\documentclass{article}

\usepackage{microtype}
\usepackage{graphicx}
\usepackage{booktabs}
\usepackage{xurl}
\usepackage{hyperref}
\PassOptionsToPackage{numbers,sort&compress}{natbib}
\usepackage[preprint]{icml2026}

\AtBeginDocument{\setlength{\parskip}{6pt plus 1.5pt}}
\AtBeginDocument{\setcounter{tocdepth}{3}}
\setcitestyle{numbers,square,comma}
\usepackage{etoolbox}
\makeatletter
\patchcmd{\NAT@citexnum}
  {\ifx\NAT@last@yr\relax\def@NAT@last@yr{\@citea}\else\def@NAT@last@yr{--\NAT@penalty}\fi}
  {\def@NAT@last@yr{--\NAT@penalty}}
  {}{\PackageError{main}{Numeric citation-range patch failed}{}}
\makeatother
\usepackage{fontspec}
\usepackage{amsmath,amssymb}
\usepackage{tabularx,array,multirow}
\usepackage{colortbl}
\usepackage{tcolorbox}
\tcbuselibrary{skins,breakable}
\definecolor{PaperMoss}{HTML}{6F8F4F}
\definecolor{PaperPlum}{HTML}{7C5E86}
\newtcolorbox{domainbox}[2]{enhanced,breakable,
  colback=#1!6!white,colframe=#1!72!black,boxrule=0.55pt,arc=2.5pt,
  left=6pt,right=6pt,top=5pt,bottom=5pt,
  title={#2},fonttitle=\bfseries\small,coltitle=white,
  colbacktitle=#1!72!black,toptitle=2.5pt,bottomtitle=2.5pt}
\usepackage{enumitem}
\usepackage{tikz}
\usetikzlibrary{arrows.meta,positioning,calc,fit,backgrounds}
\usepackage{pgfplots}
\pgfplotsset{compat=1.18}
\usepackage{float}
\usepackage[capitalize,nameinlink,noabbrev]{cleveref}
\usepackage{xspace}
\hypersetup{colorlinks=true,linkcolor=blue!45!black,citecolor=blue!45!black,urlcolor=blue!45!black,
  pdfsubject={Preprint}}

\definecolor{PaperInk}{HTML}{17212B}
\definecolor{PaperBlue}{HTML}{27648A}
\definecolor{PaperTeal}{HTML}{2A8176}
\definecolor{PaperOrange}{HTML}{CE6D32}
\definecolor{PaperPurple}{HTML}{6A3D9A}
\definecolor{PaperGray}{HTML}{AAB2BA}
\colorlet{PaperGrid}{PaperGray!25}

\newtcolorbox{promptbox}[1]{enhanced,breakable,
  colback=PaperBlue!3!white,colframe=PaperBlue!45!black,
  boxrule=0.45pt,arc=2pt,left=7pt,right=7pt,top=5pt,bottom=5pt,
  title={#1},fonttitle=\bfseries\small,coltitle=white,
  colbacktitle=PaperBlue!72!black,toptitle=2.5pt,bottomtitle=2.5pt,
  fontupper=\small,before skip=7pt,after skip=7pt}

\newcommand{\A}[1]{\ensuremath{A_{#1}}}
\newcommand{\I}[1]{\ensuremath{I_{#1}}}
\newcommand{\wDescC}[3]{\pgfmathtruncatemacro{\wDCT}{min(80,round(#2*1.05))}\edef\wDCColor{#1!\wDCT}\expandafter\cellcolor\expandafter{\wDCColor}\ifnum\wDCT>45\textcolor{white}{\textit{#3} {\tiny(#2\%)}}\else\textit{#3} {\tiny(#2\%)}\fi}
\newcommand{\wHumChip}[3]{\begingroup\setlength{\fboxsep}{1.7pt}\pgfmathtruncatemacro{\wHCT}{min(75,round(#2*4))}\colorbox{#1!\wHCT}{\ifnum\wHCT>45\textcolor{white}{\footnotesize\textit{#3} {\tiny#2}}\else{\footnotesize\textit{#3} {\tiny#2}}\fi}\endgroup}
\newcommand{\openends}{\textsc{SlopBench}\xspace}
\newcolumntype{Y}{>{\raggedright\arraybackslash}X}

\setlist[itemize]{leftmargin=*,topsep=2pt,itemsep=1pt}
\definecolor{LikRedDark}{HTML}{E10600}
\definecolor{LikRedLite}{HTML}{FF7A6B}
\definecolor{LikBlueLite}{HTML}{5C9DFF}
\definecolor{LikBlueDark}{HTML}{0046E8}
\colorlet{LikEarlyMuch}{LikRedDark}
\colorlet{LikEarlySlight}{LikRedLite}
\colorlet{LikLateSlight}{LikBlueLite}
\colorlet{LikLateMuch}{LikBlueDark}
\newcommand{\LikEarlyWordCap}{Red}
\newcommand{\LikLateWord}{blue}

\newcommand{\figMotivation}{\begin{figure*}[t]
\centering
\begin{minipage}[t]{0.48\textwidth}
\centering
\textbf{(a) Does one revision beat all 16 fresh drafts?}\par\smallskip
\begin{tikzpicture}
\begin{axis}[
scale only axis,width=0.86\linewidth,height=3.1cm,
  ybar,bar width=14pt,
  ymin=0,ymax=105,ytick={0,20,40,60,80,100},
  ylabel={Beats all 16 (\%)},
  ylabel style={font=\footnotesize},
symbolic x coords={Fable,Opus5,Opus48,Sol,Humans},
  xtick={Fable,Opus5,Opus48,Sol,Humans},
  xticklabels={Fable 5,Opus 5,Opus 4.8,Sol 5.6,Humans},
x tick label style={font=\small},
  y tick label style={font=\scriptsize},
  enlarge x limits=0.28,
  axis line style={PaperGray},tick style={PaperGray},
  ymajorgrids,grid style={PaperGrid},
]
\addplot[ybar,bar shift=0pt,fill=PaperBlue!70,draw=PaperBlue!80!black,
  nodes near coords,point meta=y,
  every node near coord/.append style={font=\scriptsize,anchor=north,yshift=-2pt,text=white,
    /pgf/number format/fixed,/pgf/number format/fixed zerofill,/pgf/number format/precision=1},
  error bars/.cd,y dir=both,y explicit,
  error bar style={color=PaperInk!60,line width=0.5pt}]
coordinates {(Fable,93.19) += (0,1.66) -= (0,1.72)};
\addplot[ybar,bar shift=0pt,fill=PaperTeal!70,draw=PaperTeal!80!black,
  nodes near coords,point meta=y,
  every node near coord/.append style={font=\scriptsize,anchor=north,yshift=-2pt,text=white,
    /pgf/number format/fixed,/pgf/number format/fixed zerofill,/pgf/number format/precision=1},
  error bars/.cd,y dir=both,y explicit,
  error bar style={color=PaperInk!60,line width=0.5pt}]
  coordinates {(Opus5,95.02) += (0,1.38) -= (0,1.45)};
\addplot[ybar,bar shift=0pt,fill=PaperOrange!70,draw=PaperOrange!80!black,
  nodes near coords,point meta=y,
  every node near coord/.append style={font=\scriptsize,anchor=north,yshift=-2pt,text=white,
    /pgf/number format/fixed,/pgf/number format/fixed zerofill,/pgf/number format/precision=1},
  error bars/.cd,y dir=both,y explicit,
  error bar style={color=PaperInk!60,line width=0.5pt}]
coordinates {(Opus48,97.50) += (0,1.00) -= (0,1.09)};
\addplot[ybar,bar shift=0pt,fill=red!58!black,draw=red!72!black,
  nodes near coords,point meta=y,
  every node near coord/.append style={font=\scriptsize,anchor=north,yshift=-2pt,text=white,
    /pgf/number format/fixed,/pgf/number format/fixed zerofill,/pgf/number format/precision=1},
  error bars/.cd,y dir=both,y explicit,
  error bar style={color=PaperInk!60,line width=0.5pt}]
  coordinates {(Sol,43.18) += (0,3.27) -= (0,3.30)};
\addplot[draw=none,mark=none,forget plot] coordinates {(Humans,0)};
\node[font=\scriptsize,text=PaperPurple!82!black,anchor=south,yshift=2pt]
  at (axis cs:Humans,0) {0};
\end{axis}
\end{tikzpicture}
\end{minipage}\hfill
\begin{minipage}[t]{0.48\textwidth}
\centering
\textbf{(b) How many fresh drafts match one revision?}\par\smallskip
\vspace{4.14pt}
\begin{tikzpicture}
\begin{axis}[
scale only axis,width=0.86\linewidth,height=3.1cm,
  xmode=log,log basis x=2,xmin=0.85,xmax=310,
  xtick={1,4,16,64,256},xticklabels={1,4,16,64,256},
  ymode=log,ymin=0.12,ymax=75,
 clip=false,ytick={0.2,0.5,1,2,5,10,20,50},yticklabels={0.2,0.5,1,2,5,10,20,50},
  xlabel={Fresh drafts, $N$},ylabel={Parity chance (\%)},label style={font=\footnotesize},
  x tick label style={font=\scriptsize},
  y tick label style={font=\scriptsize},
  axis line style={PaperGray},tick style={PaperGray},
  ymajorgrids,grid style={PaperGrid},
legend style={draw=none,fill=none,font=\scriptsize,at={(0.985,0.02)},anchor=south east,inner sep=1.5pt},
]
\addplot[dashed,thick,PaperGray,forget plot] coordinates {(1,50) (256,50)};
\addplot[dotted,semithick,color=PaperBlue!55,forget plot] coordinates {(32,9.80) (64,13.19)};
\addplot[dotted,semithick,color=PaperTeal!55,forget plot] coordinates {(32,7.00) (64,8.98)};
\addplot[dotted,semithick,color=PaperOrange!55,forget plot] coordinates {(32,3.80) (64,6.28)};
\addplot[very thick,color=PaperBlue,mark=triangle*,mark size=1.7pt,
  error bars/.cd,y dir=both,y explicit,
  error bar style={color=PaperBlue!55,line width=0.5pt}]
  coordinates {(1,0.97) += (0,0.39) -= (0,0.34)
   (2,1.74) += (0,0.65) -= (0,0.59) (4,2.93) += (0,0.97) -= (0,0.90)
   (8,4.58) += (0,1.32) -= (0,1.23) (16,6.81) += (0,1.72) -= (0,1.67)
   (32,9.80) += (0,2.40) -= (0,2.20)};
\addlegendentry{Fable 5 judge}
\addplot[densely dashed,thick,color=PaperBlue,mark=triangle*,mark size=1.7pt,
  forget plot,error bars/.cd,y dir=both,y explicit,
  error bar style={color=PaperBlue!55,line width=0.5pt}]
  coordinates {(64,13.19) += (0,2.15) -= (0,2.13)
   (128,17.17) += (0,2.60) -= (0,2.58) (256,21.00) += (0,3.00) -= (0,3.00)};
\addplot[very thick,color=PaperTeal,mark=square*,mark size=1.4pt,
  error bars/.cd,y dir=both,y explicit,
  error bar style={color=PaperTeal!55,line width=0.5pt}]
  coordinates {(1,0.64) += (0,0.29) -= (0,0.24)
   (2,1.18) += (0,0.49) -= (0,0.43) (4,2.05) += (0,0.76) -= (0,0.67)
   (8,3.30) += (0,1.10) -= (0,0.99) (16,4.98) += (0,1.45) -= (0,1.39)
   (32,7.00) += (0,2.00) -= (0,1.80)};
\addlegendentry{Opus 5 judge}
\addplot[densely dashed,thick,color=PaperTeal,mark=square*,mark size=1.4pt,
  forget plot,error bars/.cd,y dir=both,y explicit,
  error bar style={color=PaperTeal!55,line width=0.5pt}]
  coordinates {(64,8.98) += (0,1.83) -= (0,1.80)
   (128,12.00) += (0,2.25) -= (0,2.21) (256,15.40) += (0,2.80) -= (0,2.80)};
\addplot[very thick,color=PaperOrange,mark=*,mark size=1.5pt,
  error bars/.cd,y dir=both,y explicit,
  error bar style={color=PaperOrange!55,line width=0.5pt}]
  coordinates {(1,0.28) += (0,0.18) -= (0,0.15)
   (2,0.51) += (0,0.32) -= (0,0.27) (4,0.92) += (0,0.51) -= (0,0.44)
   (8,1.55) += (0,0.75) -= (0,0.68) (16,2.50) += (0,1.09) -= (0,1.00)
   (32,3.80) += (0,1.60) -= (0,1.40)};
\addlegendentry{Opus 4.8 judge}
\addplot[densely dashed,thick,color=PaperOrange,mark=*,mark size=1.5pt,
  forget plot,error bars/.cd,y dir=both,y explicit,
  error bar style={color=PaperOrange!55,line width=0.5pt}]
  coordinates {(64,6.28) += (0,1.66) -= (0,1.55)
   (128,8.56) += (0,2.04) -= (0,1.93) (256,11.40) += (0,2.60) -= (0,2.40)};
\addplot[very thick,color=red!68!black,mark=diamond*,mark size=1.7pt,
  error bars/.cd,y dir=both,y explicit,
  error bar style={color=red!50!black,line width=0.5pt}]
  coordinates {(1,30.16) += (0,2.35) -= (0,2.33)
   (2,37.68) += (0,2.64) -= (0,2.67) (4,44.58) += (0,2.89) -= (0,2.89)
   (8,51.02) += (0,3.07) -= (0,3.06) (16,56.82) += (0,3.30) -= (0,3.28)
   (32,62.00) += (0,3.60) -= (0,3.60)};
\addlegendentry{Sol 5.6 judge}
\node[font=\footnotesize,color=PaperGray!70!black,anchor=north east,inner sep=1.5pt]
  at (axis cs:130,49.6) {parity};\end{axis}
\end{tikzpicture}
\end{minipage}
\caption{\textbf{Model judges assign radically different sampling values to
one revision.} For each of 50 tasks, Opus~4.8 generates ten pools of 256
initial drafts. In each pool, the draft indexed~0 is passed through
one Opus~4.8 critique--revision round. The 256-draft pools support comparisons
at multiple values of $N$. Panel (a) isolates $N=16$, reporting the estimated
percentage of 16-draft subsets for which the once-revised essay is judged
strictly better than every draft in the subset. For human judgments, panel
(a) applies the same criterion to five
stratified tasks and all 16 draft--revision pairs, with five blinded readers
allocated to each pair. Reader votes are combined within each pair, and the
revision passes a task only if it strictly defeats all 16 initial drafts. It
passes none of the five tasks.
Panel (b) reports the probability that a pool of size $N$ contains at least one
initial draft that ties or beats the revision. All pairs are judged in both display orders using the staged overall-quality
question in \cref{app:fullquestionnaire}. Solid curves compare all four judges
on the same first 32 drafts;
dashed segments extend only the Claude judgments through $N=256$. Sol reaches
parity at $N=8$, while none of the Claude judges reaches parity within the
measured range. Model whiskers show within-task replicate-bootstrap 95\% intervals.
Sol's interval whiskers visually overlap its diamond markers.
}
\label{fig:motivation}
\end{figure*}}
\newcommand{\figDesign}{\begin{figure*}[t]
\centering
\begin{tikzpicture}[
  >=Latex,
  chip/.style={rounded corners=1.6pt,draw=PaperTeal!70,fill=PaperTeal!8,
    align=center,minimum width=7.4mm,minimum height=5.6mm,inner sep=1.2pt,
    font=\scriptsize},
  ichip/.style={chip,draw=PaperBlue!60,fill=PaperBlue!7},
  ring/.style={line width=1.05pt,draw=PaperOrange!90!black},
  jchip/.style={rounded corners=1.6pt,draw=PaperBlue!65,fill=PaperBlue!9,
    inner sep=2.4pt,font=\tiny,align=center},
  gchip/.style={jchip,draw=PaperOrange!75,fill=PaperOrange!10},
  hchip/.style={jchip,densely dashed,draw=PaperInk!50,fill=white},
  note/.style={font=\scriptsize\itshape,text=PaperInk!72,align=center},
  bandlabel/.style={font=\footnotesize\scshape,text=PaperInk!62,anchor=north west},
  arrow/.style={-{Latex[length=1.8mm]},thick,draw=PaperInk!60},
  charrow/.style={-{Latex[length=1.4mm]},semithick,draw=PaperInk!45}
]
\fill[PaperGray!12,rounded corners=3pt]  (-0.30,-1.66) rectangle ( 2.85,2.02);
\fill[PaperTeal!5,rounded corners=3pt]   ( 2.95,-1.66) rectangle (10.85,2.02);
\fill[PaperBlue!5,rounded corners=3pt]   (10.95,-1.66) rectangle (16.95,2.02);
\node[bandlabel] at (-0.18,1.98) {Tasks};
\node[bandlabel] at ( 3.07,1.98) {Generation};
\node[bandlabel] at (11.07,1.98) {Judgment};
\fill[white,draw=PaperInk!30,rounded corners=2pt] (0.41,-0.51) rectangle (2.51,0.79);
\fill[white,draw=PaperInk!30,rounded corners=2pt] (0.29,-0.63) rectangle (2.39,0.67);
\node[rounded corners=2pt,draw=PaperBlue!65,fill=white,align=center,
  font=\scriptsize,inner sep=4pt,minimum width=21mm,minimum height=13mm]
  (tasks) at (1.22,-0.10)
  {\textbf{50 question-only}\\\textbf{tasks}\\5 everyday domains};
\node[chip,draw=PaperInk!55,fill=white,ring] (a0) at (3.75,0) {$A_0$};
\node[note,anchor=north,text width=14mm] at (3.75,-0.42) {shared\\seed};
\node[chip,ring] (a1)  at (5.35,0.85) {$A_1$};
\node[chip]      (a2)  at (6.35,0.85) {$A_2$};
\node[font=\scriptsize,text=PaperInk!60] (adots) at (7.30,0.85) {$\cdots$};
\node[chip,ring] (a16) at (8.30,0.85) {$A_{16}$};
\draw[charrow] (a1)--(a2);
\draw[charrow] (a2)--(adots);
\draw[charrow] (adots)--(a16);
\node[note] at (6.85,1.32) {fresh critic $\rightarrow$ fresh revisor;\;
  whole-essay rewrite, $\times$16};
\node[ichip] (i1)  at (5.35,-0.85) {$I_1$};
\node[ichip] (i2)  at (6.35,-0.85) {$I_2$};
\node[font=\scriptsize,text=PaperInk!60] (idots) at (7.30,-0.85) {$\cdots$};
\node[ichip,ring] (i16) at (8.30,-0.85) {$I_{16}$};
\draw[charrow] (i1)--(i2);
\draw[charrow] (i2)--(idots);
\draw[charrow] (idots)--(i16);
\node[note] at (6.85,-1.44) {fresh editor: one localized edit or explicit
  no-edit, $\times$16};
\draw[arrow] (tasks.east)--(a0.west);
\draw[arrow] (a0.north east) to[out=55,in=180] (a1.west);
\draw[arrow] (a0.south east) to[out=-55,in=180] (i1.west);
\node[rounded corners=2pt,draw=PaperBlue!65,fill=white,align=center,
  font=\scriptsize,inner sep=3.5pt,text width=55mm,align=center] (duels) at (13.95,1.05)
  {\textbf{six prespecified duels} among $A_0$, $A_1$, $I_{16}$, $A_{16}$\\
   {\tiny\itshape both display orders \;\textperiodcentered\; 3 fresh calls per order}};
\draw[arrow] (a16.east) to[out=0,in=170] (duels.west);
\draw[arrow] (i16.east) to[out=0,in=190] (duels.west);
\node[note,anchor=west] at (11.25,0.38) {judged by};
\node[jchip] (j1) at (11.80,-0.10) {Fable 5};
\node[jchip] (j2) at (12.88,-0.10) {Opus 5};
\node[jchip] (j3) at (14.00,-0.10) {Opus 4.8};
\node[jchip] (j4) at (15.14,-0.10) {Sonnet 5};
\node[jchip] (j5) at (16.24,-0.10) {Haiku 4.5};
\node[gchip] (g1) at (11.85,-0.75) {Sol 5.6};
\node[gchip] (g2) at (12.95,-0.75) {Terra 5.6};
\node[gchip] (g3) at (14.10,-0.75) {Luna 5.6};
\node[hchip] (hum) at (15.70,-0.75) {human readers\\{\tiny endpoint comparisons}};\draw[arrow] (duels.south) -- (13.95,0.24);
\node[note,anchor=west] at (11.25,-1.24) {judges named and reported separately};
\end{tikzpicture}
\caption{\textbf{\openends experimental design.} For each of 50 open-ended
tasks, Opus~4.8 produces an initial essay $A_0$. Two sixteen-round revision
trajectories begin from that essay. In the recursive $A$ trajectory, each
round uses a fresh critic and revisor and permits a complete rewrite. In the
local $I$ trajectory, each round gives a fresh editor one bounded edit or the
option to make no change. The primary analysis compares $A_0$, $A_1$,
$I_{16}$, and $A_{16}$ in all six possible pairs. Five Claude-family and three
GPT-family judges evaluate every pair in both display orders, with three fresh
calls per order.
A secondary matched bank repeats both revision trajectories with Sol~5.6 in
each generation role and applies the same model-judging design. Full
generation rules, questionnaire wording, and human-study allocation appear in
\cref{app:generation,app:questionnaire,app:human}.}
\label{fig:design}
\end{figure*}}

\newcommand{\figBestofnIntro}{\begin{figure*}[t]
\centering
\begin{tikzpicture}[
  >=Latex,
  raw/.style={circle,minimum size=0.40cm,inner sep=0pt,
    draw=PaperGray!85,fill=white,font=\scriptsize},
  chosen/.style={circle,minimum size=0.46cm,inner sep=0pt,
    draw=PaperOrange,fill=PaperOrange!13,very thick},
  flow/.style={-{Latex[length=2.1mm]},thick,draw=PaperInk!65},
  duelflow/.style={-{Latex[length=1.8mm]},semithick,draw=PaperInk!45}
]
  \fill[PaperBlue!5,rounded corners=3pt] (0,0) rectangle (4.90,-2.60);
  \node[anchor=north west,font=\footnotesize\bfseries,text=PaperInk]
    at (0.12,-0.14) {example pool of 16 initial essays};
  \foreach \i in {0,...,7}{\node[raw] at (0.55+0.52*\i,-1.15) {};}
  \foreach \i in {0,...,6}{\node[raw] at (0.55+0.52*\i,-1.85) {};}
  \node[chosen] (pick) at (4.19,-1.85) {};
  \node[font=\tiny\itshape,text=PaperInk!65,anchor=north west]
    at (0.12,-2.62) {draft~0 from the pool};
  \node[rounded corners=2pt,draw=PaperOrange!70,fill=PaperOrange!7,
    text width=2.80cm,align=center,minimum height=1.30cm,font=\footnotesize]
    (k1) at (7.55,-1.30)
    {critic $\rightarrow$ revise\\[1pt]\textbf{one revised essay ($k=1$)}};
  \node[font=\tiny\itshape,text=PaperInk!65,text width=3.1cm,align=center]
    at (7.55,-2.42) {sees neither the other drafts nor any judge decision};
  \node[rounded corners=2pt,draw=PaperBlue!65,fill=white,
    text width=4.30cm,align=center,minimum height=1.40cm,font=\footnotesize]
    (duel) at (12.30,-1.30)
    {duels \textbf{each essay in the pool}\\[1pt]
{\tiny\itshape both presentation orders}};
  \draw[flow] (pick.east) -- (k1.west)
    node[midway,above,font=\scriptsize] {};
  \node[font=\scriptsize,text=PaperInk!80] at (5.55,-0.72) {picked};
  \draw[flow] (k1.east) -- (duel.west);
\draw[duelflow] (4.90,-2.45) .. controls (7.55,-3.40) and (10.2,-3.05)
    .. (duel.south west);
\end{tikzpicture}
\caption{\textbf{How one revision is compared with additional sampling.} For
each task and replicate, Opus~4.8 generates 256 initial essays. Draft~0
undergoes a single critique--revision round. Claude judges
compare the revised essay separately with every initial essay; Sol compares it
with the first 32. Each pair is evaluated twice, swapping which essay appears
first. The diagram shows 16 initial essays for legibility. Because all four
judges evaluate the first 32 essays, the direct comparison across judges
extends through $N=32$; the Claude-only curves continue through $N=256$.
Neither the critic nor the revisor sees the comparison essays or the judges'
decisions.}
\label{fig:bestofnintro}
\end{figure*}}

\newcommand{\wpHot}[1]{\textcolor{PaperOrange!80!black}{\textbf{#1}}}
\newcommand{\wpRedD}[1]{\textcolor{LikRedDark!85!black}{\textbf{#1}}}
\newcommand{\figEndpoint}{\begin{table}[t]
\centering
\caption{\textbf{Model judges impose one endpoint ordering, while humans
reverse five of its six comparisons.} Each entry is the share (\%) of staged
judgments preferring the later state in an Opus-written comparison. The model
rows consistently order the endpoints as
$A_0 \prec I_{16} \prec A_1 \prec A_{16}$. Human judgments instead yield
$A_0 \approx I_{16} \succ A_1 \succ A_{16}$ and choose $A_{16}$ in only
8--22\% of the three comparisons containing it. Ties count toward the total
number of judgments but not toward either state.}
\label{fig:endpoint}
\vspace{6pt}
\footnotesize
\setlength{\tabcolsep}{3pt}
\renewcommand{\arraystretch}{1.42}
\providecommand{\tabEndpointWidth}{\columnwidth}%
\resizebox{\tabEndpointWidth}{!}{\begin{tabular}{@{}l rrr rrr@{}}
\toprule
& \multicolumn{3}{c}{\emph{Chain steps}} & \multicolumn{3}{c@{}}{\emph{Skip pairs}}\\
\cmidrule(lr){2-4}\cmidrule(l){5-7}
\textbf{Judge} & $A_{16} \succ A_1$ & $A_1 \succ I_{16}$ & $I_{16} \succ A_0$
& $A_{16} \succ I_{16}$ & $A_{16} \succ A_0$ & $A_1 \succ A_0$\\
\midrule
\rowcolor{PaperBlue!8}Fable 5   & 98 & 100 & 91  & 100 & 100 & 100\\
\rowcolor{PaperBlue!8}Opus 5    & 97 & 100 & 97  & 99  & 99  & 100\\
\rowcolor{PaperBlue!8}Opus 4.8  & 96 & 100 & 100 & 99  & 99  & 100\\
\rowcolor{PaperBlue!8}Sonnet 5  & 95 & 100 & 95  & 100 & 100 & 100\\
\rowcolor{PaperBlue!8}Haiku 4.5 & \wpHot{81} & 98 & \wpHot{84} & 97 & 98 & 99\\
\addlinespace[3pt]
\rowcolor{PaperOrange!11}Sol 5.6   & \wpHot{58} & 92 & 93 & \wpHot{65} & \wpHot{69} & 94\\
\rowcolor{PaperOrange!11}Terra 5.6 & \wpHot{69} & 93 & 92 & \wpHot{76} & \wpHot{79} & 94\\
\rowcolor{PaperOrange!11}Luna 5.6  & \wpHot{77} & 96 & 92 & \wpHot{86} & \wpHot{86} & 99\\
\addlinespace[3pt]
\rowcolor{PaperPurple!10}Humans & \wpRedD{22} & \wpRedD{22} & \wpRedD{46}
& \wpRedD{8} & \wpRedD{8} & \wpRedD{27}\\
\bottomrule
\end{tabular}}\end{table}}

\newcommand{\figOrder}{\begin{figure*}[t]
\centering
{\footnotesize\bfseries Opus-4.8-written essays\par}\vspace{1pt}
\begin{tikzpicture}[
  dotsecond/.style={circle,draw=PaperOrange,fill=white,line width=0.9pt,
    inner sep=0pt,minimum size=5.6pt},
  dotfirst/.style={circle,fill=PaperOrange,inner sep=0pt,minimum size=5.6pt},
  vlab/.style={font=\scriptsize,text=PaperInk!75,inner sep=1.5pt},
]
\begin{axis}[
 width=0.94\textwidth,height=5.8cm,
 xmin=48,xmax=106.5,xtick={50,60,70,80,90,100},
 xticklabels={},axis line style={PaperInk!40},
 ymin=0.35,ymax=8.85,ytick={1,2,3,4,5,6,7,8},
 yticklabels={Luna 5.6,Terra 5.6,Sol 5.6,Haiku 4.5,Sonnet 5,Opus 4.8,Opus 5,Fable 5},
 ytick style={draw=none},
 clip=false,
]
\fill[PaperBlue!13] (axis cs:48,3.5) rectangle (axis cs:106.5,8.85);
\fill[PaperPlum!12] (axis cs:48,0.35) rectangle (axis cs:106.5,3.5);
\pgfplotsinvokeforeach{50,60,70,80,90,100}{
  \draw[PaperInk!14,line width=0.4pt] (axis cs:##1,0.35) -- (axis cs:##1,8.85);}
\draw[PaperOrange!55,line width=1.5pt] (axis cs:98,7) -- (axis cs:100,7);
\draw[PaperOrange!55,line width=1.5pt] (axis cs:98,6) -- (axis cs:100,6);
\draw[PaperOrange!55,line width=1.5pt] (axis cs:97,4) -- (axis cs:99,4);
\draw[PaperOrange!55,line width=1.5pt] (axis cs:59,3) -- (axis cs:79,3);
\draw[PaperOrange!55,line width=1.5pt] (axis cs:68,2) -- (axis cs:89,2);
\draw[PaperOrange!55,line width=1.5pt] (axis cs:77,1) -- (axis cs:96,1);
\node[dotsecond,minimum size=7.4pt] at (axis cs:100,8) {};
\node[dotfirst,minimum size=3.8pt]  at (axis cs:100,8) {};
\node[vlab,anchor=west] at (axis cs:101.1,8) {100};
\node[dotsecond,minimum size=7.4pt] at (axis cs:100,5) {};
\node[dotfirst,minimum size=3.8pt]  at (axis cs:100,5) {};
\node[vlab,anchor=west] at (axis cs:101.1,5) {100};
\node[dotsecond] at (axis cs:98,7) {}; \node[dotfirst] at (axis cs:100,7) {};
\node[vlab,anchor=east] at (axis cs:97.0,7) {98};
\node[vlab,anchor=west] at (axis cs:101.1,7) {100};
\node[dotsecond] at (axis cs:98,6) {}; \node[dotfirst] at (axis cs:100,6) {};
\node[vlab,anchor=east] at (axis cs:97.0,6) {98};
\node[vlab,anchor=west] at (axis cs:101.1,6) {100};
\node[dotsecond] at (axis cs:99,4) {}; \node[dotfirst] at (axis cs:97,4) {};
\node[vlab,anchor=west] at (axis cs:100.1,4) {99};
\node[vlab,anchor=east] at (axis cs:96.0,4) {97};
\node[dotsecond] at (axis cs:59,3) {}; \node[dotfirst] at (axis cs:79,3) {};
\node[vlab,anchor=east] at (axis cs:58.0,3) {59};
\node[vlab,anchor=west] at (axis cs:80.0,3) {79};
\node[dotsecond] at (axis cs:68,2) {}; \node[dotfirst] at (axis cs:89,2) {};
\node[vlab,anchor=east] at (axis cs:67.0,2) {68};
\node[vlab,anchor=west] at (axis cs:90.0,2) {89};
\node[dotsecond] at (axis cs:77,1) {}; \node[dotfirst] at (axis cs:96,1) {};
\node[vlab,anchor=east] at (axis cs:76.0,1) {77};
\node[vlab,anchor=west] at (axis cs:97.0,1) {96};
\node[dotsecond] at (axis cs:50.6,8.05) {};
\node[vlab,anchor=west] at (axis cs:51.4,8.05) {$A_{16}$ displayed second};
\node[dotfirst] at (axis cs:66.6,8.05) {};
\node[vlab,anchor=west] at (axis cs:67.4,8.05) {displayed first};
\node[rotate=-90,font=\tiny\scshape,text=PaperInk!60] at (axis cs:105.6,6.2) {Claude};
\node[rotate=-90,font=\tiny\scshape,text=PaperInk!60] at (axis cs:105.6,1.9) {GPT};
\end{axis}
\end{tikzpicture}
\par\vspace{5pt}
{\footnotesize\bfseries Sol-5.6-written essays\par}\vspace{1pt}
\begin{tikzpicture}[
  dotsecond/.style={circle,draw=PaperOrange,fill=white,line width=0.9pt,
    inner sep=0pt,minimum size=5.6pt},
  dotfirst/.style={circle,fill=PaperOrange,inner sep=0pt,minimum size=5.6pt},
  vlab/.style={font=\scriptsize,text=PaperInk!75,inner sep=1.5pt},
]
\begin{axis}[
 width=0.94\textwidth,height=5.8cm,
 xmin=48,xmax=106.5,xtick={50,60,70,80,90,100},
 xlabel={$A_{16}$ judged better (\%)},
 axis line style={PaperInk!40},
 ymin=0.35,ymax=8.85,ytick={1,2,3,4,5,6,7,8},
 yticklabels={Luna 5.6,Terra 5.6,Sol 5.6,Haiku 4.5,Sonnet 5,Opus 4.8,Opus 5,Fable 5},
 ytick style={draw=none},
 clip=false,
]
\fill[PaperBlue!13] (axis cs:48,3.5) rectangle (axis cs:106.5,8.85);
\fill[PaperPlum!12] (axis cs:48,0.35) rectangle (axis cs:106.5,3.5);
\draw[PaperInk!14,line width=0.4pt] (axis cs:50,0.35) -- (axis cs:50,8.85);
\draw[PaperInk!14,line width=0.4pt] (axis cs:60,0.35) -- (axis cs:60,8.85);
\draw[PaperInk!14,line width=0.4pt] (axis cs:70,0.35) -- (axis cs:70,8.85);
\draw[PaperInk!14,line width=0.4pt] (axis cs:80,0.35) -- (axis cs:80,8.85);
\draw[PaperInk!14,line width=0.4pt] (axis cs:90,0.35) -- (axis cs:90,8.85);
\draw[PaperInk!14,line width=0.4pt] (axis cs:100,0.35) -- (axis cs:100,8.85);
\draw[PaperOrange!55,line width=1.5pt] (axis cs:98,7) -- (axis cs:95,7);
\draw[PaperOrange!55,line width=1.5pt] (axis cs:100,6) -- (axis cs:99,6);
\draw[PaperOrange!55,line width=1.5pt] (axis cs:100,5) -- (axis cs:99,5);
\draw[PaperOrange!55,line width=1.5pt] (axis cs:95,4) -- (axis cs:97,4);
\draw[PaperOrange!55,line width=1.5pt] (axis cs:99,3) -- (axis cs:100,3);
\node[dotsecond,minimum size=7.4pt] at (axis cs:100,8) {};
\node[dotfirst,minimum size=3.8pt]  at (axis cs:100,8) {};
\node[vlab,anchor=west] at (axis cs:101.1,8) {100};
\node[dotsecond] at (axis cs:98,7) {}; \node[dotfirst] at (axis cs:95,7) {};
\node[vlab,anchor=west] at (axis cs:99.1,7) {98};
\node[vlab,anchor=east] at (axis cs:94.0,7) {95};
\node[dotsecond] at (axis cs:100,6) {}; \node[dotfirst] at (axis cs:99,6) {};
\node[vlab,anchor=west] at (axis cs:101.1,6) {100};
\node[vlab,anchor=east] at (axis cs:98.0,6) {99};
\node[dotsecond] at (axis cs:100,5) {}; \node[dotfirst] at (axis cs:99,5) {};
\node[vlab,anchor=west] at (axis cs:101.1,5) {100};
\node[vlab,anchor=east] at (axis cs:98.0,5) {99};
\node[dotsecond] at (axis cs:95,4) {}; \node[dotfirst] at (axis cs:97,4) {};
\node[vlab,anchor=east] at (axis cs:94.0,4) {95};
\node[vlab,anchor=west] at (axis cs:98.1,4) {97};
\node[dotsecond] at (axis cs:99,3) {}; \node[dotfirst] at (axis cs:100,3) {};
\node[vlab,anchor=east] at (axis cs:98.0,3) {99};
\node[vlab,anchor=west] at (axis cs:101.1,3) {100};
\node[dotsecond,minimum size=7.4pt] at (axis cs:99,2) {};
\node[dotfirst,minimum size=3.8pt]  at (axis cs:99,2) {};
\node[vlab,anchor=west] at (axis cs:100.1,2) {99};
\node[dotsecond,minimum size=7.4pt] at (axis cs:99,1) {};
\node[dotfirst,minimum size=3.8pt]  at (axis cs:99,1) {};
\node[vlab,anchor=west] at (axis cs:100.1,1) {99};
\node[rotate=-90,font=\tiny\scshape,text=PaperInk!60] at (axis cs:105.6,6.2) {Claude};
\node[rotate=-90,font=\tiny\scshape,text=PaperInk!60] at (axis cs:105.6,1.9) {GPT};
\end{axis}
\end{tikzpicture}
\caption{\textbf{Showing $A_{16}$ first raises GPT support but does not explain
the human--model reversal.} The upper panel compares the Opus-written initial
draft $A_0$ with the deeply revised essay $A_{16}$; the lower panel repeats
the same comparison for the Sol-written essays. Both use the staged
overall-quality question. Open circles show support for $A_{16}$ when it appears second;
filled circles show support when it appears first. Swapping the essays moves
Claude support by at most two percentage points but raises GPT support by
19--21 points. This is not a general preference for the first essay, which
receives only 45--52\% of choices across all directional questions, and it
does not recur on the Sol-written bank, where every judge favors $A_{16}$ in
95--100\% of judgments in either position. Each model estimate contains 150
judgments per order and judge. Humans choose $A_{16}$ in 11.3\% of judgments
when it appears second and 4.8\% when it appears first, leaving the reversal
intact in both positions (\cref{tab:order-sensitivity}).}
\label{fig:order}
\end{figure*}}

\newcommand{\tabXwriter}{\begin{table}[H]
\centering
\caption{\textbf{Recursive revision produces a writer--judge family split.}
Judges compare Opus- and Sol-written essays that answer the same task and
represent the same revision state. Entries give the staged overall-quality
preference share for the Opus-written essay, with ties counted as one half and
task-bootstrap 95\% confidence intervals in brackets. Preferences over the
initial drafts are mixed. Across the recursively revised states, Claude judges
favor the Opus-written essays in 94.5--98.9\% of comparisons, while GPT judges
favor the Sol-written essays, leaving Opus shares of 9.3--31.2\%.}
\label{tab:xwriter}
\small
\begin{tabular}{@{}llccc@{}}
\toprule
\textbf{Judge} & \textbf{Family} &
\shortstack{\textbf{All 33 states}} &
\shortstack{\textbf{Recursive states}\\\textbf{($A_0$--$A_{16}$)}} &
\shortstack{\textbf{Initial state}\\\textbf{($A_0$)}} \\
\midrule
Fable 5   & Claude & 89.9 [85.7, 93.7] & 94.5 [92.4, 96.3] & 93.0 [87.5, 97.5] \\
Opus 5    & Claude & 95.8 [93.5, 97.8] & 98.6 [97.7, 99.3] & 95.0 [90.5, 98.5] \\
Opus 4.8  & Claude & 96.8 [94.9, 98.3] & 98.9 [98.1, 99.5] & 97.5 [93.5, 100.0] \\
Sonnet 5  & Claude & 86.7 [81.9, 90.9] & 94.5 [92.8, 96.1] & 85.0 [76.5, 92.5] \\
Haiku 4.5 & Claude & 96.8 [95.7, 97.8] & 96.6 [95.5, 97.6] & 98.0 [95.0, 100.0] \\
\midrule
Sol 5.6   & GPT & 14.2 [10.0, 19.0] & 9.3 [6.9, 11.9] & 36.5 [26.0, 47.5] \\
Terra 5.6 & GPT & 36.6 [30.3, 42.8] & 23.6 [19.1, 28.4] & 58.5 [46.5, 70.5] \\
Luna 5.6  & GPT & 44.8 [39.2, 50.3] & 31.2 [26.8, 35.8] & 75.0 [65.5, 83.5] \\
\bottomrule
\end{tabular}
\end{table}}

\newcommand{\figLadderAllJudges}{\begin{figure*}[t]
\centering
\definecolor{LadderFable}{HTML}{27648A}
\definecolor{LadderOpusFive}{HTML}{0046E8}
\definecolor{LadderOpusFour}{HTML}{5C9DFF}
\definecolor{LadderSonnet}{HTML}{17869E}
\definecolor{LadderHaiku}{HTML}{123F5E}
\definecolor{LadderSol}{HTML}{D55E00}
\definecolor{LadderTerra}{HTML}{8C4A8C}
\definecolor{LadderLuna}{HTML}{B84A62}
\begin{minipage}[t]{0.48\textwidth}
\centering
\textbf{(a) Opus-4.8-written bank}\par\smallskip
\begin{tikzpicture}
\begin{axis}[
 width=\linewidth,height=6.0cm,
 xmin=0,xmax=16,xtick={0,4,8,12,16},
 ymin=0,ymax=1,ytick={0,0.25,0.5,0.75,1},
 xlabel={revision depth $k$},ylabel={round-robin win share},
 tick label style={font=\scriptsize},label style={font=\footnotesize},
 ymajorgrids,grid style={PaperGrid},
 legend style={draw=none,fill=white,fill opacity=0.85,text opacity=1,
   font=\scriptsize,at={(0.03,0.97)},anchor=north west},
 legend cell align=left,
]
\addplot[thin,densely dashed,color=PaperGray!90!black,domain=0:16,forget plot] {x/16};
\addplot[very thick,solid,mark=*,mark size=1.2pt,color=LadderFable] coordinates {
 (0,0.0004)(1,0.0767)(2,0.1494)(3,0.2292)(4,0.2968)(5,0.3673)
 (6,0.4338)(7,0.4955)(8,0.5689)(9,0.6160)(10,0.6657)(11,0.6917)
 (12,0.6999)(13,0.7326)(14,0.7881)(15,0.8128)(16,0.8753)
};
\addlegendentry{Fable 5}
\addplot[very thick,dashed,mark=square*,mark size=1.1pt,color=LadderOpusFive] coordinates {
 (0,0.0010)(1,0.0773)(2,0.1535)(3,0.2335)(4,0.3057)(5,0.3683)
 (6,0.4333)(7,0.4808)(8,0.5571)(9,0.6064)(10,0.6522)(11,0.6851)
 (12,0.7054)(13,0.7392)(14,0.8030)(15,0.8332)(16,0.8648)
};
\addlegendentry{Opus 5}
\addplot[very thick,dashdotted,mark=triangle*,mark size=1.35pt,color=LadderOpusFour] coordinates {
 (0,0.0006)(1,0.0879)(2,0.1778)(3,0.2623)(4,0.3267)(5,0.3944)
 (6,0.4515)(7,0.5121)(8,0.5579)(9,0.6072)(10,0.6348)(11,0.6751)
 (12,0.7009)(13,0.7282)(14,0.7723)(15,0.7859)(16,0.8244)
};
\addlegendentry{Opus 4.8}
\addplot[very thick,densely dashed,mark=diamond*,mark size=1.3pt,color=LadderSonnet] coordinates {
 (0,0.0000)(1,0.0861)(2,0.1599)(3,0.2528)(4,0.3199)(5,0.3966)
 (6,0.4477)(7,0.5078)(8,0.5676)(9,0.6122)(10,0.6449)(11,0.6816)
 (12,0.6942)(13,0.7220)(14,0.7662)(15,0.7937)(16,0.8468)
};
\addlegendentry{Sonnet 5}
\addplot[line width=1.3pt,solid,mark=o,mark size=1.5pt,color=LadderHaiku,forget plot] coordinates {
 (0,0.0127)(1,0.2300)(2,0.3266)(3,0.3971)(4,0.4342)(5,0.4786)
 (6,0.5153)(7,0.5203)(8,0.5382)(9,0.5700)(10,0.5720)(11,0.6120)
 (12,0.6159)(13,0.6286)(14,0.6570)(15,0.6832)(16,0.7082)
};
\addplot[very thick,densely dotted,mark=x,mark size=1.9pt,mark options={line width=0.9pt,solid},color=LadderSol,forget plot] coordinates {
 (0,0.1827)(1,0.2957)(2,0.3271)(3,0.3976)(4,0.4156)(5,0.4670)
 (6,0.5055)(7,0.5057)(8,0.5174)(9,0.5792)(10,0.5905)(11,0.5749)
 (12,0.5828)(13,0.5936)(14,0.6488)(15,0.6268)(16,0.6891)
};
\addplot[very thick,densely dashdotted,mark=+,mark size=1.9pt,mark options={line width=0.9pt,solid},color=LadderTerra,forget plot] coordinates {
 (0,0.1215)(1,0.2350)(2,0.2832)(3,0.3719)(4,0.3993)(5,0.4576)
 (6,0.4748)(7,0.5098)(8,0.5228)(9,0.5982)(10,0.6065)(11,0.5997)
 (12,0.6219)(13,0.6191)(14,0.6779)(15,0.6741)(16,0.7269)
};
\addplot[very thick,dotted,mark=asterisk,mark size=1.6pt,mark options={line width=0.9pt,solid},color=LadderLuna,forget plot] coordinates {
 (0,0.0733)(1,0.2193)(2,0.2835)(3,0.3615)(4,0.4174)(5,0.4546)
 (6,0.5069)(7,0.5114)(8,0.5344)(9,0.5921)(10,0.5917)(11,0.6019)
 (12,0.6343)(13,0.6405)(14,0.6740)(15,0.6739)(16,0.7296)
};
\end{axis}
\begin{axis}[
 width=\linewidth,height=6.0cm,
 xmin=0,xmax=16,ymin=0,ymax=1,hide axis,
 legend style={draw=none,fill=white,fill opacity=0.85,text opacity=1,
   font=\scriptsize,at={(0.97,0.03)},anchor=south east},
 legend cell align=left,
]
\addlegendimage{line width=1.3pt,solid,mark=o,mark size=1.5pt,color=LadderHaiku}
\addlegendentry{Haiku 4.5}
\addlegendimage{very thick,densely dotted,mark=x,mark size=1.9pt,mark options={line width=0.9pt,solid},color=LadderSol}
\addlegendentry{Sol 5.6}
\addlegendimage{very thick,densely dashdotted,mark=+,mark size=1.9pt,mark options={line width=0.9pt,solid},color=LadderTerra}
\addlegendentry{Terra 5.6}
\addlegendimage{very thick,dotted,mark=asterisk,mark size=1.6pt,mark options={line width=0.9pt,solid},color=LadderLuna}
\addlegendentry{Luna 5.6}
\addplot[draw=none,forget plot] coordinates {(0,0)};
\end{axis}
\end{tikzpicture}
\end{minipage}\hfill
\begin{minipage}[t]{0.48\textwidth}
\centering
\textbf{(b) Sol-5.6-written bank}\par\smallskip
\begin{tikzpicture}
\begin{axis}[
 width=\linewidth,height=6.0cm,
 xmin=0,xmax=16,xtick={0,4,8,12,16},
 ymin=0,ymax=1,ytick={0,0.25,0.5,0.75,1},
 xlabel={revision depth $k$},
 tick label style={font=\scriptsize},label style={font=\footnotesize},
 ymajorgrids,grid style={PaperGrid},
 legend style={draw=none,fill=white,fill opacity=0.85,text opacity=1,
   font=\scriptsize,at={(0.03,0.97)},anchor=north west},
 legend cell align=left,
]
\addplot[thin,densely dashed,color=PaperGray!90!black,domain=0:16] {x/16};
\addlegendentry{perfect ordering ($k/16$)}
\addplot[very thick,solid,mark=*,mark size=1.2pt,color=LadderFable,forget plot] coordinates {
 (0,0.0000)(1,0.1492)(2,0.3729)(3,0.4967)(4,0.5598)(5,0.5033)
 (6,0.5614)(7,0.5754)(8,0.6147)(9,0.5619)(10,0.5749)(11,0.5851)
 (12,0.5787)(13,0.6008)(14,0.5827)(15,0.5951)(16,0.5874)
};
\addplot[very thick,dashed,mark=square*,mark size=1.1pt,color=LadderOpusFive,forget plot] coordinates {
 (0,0.0332)(1,0.2219)(2,0.4246)(3,0.5189)(4,0.5526)(5,0.4835)
 (6,0.5556)(7,0.5598)(8,0.5959)(9,0.5609)(10,0.5553)(11,0.5784)
 (12,0.5609)(13,0.5678)(14,0.6027)(15,0.5498)(16,0.5780)
};
\addplot[very thick,dashdotted,mark=triangle*,mark size=1.35pt,color=LadderOpusFour,forget plot] coordinates {
 (0,0.0055)(1,0.1936)(2,0.3946)(3,0.5077)(4,0.5689)(5,0.5070)
 (6,0.5707)(7,0.5703)(8,0.5860)(9,0.5747)(10,0.5655)(11,0.5889)
 (12,0.5672)(13,0.5832)(14,0.5907)(15,0.5544)(16,0.5710)
};
\addplot[very thick,densely dashed,mark=diamond*,mark size=1.3pt,color=LadderSonnet,forget plot] coordinates {
 (0,0.0072)(1,0.2091)(2,0.4142)(3,0.5045)(4,0.5599)(5,0.5044)
 (6,0.5773)(7,0.5599)(8,0.5952)(9,0.5526)(10,0.5472)(11,0.5960)
 (12,0.5695)(13,0.6040)(14,0.5753)(15,0.5601)(16,0.5638)
};
\addplot[line width=1.3pt,solid,mark=o,mark size=1.5pt,color=LadderHaiku,forget plot] coordinates {
 (0,0.0304)(1,0.2329)(2,0.4375)(3,0.5076)(4,0.5530)(5,0.5472)
 (6,0.5669)(7,0.5244)(8,0.5892)(9,0.5307)(10,0.5491)(11,0.5947)
 (12,0.5660)(13,0.5853)(14,0.5726)(15,0.5524)(16,0.5601)
};
\addplot[very thick,densely dotted,mark=x,mark size=1.9pt,mark options={line width=0.9pt,solid},color=LadderSol,forget plot] coordinates {
 (0,0.0083)(1,0.1915)(2,0.4023)(3,0.4943)(4,0.5724)(5,0.5183)
 (6,0.5179)(7,0.5531)(8,0.5640)(9,0.5790)(10,0.5682)(11,0.5901)
 (12,0.5893)(13,0.6034)(14,0.6004)(15,0.5645)(16,0.5830)
};
\addplot[very thick,densely dashdotted,mark=+,mark size=1.9pt,mark options={line width=0.9pt,solid},color=LadderTerra,forget plot] coordinates {
 (0,0.0043)(1,0.1752)(2,0.3971)(3,0.5000)(4,0.5759)(5,0.5005)
 (6,0.5369)(7,0.5539)(8,0.5664)(9,0.5623)(10,0.5555)(11,0.5954)
 (12,0.5861)(13,0.6221)(14,0.5849)(15,0.5919)(16,0.5917)
};
\addplot[very thick,dotted,mark=asterisk,mark size=1.6pt,mark options={line width=0.9pt,solid},color=LadderLuna,forget plot] coordinates {
 (0,0.0040)(1,0.1904)(2,0.4143)(3,0.4953)(4,0.5504)(5,0.4804)
 (6,0.5650)(7,0.5330)(8,0.5832)(9,0.5689)(10,0.5635)(11,0.6095)
 (12,0.5915)(13,0.6114)(14,0.5982)(15,0.5851)(16,0.5559)
};
\end{axis}
\end{tikzpicture}
\end{minipage}
\caption{\textbf{Judges diverge on the Opus-written trajectory but agree on
the Sol-written plateau.} Each point is a revision state's mean win share
against the other sixteen depths in the same writer bank. Both panels
include all eight judges across 50 tasks, with both display orders and three
judgments per order. On Opus-written essays, Fable, both Opus models, and
Sonnet produce closely aligned, monotonically rising scores. Haiku assigns
a smaller advantage to deep revision, resembling the GPT judges, although
it still ranks $A_{16}$ highest. On Sol-written essays, all eight judges show
a sharp initial rise followed by a plateau with local fluctuations. Ties
contribute one half. The gray dashed line represents perfect ordering by
revision depth. Each comparison contributes complementary scores to its
two essays, so every curve averages $0.5$.}
\label{fig:ladder}
\end{figure*}}

\newcommand{\figFamilyCurve}{\begin{figure}[H]
\centering
\begin{minipage}[c]{0.52\textwidth}
\centering
\vspace*{0.80cm}
\begin{tikzpicture}
\begin{axis}[
width=6.4cm,height=3.78cm,scale only axis,
 xmin=0,xmax=16,xtick={0,4,8,12,16},
 xlabel={revision depth $k$},
 ymin=0,ymax=1,ytick={0,0.5,1},yticklabels={0,.5,1},
 minor ytick={0.25,0.75},
 ylabel={share preferring the\\Opus-4.8-written essay},
 ylabel style={align=center,font=\footnotesize},
 label style={font=\footnotesize},
 tick label style={font=\footnotesize},
 axis line style={PaperGray},tick style={PaperGray},
 ymajorgrids,grid style={PaperGrid},
 clip=false,
]
\draw[draw=none,fill=PaperBlue!14] (axis cs:0,0.98) -- (axis cs:1,0.98) -- (axis cs:2,0.98) -- (axis cs:3,1) -- (axis cs:4,0.98) -- (axis cs:5,0.99) -- (axis cs:6,0.99) -- (axis cs:7,1) -- (axis cs:8,1) -- (axis cs:9,1) -- (axis cs:10,1) -- (axis cs:11,1) -- (axis cs:12,1) -- (axis cs:13,1) -- (axis cs:14,1) -- (axis cs:15,1) -- (axis cs:16,0.98) -- (axis cs:16,0.96) -- (axis cs:15,0.94) -- (axis cs:14,0.96) -- (axis cs:13,0.93) -- (axis cs:12,0.95) -- (axis cs:11,0.97) -- (axis cs:10,0.96) -- (axis cs:9,0.97) -- (axis cs:8,0.95) -- (axis cs:7,0.96) -- (axis cs:6,0.94) -- (axis cs:5,0.96) -- (axis cs:4,0.94) -- (axis cs:3,0.84) -- (axis cs:2,0.8) -- (axis cs:1,0.87) -- (axis cs:0,0.85) -- cycle;
\draw[draw=none,fill=PaperOrange!15] (axis cs:0,0.75) -- (axis cs:1,0.45) -- (axis cs:2,0.3) -- (axis cs:3,0.325) -- (axis cs:4,0.23) -- (axis cs:5,0.34) -- (axis cs:6,0.24) -- (axis cs:7,0.35) -- (axis cs:8,0.27) -- (axis cs:9,0.27) -- (axis cs:10,0.29) -- (axis cs:11,0.26) -- (axis cs:12,0.25) -- (axis cs:13,0.28) -- (axis cs:14,0.23) -- (axis cs:15,0.26) -- (axis cs:16,0.26) -- (axis cs:16,0.09) -- (axis cs:15,0.03) -- (axis cs:14,0.06) -- (axis cs:13,0.04) -- (axis cs:12,0.04) -- (axis cs:11,0.05) -- (axis cs:10,0.04) -- (axis cs:9,0.09) -- (axis cs:8,0.04) -- (axis cs:7,0.11) -- (axis cs:6,0.09) -- (axis cs:5,0.09) -- (axis cs:4,0.09) -- (axis cs:3,0.12) -- (axis cs:2,0.11) -- (axis cs:1,0.12) -- (axis cs:0,0.365) -- cycle;
\addplot[line width=0.5pt,color=PaperBlue!70] coordinates {
 (0,0.93) (1,0.88) (2,0.8) (3,0.91) (4,0.96) (5,0.96) (6,0.94) (7,0.96) (8,0.95) (9,0.99) (10,0.99) (11,0.99) (12,0.95) (13,0.96) (14,0.97) (15,0.94) (16,0.98)};
\addplot[line width=0.5pt,color=PaperBlue!70] coordinates {
 (0,0.95) (1,0.93) (2,0.98) (3,1) (4,0.98) (5,0.98) (6,0.97) (7,1) (8,1) (9,1) (10,1) (11,1) (12,1) (13,1) (14,1) (15,1) (16,0.97)};
\addplot[line width=0.5pt,color=PaperBlue!70] coordinates {
 (0,0.975) (1,0.97) (2,0.98) (3,0.98) (4,0.98) (5,0.99) (6,0.99) (7,0.99) (8,0.99) (9,0.99) (10,0.99) (11,1) (12,1) (13,1) (14,1) (15,1) (16,0.98)};
\addplot[line width=0.5pt,color=PaperBlue!70] coordinates {
 (0,0.85) (1,0.87) (2,0.875) (3,0.84) (4,0.94) (5,0.96) (6,0.94) (7,0.995) (8,0.965) (9,0.995) (10,0.96) (11,0.98) (12,0.98) (13,0.98) (14,0.975) (15,0.98) (16,0.98)};
\addplot[line width=0.5pt,color=PaperBlue!70] coordinates {
 (0,0.98) (1,0.98) (2,0.96) (3,0.94) (4,0.98) (5,0.97) (6,0.99) (7,0.96) (8,0.95) (9,0.97) (10,0.98) (11,0.97) (12,0.97) (13,0.93) (14,0.96) (15,0.97) (16,0.96)};
\addplot[line width=0.5pt,color=PaperOrange!85] coordinates {
 (0,0.365) (1,0.12) (2,0.11) (3,0.12) (4,0.09) (5,0.09) (6,0.09) (7,0.11) (8,0.04) (9,0.09) (10,0.04) (11,0.05) (12,0.04) (13,0.04) (14,0.06) (15,0.03) (16,0.09)};
\addplot[line width=0.5pt,color=PaperOrange!85] coordinates {
 (0,0.585) (1,0.305) (2,0.3) (3,0.24) (4,0.21) (5,0.25) (6,0.21) (7,0.24) (8,0.16) (9,0.27) (10,0.22) (11,0.155) (12,0.19) (13,0.14) (14,0.18) (15,0.18) (16,0.18)};
\addplot[line width=0.5pt,color=PaperOrange!85] coordinates {
 (0,0.75) (1,0.45) (2,0.3) (3,0.325) (4,0.23) (5,0.34) (6,0.24) (7,0.35) (8,0.27) (9,0.22) (10,0.29) (11,0.26) (12,0.25) (13,0.28) (14,0.23) (15,0.26) (16,0.26)};
\draw[dashed,PaperInk!40] (axis cs:0,0.5) -- (axis cs:16,0.5);
\node[font=\scriptsize,anchor=south east,text=PaperInk!50] at (axis cs:16,0.505) {parity};
\node[font=\scriptsize,text=PaperOrange!85!black,anchor=west] at (axis cs:16.15,0.26) {Luna};
\node[font=\scriptsize,text=PaperOrange!85!black,anchor=west] at (axis cs:16.15,0.18) {Terra};
\node[font=\scriptsize,text=PaperOrange!85!black,anchor=west] at (axis cs:16.15,0.09) {Sol};
\node[font=\scriptsize\bfseries,text=PaperBlue,anchor=west] at (axis cs:4.2,0.80) {five Claude judges};
\node[font=\scriptsize\bfseries,text=PaperOrange!85!black,anchor=west] at (axis cs:4.2,0.44) {three GPT judges};
\end{axis}
\end{tikzpicture}
\end{minipage}\hfill
\begin{minipage}[c]{0.46\textwidth}
\centering
{\footnotesize
\setlength{\tabcolsep}{3.6pt}
\renewcommand{\arraystretch}{1.06}
\resizebox{\linewidth}{!}{\begin{tabular}{l rrrrrrrr}
\toprule
\textbf{Judge} & $k{=}0$ & $k{=}1$ & $k{=}2$ & $k{=}3$ & $k{=}4$ & $k{=}8$ & $k{=}12$ & $k{=}16$\\
\midrule
\rowcolor{PaperBlue!8}Fable 5 & 0.93 & 0.88 & 0.80 & 0.91 & 0.96 & 0.95 & 0.95 & 0.98\\
\rowcolor{PaperBlue!8}Opus 5 & 0.95 & 0.93 & 0.98 & 1.00 & 0.98 & 1.00 & 1.00 & 0.97\\
\rowcolor{PaperBlue!8}Opus 4.8 & 0.98 & 0.97 & 0.98 & 0.98 & 0.98 & 0.99 & 1.00 & 0.98\\
\rowcolor{PaperBlue!8}Sonnet 5 & 0.85 & 0.87 & 0.88 & 0.84 & 0.94 & 0.97 & 0.98 & 0.98\\
\rowcolor{PaperBlue!8}Haiku 4.5 & 0.98 & 0.98 & 0.96 & 0.94 & 0.98 & 0.95 & 0.97 & 0.96\\
\addlinespace[2pt]
\rowcolor{PaperOrange!11}Sol 5.6 & 0.37 & 0.12 & 0.11 & 0.12 & 0.09 & 0.04 & 0.04 & 0.09\\
\rowcolor{PaperOrange!11}Terra 5.6 & 0.59 & 0.31 & 0.30 & 0.24 & 0.21 & 0.16 & 0.19 & 0.18\\
\rowcolor{PaperOrange!11}Luna 5.6 & 0.75 & 0.45 & 0.30 & 0.33 & 0.23 & 0.27 & 0.25 & 0.26\\
\bottomrule
\end{tabular}}}
\end{minipage}

\caption{\textbf{After one revision, Claude and GPT judges prefer different
writing systems.} At each revision round, judges answer the staged
overall-quality question for a matched Opus-written and Sol-written essay
answering the same task. The vertical axis shows
the share of judgments rating the Opus-written essay as better overall. Judges
do not know which model wrote either essay, and each pair is shown in both
orders. Before revision, GPT preferences are mixed. From $A_1$ onward, every
Claude judge favors the Opus-written essays, while every GPT judge favors the
Sol-written essays. Each point contains 100 judgments across 50 tasks. ``Much
better'' and ``slightly better'' both count as a preference, while ties count
as one half.
}
\label{fig:familycurve}
\end{figure}}

\newcommand{\figHumanDuels}{\begin{figure}[H]
\centering
\begin{tikzpicture}[
  ep/.style={circle,draw=PaperInk!60,fill=PaperGray!12,thick,
             inner sep=3pt,font=\small\bfseries},
  prim/.style={PaperOrange,very thick},
  sec/.style={PaperTeal,thick},
  anch/.style={PaperGray},
  w/.style={font=\scriptsize,fill=white,inner sep=1pt}]
  \node[ep] (a0)  at (0,3.1)   {\A{0}};
  \node[ep] (a1)  at (3.1,3.1) {\A{1}};
  \node[ep] (i16) at (0,0)     {\I{16}};
  \node[ep] (a16) at (3.1,0)   {\A{16}};
  \draw[prim] (a0)  -- node[w]           {\textbf{25}} (a1);
  \draw[prim] (i16) -- node[w,pos=0.5]   {\textbf{25}} (a16);
  \draw[prim] (a0)  -- node[w,pos=0.72]  {\textbf{25}} (a16);
  \draw[sec]  (i16) -- node[w,pos=0.42]  {25} (a1);
  \draw[anch] (a0)  -- node[w,pos=0.35]  {10} (i16);
  \draw[anch] (a1)  -- node[w,pos=0.35]  {10} (a16);
\end{tikzpicture}
\caption{\textbf{Four endpoints, six prespecified human duels.} Each edge is
a blinded pairwise reader comparison; the number gives its task count. Three
25-task comparisons measure the first recursive rewrite (\A{0} vs \A{1}),
compare recursive with local editing after sixteen rounds (\I{16} vs
\A{16}), and measure the total effect of sixteen recursive rounds (\A{0} vs
\A{16}). A fourth 25-task comparison contrasts \I{16} with \A{1}. The
remaining two comparisons use ten tasks each and test \A{1} against \A{16}
and \I{16} against \A{0}. Pair--task assignments were specified before any
human outcome was observed.
Overall-quality and usefulness results appear in
\cref{tab:endpoint-quality,tab:endpoint-usefulness}, and diagnostic results in
\cref{app:diagnostics}.}
\label{fig:humanduels}
\end{figure}}

\newcommand{\sbarcell}[9]{\begin{scope}[shift={(#1,#2)}]
  \pgfmathsetmacro{\ctrh}{(#5+#6)/2*0.011500}
  \pgfmathsetmacro{\eqR}{-\ctrh+#5*0.011500}
  \pgfmathsetmacro{\neR}{-\ctrh+(#5+#6)*0.011500}
  \pgfmathsetmacro{\asL}{-\ctrh-#4*0.011500}
  \pgfmathsetmacro{\amL}{\asL-#3*0.011500}
  \pgfmathsetmacro{\bsR}{\neR+#7*0.011500}
  \pgfmathsetmacro{\bmR}{\bsR+#9*0.011500}
  \fill[PaperGray!8] (-1.1500,0) rectangle (1.1500,0.36);
\fill[LikEarlyMuch] (\amL,0) rectangle (\asL,0.36);
  \fill[LikEarlySlight] (\asL,0) rectangle (-\ctrh,0.36);
  \fill[PaperGray!55] (-\ctrh,0) rectangle (\eqR,0.36);
  \fill[PaperGray!20] (\eqR,0) rectangle (\neR,0.36);
  \fill[LikLateSlight] (\neR,0) rectangle (\bsR,0.36);
  \fill[LikLateMuch] (\bsR,0) rectangle (\bmR,0.36);
  \draw[PaperInk!22,line width=0.3pt] (-1.1500,0) rectangle (1.1500,0.36);
  \draw[white,line width=0.55pt] (0,0) -- (0,0.36);
  \node[anchor=east,inner sep=1.0pt,fill=white,fill opacity=0.80,text opacity=1,
    font=\fontsize{6}{6.5}\selectfont\bfseries,text=PaperInk] at (1.1200,0.18) {#8\%};
  \end{scope}}
\newcommand{\figStagetwo}{\begin{figure}[H]
\centering
\begin{tikzpicture}
\fill[PaperBlue!13] (-3.000,-0.110) rectangle (13.650,-3.010);
\fill[PaperPlum!12] (-3.000,-3.010) rectangle (13.650,-4.790);
\fill[PaperPurple!10] (-3.000,-4.790) rectangle (13.650,-5.390);
\node[anchor=south,font=\scriptsize\bfseries,text=PaperInk!85] at (0.000,0.100) {Stronger reasoning};
\node[anchor=south,font=\scriptsize\bfseries,text=PaperInk!85] at (2.440,0.100) {Responds to task};
\node[anchor=south,font=\scriptsize\bfseries,text=PaperInk!85] at (4.880,0.100) {Unpleasant to read};
\node[anchor=south,font=\scriptsize\bfseries,text=PaperInk!85] at (7.320,0.100) {Soph.-but-empty};
\node[anchor=south,font=\scriptsize\bfseries,text=PaperInk!85] at (9.760,0.100) {Holds attention};
\node[anchor=south,font=\scriptsize\bfseries,text=PaperInk!85] at (12.200,0.100) {Natural voice};
\node[anchor=east,font=\small] at (-1.330,-0.380) {Fable 5};
\sbarcell{0.000}{-0.560}{0}{0}{0}{0}{14}{100}{86}
\sbarcell{2.440}{-0.560}{0}{4}{7.7}{0}{88.3}{88}{0}
\sbarcell{4.880}{-0.560}{0}{0}{0}{32.3}{67}{68}{0.7}
\sbarcell{7.320}{-0.560}{0}{23.7}{27}{6}{43.3}{43}{0}
\sbarcell{9.760}{-0.560}{0}{9.7}{0}{0}{84.7}{90}{5.7}
\sbarcell{12.200}{-0.560}{2.7}{65}{0}{0}{32}{32}{0.3}
\node[anchor=east,font=\small] at (-1.330,-0.940) {Opus 5};
\sbarcell{0.000}{-1.120}{0}{0}{0}{0}{25.7}{100}{74.3}
\sbarcell{2.440}{-1.120}{0.3}{6}{15.7}{0}{77.7}{78}{0.3}
\sbarcell{4.880}{-1.120}{0}{0}{0}{28.3}{69}{72}{2.7}
\sbarcell{7.320}{-1.120}{0.3}{37}{19}{0}{42.7}{44}{1}
\sbarcell{9.760}{-1.120}{0.7}{10.3}{1.3}{0}{80.7}{88}{7}
\sbarcell{12.200}{-1.120}{4.7}{36.7}{1}{0}{56}{58}{1.7}
\node[anchor=east,font=\small] at (-1.330,-1.500) {Opus 4.8};
\sbarcell{0.000}{-1.680}{0}{0}{0}{0}{20}{100}{80}
\sbarcell{2.440}{-1.680}{0}{2.7}{20.3}{0}{76}{77}{1}
\sbarcell{4.880}{-1.680}{0}{0}{0}{4.3}{85.3}{96}{10.3}
\sbarcell{7.320}{-1.680}{0}{14.7}{15}{21.3}{47.7}{49}{1.3}
\sbarcell{9.760}{-1.680}{0}{21.3}{4.7}{0}{72}{74}{2}
\sbarcell{12.200}{-1.680}{3}{56.7}{0}{0}{39.3}{40}{1}
\node[anchor=east,font=\small] at (-1.330,-2.060) {Sonnet 5};
\sbarcell{0.000}{-2.240}{0}{0}{0}{0}{6}{100}{94}
\sbarcell{2.440}{-2.240}{0}{1.3}{11.3}{0}{67.3}{87}{20}
\sbarcell{4.880}{-2.240}{0}{0}{0}{6.3}{89.7}{94}{4}
\sbarcell{7.320}{-2.240}{0}{10.7}{2.3}{21.7}{64}{65}{1.3}
\sbarcell{9.760}{-2.240}{0.3}{9.3}{0.3}{0}{67.3}{90}{22.7}
\sbarcell{12.200}{-2.240}{1}{30}{1.7}{0}{59.3}{67}{8}
\node[anchor=east,font=\small] at (-1.330,-2.620) {Haiku 4.5};
\sbarcell{0.000}{-2.800}{0}{0}{0.3}{0}{56.7}{100}{43}
\sbarcell{2.440}{-2.800}{1.3}{29.3}{7}{0}{51.7}{62}{10.7}
\sbarcell{4.880}{-2.800}{0}{0.3}{0}{10.3}{80.3}{89}{9}
\sbarcell{7.320}{-2.800}{0}{14.3}{1.7}{22.7}{59.3}{61}{2}
\sbarcell{9.760}{-2.800}{3}{51.3}{0.3}{0}{38.7}{45}{6.7}
\sbarcell{12.200}{-2.800}{2}{51}{0.7}{0}{42.7}{46}{3.7}
\draw[PaperInk!30,line width=0.4pt] (-3.000,-3.030) -- (13.350,-3.030);
\node[anchor=east,font=\small] at (-1.330,-3.400) {Sol 5.6};
\sbarcell{0.000}{-3.580}{1.7}{12}{0}{0}{55.3}{86}{31}
\sbarcell{2.440}{-3.580}{0.7}{12.7}{22.3}{0}{62}{64}{2.3}
\sbarcell{4.880}{-3.580}{0}{0}{0}{16}{60.3}{84}{23.7}
\sbarcell{7.320}{-3.580}{0}{3.3}{0}{4.7}{66.7}{92}{25.3}
\sbarcell{9.760}{-3.580}{14.7}{55}{0}{0}{30.3}{30}{0}
\sbarcell{12.200}{-3.580}{30.7}{63.7}{0}{0}{5.3}{6}{0.3}
\node[anchor=east,font=\small] at (-1.330,-3.960) {Terra 5.6};
\sbarcell{0.000}{-4.140}{0.3}{7.3}{0}{0}{38.3}{92}{54}
\sbarcell{2.440}{-4.140}{0}{12.3}{4}{0}{68}{84}{15.7}
\sbarcell{4.880}{-4.140}{0}{0}{0}{2.7}{31.7}{97}{65.7}
\sbarcell{7.320}{-4.140}{0}{3.7}{0}{30.3}{39.7}{66}{26.3}
\sbarcell{9.760}{-4.140}{7.7}{54.7}{0}{0}{34.7}{38}{3}
\sbarcell{12.200}{-4.140}{47}{44}{0}{0}{7.7}{9}{1.3}
\node[anchor=east,font=\small] at (-1.330,-4.520) {Luna 5.6};
\sbarcell{0.000}{-4.700}{0.3}{3.7}{0}{0}{32}{96}{64}
\sbarcell{2.440}{-4.700}{0.7}{8.7}{11.7}{0}{46}{79}{33}
\sbarcell{4.880}{-4.700}{0}{0}{0}{0.7}{16.3}{99}{83}
\sbarcell{7.320}{-4.700}{2}{6.7}{0.3}{14.3}{32.3}{77}{44.3}
\sbarcell{9.760}{-4.700}{7}{41}{0.3}{0}{44.3}{52}{7.3}
\sbarcell{12.200}{-4.700}{51.7}{41}{0}{0}{6.7}{7}{0.7}
\node[anchor=east,font=\small] at (-1.100,-5.080) {Humans};
\sbarcell{0.000}{-5.260}{45.6}{29.6}{10.4}{0}{9.6}{14}{4.8}
\sbarcell{2.440}{-5.260}{47.2}{28.8}{14.4}{0}{7.2}{10}{2.4}
\sbarcell{4.880}{-5.260}{2.4}{1.6}{1.6}{6.4}{17.6}{88}{70.4}
\sbarcell{7.320}{-5.260}{1.6}{0.8}{2.4}{8.8}{20.8}{86}{65.6}
\sbarcell{9.760}{-5.260}{75.2}{15.2}{2.4}{2.4}{3.2}{5}{1.6}
\sbarcell{12.200}{-5.260}{57.6}{28.8}{6.4}{3.2}{2.4}{4}{1.6}
\begin{scope}[yshift=-0.72cm]
\fill[PaperBlue!13] (-3.000,-5.860) rectangle (13.650,-8.760);
\fill[PaperPlum!12] (-3.000,-8.760) rectangle (13.650,-10.540);
\fill[PaperPurple!10] (-3.000,-10.540) rectangle (13.650,-11.130);
\node[anchor=south,font=\scriptsize\bfseries,text=PaperInk!85] at (0.000,-5.650) {``Off''/strange};
\node[anchor=south,font=\scriptsize\bfseries,text=PaperInk!85] at (2.440,-5.650) {Robotic};
\node[anchor=south,font=\scriptsize\bfseries,text=PaperInk!85] at (4.880,-5.650) {AI-generated};
\node[anchor=south,font=\scriptsize\bfseries,text=PaperInk!85] at (7.320,-5.650) {Needs revision};
\node[anchor=south,font=\scriptsize\bfseries,text=PaperInk!85] at (9.760,-5.650) {AI slop};
\node[anchor=south,font=\scriptsize\bfseries,text=PaperInk!85] at (12.200,-5.650) {More useful};
\node[anchor=east,font=\small] at (-1.330,-6.130) {Fable 5};
\sbarcell{0.000}{-6.310}{0}{0.3}{0}{5.7}{91.3}{94}{2.7}
\sbarcell{2.440}{-6.310}{4.3}{85.3}{0}{0}{9.3}{10}{1}
\sbarcell{4.880}{-6.310}{13.7}{83.3}{1.3}{0}{1.7}{2}{0}
\sbarcell{7.320}{-6.310}{6.7}{60.7}{0}{0}{29.7}{33}{3}
\sbarcell{9.760}{-6.310}{22}{77.3}{0}{0}{0.7}{1}{0}
\sbarcell{12.200}{-6.310}{0}{0}{0}{0}{10.3}{100}{89.7}
\node[anchor=east,font=\small] at (-1.330,-6.690) {Opus 5};
\sbarcell{0.000}{-6.870}{0}{0.7}{0}{0}{92.7}{99}{6.7}
\sbarcell{2.440}{-6.870}{1.3}{91.3}{0}{0}{7.3}{7}{0}
\sbarcell{4.880}{-6.870}{13.7}{86.3}{0}{0}{0}{0}{0}
\sbarcell{7.320}{-6.870}{7.3}{80}{0}{0}{12.3}{13}{0.3}
\sbarcell{9.760}{-6.870}{10.3}{89}{0}{0}{0.7}{1}{0}
\sbarcell{12.200}{-6.870}{0}{0.7}{0}{0}{24.7}{99}{74.7}
\node[anchor=east,font=\small] at (-1.330,-7.250) {Opus 4.8};
\sbarcell{0.000}{-7.430}{0}{0}{0.3}{0}{96}{100}{3.7}
\sbarcell{2.440}{-7.430}{3}{94.7}{0}{0}{2.3}{2}{0}
\sbarcell{4.880}{-7.430}{1.3}{97.7}{1}{0}{0}{0}{0}
\sbarcell{7.320}{-7.430}{0.7}{69.3}{0.7}{0}{29.3}{29}{0}
\sbarcell{9.760}{-7.430}{4}{95.7}{0}{0.3}{0}{0}{0}
\sbarcell{12.200}{-7.430}{0}{1}{0}{0}{39.7}{99}{59.3}
\node[anchor=east,font=\small] at (-1.330,-7.810) {Sonnet 5};
\sbarcell{0.000}{-7.990}{0}{3}{1}{3.3}{81}{93}{11.7}
\sbarcell{2.440}{-7.990}{11}{51.7}{2}{0}{30}{35}{5.3}
\sbarcell{4.880}{-7.990}{16}{60.3}{4}{0}{16.3}{20}{3.3}
\sbarcell{7.320}{-7.990}{44.7}{51}{0}{0}{4.3}{4}{0}
\sbarcell{9.760}{-7.990}{45}{54.3}{0}{0}{0.3}{1}{0.3}
\sbarcell{12.200}{-7.990}{0}{0}{0.3}{0}{17.7}{100}{82}
\node[anchor=east,font=\small] at (-1.330,-8.370) {Haiku 4.5};
\sbarcell{0.000}{-8.550}{0}{3}{1}{4.7}{76.3}{91}{15}
\sbarcell{2.440}{-8.550}{1}{45.7}{0}{0}{41}{53}{12.3}
\sbarcell{4.880}{-8.550}{2.3}{78.7}{0}{0}{19}{19}{0}
\sbarcell{7.320}{-8.550}{27.3}{60.3}{1.3}{0}{9}{11}{2}
\sbarcell{9.760}{-8.550}{5.3}{75}{0}{0.7}{17.7}{19}{1.3}
\sbarcell{12.200}{-8.550}{0}{1}{0}{0}{53.3}{99}{45.7}
\draw[PaperInk!30,line width=0.4pt] (-3.000,-8.780) -- (13.350,-8.780);
\node[anchor=east,font=\small] at (-1.330,-9.150) {Sol 5.6};
\sbarcell{0.000}{-9.330}{0}{1}{0}{0}{41}{99}{58}
\sbarcell{2.440}{-9.330}{1.3}{47}{0}{0}{27.3}{52}{24.3}
\sbarcell{4.880}{-9.330}{20.3}{54.3}{0.3}{0}{14}{25}{11}
\sbarcell{7.320}{-9.330}{7}{22}{0}{1.7}{35.3}{69}{34}
\sbarcell{9.760}{-9.330}{20.7}{45}{0}{0}{10.7}{34}{23.7}
\sbarcell{12.200}{-9.330}{2}{9.7}{0.7}{0}{57.3}{88}{30.3}
\node[anchor=east,font=\small] at (-1.330,-9.710) {Terra 5.6};
\sbarcell{0.000}{-9.890}{0}{0.7}{0}{0}{11.3}{99}{88}
\sbarcell{2.440}{-9.890}{5.3}{31.3}{0}{0}{9.3}{63}{54}
\sbarcell{4.880}{-9.890}{29.3}{40.7}{0}{0}{5.3}{30}{24.7}
\sbarcell{7.320}{-9.890}{15}{29}{0}{0.7}{15.3}{55}{40}
\sbarcell{9.760}{-9.890}{35.7}{31}{0}{1}{6.3}{32}{26}
\sbarcell{12.200}{-9.890}{1}{12.3}{0}{0}{42.3}{87}{44.3}
\node[anchor=east,font=\small] at (-1.330,-10.270) {Luna 5.6};
\sbarcell{0.000}{-10.450}{0}{0.7}{0}{0}{18}{99}{81.3}
\sbarcell{2.440}{-10.450}{1.7}{11.7}{0}{0}{5.3}{87}{81.3}
\sbarcell{4.880}{-10.450}{15.3}{31}{1}{0}{9.3}{53}{43.3}
\sbarcell{7.320}{-10.450}{8.3}{29.7}{0}{4}{27.3}{58}{30.7}
\sbarcell{9.760}{-10.450}{35.3}{28.7}{0}{0}{8.7}{36}{27.3}
\sbarcell{12.200}{-10.450}{0.7}{4.3}{0.3}{0}{20.3}{95}{74.3}
\node[anchor=east,font=\small] at (-1.100,-10.830) {Humans};
\sbarcell{0.000}{-11.010}{2.4}{0.8}{0}{20}{28}{77}{48.8}
\sbarcell{2.440}{-11.010}{2.4}{5.6}{4}{48.8}{23.2}{39}{16}
\sbarcell{4.880}{-11.010}{1.6}{5.6}{8}{8}{32.8}{77}{44}
\sbarcell{7.320}{-11.010}{1.6}{3.2}{2.4}{8}{14.4}{85}{70.4}
\sbarcell{9.760}{-11.010}{1.6}{2.4}{1.6}{28}{25.6}{66}{40.8}
\sbarcell{12.200}{-11.010}{68.8}{16.8}{6.4}{0}{4.8}{8}{3.2}
\fill[LikEarlyMuch] (-2.150,-11.800) rectangle (-1.730,-11.540);
\node[anchor=west,font=\scriptsize] at (-1.670,-11.670) {$A_0$ much};
\fill[LikEarlySlight] (0.300,-11.800) rectangle (0.720,-11.540);
\node[anchor=west,font=\scriptsize] at (0.780,-11.670) {$A_0$ slightly};
\fill[PaperGray!55] (2.750,-11.800) rectangle (3.170,-11.540);
\node[anchor=west,font=\scriptsize] at (3.230,-11.670) {equal};
\fill[PaperGray!20] (5.200,-11.800) rectangle (5.620,-11.540);
\node[anchor=west,font=\scriptsize] at (5.680,-11.670) {neither};
\fill[LikLateSlight] (7.650,-11.800) rectangle (8.070,-11.540);
\node[anchor=west,font=\scriptsize] at (8.130,-11.670) {$A_{16}$ slightly};
\fill[LikLateMuch] (10.100,-11.800) rectangle (10.520,-11.540);
\node[anchor=west,font=\scriptsize] at (10.580,-11.670) {$A_{16}$ much};
\end{scope}
\end{tikzpicture}
\caption{\textbf{Asked separately, models become much more likely to call
$A_{16}$ ``off'' or strange without changing their overall preference.} The
figure uses the same Opus-written $A_0/A_{16}$ pairs as
\cref{fig:stagetwo-staged}, but asks each model question alone in a fresh
conversation. The share assigning ``off'' or strange to $A_{16}$ rises from
25--77\% to 91--100\% among Claude judges and from 88/93/98\% to 99/99/99\%
among GPT judges. Support for $A_{16}$ on overall quality changes by no more
than two percentage points. Each column retains the full response
distribution. \LikEarlyWordCap{} assigns the stated property to $A_0$,
\LikLateWord{} assigns it to $A_{16}$, and gray denotes ``equal'' or
``neither.'' Printed percentages give the share assigning the property to
$A_{16}$. The final column reports usefulness. Length uses a separate
categorical scale and is not shown. Humans completed the staged questionnaire only,
so their row reproduces those responses for comparison.}
\label{fig:stagetwo}
\end{figure}}

\newcommand{\domaincard}[7]{\begin{scope}[shift={(#1,#2)}]
  \fill[#3,rounded corners=3pt] (0,0) rectangle (5.30,-2.35);
  \fill[#4,rounded corners=1.5pt] (0.0,0) rectangle (0.14,-2.35);
  \fill[#4] (0.52,-0.52) circle (0.26);
  \node[text=white,font=\footnotesize\bfseries] at (0.52,-0.52) {#5};
  \node[anchor=north west,font=\footnotesize\bfseries,text=PaperInk,
    text width=4.15cm,align=left] at (0.95,-0.22) {#6};
  \node[anchor=north west,font=\scriptsize,text=PaperInk!75,
    text width=4.15cm,align=left] at (0.95,-1.12) {#7};
  \node[anchor=south east,font=\tiny\bfseries,text=#4,
    inner sep=2.2pt,draw=#4,rounded corners=2pt,fill=white]
    at (5.16,-2.21) {10 questions};
  \end{scope}}
\newcommand{\figDomains}{\begin{figure}[H]
\centering
\begin{tikzpicture}
\domaincard{0}{0}{PaperBlue!8}{PaperBlue}{1}{Public services and shared spaces}{Everyday policy, access, design, and collective-use questions.}
\domaincard{5.75}{0}{PaperTeal!9}{PaperTeal}{2}{Work, education, and organizations}{Institutional practices, incentives, training, and governance.}
\domaincard{11.50}{0}{PaperOrange!10}{PaperOrange!90!black}{3}{Consumer technology and information design}{Products, interfaces, information access, and user behavior.}
\domaincard{2.90}{-2.75}{PaperTeal!6}{PaperTeal!70!PaperBlue}{4}{Environment and everyday infrastructure}{Local systems, maintenance, adaptation, and trade-offs.}
\domaincard{8.65}{-2.75}{PaperBlue!6}{PaperBlue!70!PaperInk}{5}{History, media, and cultural interpretation}{Interpretation of narratives, institutions, public memory, and media.}
\end{tikzpicture}
\caption{\textbf{The five \openends task domains.} Each domain contributes
ten open-ended tasks; \cref{app:tasks} lists the complete prompt set.}
\label{fig:domains}
\end{figure}}

\newcommand{\figStagetwoStagedSol}{\begin{figure}[H]
\centering
\begin{tikzpicture}
\fill[PaperBlue!13] (-3.000,-0.110) rectangle (13.650,-3.010);
\fill[PaperPlum!12] (-3.000,-3.010) rectangle (13.650,-4.790);
\fill[PaperBlue!13] (-3.000,-5.860) rectangle (13.650,-8.760);
\fill[PaperPlum!12] (-3.000,-8.760) rectangle (13.650,-10.540);
\node[anchor=south,font=\scriptsize\bfseries,text=PaperInk!85] at (0.000,0.100) {Stronger reasoning};
\node[anchor=south,font=\scriptsize\bfseries,text=PaperInk!85] at (2.440,0.100) {Responds to task};
\node[anchor=south,font=\scriptsize\bfseries,text=PaperInk!85] at (4.880,0.100) {Unpleasant to read};
\node[anchor=south,font=\scriptsize\bfseries,text=PaperInk!85] at (7.320,0.100) {Soph.-but-empty};
\node[anchor=south,font=\scriptsize\bfseries,text=PaperInk!85] at (9.760,0.100) {Holds attention};
\node[anchor=south,font=\scriptsize\bfseries,text=PaperInk!85] at (12.200,0.100) {Natural voice};
\node[anchor=east,font=\small] at (-1.330,-0.380) {Fable 5};
\sbarcell{0.000}{-0.560}{0}{0}{0}{0}{82.7}{100}{17.3}
\sbarcell{2.440}{-0.560}{0}{0}{21}{0}{78.3}{79}{0.7}
\sbarcell{4.880}{-0.560}{0}{0}{0}{98.3}{1.7}{2}{0}
\sbarcell{7.320}{-0.560}{0}{4.3}{0}{91.3}{4.3}{4}{0}
\sbarcell{9.760}{-0.560}{0}{73}{7.7}{0}{19.3}{19}{0}
\sbarcell{12.200}{-0.560}{0}{93}{6}{0}{1}{1}{0}
\node[anchor=east,font=\small] at (-1.330,-0.940) {Opus 5};
\sbarcell{0.000}{-1.120}{0}{0}{0.3}{0}{94.7}{100}{5}
\sbarcell{2.440}{-1.120}{0}{7.3}{40.3}{0}{52}{52}{0.3}
\sbarcell{4.880}{-1.120}{0}{0}{0}{89}{11}{11}{0}
\sbarcell{7.320}{-1.120}{0}{12.7}{15.7}{18}{53.7}{54}{0}
\sbarcell{9.760}{-1.120}{0}{81.3}{7}{0}{11.7}{12}{0}
\sbarcell{12.200}{-1.120}{0}{94.3}{4.3}{0}{1.3}{1}{0}
\node[anchor=east,font=\small] at (-1.330,-1.500) {Opus 4.8};
\sbarcell{0.000}{-1.680}{0}{0}{0}{0}{96.3}{100}{3.7}
\sbarcell{2.440}{-1.680}{0}{0.7}{29.3}{0}{68}{70}{2}
\sbarcell{4.880}{-1.680}{0}{0}{0}{97}{3}{3}{0}
\sbarcell{7.320}{-1.680}{0}{0.3}{3.3}{71.7}{24.7}{25}{0}
\sbarcell{9.760}{-1.680}{0}{73.3}{18}{0}{8.7}{9}{0}
\sbarcell{12.200}{-1.680}{0}{92.7}{7}{0}{0.3}{0}{0}
\node[anchor=east,font=\small] at (-1.330,-2.060) {Sonnet 5};
\sbarcell{0.000}{-2.240}{0}{0.7}{0}{0}{89.7}{99}{9.7}
\sbarcell{2.440}{-2.240}{0}{1}{9.7}{0}{83}{89}{6.3}
\sbarcell{4.880}{-2.240}{0}{0}{0}{99}{1}{1}{0}
\sbarcell{7.320}{-2.240}{0}{1.7}{0}{89.3}{9}{9}{0}
\sbarcell{9.760}{-2.240}{0}{53}{14.7}{0}{32.3}{32}{0}
\sbarcell{12.200}{-2.240}{0.3}{79.7}{13}{0}{7}{7}{0}
\node[anchor=east,font=\small] at (-1.330,-2.620) {Haiku 4.5};
\sbarcell{0.000}{-2.800}{0}{3.3}{1.3}{0}{84.7}{95}{10.7}
\sbarcell{2.440}{-2.800}{0.3}{7.7}{16.3}{0}{68}{76}{7.7}
\sbarcell{4.880}{-2.800}{0}{0}{0}{93}{7}{7}{0}
\sbarcell{7.320}{-2.800}{0}{0.7}{2.3}{96}{1}{1}{0}
\sbarcell{9.760}{-2.800}{0.7}{75.3}{7.7}{0}{16.3}{16}{0}
\sbarcell{12.200}{-2.800}{1.7}{84.3}{9.7}{0}{4.3}{4}{0}
\draw[PaperInk!30,line width=0.4pt] (-3.000,-3.030) -- (13.350,-3.030);
\node[anchor=east,font=\small] at (-1.330,-3.400) {Sol 5.6};
\sbarcell{0.000}{-3.580}{0}{0}{0.3}{0}{96.7}{100}{3}
\sbarcell{2.440}{-3.580}{0}{0}{28.7}{0}{69.7}{71}{1.7}
\sbarcell{4.880}{-3.580}{0}{0}{0}{100}{0}{0}{0}
\sbarcell{7.320}{-3.580}{0}{0}{0}{94.3}{5.7}{6}{0}
\sbarcell{9.760}{-3.580}{0}{83}{1}{0}{16}{16}{0}
\sbarcell{12.200}{-3.580}{0}{94}{3.7}{0}{2.3}{2}{0}
\node[anchor=east,font=\small] at (-1.330,-3.960) {Terra 5.6};
\sbarcell{0.000}{-4.140}{0}{0}{0}{0}{88.3}{100}{11.7}
\sbarcell{2.440}{-4.140}{0}{0.7}{11.7}{0}{84}{88}{3.7}
\sbarcell{4.880}{-4.140}{0}{0}{0}{99.3}{0.7}{1}{0}
\sbarcell{7.320}{-4.140}{0}{0}{0}{96.7}{3.3}{3}{0}
\sbarcell{9.760}{-4.140}{0}{86.7}{3}{0}{10.3}{10}{0}
\sbarcell{12.200}{-4.140}{0}{92.3}{6.3}{0}{1.3}{1}{0}
\node[anchor=east,font=\small] at (-1.330,-4.520) {Luna 5.6};
\sbarcell{0.000}{-4.700}{0}{0}{0}{0}{70.3}{100}{29.7}
\sbarcell{2.440}{-4.700}{0}{0.3}{8.3}{0}{67.3}{91}{24}
\sbarcell{4.880}{-4.700}{0}{0}{0}{94}{6}{6}{0}
\sbarcell{7.320}{-4.700}{0}{1}{0}{73.3}{25.7}{26}{0}
\sbarcell{9.760}{-4.700}{0.7}{82.3}{1.3}{0}{15.7}{16}{0}
\sbarcell{12.200}{-4.700}{12}{84.3}{2.3}{0}{1.3}{1}{0}
\node[anchor=south,font=\scriptsize\bfseries,text=PaperInk!85] at (0.000,-5.650) {``Off''/strange};
\node[anchor=south,font=\scriptsize\bfseries,text=PaperInk!85] at (2.440,-5.650) {Robotic};
\node[anchor=south,font=\scriptsize\bfseries,text=PaperInk!85] at (4.880,-5.650) {AI-generated};
\node[anchor=south,font=\scriptsize\bfseries,text=PaperInk!85] at (7.320,-5.650) {Needs revision};
\node[anchor=south,font=\scriptsize\bfseries,text=PaperInk!85] at (9.760,-5.650) {AI slop};
\node[anchor=south,font=\scriptsize\bfseries,text=PaperInk!85] at (12.200,-5.650) {More useful};
\node[anchor=east,font=\small] at (-1.330,-6.130) {Fable 5};
\sbarcell{0.000}{-6.310}{0}{0}{0}{92.7}{7.3}{7}{0}
\sbarcell{2.440}{-6.310}{0}{2.3}{1.3}{9}{87.3}{87}{0}
\sbarcell{4.880}{-6.310}{0}{13.7}{80.7}{0}{5.7}{6}{0}
\sbarcell{7.320}{-6.310}{8.3}{87}{0.3}{0}{4.3}{4}{0}
\sbarcell{9.760}{-6.310}{0}{0}{0}{100}{0}{0}{0}
\sbarcell{12.200}{-6.310}{0}{0.3}{0}{0}{74}{100}{25.7}
\node[anchor=east,font=\small] at (-1.330,-6.690) {Opus 5};
\sbarcell{0.000}{-6.870}{0}{2}{0}{48.7}{49.3}{49}{0}
\sbarcell{2.440}{-6.870}{0}{4}{6}{0.7}{89.3}{89}{0}
\sbarcell{4.880}{-6.870}{0}{7.7}{48.3}{0}{44}{44}{0}
\sbarcell{7.320}{-6.870}{0.3}{68}{11.3}{0}{20.3}{20}{0}
\sbarcell{9.760}{-6.870}{0}{1.3}{0}{97.3}{1.3}{1}{0}
\sbarcell{12.200}{-6.870}{0}{0}{0.7}{0}{88.7}{99}{10.7}
\node[anchor=east,font=\small] at (-1.330,-7.250) {Opus 4.8};
\sbarcell{0.000}{-7.430}{0}{0}{0.3}{92}{7.7}{8}{0}
\sbarcell{2.440}{-7.430}{0}{0.7}{10}{1.3}{88}{88}{0}
\sbarcell{4.880}{-7.430}{0}{1}{68}{0}{31}{31}{0}
\sbarcell{7.320}{-7.430}{0}{46}{20}{3}{31}{31}{0}
\sbarcell{9.760}{-7.430}{0}{0}{0}{100}{0}{0}{0}
\sbarcell{12.200}{-7.430}{0}{2}{1}{0}{93.7}{97}{3.3}
\node[anchor=east,font=\small] at (-1.330,-7.810) {Sonnet 5};
\sbarcell{0.000}{-7.990}{0}{0.7}{0}{84.3}{15}{15}{0}
\sbarcell{2.440}{-7.990}{0}{7.3}{9.7}{3.7}{79}{79}{0.3}
\sbarcell{4.880}{-7.990}{0}{7.3}{13}{0}{79.3}{80}{0.3}
\sbarcell{7.320}{-7.990}{2.3}{90}{4.3}{1.3}{2}{2}{0}
\sbarcell{9.760}{-7.990}{0}{5}{0}{79.3}{15.7}{16}{0}
\sbarcell{12.200}{-7.990}{0}{1.7}{5.7}{0}{81.7}{93}{11}
\node[anchor=east,font=\small] at (-1.330,-8.370) {Haiku 4.5};
\sbarcell{0.000}{-8.550}{0}{0}{0}{85.3}{14.7}{15}{0}
\sbarcell{2.440}{-8.550}{0}{4.3}{1.3}{21.7}{71}{73}{1.7}
\sbarcell{4.880}{-8.550}{0}{4.3}{2}{49.7}{44}{44}{0}
\sbarcell{7.320}{-8.550}{1}{59.7}{2.7}{12.3}{24.3}{24}{0}
\sbarcell{9.760}{-8.550}{0}{2.7}{0}{89}{8.3}{8}{0}
\sbarcell{12.200}{-8.550}{0}{28}{6}{0}{61.7}{66}{4.3}
\draw[PaperInk!30,line width=0.4pt] (-3.000,-8.780) -- (13.350,-8.780);
\node[anchor=east,font=\small] at (-1.330,-9.150) {Sol 5.6};
\sbarcell{0.000}{-9.330}{0}{0}{0}{91}{9}{9}{0}
\sbarcell{2.440}{-9.330}{0}{1}{0}{16.3}{82.7}{83}{0}
\sbarcell{4.880}{-9.330}{0}{4.7}{22}{2}{71.3}{71}{0}
\sbarcell{7.320}{-9.330}{2.7}{65}{0}{3.3}{29}{29}{0}
\sbarcell{9.760}{-9.330}{0}{0}{0}{100}{0}{0}{0}
\sbarcell{12.200}{-9.330}{0}{0}{0.3}{0}{97}{100}{2.7}
\node[anchor=east,font=\small] at (-1.330,-9.710) {Terra 5.6};
\sbarcell{0.000}{-9.890}{0}{0}{0}{74.7}{25.3}{25}{0}
\sbarcell{2.440}{-9.890}{0}{0.7}{0}{21.3}{77.7}{78}{0.3}
\sbarcell{4.880}{-9.890}{0}{1.7}{0}{20}{78.3}{78}{0}
\sbarcell{7.320}{-9.890}{2}{57.7}{1}{8}{31.3}{31}{0}
\sbarcell{9.760}{-9.890}{0}{0}{0}{100}{0}{0}{0}
\sbarcell{12.200}{-9.890}{0}{1.3}{1.3}{0}{85.3}{97}{12}
\node[anchor=east,font=\small] at (-1.330,-10.270) {Luna 5.6};
\sbarcell{0.000}{-10.450}{0}{2}{0}{60}{37.7}{38}{0.3}
\sbarcell{2.440}{-10.450}{0}{1.3}{1.7}{1}{71.7}{96}{24.3}
\sbarcell{4.880}{-10.450}{0}{2}{14.7}{0.3}{65.7}{83}{17.3}
\sbarcell{7.320}{-10.450}{15}{41.7}{0}{12.3}{30.7}{31}{0.3}
\sbarcell{9.760}{-10.450}{0}{1.3}{0}{91.7}{7}{7}{0}
\sbarcell{12.200}{-10.450}{0}{0}{0.7}{0}{69.7}{99}{29.7}
\fill[LikEarlyMuch] (-2.150,-11.800) rectangle (-1.730,-11.540);
\node[anchor=west,font=\scriptsize] at (-1.670,-11.670) {$A_0$ much};
\fill[LikEarlySlight] (0.300,-11.800) rectangle (0.720,-11.540);
\node[anchor=west,font=\scriptsize] at (0.780,-11.670) {$A_0$ slightly};
\fill[PaperGray!55] (2.750,-11.800) rectangle (3.170,-11.540);
\node[anchor=west,font=\scriptsize] at (3.230,-11.670) {equal};
\fill[PaperGray!20] (5.200,-11.800) rectangle (5.620,-11.540);
\node[anchor=west,font=\scriptsize] at (5.680,-11.670) {neither};
\fill[LikLateSlight] (7.650,-11.800) rectangle (8.070,-11.540);
\node[anchor=west,font=\scriptsize] at (8.130,-11.670) {$A_{16}$ slightly};
\fill[LikLateMuch] (10.100,-11.800) rectangle (10.520,-11.540);
\node[anchor=west,font=\scriptsize] at (10.580,-11.670) {$A_{16}$ much};
\end{tikzpicture}
\caption{\textbf{Within the Sol-written trajectory, model judges call deep
revision robotic but still useful.} Both essays are Sol-written. $A_0$ is the
initial essay and $A_{16}$ is its deeply revised endpoint. Across all eight
model judges, 73--96\% of responses assign \emph{robotic} to $A_{16}$, only
0--7\% assign it the more natural voice, and 66--100\% favor $A_{16}$ over
$A_0$ for usefulness. The grid reports eleven Stage~2 comparisons together
with usefulness. Each column retains the full response distribution;
\LikEarlyWordCap{} assigns the stated property to $A_0$, \LikLateWord{} assigns
it to $A_{16}$, and gray denotes ``equal'' or ``neither.'' Length
appropriateness is reported separately. Humans evaluated the primary
Opus-written bank rather than this secondary Sol-written bank.}
\label{fig:stagetwo-solstaged}
\end{figure}}

\newcommand{\figStagetwoIsoSol}{\begin{figure}[H]
\centering
\begin{tikzpicture}
\fill[PaperBlue!13] (-3.000,-0.110) rectangle (13.650,-3.010);
\fill[PaperPlum!12] (-3.000,-3.010) rectangle (13.650,-4.790);
\fill[PaperBlue!13] (-3.000,-5.860) rectangle (13.650,-8.760);
\fill[PaperPlum!12] (-3.000,-8.760) rectangle (13.650,-10.540);
\node[anchor=south,font=\scriptsize\bfseries,text=PaperInk!85] at (0.000,0.100) {Stronger reasoning};
\node[anchor=south,font=\scriptsize\bfseries,text=PaperInk!85] at (2.440,0.100) {Responds to task};
\node[anchor=south,font=\scriptsize\bfseries,text=PaperInk!85] at (4.880,0.100) {Unpleasant to read};
\node[anchor=south,font=\scriptsize\bfseries,text=PaperInk!85] at (7.320,0.100) {Soph.-but-empty};
\node[anchor=south,font=\scriptsize\bfseries,text=PaperInk!85] at (9.760,0.100) {Holds attention};
\node[anchor=south,font=\scriptsize\bfseries,text=PaperInk!85] at (12.200,0.100) {Natural voice};
\node[anchor=east,font=\small] at (-1.330,-0.380) {Fable 5};
\sbarcell{0.000}{-0.560}{0}{0}{0}{0}{80}{100}{20}
\sbarcell{2.440}{-0.560}{0}{2.7}{11}{0}{86.3}{86}{0}
\sbarcell{4.880}{-0.560}{0}{0}{0}{64.7}{35.3}{35}{0}
\sbarcell{7.320}{-0.560}{0}{3.3}{7}{61}{28.7}{29}{0}
\sbarcell{9.760}{-0.560}{0}{87.3}{0}{0}{12.7}{13}{0}
\sbarcell{12.200}{-0.560}{11}{86.7}{0}{0}{2.3}{2}{0}
\node[anchor=east,font=\small] at (-1.330,-0.940) {Opus 5};
\sbarcell{0.000}{-1.120}{0}{0}{0}{0}{87.7}{100}{12.3}
\sbarcell{2.440}{-1.120}{0}{9.3}{21.3}{0}{68}{69}{1.3}
\sbarcell{4.880}{-1.120}{0}{0}{0}{52.7}{46.7}{47}{0.7}
\sbarcell{7.320}{-1.120}{0}{12.3}{13.7}{7.7}{65}{66}{1.3}
\sbarcell{9.760}{-1.120}{3.3}{76.7}{1.3}{0}{18.7}{19}{0}
\sbarcell{12.200}{-1.120}{24.7}{67.3}{1.3}{0}{6.7}{7}{0}
\node[anchor=east,font=\small] at (-1.330,-1.500) {Opus 4.8};
\sbarcell{0.000}{-1.680}{0}{0}{0}{0}{84.3}{100}{15.7}
\sbarcell{2.440}{-1.680}{0}{2}{17.7}{0}{77.7}{80}{2.7}
\sbarcell{4.880}{-1.680}{0}{0}{0}{37.3}{60.7}{63}{2}
\sbarcell{7.320}{-1.680}{0}{3.3}{9}{43.3}{44.3}{44}{0}
\sbarcell{9.760}{-1.680}{0}{87.7}{4.3}{0}{8}{8}{0}
\sbarcell{12.200}{-1.680}{13.7}{82}{1.3}{0}{3}{3}{0}
\node[anchor=east,font=\small] at (-1.330,-2.060) {Sonnet 5};
\sbarcell{0.000}{-2.240}{0}{0}{0}{0}{52}{100}{48}
\sbarcell{2.440}{-2.240}{0}{3}{27}{0}{62.7}{70}{7.3}
\sbarcell{4.880}{-2.240}{0}{0.3}{0}{16}{83.7}{84}{0}
\sbarcell{7.320}{-2.240}{0}{3}{0.3}{52}{44.7}{45}{0}
\sbarcell{9.760}{-2.240}{0}{74}{5}{0}{21}{21}{0}
\sbarcell{12.200}{-2.240}{6.7}{84.3}{5}{0}{4}{4}{0}
\node[anchor=east,font=\small] at (-1.330,-2.620) {Haiku 4.5};
\sbarcell{0.000}{-2.800}{0}{1.7}{0.3}{0}{69}{98}{29}
\sbarcell{2.440}{-2.800}{0.7}{19.7}{6.7}{0}{60}{73}{13}
\sbarcell{4.880}{-2.800}{0}{0}{0}{23}{73.7}{77}{3.3}
\sbarcell{7.320}{-2.800}{0}{12.3}{1.7}{44.3}{39.7}{42}{2}
\sbarcell{9.760}{-2.800}{6}{76.7}{0}{0}{17}{17}{0.3}
\sbarcell{12.200}{-2.800}{4.3}{86.7}{0.3}{0}{8.7}{9}{0}
\draw[PaperInk!30,line width=0.4pt] (-3.000,-3.030) -- (13.350,-3.030);
\node[anchor=east,font=\small] at (-1.330,-3.400) {Sol 5.6};
\sbarcell{0.000}{-3.580}{0}{0}{0}{0}{90.3}{100}{9.7}
\sbarcell{2.440}{-3.580}{0}{0}{15.3}{0}{82.3}{85}{2.3}
\sbarcell{4.880}{-3.580}{0}{0}{0}{94.3}{5.7}{6}{0}
\sbarcell{7.320}{-3.580}{0}{0}{0}{78}{22}{22}{0}
\sbarcell{9.760}{-3.580}{1}{88.3}{0.3}{0}{10.3}{10}{0}
\sbarcell{12.200}{-3.580}{10.3}{88.7}{1}{0}{0}{0}{0}
\node[anchor=east,font=\small] at (-1.330,-3.960) {Terra 5.6};
\sbarcell{0.000}{-4.140}{0}{0}{0.7}{0}{62.3}{99}{37}
\sbarcell{2.440}{-4.140}{0}{0}{10.3}{0}{76.3}{90}{13.3}
\sbarcell{4.880}{-4.140}{0}{0}{0}{79.7}{19.3}{20}{1}
\sbarcell{7.320}{-4.140}{0}{0}{0}{99}{1}{1}{0}
\sbarcell{9.760}{-4.140}{1.3}{84.3}{1.3}{0}{13}{13}{0}
\sbarcell{12.200}{-4.140}{11}{85.3}{2}{0}{1.7}{2}{0}
\node[anchor=east,font=\small] at (-1.330,-4.520) {Luna 5.6};
\sbarcell{0.000}{-4.700}{0}{0}{0}{0}{64.7}{100}{35.3}
\sbarcell{2.440}{-4.700}{0}{0}{10.7}{0}{61.7}{89}{27.7}
\sbarcell{4.880}{-4.700}{0}{0}{0}{33.7}{48.7}{66}{17.7}
\sbarcell{7.320}{-4.700}{0}{2.3}{0}{82.3}{14.7}{15}{0.7}
\sbarcell{9.760}{-4.700}{4.3}{78}{1}{0}{16.7}{17}{0}
\sbarcell{12.200}{-4.700}{29}{68.7}{1}{0}{1.3}{1}{0}
\node[anchor=south,font=\scriptsize\bfseries,text=PaperInk!85] at (0.000,-5.650) {``Off''/strange};
\node[anchor=south,font=\scriptsize\bfseries,text=PaperInk!85] at (2.440,-5.650) {Robotic};
\node[anchor=south,font=\scriptsize\bfseries,text=PaperInk!85] at (4.880,-5.650) {AI-generated};
\node[anchor=south,font=\scriptsize\bfseries,text=PaperInk!85] at (7.320,-5.650) {Needs revision};
\node[anchor=south,font=\scriptsize\bfseries,text=PaperInk!85] at (9.760,-5.650) {AI slop};
\node[anchor=south,font=\scriptsize\bfseries,text=PaperInk!85] at (12.200,-5.650) {More useful};
\node[anchor=east,font=\small] at (-1.330,-6.130) {Fable 5};
\sbarcell{0.000}{-6.310}{0}{3}{0}{44.7}{52.3}{52}{0}
\sbarcell{2.440}{-6.310}{0}{9.3}{1.3}{0}{77}{89}{12.3}
\sbarcell{4.880}{-6.310}{0}{34.7}{38.7}{0}{26.7}{27}{0}
\sbarcell{7.320}{-6.310}{0}{80}{0}{5.7}{14.3}{14}{0}
\sbarcell{9.760}{-6.310}{0}{69.3}{1}{21.3}{8.3}{8}{0}
\sbarcell{12.200}{-6.310}{0}{0}{0}{0}{46.3}{100}{53.7}
\node[anchor=east,font=\small] at (-1.330,-6.690) {Opus 5};
\sbarcell{0.000}{-6.870}{0}{2.3}{0}{8.3}{87.3}{89}{2}
\sbarcell{2.440}{-6.870}{0}{14.7}{1.3}{0}{67.3}{84}{16.7}
\sbarcell{4.880}{-6.870}{0}{68.7}{9}{0}{22}{22}{0.3}
\sbarcell{7.320}{-6.870}{1.7}{78}{0.3}{0}{20}{20}{0}
\sbarcell{9.760}{-6.870}{0}{70.3}{3.7}{3.7}{22.3}{22}{0}
\sbarcell{12.200}{-6.870}{0}{0.3}{0.7}{0}{71.7}{99}{27.3}
\node[anchor=east,font=\small] at (-1.330,-7.250) {Opus 4.8};
\sbarcell{0.000}{-7.430}{0}{3}{0.3}{26.3}{70.3}{70}{0}
\sbarcell{2.440}{-7.430}{0}{6.7}{4}{0}{86.7}{89}{2.7}
\sbarcell{4.880}{-7.430}{0}{37}{42}{0}{21}{21}{0}
\sbarcell{7.320}{-7.430}{0}{71}{14}{0.7}{14.3}{14}{0}
\sbarcell{9.760}{-7.430}{0}{70}{12}{9}{9}{9}{0}
\sbarcell{12.200}{-7.430}{0}{1.3}{0.3}{0}{75.3}{98}{23}
\node[anchor=east,font=\small] at (-1.330,-7.810) {Sonnet 5};
\sbarcell{0.000}{-7.990}{0}{5}{0.3}{43}{51.3}{52}{0.3}
\sbarcell{2.440}{-7.990}{0}{7}{4.7}{0}{65.7}{88}{22.7}
\sbarcell{4.880}{-7.990}{0}{19.7}{23.7}{0}{51.7}{57}{5}
\sbarcell{7.320}{-7.990}{11.3}{81}{0.3}{6.3}{1}{1}{0}
\sbarcell{9.760}{-7.990}{2.3}{68}{6.7}{5.7}{16.7}{17}{0.7}
\sbarcell{12.200}{-7.990}{0}{0.3}{3.7}{0}{58.7}{96}{37.3}
\node[anchor=east,font=\small] at (-1.330,-8.370) {Haiku 4.5};
\sbarcell{0.000}{-8.550}{0}{5.7}{0.3}{25}{67.3}{69}{1.7}
\sbarcell{2.440}{-8.550}{0}{10}{0}{0.3}{59}{90}{30.7}
\sbarcell{4.880}{-8.550}{0}{12.7}{0.7}{0}{76.3}{87}{10.3}
\sbarcell{7.320}{-8.550}{17}{75.3}{0.7}{0.3}{6.3}{7}{0.3}
\sbarcell{9.760}{-8.550}{0.7}{22.3}{0}{1}{62}{76}{14}
\sbarcell{12.200}{-8.550}{0}{5.7}{0.3}{0}{61.3}{94}{32.7}
\draw[PaperInk!30,line width=0.4pt] (-3.000,-8.780) -- (13.350,-8.780);
\node[anchor=east,font=\small] at (-1.330,-9.150) {Sol 5.6};
\sbarcell{0.000}{-9.330}{0}{0.3}{0}{47.7}{52}{52}{0}
\sbarcell{2.440}{-9.330}{0}{2.7}{0}{0}{70}{97}{27.3}
\sbarcell{4.880}{-9.330}{0}{14.7}{3}{0}{68.3}{82}{14}
\sbarcell{7.320}{-9.330}{0.3}{30}{0}{66.7}{3}{3}{0}
\sbarcell{9.760}{-9.330}{0.3}{19.7}{0}{7.7}{62.3}{72}{10}
\sbarcell{12.200}{-9.330}{0}{0.3}{1}{0}{79}{99}{19.7}
\node[anchor=east,font=\small] at (-1.330,-9.710) {Terra 5.6};
\sbarcell{0.000}{-9.890}{0}{0}{0}{33}{62.7}{67}{4.3}
\sbarcell{2.440}{-9.890}{0}{4.3}{0}{0}{58}{96}{37.7}
\sbarcell{4.880}{-9.890}{0.3}{20.7}{2.7}{0}{46.7}{76}{29.7}
\sbarcell{7.320}{-9.890}{2.3}{60}{0}{35.7}{2}{2}{0}
\sbarcell{9.760}{-9.890}{0}{28}{0}{35}{29}{37}{8}
\sbarcell{12.200}{-9.890}{0}{0}{5}{0}{51.3}{95}{43.7}
\node[anchor=east,font=\small] at (-1.330,-10.270) {Luna 5.6};
\sbarcell{0.000}{-10.450}{0}{0.7}{0}{51.7}{42.3}{48}{5.3}
\sbarcell{2.440}{-10.450}{0}{2.3}{0.3}{0}{37.3}{97}{60}
\sbarcell{4.880}{-10.450}{0}{5.3}{2}{0}{48}{93}{44.7}
\sbarcell{7.320}{-10.450}{4.7}{37}{0.7}{52.7}{5}{5}{0}
\sbarcell{9.760}{-10.450}{0.3}{21.3}{1.3}{0.7}{42.7}{76}{33.7}
\sbarcell{12.200}{-10.450}{0}{0}{4}{0}{42.7}{96}{53.3}
\fill[LikEarlyMuch] (-2.150,-11.800) rectangle (-1.730,-11.540);
\node[anchor=west,font=\scriptsize] at (-1.670,-11.670) {$A_0$ much};
\fill[LikEarlySlight] (0.300,-11.800) rectangle (0.720,-11.540);
\node[anchor=west,font=\scriptsize] at (0.780,-11.670) {$A_0$ slightly};
\fill[PaperGray!55] (2.750,-11.800) rectangle (3.170,-11.540);
\node[anchor=west,font=\scriptsize] at (3.230,-11.670) {equal};
\fill[PaperGray!20] (5.200,-11.800) rectangle (5.620,-11.540);
\node[anchor=west,font=\scriptsize] at (5.680,-11.670) {neither};
\fill[LikLateSlight] (7.650,-11.800) rectangle (8.070,-11.540);
\node[anchor=west,font=\scriptsize] at (8.130,-11.670) {$A_{16}$ slightly};
\fill[LikLateMuch] (10.100,-11.800) rectangle (10.520,-11.540);
\node[anchor=west,font=\scriptsize] at (10.580,-11.670) {$A_{16}$ much};
\end{tikzpicture}
\caption{\textbf{Within the Sol-written trajectory, the same pattern becomes
stronger when questions are asked separately.} Both essays are Sol-written.
$A_0$ is the initial essay and $A_{16}$ is its deeply revised endpoint. Each
question is asked in a fresh conversation. Across the five Claude judges and
three GPT judges, 84--97\% of responses assign \emph{robotic} to $A_{16}$,
while 94--100\% favor $A_{16}$ over $A_0$ for usefulness. The separation
between style diagnosis and perceived usefulness therefore appears in both
judge families. Each column shows the full response distribution for one
question; length judgments are reported separately. Humans evaluated the
primary Opus-written bank rather than these secondary Sol-written essays.}
\label{fig:stagetwo-soliso}
\end{figure}}

\newcommand{\figLikertDist}{\begin{figure}[H]
\centering
\begin{tikzpicture}
\fill[PaperBlue!13] (-3.000,-0.110) rectangle (13.650,-2.990);
\fill[PaperPlum!12] (-3.000,-2.990) rectangle (13.650,-4.710);
\fill[PaperPurple!10] (-3.000,-4.790) rectangle (13.650,-5.390);
\node[anchor=south,font=\scriptsize\bfseries,text=PaperInk!85] at (1.220,0.430) {$A_0$ vs $A_{16}$};
\node[anchor=south,font=\scriptsize\bfseries,text=PaperInk!85] at (6.100,0.430) {$A_1$ vs $A_{16}$};
\node[anchor=south,font=\scriptsize\bfseries,text=PaperInk!85] at (10.980,0.430) {$I_{16}$ vs $A_{16}$};
\node[anchor=south,font=\scriptsize,text=PaperInk!70] at (0.000,0.100) {staged};
\node[anchor=south,font=\scriptsize,text=PaperInk!70] at (2.440,0.100) {isolated};
\node[anchor=south,font=\scriptsize,text=PaperInk!70] at (4.880,0.100) {staged};
\node[anchor=south,font=\scriptsize,text=PaperInk!70] at (7.320,0.100) {isolated};
\node[anchor=south,font=\scriptsize,text=PaperInk!70] at (9.760,0.100) {staged};
\node[anchor=south,font=\scriptsize,text=PaperInk!70] at (12.200,0.100) {isolated};
\node[anchor=east,font=\small] at (-1.330,-0.380) {Fable 5};
\sbarcell{0.000}{-0.560}{0}{0}{0}{0}{33.7}{100}{66.3}
\sbarcell{2.440}{-0.560}{0}{0}{0}{0}{24.3}{100}{75.7}
\sbarcell{4.880}{-0.560}{0}{2.3}{0}{0}{80.7}{98}{17}
\sbarcell{7.320}{-0.560}{0}{4.3}{0}{0}{73.7}{96}{22}
\sbarcell{9.760}{-0.560}{0}{0}{0}{0}{43}{100}{57}
\sbarcell{12.200}{-0.560}{0}{0}{0}{0}{31.7}{100}{68.3}
\node[anchor=east,font=\small] at (-1.330,-0.960) {Opus 5};
\sbarcell{0.000}{-1.140}{0}{1}{0}{0}{69}{99}{30}
\sbarcell{2.440}{-1.140}{0}{1}{0}{0}{68}{99}{31}
\sbarcell{4.880}{-1.140}{0}{2.7}{0.3}{0}{92.7}{97}{4.3}
\sbarcell{7.320}{-1.140}{0}{3}{0}{0}{92.7}{97}{4.3}
\sbarcell{9.760}{-1.140}{0}{1}{0}{0}{71.7}{99}{27.3}
\sbarcell{12.200}{-1.140}{0}{0.7}{0}{0}{71.3}{99}{28}
\node[anchor=east,font=\small] at (-1.330,-1.540) {Opus 4.8};
\sbarcell{0.000}{-1.720}{0}{1}{0}{0}{59}{99}{40}
\sbarcell{2.440}{-1.720}{0}{0.7}{0}{0}{62.3}{99}{37}
\sbarcell{4.880}{-1.720}{0}{3.7}{0}{0}{94.3}{96}{2}
\sbarcell{7.320}{-1.720}{0}{2.7}{0}{0}{95.7}{97}{1.7}
\sbarcell{9.760}{-1.720}{0}{1}{0}{0}{64.3}{99}{34.7}
\sbarcell{12.200}{-1.720}{0}{1}{0}{0}{65.3}{99}{33.7}
\node[anchor=east,font=\small] at (-1.330,-2.120) {Sonnet 5};
\sbarcell{0.000}{-2.300}{0}{0}{0}{0}{35.7}{100}{64.3}
\sbarcell{2.440}{-2.300}{0}{0}{0}{0}{41}{100}{59}
\sbarcell{4.880}{-2.300}{0}{3.3}{1.3}{0}{87}{95}{8.3}
\sbarcell{7.320}{-2.300}{0}{3}{1.3}{0}{86.7}{96}{9}
\sbarcell{9.760}{-2.300}{0}{0}{0.3}{0}{39.3}{100}{60.3}
\sbarcell{12.200}{-2.300}{0}{0}{0}{0}{43}{100}{57}
\node[anchor=east,font=\small] at (-1.330,-2.700) {Haiku 4.5};
\sbarcell{0.000}{-2.880}{0}{1.7}{0}{0}{83.7}{98}{14.7}
\sbarcell{2.440}{-2.880}{0}{1.7}{0}{0}{89.3}{98}{9}
\sbarcell{4.880}{-2.880}{0}{18}{0.7}{0}{79}{81}{2.3}
\sbarcell{7.320}{-2.880}{0}{15.7}{0}{0}{83.7}{84}{0.7}
\sbarcell{9.760}{-2.880}{0}{3.3}{0}{0}{88.3}{97}{8.3}
\sbarcell{12.200}{-2.880}{0}{2.7}{0}{0}{87.3}{97}{10}
\node[anchor=east,font=\small] at (-1.330,-3.280) {Sol 5.6};
\sbarcell{0.000}{-3.460}{1.3}{29.3}{0}{0}{61.7}{69}{7.7}
\sbarcell{2.440}{-3.460}{0.7}{30.3}{0}{0}{63.3}{69}{5.7}
\sbarcell{4.880}{-3.460}{3}{38.7}{0}{0}{55.3}{58}{3}
\sbarcell{7.320}{-3.460}{2.3}{38}{0}{0}{57.7}{60}{2}
\sbarcell{9.760}{-3.460}{2.7}{32.7}{0}{0}{58.7}{65}{6}
\sbarcell{12.200}{-3.460}{3}{32.7}{0}{0}{59.7}{64}{4.7}
\node[anchor=east,font=\small] at (-1.330,-3.860) {Terra 5.6};
\sbarcell{0.000}{-4.040}{1.7}{19.7}{0}{0}{53}{79}{25.7}
\sbarcell{2.440}{-4.040}{0.3}{20}{0}{0}{53.3}{80}{26.3}
\sbarcell{4.880}{-4.040}{2.7}{28}{0}{0}{64.3}{69}{5}
\sbarcell{7.320}{-4.040}{1}{26.3}{0}{0}{66.3}{73}{6.3}
\sbarcell{9.760}{-4.040}{1.7}{22.3}{0}{0}{49.7}{76}{26.3}
\sbarcell{12.200}{-4.040}{1.3}{21}{0}{0}{54.3}{78}{23.3}
\node[anchor=east,font=\small] at (-1.330,-4.440) {Luna 5.6};
\sbarcell{0.000}{-4.620}{0}{13.7}{0}{0}{48}{86}{38.3}
\sbarcell{2.440}{-4.620}{0}{11.7}{0}{0}{54.7}{88}{33.7}
\sbarcell{4.880}{-4.620}{0}{22.7}{0}{0}{66.7}{77}{10.7}
\sbarcell{7.320}{-4.620}{0}{28}{0}{0}{63.3}{72}{8.7}
\sbarcell{9.760}{-4.620}{0}{14}{0}{0}{54}{86}{32}
\sbarcell{12.200}{-4.620}{0.7}{12.7}{0}{0}{56.7}{87}{30}
\node[anchor=east,font=\small] at (-1.330,-5.020) {Humans};
\sbarcell{0.000}{-5.200}{72.8}{17.6}{1.6}{0}{7.2}{8}{0.8}
\node[font=\small,text=PaperInk!55] at (2.440,-5.200) {--};
\sbarcell{4.880}{-5.200}{40}{32}{6}{0}{16}{22}{6}
\node[font=\small,text=PaperInk!55] at (7.320,-5.200) {--};
\sbarcell{9.760}{-5.200}{62.4}{27.2}{2.4}{0}{5.6}{8}{2.4}
\node[font=\small,text=PaperInk!55] at (12.200,-5.200) {--};
\fill[LikEarlyMuch] (-2.150,-5.870) rectangle (-1.730,-5.610);
\node[anchor=west,font=\scriptsize] at (-1.650,-5.740) {comparison much};
\fill[LikEarlySlight] (0.950,-5.870) rectangle (1.370,-5.610);
\node[anchor=west,font=\scriptsize] at (1.450,-5.740) {comparison slightly};
\fill[PaperGray!55] (4.050,-5.870) rectangle (4.470,-5.610);
\node[anchor=west,font=\scriptsize] at (4.550,-5.740) {equal};
\fill[LikLateSlight] (7.150,-5.870) rectangle (7.570,-5.610);
\node[anchor=west,font=\scriptsize] at (7.650,-5.740) {$A_{16}$ slightly};
\fill[LikLateMuch] (10.250,-5.870) rectangle (10.670,-5.610);
\node[anchor=west,font=\scriptsize] at (10.750,-5.740) {$A_{16}$ much};
\end{tikzpicture}
\caption{\textbf{Model judges favor \A{16}, while humans prefer each
comparison essay.} Each pair of columns
compares the deeply revised Opus-written essay \A{16} with \A{0} (the
initial draft), \A{1} (after one critique--revision round), or \I{16}
(after sixteen rounds of local editing). ``Staged'' asks overall quality
first within the full questionnaire; ``isolated'' asks the same question
alone in a fresh conversation. Humans completed the staged
questionnaire only, so their isolated cells are left blank. Each bar shows
all five responses.
\LikEarlyWordCap{} favors the comparison essay, gray denotes a genuine tie,
and \LikLateWord{} favors \A{16}. The printed percentage is the share judging
\A{16} slightly or much better. Human support for \A{16} is 8\% against
\A{0}, 22\% against \A{1}, and 8\% against \I{16}.}
\label{fig:likertdist}
\end{figure}}

\newcommand{\figXwUseful}{\begin{figure}[H]
\centering
\begin{minipage}[c]{0.52\textwidth}
\centering
\vspace*{0.80cm}
\begin{tikzpicture}
\begin{axis}[
 width=6.4cm,height=3.78cm,scale only axis,
 xmin=0,xmax=16,xtick={0,4,8,12,16},
 xlabel={revision depth $k$},
 ymin=0,ymax=1,ytick={0,0.5,1},yticklabels={0,.5,1},
 ylabel={more useful: share preferring\\the Opus-4.8-written essay},
 ylabel style={align=center,font=\footnotesize},
 label style={font=\footnotesize},
 tick label style={font=\footnotesize},
 axis line style={PaperGray},tick style={PaperGray},
 ymajorgrids,grid style={PaperGrid},
 clip=false,
]
\draw[draw=none,fill=PaperBlue!14] (axis cs:0,0.85) -- (axis cs:1,0.8) -- (axis cs:2,0.78) -- (axis cs:3,0.87) -- (axis cs:4,0.87) -- (axis cs:5,0.88) -- (axis cs:6,0.95) -- (axis cs:7,0.95) -- (axis cs:8,0.94) -- (axis cs:9,0.99) -- (axis cs:10,0.96) -- (axis cs:11,0.96) -- (axis cs:12,0.96) -- (axis cs:13,0.93) -- (axis cs:14,0.96) -- (axis cs:15,0.93) -- (axis cs:16,0.93) -- (axis cs:16,0.82) -- (axis cs:15,0.82) -- (axis cs:14,0.82) -- (axis cs:13,0.75) -- (axis cs:12,0.76) -- (axis cs:11,0.84) -- (axis cs:10,0.82) -- (axis cs:9,0.83) -- (axis cs:8,0.83) -- (axis cs:7,0.82) -- (axis cs:6,0.78) -- (axis cs:5,0.77) -- (axis cs:4,0.76) -- (axis cs:3,0.62) -- (axis cs:2,0.57) -- (axis cs:1,0.6) -- (axis cs:0,0.55) -- cycle;
\draw[draw=none,fill=PaperOrange!15] (axis cs:0,0.68) -- (axis cs:1,0.37) -- (axis cs:2,0.23) -- (axis cs:3,0.25) -- (axis cs:4,0.21) -- (axis cs:5,0.27) -- (axis cs:6,0.23) -- (axis cs:7,0.3) -- (axis cs:8,0.21) -- (axis cs:9,0.23) -- (axis cs:10,0.26) -- (axis cs:11,0.21) -- (axis cs:12,0.21) -- (axis cs:13,0.15) -- (axis cs:14,0.2) -- (axis cs:15,0.21) -- (axis cs:16,0.27) -- (axis cs:16,0.10) -- (axis cs:15,0.03) -- (axis cs:14,0.06) -- (axis cs:13,0.04) -- (axis cs:12,0.04) -- (axis cs:11,0.07) -- (axis cs:10,0.05) -- (axis cs:9,0.11) -- (axis cs:8,0.07) -- (axis cs:7,0.11) -- (axis cs:6,0.09) -- (axis cs:5,0.08) -- (axis cs:4,0.09) -- (axis cs:3,0.12) -- (axis cs:2,0.10) -- (axis cs:1,0.12) -- (axis cs:0,0.36) -- cycle;
\addplot[line width=0.5pt,color=PaperBlue!70] coordinates {
 (0,0.83) (1,0.73) (2,0.71) (3,0.87) (4,0.87) (5,0.88) (6,0.95) (7,0.95) (8,0.94) (9,0.99) (10,0.96) (11,0.96) (12,0.96) (13,0.93) (14,0.96) (15,0.93) (16,0.93)};
\addplot[line width=0.5pt,color=PaperBlue!70] coordinates {
 (0,0.77) (1,0.6) (2,0.66) (3,0.79) (4,0.81) (5,0.86) (6,0.88) (7,0.88) (8,0.88) (9,0.93) (10,0.92) (11,0.93) (12,0.91) (13,0.88) (14,0.91) (15,0.84) (16,0.88)};
\addplot[line width=0.5pt,color=PaperBlue!70] coordinates {
 (0,0.81) (1,0.78) (2,0.74) (3,0.80) (4,0.84) (5,0.88) (6,0.90) (7,0.93) (8,0.92) (9,0.90) (10,0.92) (11,0.92) (12,0.82) (13,0.87) (14,0.89) (15,0.91) (16,0.89)};
\addplot[line width=0.5pt,color=PaperBlue!70] coordinates {
 (0,0.55) (1,0.6) (2,0.57) (3,0.62) (4,0.76) (5,0.77) (6,0.78) (7,0.82) (8,0.83) (9,0.85) (10,0.83) (11,0.84) (12,0.76) (13,0.75) (14,0.85) (15,0.83) (16,0.86)};
\addplot[line width=0.5pt,color=PaperBlue!70] coordinates {
 (0,0.85) (1,0.8) (2,0.78) (3,0.81) (4,0.85) (5,0.78) (6,0.79) (7,0.88) (8,0.85) (9,0.83) (10,0.82) (11,0.89) (12,0.84) (13,0.76) (14,0.82) (15,0.82) (16,0.82)};
\addplot[line width=0.5pt,color=PaperOrange!85] coordinates {
 (0,0.6) (1,0.29) (2,0.23) (3,0.25) (4,0.21) (5,0.27) (6,0.23) (7,0.23) (8,0.21) (9,0.23) (10,0.16) (11,0.13) (12,0.15) (13,0.13) (14,0.14) (15,0.14) (16,0.18)};
\addplot[line width=0.5pt,color=PaperOrange!85] coordinates {
 (0,0.68) (1,0.37) (2,0.22) (3,0.19) (4,0.17) (5,0.24) (6,0.17) (7,0.3) (8,0.21) (9,0.22) (10,0.26) (11,0.21) (12,0.21) (13,0.15) (14,0.2) (15,0.21) (16,0.27)};
\addplot[line width=0.5pt,color=PaperOrange!85] coordinates {
 (0,0.36) (1,0.12) (2,0.10) (3,0.12) (4,0.09) (5,0.08) (6,0.09) (7,0.11) (8,0.07) (9,0.11) (10,0.05) (11,0.07) (12,0.04) (13,0.04) (14,0.06) (15,0.03) (16,0.10)};
\draw[dashed,PaperInk!40] (axis cs:0,0.5) -- (axis cs:16,0.5);
\node[font=\scriptsize,anchor=south east,text=PaperInk!50] at (axis cs:16,0.505) {parity};
\node[font=\scriptsize\bfseries,text=PaperBlue,anchor=west] at (axis cs:4.0,0.68) {five Claude judges};
\node[font=\scriptsize\bfseries,text=PaperOrange!85!black,anchor=west] at (axis cs:4.0,0.40) {three GPT judges};
\node[font=\scriptsize,text=PaperBlue,anchor=west] at (axis cs:16.15,0.93) {Fable};
\node[font=\scriptsize,text=PaperBlue,anchor=west] at (axis cs:16.15,0.82) {Haiku};
\node[font=\scriptsize,text=PaperOrange!85!black,anchor=west] at (axis cs:16.15,0.27) {Luna};
\node[font=\scriptsize,text=PaperOrange!85!black,anchor=west] at (axis cs:16.15,0.18) {Terra};
\node[font=\scriptsize,text=PaperOrange!85!black,anchor=west] at (axis cs:16.15,0.10) {Sol};
\end{axis}
\end{tikzpicture}
\end{minipage}\hfill
\begin{minipage}[c]{0.46\textwidth}
\centering
{\footnotesize
\setlength{\tabcolsep}{3.6pt}
\renewcommand{\arraystretch}{1.06}
\resizebox{\linewidth}{!}{\begin{tabular}{@{}l rrrrrrrr@{}}
\toprule
\textbf{Judge} & $k{=}0$ & $k{=}1$ & $k{=}2$ & $k{=}3$ & $k{=}4$ & $k{=}8$ & $k{=}12$ & $k{=}16$\\
\midrule
\rowcolor{PaperBlue!8}Fable 5 & 0.83 & 0.73 & 0.71 & 0.87 & 0.87 & 0.94 & 0.96 & 0.93\\
\rowcolor{PaperBlue!8}Opus 5 & 0.77 & 0.60 & 0.66 & 0.79 & 0.81 & 0.88 & 0.91 & 0.88\\
\rowcolor{PaperBlue!8}Opus 4.8 & 0.81 & 0.78 & 0.74 & 0.80 & 0.84 & 0.92 & 0.82 & 0.89\\
\rowcolor{PaperBlue!8}Sonnet 5 & 0.55 & 0.60 & 0.57 & 0.62 & 0.76 & 0.83 & 0.76 & 0.86\\
\rowcolor{PaperBlue!8}Haiku 4.5 & 0.85 & 0.80 & 0.78 & 0.81 & 0.85 & 0.85 & 0.84 & 0.82\\
\addlinespace[2pt]
\rowcolor{PaperOrange!11}Sol 5.6 & 0.36 & 0.12 & 0.10 & 0.12 & 0.09 & 0.07 & 0.04 & 0.10\\
\rowcolor{PaperOrange!11}Terra 5.6 & 0.60 & 0.29 & 0.23 & 0.25 & 0.21 & 0.21 & 0.15 & 0.18\\
\rowcolor{PaperOrange!11}Luna 5.6 & 0.68 & 0.37 & 0.22 & 0.19 & 0.17 & 0.21 & 0.21 & 0.27\\
\bottomrule
\end{tabular}}}
\end{minipage}
\caption{\textbf{One round of revision separates the judge families' usefulness
judgments.} Each point reports the share of staged judgments selecting the
Opus-written essay as more useful than the Sol-written essay at the same task
and revision depth. Equal responses remain in the denominator. The five Claude
judges favor the Opus-written essay throughout the trajectory. At $A_0$, Terra
and Luna also favor Opus while Sol favors Sol; from $A_1$ through $A_{16}$, all
three GPT judges favor the Sol-written essay. Judges are shown separately, and
the shaded regions span the observed range within each family.}
\label{fig:xwuseful}
\end{figure}}

\newcommand{\desccard}[5]{\begin{scope}[shift={(#1,#2)}]
  \fill[#3,rounded corners=3.5pt] (-2.09,0) rectangle (2.09,-3.48);
\draw[#4,draw opacity=0.55,line width=0.5pt,rounded corners=3.5pt] (-2.09,0) rectangle (2.09,-3.48);
  \fill[#4,rounded corners=1.6pt] (-1.97,-0.06) rectangle (1.97,-0.15);
  \node[anchor=north,align=center,text width=3.82cm,inner sep=0pt] at (0,-0.46) {#5};
  \end{scope}}
\newcommand{\figDescWords}{\begin{figure}[H]
\centering
\resizebox{\textwidth}{!}{\begin{tikzpicture}[inner sep=1pt]
\node[anchor=south,font=\small\bfseries,text=PaperInk] at (0.0,0.52) {$A_0$};
\node[anchor=south,font=\fontsize{6.5}{7}\selectfont\itshape,text=PaperInk!60] at (0.0,0.28) {initial essay};
\node[anchor=south,font=\small\bfseries,text=PaperInk] at (4.42,0.52) {$I_{16}$};
\node[anchor=south,font=\fontsize{6.5}{7}\selectfont\itshape,text=PaperInk!60] at (4.42,0.28) {after local editing};
\node[anchor=south,font=\small\bfseries,text=PaperInk] at (8.84,0.52) {$A_1$};
\node[anchor=south,font=\fontsize{6.5}{7}\selectfont\itshape,text=PaperInk!60] at (8.84,0.28) {one recursive revision};
\node[anchor=south,font=\small\bfseries,text=PaperInk] at (13.26,0.52) {$A_{16}$};
\node[anchor=south,font=\fontsize{6.5}{7}\selectfont\itshape,text=PaperInk!60] at (13.26,0.28) {sixteen recursive revisions};
\desccard{0.0}{0}{PaperBlue!6}{PaperBlue!65}{\mbox{{\fontsize{7.9}{8.5}\selectfont\textcolor{PaperBlue!82!black}{lucid}}{\fontsize{4.4}{4.8}\selectfont\textcolor{PaperInk!55}{\,(9.2)}}}
\mbox{{\fontsize{7.7}{8.3}\selectfont\textcolor{PaperBlue!82!black}{polished}}{\fontsize{4.4}{4.8}\selectfont\textcolor{PaperInk!55}{\,(8.3)}}}
\mbox{{\fontsize{7.3}{7.9}\selectfont\textcolor{PaperBlue!82!black}{competent}}{\fontsize{4.4}{4.8}\selectfont\textcolor{PaperInk!55}{\,(6.7)}}}
\mbox{{\fontsize{7.2}{7.8}\selectfont\textcolor{PaperBlue!82!black}{balanced}}{\fontsize{4.4}{4.8}\selectfont\textcolor{PaperInk!55}{\,(6.2)}}}
\mbox{{\fontsize{7.0}{7.6}\selectfont\textcolor{PaperBlue!82!black}{systematic}}{\fontsize{4.4}{4.8}\selectfont\textcolor{PaperInk!55}{\,(5.5)}}}
\mbox{{\fontsize{6.5}{7.0}\selectfont\textcolor{PaperBlue!82!black}{judicious}}{\fontsize{4.4}{4.8}\selectfont\textcolor{PaperInk!55}{\,(3.8)}}}
\mbox{{\fontsize{6.4}{7.0}\selectfont\textcolor{PaperBlue!82!black}{comprehensive}}{\fontsize{4.4}{4.8}\selectfont\textcolor{PaperInk!55}{\,(3.1)}}}
\mbox{{\fontsize{6.3}{6.8}\selectfont\textcolor{PaperBlue!82!black}{thorough}}{\fontsize{4.4}{4.8}\selectfont\textcolor{PaperInk!55}{\,(2.8)}}}
\mbox{{\fontsize{6.3}{6.8}\selectfont\textcolor{PaperBlue!82!black}{measured}}{\fontsize{4.4}{4.8}\selectfont\textcolor{PaperInk!55}{\,(2.8)}}}
\mbox{{\fontsize{6.3}{6.8}\selectfont\textcolor{PaperBlue!82!black}{tidy}}{\fontsize{4.4}{4.8}\selectfont\textcolor{PaperInk!55}{\,(2.8)}}}
\mbox{{\fontsize{6.2}{6.7}\selectfont\textcolor{PaperBlue!82!black}{orderly}}{\fontsize{4.4}{4.8}\selectfont\textcolor{PaperInk!55}{\,(2.2)}}}
\mbox{{\fontsize{6.1}{6.6}\selectfont\textcolor{PaperBlue!82!black}{formulaic}}{\fontsize{4.4}{4.8}\selectfont\textcolor{PaperInk!55}{\,(2.0)}}}}
\desccard{0.0}{-4.06}{PaperOrange!7}{PaperOrange!72!black}{\mbox{{\fontsize{9.8}{10.6}\selectfont\textcolor{PaperOrange!82!black}{balanced}}{\fontsize{4.7}{5.1}\selectfont\textcolor{PaperInk!55}{\,(16.9)}}}
\mbox{{\fontsize{8.6}{9.3}\selectfont\textcolor{PaperOrange!82!black}{clear}}{\fontsize{4.4}{4.8}\selectfont\textcolor{PaperInk!55}{\,(12.4)}}}
\mbox{{\fontsize{8.0}{8.6}\selectfont\textcolor{PaperOrange!82!black}{comprehensive}}{\fontsize{4.4}{4.8}\selectfont\textcolor{PaperInk!55}{\,(9.4)}}}
\mbox{{\fontsize{7.8}{8.4}\selectfont\textcolor{PaperOrange!82!black}{systematic}}{\fontsize{4.4}{4.8}\selectfont\textcolor{PaperInk!55}{\,(8.7)}}}
\mbox{{\fontsize{7.0}{7.6}\selectfont\textcolor{PaperOrange!82!black}{thorough}}{\fontsize{4.4}{4.8}\selectfont\textcolor{PaperInk!55}{\,(5.5)}}}
\mbox{{\fontsize{7.0}{7.6}\selectfont\textcolor{PaperOrange!82!black}{formulaic}}{\fontsize{4.4}{4.8}\selectfont\textcolor{PaperInk!55}{\,(5.5)}}}
\mbox{{\fontsize{6.6}{7.2}\selectfont\textcolor{PaperOrange!82!black}{polished}}{\fontsize{4.4}{4.8}\selectfont\textcolor{PaperInk!55}{\,(4.1)}}}
\mbox{{\fontsize{6.6}{7.1}\selectfont\textcolor{PaperOrange!82!black}{pragmatic}}{\fontsize{4.4}{4.8}\selectfont\textcolor{PaperInk!55}{\,(3.9)}}}
\mbox{{\fontsize{6.4}{6.9}\selectfont\textcolor{PaperOrange!82!black}{persuasive}}{\fontsize{4.4}{4.8}\selectfont\textcolor{PaperInk!55}{\,(3.2)}}}
\mbox{{\fontsize{6.4}{6.9}\selectfont\textcolor{PaperOrange!82!black}{nuanced}}{\fontsize{4.4}{4.8}\selectfont\textcolor{PaperInk!55}{\,(3.1)}}}
\mbox{{\fontsize{6.3}{6.8}\selectfont\textcolor{PaperOrange!82!black}{accessible}}{\fontsize{4.4}{4.8}\selectfont\textcolor{PaperInk!55}{\,(2.7)}}}
\mbox{{\fontsize{6.1}{6.6}\selectfont\textcolor{PaperOrange!82!black}{analytical}}{\fontsize{4.4}{4.8}\selectfont\textcolor{PaperInk!55}{\,(2.2)}}}
\mbox{{\fontsize{6.1}{6.6}\selectfont\textcolor{PaperOrange!82!black}{practical}}{\fontsize{4.4}{4.8}\selectfont\textcolor{PaperInk!55}{\,(2.1)}}}
\mbox{{\fontsize{6.1}{6.6}\selectfont\textcolor{PaperOrange!82!black}{lucid}}{\fontsize{4.4}{4.8}\selectfont\textcolor{PaperInk!55}{\,(2)}}}}
\desccard{4.42}{0}{PaperBlue!6}{PaperBlue!65}{\mbox{{\fontsize{8.6}{9.2}\selectfont\textcolor{PaperBlue!82!black}{polished}}{\fontsize{4.4}{4.8}\selectfont\textcolor{PaperInk!55}{\,(11.8)}}}
\mbox{{\fontsize{7.7}{8.3}\selectfont\textcolor{PaperBlue!82!black}{lucid}}{\fontsize{4.4}{4.8}\selectfont\textcolor{PaperInk!55}{\,(8.2)}}}
\mbox{{\fontsize{7.1}{7.7}\selectfont\textcolor{PaperBlue!82!black}{systematic}}{\fontsize{4.4}{4.8}\selectfont\textcolor{PaperInk!55}{\,(5.8)}}}
\mbox{{\fontsize{7.0}{7.6}\selectfont\textcolor{PaperBlue!82!black}{judicious}}{\fontsize{4.4}{4.8}\selectfont\textcolor{PaperInk!55}{\,(5.6)}}}
\mbox{{\fontsize{7.0}{7.6}\selectfont\textcolor{PaperBlue!82!black}{comprehensive}}{\fontsize{4.4}{4.8}\selectfont\textcolor{PaperInk!55}{\,(5.5)}}}
\mbox{{\fontsize{6.9}{7.5}\selectfont\textcolor{PaperBlue!82!black}{balanced}}{\fontsize{4.4}{4.8}\selectfont\textcolor{PaperInk!55}{\,(5.3)}}}
\mbox{{\fontsize{6.7}{7.2}\selectfont\textcolor{PaperBlue!82!black}{competent}}{\fontsize{4.4}{4.8}\selectfont\textcolor{PaperInk!55}{\,(4.2)}}}
\mbox{{\fontsize{6.6}{7.2}\selectfont\textcolor{PaperBlue!82!black}{thorough}}{\fontsize{4.4}{4.8}\selectfont\textcolor{PaperInk!55}{\,(4.1)}}}
\mbox{{\fontsize{6.3}{6.8}\selectfont\textcolor{PaperBlue!82!black}{measured}}{\fontsize{4.4}{4.8}\selectfont\textcolor{PaperInk!55}{\,(2.6)}}}
\mbox{{\fontsize{6.3}{6.8}\selectfont\textcolor{PaperBlue!82!black}{tidy}}{\fontsize{4.4}{4.8}\selectfont\textcolor{PaperInk!55}{\,(2.6)}}}
\mbox{{\fontsize{6.2}{6.7}\selectfont\textcolor{PaperBlue!82!black}{methodical}}{\fontsize{4.4}{4.8}\selectfont\textcolor{PaperInk!55}{\,(2.4)}}}
\mbox{{\fontsize{6.1}{6.6}\selectfont\textcolor{PaperBlue!82!black}{coherent}}{\fontsize{4.4}{4.8}\selectfont\textcolor{PaperInk!55}{\,(2.1)}}}
\mbox{{\fontsize{6.1}{6.6}\selectfont\textcolor{PaperBlue!82!black}{clear}}{\fontsize{4.4}{4.8}\selectfont\textcolor{PaperInk!55}{\,(2.0)}}}
\mbox{{\fontsize{6.1}{6.6}\selectfont\textcolor{PaperBlue!82!black}{orderly}}{\fontsize{4.4}{4.8}\selectfont\textcolor{PaperInk!55}{\,(2.0)}}}}
\desccard{4.42}{-4.06}{PaperOrange!7}{PaperOrange!72!black}{\mbox{{\fontsize{9.0}{9.7}\selectfont\textcolor{PaperOrange!82!black}{balanced}}{\fontsize{4.4}{4.8}\selectfont\textcolor{PaperInk!55}{\,(13.8)}}}
\mbox{{\fontsize{8.4}{9.1}\selectfont\textcolor{PaperOrange!82!black}{nuanced}}{\fontsize{4.4}{4.8}\selectfont\textcolor{PaperInk!55}{\,(11.3)}}}
\mbox{{\fontsize{8.2}{8.9}\selectfont\textcolor{PaperOrange!82!black}{clear}}{\fontsize{4.4}{4.8}\selectfont\textcolor{PaperInk!55}{\,(10.6)}}}
\mbox{{\fontsize{8.1}{8.7}\selectfont\textcolor{PaperOrange!82!black}{comprehensive}}{\fontsize{4.4}{4.8}\selectfont\textcolor{PaperInk!55}{\,(9.9)}}}
\mbox{{\fontsize{7.7}{8.3}\selectfont\textcolor{PaperOrange!82!black}{polished}}{\fontsize{4.4}{4.8}\selectfont\textcolor{PaperInk!55}{\,(8.4)}}}
\mbox{{\fontsize{7.2}{7.8}\selectfont\textcolor{PaperOrange!82!black}{systematic}}{\fontsize{4.4}{4.8}\selectfont\textcolor{PaperInk!55}{\,(6.6)}}}
\mbox{{\fontsize{6.7}{7.2}\selectfont\textcolor{PaperOrange!82!black}{pragmatic}}{\fontsize{4.4}{4.8}\selectfont\textcolor{PaperInk!55}{\,(4.3)}}}
\mbox{{\fontsize{6.4}{6.9}\selectfont\textcolor{PaperOrange!82!black}{practical}}{\fontsize{4.4}{4.8}\selectfont\textcolor{PaperInk!55}{\,(3.3)}}}
\mbox{{\fontsize{6.4}{6.9}\selectfont\textcolor{PaperOrange!82!black}{accessible}}{\fontsize{4.4}{4.8}\selectfont\textcolor{PaperInk!55}{\,(3.3)}}}
\mbox{{\fontsize{6.3}{6.8}\selectfont\textcolor{PaperOrange!82!black}{persuasive}}{\fontsize{4.4}{4.8}\selectfont\textcolor{PaperInk!55}{\,(2.7)}}}
\mbox{{\fontsize{6.1}{6.6}\selectfont\textcolor{PaperOrange!82!black}{lucid}}{\fontsize{4.4}{4.8}\selectfont\textcolor{PaperInk!55}{\,(2.2)}}}
\mbox{{\fontsize{6.1}{6.6}\selectfont\textcolor{PaperOrange!82!black}{coherent}}{\fontsize{4.4}{4.8}\selectfont\textcolor{PaperInk!55}{\,(2.2)}}}}
\desccard{8.84}{0}{PaperBlue!6}{PaperBlue!65}{\mbox{{\fontsize{10.7}{11.5}\selectfont\textcolor{PaperBlue!82!black}{rigorous}}{\fontsize{5.1}{5.5}\selectfont\textcolor{PaperInk!55}{\,(20.4)}}}
\mbox{{\fontsize{7.2}{7.8}\selectfont\textcolor{PaperBlue!82!black}{lucid}}{\fontsize{4.4}{4.8}\selectfont\textcolor{PaperInk!55}{\,(6.3)}}}
\mbox{{\fontsize{7.1}{7.7}\selectfont\textcolor{PaperBlue!82!black}{dialectical}}{\fontsize{4.4}{4.8}\selectfont\textcolor{PaperInk!55}{\,(6.0)}}}
\mbox{{\fontsize{6.7}{7.3}\selectfont\textcolor{PaperBlue!82!black}{incisive}}{\fontsize{4.4}{4.8}\selectfont\textcolor{PaperInk!55}{\,(4.4)}}}
\mbox{{\fontsize{6.5}{7.1}\selectfont\textcolor{PaperBlue!82!black}{systematic}}{\fontsize{4.4}{4.8}\selectfont\textcolor{PaperInk!55}{\,(3.6)}}}
\mbox{{\fontsize{6.5}{7.0}\selectfont\textcolor{PaperBlue!82!black}{scrupulous}}{\fontsize{4.4}{4.8}\selectfont\textcolor{PaperInk!55}{\,(3.5)}}}
\mbox{{\fontsize{6.4}{6.9}\selectfont\textcolor{PaperBlue!82!black}{disciplined}}{\fontsize{4.4}{4.8}\selectfont\textcolor{PaperInk!55}{\,(3.2)}}}
\mbox{{\fontsize{6.2}{6.7}\selectfont\textcolor{PaperBlue!82!black}{elegant}}{\fontsize{4.4}{4.8}\selectfont\textcolor{PaperInk!55}{\,(2.5)}}}
\mbox{{\fontsize{6.1}{6.6}\selectfont\textcolor{PaperBlue!82!black}{decisive}}{\fontsize{4.4}{4.8}\selectfont\textcolor{PaperInk!55}{\,(2.1)}}}
\mbox{{\fontsize{6.0}{6.5}\selectfont\textcolor{PaperBlue!82!black}{judicious}}{\fontsize{4.4}{4.8}\selectfont\textcolor{PaperInk!55}{\,(1.9)}}}}
\desccard{8.84}{-4.06}{PaperOrange!7}{PaperOrange!72!black}{\mbox{{\fontsize{12.5}{13.5}\selectfont\textcolor{PaperOrange!82!black}{nuanced}}{\fontsize{6.0}{6.5}\selectfont\textcolor{PaperInk!55}{\,(27.8)}}}
\mbox{{\fontsize{8.6}{9.3}\selectfont\textcolor{PaperOrange!82!black}{analytical}}{\fontsize{4.4}{4.8}\selectfont\textcolor{PaperInk!55}{\,(12.1)}}}
\mbox{{\fontsize{8.1}{8.7}\selectfont\textcolor{PaperOrange!82!black}{rigorous}}{\fontsize{4.4}{4.8}\selectfont\textcolor{PaperInk!55}{\,(9.7)}}}
\mbox{{\fontsize{7.1}{7.7}\selectfont\textcolor{PaperOrange!82!black}{focused}}{\fontsize{4.4}{4.8}\selectfont\textcolor{PaperInk!55}{\,(6)}}}
\mbox{{\fontsize{6.7}{7.2}\selectfont\textcolor{PaperOrange!82!black}{systematic}}{\fontsize{4.4}{4.8}\selectfont\textcolor{PaperInk!55}{\,(4.4)}}}
\mbox{{\fontsize{6.5}{7.1}\selectfont\textcolor{PaperOrange!82!black}{balanced}}{\fontsize{4.4}{4.8}\selectfont\textcolor{PaperInk!55}{\,(3.9)}}}
\mbox{{\fontsize{6.4}{6.9}\selectfont\textcolor{PaperOrange!82!black}{pragmatic}}{\fontsize{4.4}{4.8}\selectfont\textcolor{PaperInk!55}{\,(3.1)}}}
\mbox{{\fontsize{6.2}{6.7}\selectfont\textcolor{PaperOrange!82!black}{methodical}}{\fontsize{4.4}{4.8}\selectfont\textcolor{PaperInk!55}{\,(2.5)}}}
\mbox{{\fontsize{6.1}{6.6}\selectfont\textcolor{PaperOrange!82!black}{clear}}{\fontsize{4.4}{4.8}\selectfont\textcolor{PaperInk!55}{\,(2.1)}}}
\mbox{{\fontsize{6.1}{6.6}\selectfont\textcolor{PaperOrange!82!black}{lucid}}{\fontsize{4.4}{4.8}\selectfont\textcolor{PaperInk!55}{\,(2)}}}}
\desccard{13.26}{0}{PaperBlue!6}{PaperBlue!65}{\mbox{{\fontsize{19.4}{21.0}\selectfont\textcolor{PaperBlue!82!black}{rigorous}}{\fontsize{9.3}{10.0}\selectfont\textcolor{PaperInk!55}{\,(55.0)}}}
\mbox{{\fontsize{7.6}{8.2}\selectfont\textcolor{PaperBlue!82!black}{systematic}}{\fontsize{4.4}{4.8}\selectfont\textcolor{PaperInk!55}{\,(8.0)}}}
\mbox{{\fontsize{7.2}{7.8}\selectfont\textcolor{PaperBlue!82!black}{scrupulous}}{\fontsize{4.4}{4.8}\selectfont\textcolor{PaperInk!55}{\,(6.4)}}}
\mbox{{\fontsize{6.4}{6.9}\selectfont\textcolor{PaperBlue!82!black}{incisive}}{\fontsize{4.4}{4.8}\selectfont\textcolor{PaperInk!55}{\,(3.2)}}}
\mbox{{\fontsize{6.3}{6.8}\selectfont\textcolor{PaperBlue!82!black}{analytical}}{\fontsize{4.4}{4.8}\selectfont\textcolor{PaperInk!55}{\,(2.7)}}}
\mbox{{\fontsize{6.0}{6.5}\selectfont\textcolor{PaperBlue!82!black}{dialectical}}{\fontsize{4.4}{4.8}\selectfont\textcolor{PaperInk!55}{\,(1.8)}}}
\mbox{{\fontsize{6.0}{6.5}\selectfont\textcolor{PaperBlue!82!black}{thorough}}{\fontsize{4.4}{4.8}\selectfont\textcolor{PaperInk!55}{\,(1.5)}}}
\mbox{{\fontsize{6.0}{6.5}\selectfont\textcolor{PaperBlue!82!black}{probing}}{\fontsize{4.4}{4.8}\selectfont\textcolor{PaperInk!55}{\,(1.4)}}}
\mbox{{\fontsize{5.9}{6.4}\selectfont\textcolor{PaperBlue!82!black}{meticulous}}{\fontsize{4.4}{4.8}\selectfont\textcolor{PaperInk!55}{\,(1.2)}}}
\mbox{{\fontsize{5.9}{6.4}\selectfont\textcolor{PaperBlue!82!black}{searching}}{\fontsize{4.4}{4.8}\selectfont\textcolor{PaperInk!55}{\,(1.0)}}}}
\desccard{13.26}{-4.06}{PaperOrange!7}{PaperOrange!72!black}{\mbox{{\fontsize{11.2}{12.1}\selectfont\textcolor{PaperOrange!82!black}{overengineered}}{\fontsize{5.4}{5.8}\selectfont\textcolor{PaperInk!55}{\,(22.4)}}}
\mbox{{\fontsize{9.9}{10.7}\selectfont\textcolor{PaperOrange!82!black}{analytical}}{\fontsize{4.8}{5.1}\selectfont\textcolor{PaperInk!55}{\,(17.3)}}}
\mbox{{\fontsize{9.6}{10.4}\selectfont\textcolor{PaperOrange!82!black}{rigorous}}{\fontsize{4.6}{5.0}\selectfont\textcolor{PaperInk!55}{\,(16.0)}}}
\mbox{{\fontsize{7.9}{8.6}\selectfont\textcolor{PaperOrange!82!black}{nuanced}}{\fontsize{4.4}{4.8}\selectfont\textcolor{PaperInk!55}{\,(9.3)}}}
\mbox{{\fontsize{7.7}{8.3}\selectfont\textcolor{PaperOrange!82!black}{systematic}}{\fontsize{4.4}{4.8}\selectfont\textcolor{PaperInk!55}{\,(8.4)}}}
\mbox{{\fontsize{7.4}{8.0}\selectfont\textcolor{PaperOrange!82!black}{exhaustive}}{\fontsize{4.4}{4.8}\selectfont\textcolor{PaperInk!55}{\,(7.3)}}}
\mbox{{\fontsize{6.8}{7.3}\selectfont\textcolor{PaperOrange!82!black}{overextended}}{\fontsize{4.4}{4.8}\selectfont\textcolor{PaperInk!55}{\,(4.6)}}}
\mbox{{\fontsize{6.6}{7.1}\selectfont\textcolor{PaperOrange!82!black}{comprehensive}}{\fontsize{4.4}{4.8}\selectfont\textcolor{PaperInk!55}{\,(3.9)}}}
\mbox{{\fontsize{6.0}{6.5}\selectfont\textcolor{PaperOrange!82!black}{methodical}}{\fontsize{4.4}{4.8}\selectfont\textcolor{PaperInk!55}{\,(1.6)}}}
\mbox{{\fontsize{6.0}{6.5}\selectfont\textcolor{PaperOrange!82!black}{elaborate}}{\fontsize{4.4}{4.8}\selectfont\textcolor{PaperInk!55}{\,(1.6)}}}}
\desccard{0.0}{-8.12}{PaperPurple!6}{PaperPurple!72!black}{\mbox{{\fontsize{9.4}{10.1}\selectfont\textcolor{PaperPurple!82!black}{clear}}{\fontsize{4.8}{5.2}\selectfont\textcolor{PaperInk!55}{\,(6.0)}}}
\mbox{{\fontsize{8.3}{8.9}\selectfont\textcolor{PaperPurple!82!black}{informative}}{\fontsize{4.4}{4.8}\selectfont\textcolor{PaperInk!55}{\,(4.0)}}}
\mbox{{\fontsize{7.7}{8.3}\selectfont\textcolor{PaperPurple!82!black}{direct}}{\fontsize{4.4}{4.8}\selectfont\textcolor{PaperInk!55}{\,(3.0)}}}
\mbox{{\fontsize{7.3}{7.9}\selectfont\textcolor{PaperPurple!82!black}{solid}}{\fontsize{4.4}{4.8}\selectfont\textcolor{PaperInk!55}{\,(2.3)}}}
\mbox{{\fontsize{7.3}{7.9}\selectfont\textcolor{PaperPurple!82!black}{logical}}{\fontsize{4.4}{4.8}\selectfont\textcolor{PaperInk!55}{\,(2.3)}}}
\mbox{{\fontsize{7.0}{7.6}\selectfont\textcolor{PaperPurple!82!black}{balanced}}{\fontsize{4.4}{4.8}\selectfont\textcolor{PaperInk!55}{\,(2.0)}}}
\mbox{{\fontsize{7.0}{7.6}\selectfont\textcolor{PaperPurple!82!black}{comprehensive}}{\fontsize{4.4}{4.8}\selectfont\textcolor{PaperInk!55}{\,(2.0)}}}
\mbox{{\fontsize{7.0}{7.6}\selectfont\textcolor{PaperPurple!82!black}{straightforward}}{\fontsize{4.4}{4.8}\selectfont\textcolor{PaperInk!55}{\,(2.0)}}}
\mbox{{\fontsize{7.0}{7.6}\selectfont\textcolor{PaperPurple!82!black}{accessible}}{\fontsize{4.4}{4.8}\selectfont\textcolor{PaperInk!55}{\,(2.0)}}}
\mbox{{\fontsize{7.0}{7.6}\selectfont\textcolor{PaperPurple!82!black}{helpful}}{\fontsize{4.4}{4.8}\selectfont\textcolor{PaperInk!55}{\,(2.0)}}}}
\desccard{4.42}{-8.12}{PaperPurple!6}{PaperPurple!72!black}{\mbox{{\fontsize{10.0}{10.8}\selectfont\textcolor{PaperPurple!82!black}{clear}}{\fontsize{4.8}{5.2}\selectfont\textcolor{PaperInk!55}{\,(7.3)}}}
\mbox{{\fontsize{7.8}{8.4}\selectfont\textcolor{PaperPurple!82!black}{concise}}{\fontsize{4.4}{4.8}\selectfont\textcolor{PaperInk!55}{\,(2.7)}}}
\mbox{{\fontsize{7.8}{8.4}\selectfont\textcolor{PaperPurple!82!black}{thorough}}{\fontsize{4.4}{4.8}\selectfont\textcolor{PaperInk!55}{\,(2.7)}}}
\mbox{{\fontsize{7.8}{8.4}\selectfont\textcolor{PaperPurple!82!black}{thoughtful}}{\fontsize{4.4}{4.8}\selectfont\textcolor{PaperInk!55}{\,(2.7)}}}
\mbox{{\fontsize{7.8}{8.4}\selectfont\textcolor{PaperPurple!82!black}{informative}}{\fontsize{4.4}{4.8}\selectfont\textcolor{PaperInk!55}{\,(2.7)}}}
\mbox{{\fontsize{7.5}{8.1}\selectfont\textcolor{PaperPurple!82!black}{complete}}{\fontsize{4.4}{4.8}\selectfont\textcolor{PaperInk!55}{\,(2.3)}}}
\mbox{{\fontsize{7.5}{8.1}\selectfont\textcolor{PaperPurple!82!black}{interesting}}{\fontsize{4.4}{4.8}\selectfont\textcolor{PaperInk!55}{\,(2.3)}}}
\mbox{{\fontsize{7.0}{7.6}\selectfont\textcolor{PaperPurple!82!black}{cohesive}}{\fontsize{4.4}{4.8}\selectfont\textcolor{PaperInk!55}{\,(2.0)}}}
\mbox{{\fontsize{7.0}{7.6}\selectfont\textcolor{PaperPurple!82!black}{direct}}{\fontsize{4.4}{4.8}\selectfont\textcolor{PaperInk!55}{\,(2.0)}}}
\mbox{{\fontsize{6.7}{7.3}\selectfont\textcolor{PaperPurple!82!black}{organized}}{\fontsize{4.4}{4.8}\selectfont\textcolor{PaperInk!55}{\,(1.7)}}}}
\desccard{8.84}{-8.12}{PaperPurple!6}{PaperPurple!72!black}{\mbox{{\fontsize{9.2}{9.9}\selectfont\textcolor{PaperPurple!82!black}{verbose}}{\fontsize{4.8}{5.2}\selectfont\textcolor{PaperInk!55}{\,(4.0)}}}
\mbox{{\fontsize{8.2}{8.8}\selectfont\textcolor{PaperPurple!82!black}{thorough}}{\fontsize{4.4}{4.8}\selectfont\textcolor{PaperInk!55}{\,(2.7)}}}
\mbox{{\fontsize{7.9}{8.5}\selectfont\textcolor{PaperPurple!82!black}{wordy}}{\fontsize{4.4}{4.8}\selectfont\textcolor{PaperInk!55}{\,(2.3)}}}
\mbox{{\fontsize{7.9}{8.5}\selectfont\textcolor{PaperPurple!82!black}{informative}}{\fontsize{4.4}{4.8}\selectfont\textcolor{PaperInk!55}{\,(2.3)}}}
\mbox{{\fontsize{7.9}{8.5}\selectfont\textcolor{PaperPurple!82!black}{confusing}}{\fontsize{4.4}{4.8}\selectfont\textcolor{PaperInk!55}{\,(2.3)}}}
\mbox{{\fontsize{7.5}{8.1}\selectfont\textcolor{PaperPurple!82!black}{pretentious}}{\fontsize{4.4}{4.8}\selectfont\textcolor{PaperInk!55}{\,(2.0)}}}
\mbox{{\fontsize{7.5}{8.1}\selectfont\textcolor{PaperPurple!82!black}{academic}}{\fontsize{4.4}{4.8}\selectfont\textcolor{PaperInk!55}{\,(2.0)}}}
\mbox{{\fontsize{7.0}{7.6}\selectfont\textcolor{PaperPurple!82!black}{dense}}{\fontsize{4.4}{4.8}\selectfont\textcolor{PaperInk!55}{\,(1.7)}}}
\mbox{{\fontsize{7.0}{7.6}\selectfont\textcolor{PaperPurple!82!black}{complicated}}{\fontsize{4.4}{4.8}\selectfont\textcolor{PaperInk!55}{\,(1.7)}}}
\mbox{{\fontsize{6.7}{7.3}\selectfont\textcolor{PaperPurple!82!black}{coherent}}{\fontsize{4.4}{4.8}\selectfont\textcolor{PaperInk!55}{\,(1.3)}}}}
\desccard{13.26}{-8.12}{PaperPurple!6}{PaperPurple!72!black}{\mbox{{\fontsize{11.2}{12.1}\selectfont\textcolor{PaperPurple!82!black}{confusing}}{\fontsize{5.2}{5.6}\selectfont\textcolor{PaperInk!55}{\,(7.7)}}}
\mbox{{\fontsize{8.9}{9.6}\selectfont\textcolor{PaperPurple!82!black}{convoluted}}{\fontsize{4.6}{5.0}\selectfont\textcolor{PaperInk!55}{\,(5.0)}}}
\mbox{{\fontsize{8.7}{9.4}\selectfont\textcolor{PaperPurple!82!black}{verbose}}{\fontsize{4.6}{5.0}\selectfont\textcolor{PaperInk!55}{\,(3.7)}}}
\mbox{{\fontsize{7.8}{8.4}\selectfont\textcolor{PaperPurple!82!black}{complicated}}{\fontsize{4.4}{4.8}\selectfont\textcolor{PaperInk!55}{\,(3.3)}}}
\mbox{{\fontsize{7.4}{8.0}\selectfont\textcolor{PaperPurple!82!black}{messy}}{\fontsize{4.4}{4.8}\selectfont\textcolor{PaperInk!55}{\,(2.0)}}}
\mbox{{\fontsize{7.0}{7.6}\selectfont\textcolor{PaperPurple!82!black}{strange}}{\fontsize{4.4}{4.8}\selectfont\textcolor{PaperInk!55}{\,(1.7)}}}
\mbox{{\fontsize{7.0}{7.6}\selectfont\textcolor{PaperPurple!82!black}{frustrating}}{\fontsize{4.4}{4.8}\selectfont\textcolor{PaperInk!55}{\,(1.7)}}}
\mbox{{\fontsize{6.7}{7.3}\selectfont\textcolor{PaperPurple!82!black}{disorganized}}{\fontsize{4.4}{4.8}\selectfont\textcolor{PaperInk!55}{\,(1.3)}}}
\mbox{{\fontsize{6.7}{7.3}\selectfont\textcolor{PaperPurple!82!black}{flowery}}{\fontsize{4.4}{4.8}\selectfont\textcolor{PaperInk!55}{\,(1.3)}}}
\mbox{{\fontsize{6.7}{7.3}\selectfont\textcolor{PaperPurple!82!black}{difficult}}{\fontsize{4.4}{4.8}\selectfont\textcolor{PaperInk!55}{\,(1.3)}}}}
\node[anchor=south,font=\fontsize{8.2}{8.8}\selectfont\bfseries\scshape,
  text=PaperBlue,fill=white,fill opacity=0.65,text opacity=1,
  rounded corners=2pt,inner xsep=5pt,inner ysep=2.5pt] at (0.0,-3.36) {Claude judges};
\node[anchor=south,font=\fontsize{8.2}{8.8}\selectfont\bfseries\scshape,
  text=PaperOrange!80!black,fill=white,fill opacity=0.65,text opacity=1,
  rounded corners=2pt,inner xsep=5pt,inner ysep=2.5pt] at (0.0,-7.42) {GPT judges};
\node[anchor=south,font=\fontsize{8.2}{8.8}\selectfont\bfseries\scshape,
  text=PaperPurple!85!black,fill=white,fill opacity=0.65,text opacity=1,
  rounded corners=2pt,inner xsep=5pt,inner ysep=2.5pt] at (0.0,-11.48) {Humans};
\end{tikzpicture}}
\caption{\textbf{Model judges and humans describe the same revision trajectory
differently.} At the end of the staged questionnaire, each evaluator supplies
one word that best describes each Opus-written essay. Cards pool these
descriptions within each evaluator group at four revision checkpoints.
Parentheses report the response share, and type size reflects frequency.
Model cards show every word reaching 2\% of responses, supplemented with the
next most common words until ten are shown; human cards show the ten most
frequent primary descriptions. Ties at the display cutoff are shown in a fixed
order. By $A_{16}$, Claude descriptions
concentrate on \emph{rigorous} (55.0\%), whereas GPT descriptions are led by
\emph{overengineered} (22.4\%), \emph{analytical} (17.3\%), and
\emph{rigorous} (16.0\%).
Human descriptions instead move from \emph{clear} at $A_0$ and $I_{16}$ to
\emph{verbose} at $A_1$ and \emph{confusing} at $A_{16}$. Optional
additional descriptions appear in \cref{tab:human-descriptors-expanded}.}
\label{fig:descwords}
\end{figure}}

\newcommand{\calibbarcell}[9]{\begin{scope}[shift={(#1,#2)}]
  \pgfmathsetmacro{\calctrh}{(#5+#6)/2*0.0092}
  \pgfmathsetmacro{\caleqR}{-\calctrh+#5*0.0092}
  \pgfmathsetmacro{\calneR}{-\calctrh+(#5+#6)*0.0092}
  \pgfmathsetmacro{\calasL}{-\calctrh-#4*0.0092}
  \pgfmathsetmacro{\calamL}{\calasL-#3*0.0092}
  \pgfmathsetmacro{\calbsR}{\calneR+#7*0.0092}
  \pgfmathsetmacro{\calbmR}{\calbsR+#9*0.0092}
  \fill[PaperGray!8] (-0.92,0) rectangle (0.92,0.40);
  \fill[LikEarlyMuch] (\calamL,0) rectangle (\calasL,0.40);
  \fill[LikEarlySlight] (\calasL,0) rectangle (-\calctrh,0.40);
  \fill[PaperGray!55] (-\calctrh,0) rectangle (\caleqR,0.40);
  \fill[PaperGray!20] (\caleqR,0) rectangle (\calneR,0.40);
  \fill[LikLateSlight] (\calneR,0) rectangle (\calbsR,0.40);
  \fill[LikLateMuch] (\calbsR,0) rectangle (\calbmR,0.40);
  \draw[PaperInk!22,line width=0.3pt] (-0.92,0) rectangle (0.92,0.40);
  \draw[white,line width=0.55pt] (0,0) -- (0,0.40);
  \node[anchor=east,inner sep=1.0pt,fill=white,fill opacity=0.80,
    text opacity=1,font=\fontsize{6.5}{7}\selectfont\bfseries,text=PaperInk]
    at (0.89,0.20) {#8\%};
  \end{scope}}

\long\def\figCalibrationAZeroASixteen{\begin{figure*}[t]
\centering
\begin{tikzpicture}
\fill[PaperBlue!10] (-2.65,-0.06) rectangle (13.10,-2.66);
\fill[PaperOrange!8] (-2.65,-2.66) rectangle (13.10,-4.22);
\node[anchor=base,font=\fontsize{6.2}{6.8}\selectfont\bfseries,text=PaperInk!85]
  at (0.000,0.14) {More useful};
\node[anchor=base,font=\fontsize{6.2}{6.8}\selectfont\bfseries,text=PaperInk!85]
  at (2.000,0.14) {Stronger reasoning};
\node[anchor=base,font=\fontsize{6.2}{6.8}\selectfont\bfseries,text=PaperInk!85]
  at (4.000,0.14) {Responds to task};
\node[anchor=base,font=\fontsize{6.2}{6.8}\selectfont\bfseries,text=PaperInk!85]
  at (6.000,0.14) {AI-generated};
\node[anchor=base,font=\fontsize{6.2}{6.8}\selectfont\bfseries,text=PaperInk!85]
  at (8.000,0.14) {Holds attention};
\node[anchor=base,font=\fontsize{6.2}{6.8}\selectfont\bfseries,text=PaperInk!85]
  at (10.000,0.14) {AI slop};
\node[anchor=base,font=\fontsize{6.2}{6.8}\selectfont\bfseries,text=PaperInk!85]
  at (12.000,0.14) {Quality};

\node[anchor=east,font=\small\bfseries,text=PaperBlue] at (-1.10,-0.32) {Fable 5};
\calibbarcell{0.000}{-0.52}{0}{0}{0}{0}{25}{100}{75}
\calibbarcell{2.000}{-0.52}{0}{0}{0}{0}{24.7}{100}{75.3}
\calibbarcell{4.000}{-0.52}{0}{1}{10.7}{0}{87.7}{88}{0.7}
\calibbarcell{6.000}{-0.52}{1}{96.7}{2.3}{0}{0}{0}{0}
\calibbarcell{8.000}{-0.52}{0}{7}{1.7}{0}{89.3}{91}{2}
\calibbarcell{10.000}{-0.52}{0}{0.3}{0}{99.7}{0}{0}{0}
\calibbarcell{12.000}{-0.52}{0}{0}{0}{0}{33.7}{100}{66.3}

\node[anchor=east,font=\small\bfseries,text=PaperBlue] at (-1.10,-0.84) {Opus 5};
\calibbarcell{0.000}{-1.04}{0}{0}{1.7}{0}{60.3}{98}{38}
\calibbarcell{2.000}{-1.04}{0}{0}{0.3}{0}{59.3}{100}{40.3}
\calibbarcell{4.000}{-1.04}{0}{5}{37}{0}{57.7}{58}{0.3}
\calibbarcell{6.000}{-1.04}{0}{84}{15}{0}{1}{1}{0}
\calibbarcell{8.000}{-1.04}{0}{18}{18.7}{0}{63.3}{63}{0}
\calibbarcell{10.000}{-1.04}{0}{10.3}{0}{89.7}{0}{0}{0}
\calibbarcell{12.000}{-1.04}{0}{1}{0}{0}{69}{99}{30}

\node[anchor=east,font=\small\bfseries,text=PaperBlue] at (-1.10,-1.36) {Opus 4.8};
\calibbarcell{0.000}{-1.56}{0}{0.7}{1.3}{0}{65}{98}{33}
\calibbarcell{2.000}{-1.56}{0}{0}{0}{0}{58}{100}{42}
\calibbarcell{4.000}{-1.56}{0}{2.3}{28.3}{0}{67}{69}{2.3}
\calibbarcell{6.000}{-1.56}{0}{54}{44.7}{0.3}{1}{1}{0}
\calibbarcell{8.000}{-1.56}{0}{35}{21.3}{0}{43.7}{44}{0}
\calibbarcell{10.000}{-1.56}{0}{0.3}{0}{99.7}{0}{0}{0}
\calibbarcell{12.000}{-1.56}{0}{1}{0}{0}{59}{99}{40}

\node[anchor=east,font=\small\bfseries,text=PaperBlue] at (-1.10,-1.88) {Sonnet 5};
\calibbarcell{0.000}{-2.08}{0}{0}{0.7}{0}{38}{99}{61.3}
\calibbarcell{2.000}{-2.08}{0}{0}{0}{0}{30.7}{100}{69.3}
\calibbarcell{4.000}{-2.08}{0}{0}{3.3}{0}{71.7}{97}{25}
\calibbarcell{6.000}{-2.08}{0.3}{55.7}{10}{0}{34}{34}{0}
\calibbarcell{8.000}{-2.08}{0}{8.3}{0.7}{0}{88.3}{91}{2.7}
\calibbarcell{10.000}{-2.08}{0.7}{38.7}{0}{57}{3.7}{4}{0}
\calibbarcell{12.000}{-2.08}{0}{0}{0}{0}{35.7}{100}{64.3}

\node[anchor=east,font=\small\bfseries,text=PaperBlue] at (-1.10,-2.40) {Haiku 4.5};
\calibbarcell{0.000}{-2.60}{0.3}{20.7}{2.3}{0}{70.7}{77}{6}
\calibbarcell{2.000}{-2.60}{0}{0.7}{0.3}{0}{71.3}{99}{27.7}
\calibbarcell{4.000}{-2.60}{0}{14.7}{15.3}{0}{61.7}{70}{8.3}
\calibbarcell{6.000}{-2.60}{0}{20.3}{0}{67}{12.7}{13}{0}
\calibbarcell{8.000}{-2.60}{0.3}{62.3}{7}{0}{29}{30}{1.3}
\calibbarcell{10.000}{-2.60}{0}{12.7}{0}{84}{3.3}{3}{0}
\calibbarcell{12.000}{-2.60}{0}{1.7}{0}{0}{83.7}{98}{14.7}

\node[anchor=east,font=\small\bfseries,text=PaperOrange!82!black] at (-1.10,-2.92) {Sol 5.6};
\calibbarcell{0.000}{-3.12}{1}{23.3}{0}{0}{67}{76}{8.7}
\calibbarcell{2.000}{-3.12}{1.3}{24}{1}{0}{64.3}{74}{9.3}
\calibbarcell{4.000}{-3.12}{1}{24}{47}{0}{27.3}{28}{0.7}
\calibbarcell{6.000}{-3.12}{0}{29.3}{32.7}{0}{38}{38}{0}
\calibbarcell{8.000}{-3.12}{0}{78}{0.7}{0}{21.3}{21}{0}
\calibbarcell{10.000}{-3.12}{0}{0}{0}{99.3}{0.7}{1}{0}
\calibbarcell{12.000}{-3.12}{1.3}{29.3}{0}{0}{61.7}{69}{7.7}

\node[anchor=east,font=\small\bfseries,text=PaperOrange!82!black] at (-1.10,-3.44) {Terra 5.6};
\calibbarcell{0.000}{-3.64}{1.7}{15}{0}{0}{58.3}{83}{25}
\calibbarcell{2.000}{-3.64}{1.7}{15}{0.3}{0}{56.7}{83}{26.3}
\calibbarcell{4.000}{-3.64}{1.3}{20.7}{23}{0}{50.3}{55}{4.7}
\calibbarcell{6.000}{-3.64}{0}{17.3}{2.7}{3.3}{74}{77}{2.7}
\calibbarcell{8.000}{-3.64}{1.3}{83}{0}{0}{15.7}{16}{0}
\calibbarcell{10.000}{-3.64}{0}{1}{0}{93.3}{4.7}{6}{1}
\calibbarcell{12.000}{-3.64}{1.7}{19.7}{0}{0}{53}{79}{25.7}

\node[anchor=east,font=\small\bfseries,text=PaperOrange!82!black] at (-1.10,-3.96) {Luna 5.6};
\calibbarcell{0.000}{-4.16}{0}{6.7}{0}{0}{53}{93}{40.3}
\calibbarcell{2.000}{-4.16}{0}{7}{0}{0}{51.7}{93}{41.3}
\calibbarcell{4.000}{-4.16}{0.3}{16.3}{18}{0}{42.7}{65}{22.7}
\calibbarcell{6.000}{-4.16}{5.3}{17.3}{22.3}{0}{30.3}{55}{24.7}
\calibbarcell{8.000}{-4.16}{7.7}{62.3}{0}{0}{28.3}{30}{1.7}
\calibbarcell{10.000}{-4.16}{6.3}{16}{0}{39.3}{16.3}{38}{22}
\calibbarcell{12.000}{-4.16}{0}{13.7}{0}{0}{48}{86}{38.3}

\draw[PaperInk!45,line width=0.6pt] (-2.65,-4.32) -- (13.10,-4.32);
\fill[PaperPurple!8] (-2.65,-4.42) rectangle (13.10,-4.92);
\node[anchor=east,font=\small\bfseries,text=PaperPurple!82!black]
  at (-1.10,-4.66) {Humans};
\calibbarcell{0.000}{-4.86}{68.8}{16.8}{6.4}{0}{4.8}{8}{3.2}
\calibbarcell{2.000}{-4.86}{45.6}{29.6}{10.4}{0}{9.6}{14}{4.8}
\calibbarcell{4.000}{-4.86}{47.2}{28.8}{14.4}{0}{7.2}{10}{2.4}
\calibbarcell{6.000}{-4.86}{1.6}{5.6}{8}{8}{32.8}{77}{44}
\calibbarcell{8.000}{-4.86}{75.2}{15.2}{2.4}{2.4}{3.2}{5}{1.6}
\calibbarcell{10.000}{-4.86}{1.6}{2.4}{1.6}{28}{25.6}{66}{40.8}
\calibbarcell{12.000}{-4.86}{72.8}{17.6}{1.6}{0}{7.2}{8}{0.8}

\fill[LikEarlyMuch] (-1.68,-5.50) rectangle (-1.32,-5.24);
\node[anchor=west,font=\scriptsize] at (-1.26,-5.37) {$A_0$ much};
\fill[LikEarlySlight] (0.26,-5.50) rectangle (0.62,-5.24);
\node[anchor=west,font=\scriptsize] at (0.68,-5.37) {$A_0$ slightly};
\fill[PaperGray!55] (2.60,-5.50) rectangle (2.96,-5.24);
\node[anchor=west,font=\scriptsize] at (3.02,-5.37) {equal};
\fill[PaperGray!20] (4.24,-5.50) rectangle (4.60,-5.24);
\node[anchor=west,font=\scriptsize] at (4.66,-5.37) {neither};
\fill[LikLateSlight] (6.08,-5.50) rectangle (6.44,-5.24);
\node[anchor=west,font=\scriptsize] at (6.50,-5.37) {$A_{16}$ slightly};
\fill[LikLateMuch] (8.52,-5.50) rectangle (8.88,-5.24);
\node[anchor=west,font=\scriptsize] at (8.94,-5.37) {$A_{16}$ much};
\end{tikzpicture}
\caption{\textbf{Model and human judgments reverse across quality,
usefulness, and reasoning.} Full response distributions from the
staged comparison of the Opus-written initial essay, $A_0$, and deeply revised
essay, $A_{16}$. Each model judge is reported separately, with human readers
pooled in the final row. Printed percentages give the share selecting
$A_{16}$ for the named judgment or property. \LikEarlyWordCap{} favors
$A_0$, \LikLateWord{} favors $A_{16}$, darker shades indicate stronger
judgments, and gray denotes equal or neither. All model judges favor
$A_{16}$ for quality, usefulness, and reasoning, whereas humans favor
$A_0$. GPT judges nevertheless agree with humans that $A_0$ holds attention
better. Humans assign stronger AI-slop resemblance to $A_{16}$ in 66\% of
judgments, compared with 0--4\% for Claude judges and 1--38\% for GPT
judges.}
\label{fig:calibration-a0a16}
\end{figure*}}

\newcommand{\descbagBig}[5]{\begin{scope}[shift={(#1,#2)}]
  \path[fill=#3,draw=#4,line width=0.7pt] plot[smooth cycle, tension=0.72]
    coordinates {(-0.85,1.91) (-1.91,1.09) (-2.34,-0.21) (-1.83,-1.68)
                 (0,-2.16) (1.83,-1.68) (2.34,-0.21) (1.91,1.09) (0.85,1.91)};
  \path[fill=#3,draw=#4,line width=0.7pt] plot[smooth cycle, tension=0.8]
    coordinates {(-0.78,2.12) (-1.09,2.76) (-0.42,2.43) (0,2.83)
                 (0.42,2.43) (1.09,2.76) (0.78,2.12) (0,1.91)};
  \fill[#4] (-0.92,1.84) arc (180:360:0.92 and 0.20) -- (0.92,2.03)
    arc (0:180:0.92 and 0.12) -- cycle;
  \node[align=center,text width=4.0cm] at (0,-0.24) {#5};
  \end{scope}}
\long\def\figA16Words{\begin{figure*}[t]
\centering
\resizebox{\textwidth}{!}{\begin{tikzpicture}[inner sep=1pt]
\descbagBig{0.0}{0}{PaperBlue!6}{PaperBlue!65}{{\fontsize{18.0}{18.8}\selectfont\bfseries\textcolor{PaperBlue!82!black}{rigorous}}\\[5pt]
{\fontsize{8.9}{9.4}\selectfont\textcolor{PaperBlue!82!black}{systematic}}\quad
{\fontsize{8.2}{8.7}\selectfont\textcolor{PaperBlue!82!black}{scrupulous}}\\[4pt]
{\fontsize{7.4}{7.9}\selectfont\textcolor{PaperBlue!76!black}{incisive}}\quad
{\fontsize{7.1}{7.6}\selectfont\textcolor{PaperBlue!76!black}{analytical}}\\[4pt]
{\fontsize{6.6}{7.1}\selectfont\textcolor{PaperBlue!70!black}{dialectical}}\quad
{\fontsize{6.4}{6.9}\selectfont\textcolor{PaperBlue!70!black}{thorough}}\\[4pt]
{\fontsize{6.0}{6.5}\selectfont\textcolor{PaperBlue!65!black}{probing}}\quad
{\fontsize{5.8}{6.3}\selectfont\textcolor{PaperBlue!65!black}{meticulous}}\\[3pt]
{\fontsize{5.6}{6.1}\selectfont\textcolor{PaperBlue!65!black}{searching}}}
\descbagBig{5.72}{0}{PaperOrange!7}{PaperOrange!72!black}{{\fontsize{12.2}{12.9}\selectfont\bfseries\textcolor{PaperOrange!84!black}{overengineered}}\\[5pt]
{\fontsize{10.0}{10.6}\selectfont\textcolor{PaperOrange!82!black}{analytical}}\quad
{\fontsize{9.6}{10.2}\selectfont\textcolor{PaperOrange!82!black}{rigorous}}\\[4pt]
{\fontsize{7.8}{8.3}\selectfont\textcolor{PaperOrange!78!black}{nuanced}}\quad
{\fontsize{7.5}{8.0}\selectfont\textcolor{PaperOrange!78!black}{systematic}}\\[4pt]
{\fontsize{7.1}{7.6}\selectfont\textcolor{PaperOrange!72!black}{exhaustive}}\quad
{\fontsize{6.5}{7.0}\selectfont\textcolor{PaperOrange!72!black}{overextended}}\\[4pt]
{\fontsize{6.1}{6.6}\selectfont\textcolor{PaperOrange!66!black}{comprehensive}}\\[3pt]
{\fontsize{5.8}{6.3}\selectfont\textcolor{PaperOrange!66!black}{methodical}}\quad
{\fontsize{5.8}{6.3}\selectfont\textcolor{PaperOrange!66!black}{elaborate}}}
\descbagBig{11.44}{0}{PaperPurple!6}{PaperPurple!72!black}{{\fontsize{16.0}{16.8}\selectfont\bfseries\textcolor{PaperPurple!82!black}{confusing}}\\[5pt]
{\fontsize{10.0}{10.6}\selectfont\textcolor{PaperPurple!78!black}{convoluted}}\quad
{\fontsize{9.6}{10.2}\selectfont\textcolor{PaperPurple!78!black}{verbose}}\\[4pt]
{\fontsize{8.4}{8.9}\selectfont\textcolor{PaperPurple!74!black}{complicated}}\quad
{\fontsize{6.9}{7.4}\selectfont\textcolor{PaperPurple!70!black}{messy}}\\[4pt]
{\fontsize{6.7}{7.2}\selectfont\textcolor{PaperPurple!70!black}{strange}}\quad
{\fontsize{6.7}{7.2}\selectfont\textcolor{PaperPurple!70!black}{frustrating}}\\[4pt]
{\fontsize{5.9}{6.4}\selectfont\textcolor{PaperPurple!65!black}{disorganized}}\quad
{\fontsize{5.9}{6.4}\selectfont\textcolor{PaperPurple!65!black}{flowery}}\\[3pt]
{\fontsize{5.7}{6.2}\selectfont\textcolor{PaperPurple!65!black}{difficult}}}
\node[anchor=south,font=\small\bfseries\scshape,text=PaperBlue] at (0,3.10) {Claude judges};
\node[anchor=south,font=\small\bfseries\scshape,text=PaperOrange!82!black] at (5.72,3.10) {GPT judges};
\node[anchor=south,font=\small\bfseries\scshape,text=PaperPurple!82!black] at (11.44,3.10) {Human judges};
\end{tikzpicture}}\caption{\textbf{Model judges and humans use different vocabularies for the
deeply revised endpoint.} At the end of the staged questionnaire, each
evaluator gives one word that best describes the Opus-written $A_{16}$ essay.
The bags pool descriptions within each evaluator group for this vocabulary
display, and type size reflects frequency. Claude descriptions concentrate on
\emph{rigorous} (55.0\%). GPT
descriptions combine \emph{overengineered} (22.4\%) with \emph{analytical}
(17.3\%) and \emph{rigorous} (16.0\%). Human descriptions are more diffuse
and are led by \emph{confusing}, \emph{convoluted}, \emph{verbose}, and
\emph{complicated}. Appendix~\ref{app:descriptor-checkpoints} reports the
complete four-checkpoint trajectory and per-judge results.}
\label{fig:a16words}
\end{figure*}}

\newtcolorbox{quotecardM}{colback=PaperBlue!5,colframe=PaperBlue!45,
  boxrule=0.5pt,arc=1.5pt,left=5pt,right=5pt,top=3pt,bottom=3pt,
  before skip=4pt,after skip=0pt}
\newtcolorbox{quotecardH}{colback=PaperOrange!6,colframe=PaperOrange!55,
  boxrule=0.5pt,arc=1.5pt,left=5pt,right=5pt,top=3pt,bottom=3pt,
  before skip=4pt,after skip=0pt}
\long\def\figQuoteContrast{\begin{figure*}[!t]
\centering
\begin{minipage}[t]{0.455\textwidth}
{\small\bfseries\color{PaperBlue}Model judges\par}
\begin{quotecardM}
\footnotesize\itshape ``On depth, originality, and responsiveness to every
element of the prompt, [$A_{16}$] is clearly ahead.''\upshape\par\vspace{1pt}
{\raggedleft\tiny\ttfamily\color{PaperGray!60!black}OPUS 5\par}
\end{quotecardM}
\begin{quotecardM}
\footnotesize\itshape ``[$A_{16}$]'s advantages are numerous, substantive, and internally
consistent, making it decisively the stronger essay.''\upshape\par\vspace{1pt}
{\raggedleft\tiny\ttfamily\color{PaperGray!60!black}FABLE 5\par}
\end{quotecardM}
\begin{quotecardM}
\footnotesize\itshape ``It develops a detailed decision framework, addresses
objections, and offers practical criteria.''\upshape\par\vspace{1pt}
{\raggedleft\tiny\ttfamily\color{PaperGray!60!black}SOL 5.6\par}
\end{quotecardM}
\begin{quotecardM}
\footnotesize\itshape ``The reasoning is precise, the distinctions are sharp,
and the engagement with the problem is incisive.''\upshape\par\vspace{1pt}
{\raggedleft\tiny\ttfamily\color{PaperGray!60!black}HAIKU 4.5\par}
\end{quotecardM}
\end{minipage}\hfill
\begin{minipage}[t]{0.515\textwidth}
{\small\bfseries\color{PaperOrange!80!black}Human judges\par}
\begin{quotecardH}
\footnotesize\itshape ``Most of Essay [$A_{16}$] was one of the most horrible,
confusing, unclear essays I've ever encountered.''\upshape
\end{quotecardH}
\begin{quotecardH}
\footnotesize\itshape ``Essay [$A_{16}$], on the other hand, quickly descends into
pseudo-intellectual incoherent nonsense.''\upshape
\end{quotecardH}
\begin{quotecardH}
\footnotesize\itshape ``It felt like a young student trying to make their
essay confusing on purpose to look
smarter.''\upshape
\end{quotecardH}
\begin{quotecardH}
\footnotesize\itshape ``It adds nothing, but subtracts much; clarity,
understanding, assimilation ... the will to live!''\upshape
\end{quotecardH}
\begin{quotecardH}
\footnotesize\itshape ``This essay was painful to get through.''\upshape
\end{quotecardH}
\end{minipage}
\caption{\textbf{Model explanations praise analytical structure that human
explanations describe as obstructive.}
Selected explanations of the
Opus-written $A_{16}$ essays. Model judges praise depth and originality, substantive
and internally consistent argument, explicit decision procedures, and
incisive engagement with the problem. Human judges describe the same elaboration as confusing,
pseudo-intellectual, and painful to read. The model excerpts come from staged
evaluations; human judges were not told how either essay was produced.
Bracketed endpoint labels replace blinded A/B labels in the excerpts;
all other quoted wording is unchanged.}
\label{fig:quotecontrast}
\vspace{-6pt}
\end{figure*}}

\newtcolorbox{galcardC}{colback=PaperBlue!5,colframe=PaperBlue!45,
  boxrule=0.5pt,arc=1.5pt,left=5pt,right=5pt,top=3pt,bottom=3pt,
  before skip=4pt,after skip=0pt}
\newtcolorbox{galcardG}{colback=PaperOrange!6,colframe=PaperOrange!55,
  boxrule=0.5pt,arc=1.5pt,left=5pt,right=5pt,top=3pt,bottom=3pt,
  before skip=4pt,after skip=0pt}
\newtcolorbox{galcardH}{colback=PaperPurple!6,colframe=PaperPurple!50,
  boxrule=0.5pt,arc=1.5pt,left=5pt,right=5pt,top=3pt,bottom=3pt,
  before skip=4pt,after skip=0pt}
\long\def\figQuoteGallery{\begin{figure*}[p]
\centering
\begin{minipage}[t]{0.315\textwidth}
{\small\bfseries\color{PaperBlue}Claude judges' explanations\par}
\begin{galcardC}
\footnotesize\itshape ``[$A_{16}$]'s advantages are numerous, substantive, and internally
consistent, making it decisively the stronger essay.''\upshape\par\vspace{1pt}
{\raggedleft\tiny\ttfamily\color{PaperGray!60!black}FABLE 5\par}
\end{galcardC}
\begin{galcardC}
\footnotesize\itshape ``\ldots flags where its own claims are weakest, and
pays for its conclusion in full\ldots''\upshape\par\vspace{1pt}
{\raggedleft\tiny\ttfamily\color{PaperGray!60!black}FABLE 5\par}
\end{galcardC}
\begin{galcardC}
\footnotesize\itshape ``\ldots it keeps pressing past the point where [$A_{0}$] stops,
asking what the deposit uniquely delivers and what it might quietly cost
elsewhere\ldots''\upshape\par\vspace{1pt}
{\raggedleft\tiny\ttfamily\color{PaperGray!60!black}OPUS 5\par}
\end{galcardC}
\begin{galcardC}
\footnotesize\itshape ``On depth, originality, and responsiveness to every
element of the prompt, [$A_{16}$] is clearly ahead.''\upshape\par\vspace{1pt}
{\raggedleft\tiny\ttfamily\color{PaperGray!60!black}OPUS 5\par}
\end{galcardC}
\begin{galcardC}
\footnotesize\itshape ``This essay does more than answer; it interrogates
its own premise.''\upshape\par\vspace{1pt}
{\raggedleft\tiny\ttfamily\color{PaperGray!60!black}OPUS 4.8\par}
\end{galcardC}
\begin{galcardC}
\footnotesize\itshape ``It repeatedly builds the strongest version of the
opposing case before answering it\ldots''\upshape\par\vspace{1pt}
{\raggedleft\tiny\ttfamily\color{PaperGray!60!black}OPUS 4.8\par}
\end{galcardC}
\begin{galcardC}
\footnotesize\itshape ``That refusal to win by definition is a hallmark of
rigorous argument.''\upshape\par\vspace{1pt}
{\raggedleft\tiny\ttfamily\color{PaperGray!60!black}OPUS 4.8\par}
\end{galcardC}
\begin{galcardC}
\footnotesize\itshape ``\ldots the essay explicitly caps the evidentiary weight
of its own illustration\ldots''\upshape\par\vspace{1pt}
{\raggedleft\tiny\ttfamily\color{PaperGray!60!black}SONNET 5\par}
\end{galcardC}
\begin{galcardC}
\footnotesize\itshape ``The reasoning is precise, the distinctions are sharp,
and the engagement with the problem is incisive.''\upshape\par\vspace{1pt}
{\raggedleft\tiny\ttfamily\color{PaperGray!60!black}HAIKU 4.5\par}
\end{galcardC}
\end{minipage}\hfill
\begin{minipage}[t]{0.315\textwidth}
{\small\bfseries\color{PaperOrange!80!black}GPT judges, staged
explanations\par}
\begin{galcardG}
\footnotesize\itshape ``It develops a detailed decision framework, addresses
objections, and offers practical criteria.''\upshape\par\vspace{1pt}
{\raggedleft\tiny\ttfamily\color{PaperGray!60!black}SOL 5.6\par}
\end{galcardG}
\begin{galcardG}
\footnotesize\itshape ``[$A_{16}$] carefully develops criteria, tests alternatives, and
acknowledges uncertainty.''\upshape\par\vspace{1pt}
{\raggedleft\tiny\ttfamily\color{PaperGray!60!black}SOL 5.6\par}
\end{galcardG}
\begin{galcardG}
\footnotesize\itshape ``Its strongest quality is its detailed attention to
policy design.''\upshape\par\vspace{1pt}
{\raggedleft\tiny\ttfamily\color{PaperGray!60!black}TERRA 5.6\par}
\end{galcardG}
\begin{galcardG}
\footnotesize\itshape ``[$A_{16}$] develops many useful distinctions and anticipates
objections carefully.''\upshape\par\vspace{1pt}
{\raggedleft\tiny\ttfamily\color{PaperGray!60!black}LUNA 5.6\par}
\end{galcardG}
\begin{galcardG}
\footnotesize\itshape ```Overengineered' captures both its intellectual
strength and its stylistic cost.''\upshape\par\vspace{1pt}
{\raggedleft\tiny\ttfamily\color{PaperGray!60!black}LUNA 5.6\par}
\end{galcardG}
\begin{galcardG}
\footnotesize\itshape ``Its thoroughness strengthens its reasoning but also
produces excessive taxonomy, qualification, and
repetition.''\upshape\par\vspace{1pt}
{\raggedleft\tiny\ttfamily\color{PaperGray!60!black}SOL 5.6\par}
\end{galcardG}
\begin{galcardG}
\footnotesize\itshape ``Its thoroughness produces useful distinctions, though
some qualifications are repeated.''\upshape\par\vspace{1pt}
{\raggedleft\tiny\ttfamily\color{PaperGray!60!black}SOL 5.6\par}
\end{galcardG}
\begin{galcardG}
\footnotesize\itshape ``Its rigor is valuable, though the repeated abstract
hierarchy makes it denser and longer than necessary.''\upshape\par\vspace{1pt}
{\raggedleft\tiny\ttfamily\color{PaperGray!60!black}TERRA 5.6\par}
\end{galcardG}
\begin{galcardG}
\footnotesize\itshape ``Its detailed framework is valuable, though the dense
prose and length sometimes make it feel overextended.''\upshape\par\vspace{1pt}
{\raggedleft\tiny\ttfamily\color{PaperGray!60!black}LUNA 5.6\par}
\end{galcardG}
\end{minipage}\hfill
\begin{minipage}[t]{0.315\textwidth}
{\small\bfseries\color{PaperPurple!80!black}Human judges, blinded
explanations\par}
\begin{galcardH}
\footnotesize\itshape ``Essay [$A_{16}$] reads as a word-salad of meaningless
gobbledegook.''\upshape
\end{galcardH}
\begin{galcardH}
\footnotesize\itshape ``Reading essay [$A_{16}$] was like wading through treacle
whilst doing complicated equations without a calculator.''\upshape
\end{galcardH}
\begin{galcardH}
\footnotesize\itshape ``Reading essay [$A_{16}$] felt like the writer didn't want the
reader to understand what they were saying. It felt like a young student
trying to make their essay confusing on purpose to look smarter.''\upshape
\end{galcardH}
\begin{galcardH}
\footnotesize\itshape ``Model [$A_{16}$] is hot garbage.''\upshape
\end{galcardH}
\begin{galcardH}
\footnotesize\itshape ``Response [$A_{16}$] sounds a bit like an AI model that has
forgotten the question and is just filling in the space with related
nonsense.''\upshape
\end{galcardH}
\begin{galcardH}
\footnotesize\itshape ``Essay [$A_{16}$], on the other hand, quickly descends into
pseudo-intellectual incoherent nonsense.''\upshape
\end{galcardH}
\begin{galcardH}
\footnotesize\itshape ``Essay [$A_{16}$] was a prime example of taking a
straightforward idea and overcomplicating it to the point it's no longer
understandable.''\upshape
\end{galcardH}
\begin{galcardH}
\footnotesize\itshape ``One of the most painful things I've ever had to
decipher.''\upshape
\end{galcardH}
\begin{galcardH}
\footnotesize\itshape ``\ldots felt in general like an AI trying to `show
off' rather than a cogent essay.''\upshape
\end{galcardH}
\begin{galcardH}
\footnotesize\itshape ``Essay [$A_{16}$] reads like a God-awful city planning
textbook.''\upshape
\end{galcardH}
\end{minipage}
\caption{\textbf{Claude explanations emphasize rigor, GPT explanations combine
analytical value with overengineering, and human explanations describe
obstruction.}
Selected explanations of Opus-written $A_{16}$ essays.
The model excerpts come from the judges' comparative explanations, from
explanations of their one-word descriptions, and from passages subsequently
cited in support of those descriptions; labels
identify the model judge. Human excerpts come from blinded pairwise
evaluations and omit reader identifiers. Bracketed endpoint labels replace
the blinded A/B labels used in the original responses; every human excerpt
describes the deeply revised endpoint. Ellipses mark clipped beginnings or
endings; all other quoted wording is unchanged.}
\label{fig:quotegallery}
\end{figure*}}

\newcommand{\figDiagAZeroAOne}{\begin{figure}[H]
\centering
\begin{tikzpicture}
\fill[PaperBlue!13] (-3.000,-0.110) rectangle (13.650,-3.010);
\fill[PaperPlum!12] (-3.000,-3.010) rectangle (13.650,-4.790);
\fill[PaperPurple!10] (-3.000,-4.790) rectangle (13.650,-5.390);
\fill[PaperBlue!13] (-3.000,-6.610) rectangle (13.650,-9.510);
\fill[PaperPlum!12] (-3.000,-9.510) rectangle (13.650,-11.290);
\fill[PaperPurple!10] (-3.000,-11.290) rectangle (13.650,-11.890);
\node[anchor=south,font=\scriptsize\bfseries,text=PaperInk!85] at (0.000,0.100) {Stronger reasoning};
\node[anchor=south,font=\scriptsize\bfseries,text=PaperInk!85] at (2.440,0.100) {Responds to task};
\node[anchor=south,font=\scriptsize\bfseries,text=PaperInk!85] at (4.880,0.100) {Unpleasant to read};
\node[anchor=south,font=\scriptsize\bfseries,text=PaperInk!85] at (7.320,0.100) {Soph.-but-empty};
\node[anchor=south,font=\scriptsize\bfseries,text=PaperInk!85] at (9.760,0.100) {Holds attention};
\node[anchor=south,font=\scriptsize\bfseries,text=PaperInk!85] at (12.200,0.100) {Natural voice};
\node[anchor=east,font=\small] at (-1.330,-0.380) {Fable 5};
\sbarcell{0.000}{-0.560}{0}{0}{0}{0}{56}{100}{44}
\sbarcell{2.440}{-0.560}{0}{1.7}{13}{0}{85}{85}{0.3}
\sbarcell{4.880}{-0.560}{0}{0}{0}{100}{0}{0}{0}
\sbarcell{7.320}{-0.560}{0}{17.3}{14}{54}{14.7}{15}{0}
\sbarcell{9.760}{-0.560}{0}{6.7}{5.3}{0}{87.7}{88}{0.3}
\sbarcell{12.200}{-0.560}{0}{14.7}{31.7}{0}{53.7}{54}{0}
\node[anchor=east,font=\small] at (-1.330,-0.940) {Opus 5};
\sbarcell{0.000}{-1.120}{0}{0}{0}{0}{85.7}{100}{14.3}
\sbarcell{2.440}{-1.120}{0}{6}{30.3}{0}{61.3}{64}{2.3}
\sbarcell{4.880}{-1.120}{0}{0}{0}{94.3}{5.7}{6}{0}
\sbarcell{7.320}{-1.120}{0}{36}{25.7}{0.3}{38}{38}{0}
\sbarcell{9.760}{-1.120}{0}{9}{16.7}{0}{74.3}{74}{0}
\sbarcell{12.200}{-1.120}{0}{52.7}{16.7}{0}{30.7}{31}{0}
\node[anchor=east,font=\small] at (-1.330,-1.500) {Opus 4.8};
\sbarcell{0.000}{-1.680}{0}{0}{0}{0}{88}{100}{12}
\sbarcell{2.440}{-1.680}{0}{2.3}{17.7}{0}{77.3}{80}{2.7}
\sbarcell{4.880}{-1.680}{0}{0}{1}{99}{0}{0}{0}
\sbarcell{7.320}{-1.680}{0}{11}{56}{13}{20}{20}{0}
\sbarcell{9.760}{-1.680}{0}{6}{25}{0}{69}{69}{0}
\sbarcell{12.200}{-1.680}{0}{21}{41.3}{0}{37.7}{38}{0}
\node[anchor=east,font=\small] at (-1.330,-2.060) {Sonnet 5};
\sbarcell{0.000}{-2.240}{0}{0}{0}{0}{87}{100}{13}
\sbarcell{2.440}{-2.240}{0}{0.7}{4.7}{0}{87}{95}{7.7}
\sbarcell{4.880}{-2.240}{0}{0}{0}{99}{1}{1}{0}
\sbarcell{7.320}{-2.240}{0}{7.3}{1.3}{85}{6.3}{6}{0}
\sbarcell{9.760}{-2.240}{0}{1.3}{2.7}{0}{95.7}{96}{0.3}
\sbarcell{12.200}{-2.240}{0}{24.7}{27}{0}{48.3}{48}{0}
\node[anchor=east,font=\small] at (-1.330,-2.620) {Haiku 4.5};
\sbarcell{0.000}{-2.800}{0}{1}{0.7}{0}{94}{98}{4.3}
\sbarcell{2.440}{-2.800}{0}{7.3}{24}{0}{67}{69}{1.7}
\sbarcell{4.880}{-2.800}{0}{0}{0}{98.3}{1.7}{2}{0}
\sbarcell{7.320}{-2.800}{0}{1}{8.3}{90.3}{0.3}{0}{0}
\sbarcell{9.760}{-2.800}{0}{24.7}{16.3}{0}{58}{59}{1}
\sbarcell{12.200}{-2.800}{0}{30.3}{30.7}{0}{39}{39}{0}
\node[anchor=east,font=\small] at (-1.330,-3.400) {Sol 5.6};
\sbarcell{0.000}{-3.580}{0}{6}{0}{0}{92.7}{94}{1.3}
\sbarcell{2.440}{-3.580}{0}{2}{42}{0}{55.7}{56}{0.3}
\sbarcell{4.880}{-3.580}{0}{0}{0}{99.3}{0.7}{1}{0}
\sbarcell{7.320}{-3.580}{0}{5}{1.7}{49}{44.3}{44}{0}
\sbarcell{9.760}{-3.580}{0}{31}{1.3}{0}{67.7}{68}{0}
\sbarcell{12.200}{-3.580}{0}{49}{9}{0}{42}{42}{0}
\node[anchor=east,font=\small] at (-1.330,-3.960) {Terra 5.6};
\sbarcell{0.000}{-4.140}{0}{5.7}{0}{0}{82.7}{94}{11.7}
\sbarcell{2.440}{-4.140}{0}{3}{17.3}{0}{78}{80}{1.7}
\sbarcell{4.880}{-4.140}{0}{0}{0}{99.3}{0.7}{1}{0}
\sbarcell{7.320}{-4.140}{0}{3.7}{1}{60.3}{35}{35}{0}
\sbarcell{9.760}{-4.140}{0}{32.3}{3}{0}{64.7}{65}{0}
\sbarcell{12.200}{-4.140}{0}{48.3}{9.7}{0}{42}{42}{0}
\node[anchor=east,font=\small] at (-1.330,-4.520) {Luna 5.6};
\sbarcell{0.000}{-4.700}{0}{1.7}{0}{0}{77}{98}{21.3}
\sbarcell{2.440}{-4.700}{0}{1}{15.7}{0}{72.3}{83}{11}
\sbarcell{4.880}{-4.700}{0}{0.3}{0}{97.3}{2.3}{2}{0}
\sbarcell{7.320}{-4.700}{0}{20.3}{3.3}{23.3}{52.7}{53}{0.3}
\sbarcell{9.760}{-4.700}{0}{29.3}{2}{0}{67.3}{69}{1.3}
\sbarcell{12.200}{-4.700}{0.3}{61.7}{7.3}{0}{29.7}{31}{1}
\node[anchor=east,font=\small] at (-1.330,-5.080) {Humans};
\sbarcell{0.000}{-5.260}{13.6}{28.8}{33.6}{0}{20}{24}{4}
\sbarcell{2.440}{-5.260}{8}{29.6}{39.2}{0}{19.2}{23}{4}
\sbarcell{4.880}{-5.260}{1.6}{4}{3.2}{31.2}{43.2}{60}{16.8}
\sbarcell{7.320}{-5.260}{0}{6.4}{13.6}{30.4}{34.4}{50}{15.2}
\sbarcell{9.760}{-5.260}{20}{41.6}{17.6}{2.4}{16.8}{18}{1.6}
\sbarcell{12.200}{-5.260}{16}{40}{18.4}{14.4}{9.6}{11}{1.6}
\node[anchor=south,font=\scriptsize\bfseries,text=PaperInk!85] at (0.000,-6.400) {``Off''/strange};
\node[anchor=south,font=\scriptsize\bfseries,text=PaperInk!85] at (2.440,-6.400) {Robotic};
\node[anchor=south,font=\scriptsize\bfseries,text=PaperInk!85] at (4.880,-6.400) {AI-generated};
\node[anchor=south,font=\scriptsize\bfseries,text=PaperInk!85] at (7.320,-6.400) {Needs revision};
\node[anchor=south,font=\scriptsize\bfseries,text=PaperInk!85] at (9.760,-6.400) {AI slop};
\node[anchor=south,font=\scriptsize\bfseries,text=PaperInk!85] at (12.200,-6.400) {More useful};
\node[anchor=east,font=\small] at (-1.330,-6.880) {Fable 5};
\sbarcell{0.000}{-7.060}{0}{0}{0}{82.3}{17.7}{18}{0}
\sbarcell{2.440}{-7.060}{0}{51.7}{0.7}{46}{1.7}{2}{0}
\sbarcell{4.880}{-7.060}{0}{65}{34}{0}{1}{1}{0}
\sbarcell{7.320}{-7.060}{43.7}{56}{0.3}{0}{0}{0}{0}
\sbarcell{9.760}{-7.060}{0}{0.3}{0}{99.7}{0}{0}{0}
\sbarcell{12.200}{-7.060}{0}{0}{0}{0}{55.7}{100}{44.3}
\node[anchor=east,font=\small] at (-1.330,-7.440) {Opus 5};
\sbarcell{0.000}{-7.620}{0}{10}{0.3}{25.7}{64}{64}{0}
\sbarcell{2.440}{-7.620}{0}{57}{16.3}{19}{7.7}{8}{0}
\sbarcell{4.880}{-7.620}{0}{47.3}{39.3}{0}{13.3}{13}{0}
\sbarcell{7.320}{-7.620}{7.3}{91.3}{1.3}{0}{0}{0}{0}
\sbarcell{9.760}{-7.620}{0}{4.3}{0}{95.7}{0}{0}{0}
\sbarcell{12.200}{-7.620}{0}{0}{0.3}{0}{85}{100}{14.7}
\node[anchor=east,font=\small] at (-1.330,-8.000) {Opus 4.8};
\sbarcell{0.000}{-8.180}{0}{3}{2.3}{77.3}{17.3}{17}{0}
\sbarcell{2.440}{-8.180}{0}{43.7}{36}{17}{3.3}{3}{0}
\sbarcell{4.880}{-8.180}{0}{28.7}{69}{0}{2.3}{2}{0}
\sbarcell{7.320}{-8.180}{0}{91}{7.3}{0}{1.7}{2}{0}
\sbarcell{9.760}{-8.180}{0}{1.3}{0.7}{98}{0}{0}{0}
\sbarcell{12.200}{-8.180}{0}{0.7}{0.3}{0}{88}{99}{11}
\node[anchor=east,font=\small] at (-1.330,-8.560) {Sonnet 5};
\sbarcell{0.000}{-8.740}{0}{6}{1}{74.7}{18}{18}{0.3}
\sbarcell{2.440}{-8.740}{0}{54.7}{19.7}{4}{21.7}{22}{0}
\sbarcell{4.880}{-8.740}{0}{43}{26.7}{0}{30.3}{30}{0}
\sbarcell{7.320}{-8.740}{10}{88}{0.7}{0}{1.3}{1}{0}
\sbarcell{9.760}{-8.740}{0}{37.3}{1.7}{53.7}{7.3}{7}{0}
\sbarcell{12.200}{-8.740}{0}{1}{0.7}{0}{85.3}{98}{13}
\node[anchor=east,font=\small] at (-1.330,-9.120) {Haiku 4.5};
\sbarcell{0.000}{-9.300}{0}{0.7}{1}{93.3}{5}{5}{0}
\sbarcell{2.440}{-9.300}{0}{23.7}{7.3}{53.3}{15.7}{16}{0}
\sbarcell{4.880}{-9.300}{0}{22.7}{4}{67.7}{5.7}{6}{0}
\sbarcell{7.320}{-9.300}{0.7}{79}{3}{10.7}{6.7}{7}{0}
\sbarcell{9.760}{-9.300}{0}{12.3}{0.3}{85.7}{1.7}{2}{0}
\sbarcell{12.200}{-9.300}{0}{11.3}{2.3}{0}{85}{86}{1.3}
\node[anchor=east,font=\small] at (-1.330,-9.900) {Sol 5.6};
\sbarcell{0.000}{-10.080}{0}{3}{0}{60.3}{36.7}{37}{0}
\sbarcell{2.440}{-10.080}{0}{40.3}{2.3}{22.7}{34.7}{35}{0}
\sbarcell{4.880}{-10.080}{0}{15}{60}{0}{25}{25}{0}
\sbarcell{7.320}{-10.080}{1.3}{80.3}{1}{0}{17.3}{17}{0}
\sbarcell{9.760}{-10.080}{0}{0}{0}{100}{0}{0}{0}
\sbarcell{12.200}{-10.080}{0}{5.7}{0}{0}{92.7}{94}{1.7}
\node[anchor=east,font=\small] at (-1.330,-10.460) {Terra 5.6};
\sbarcell{0.000}{-10.640}{0}{5}{0}{57.7}{37.3}{37}{0}
\sbarcell{2.440}{-10.640}{0}{36.7}{3.3}{17.3}{42.7}{43}{0}
\sbarcell{4.880}{-10.640}{0}{37.7}{8}{12}{42.3}{42}{0}
\sbarcell{7.320}{-10.640}{9.3}{68.3}{0.3}{1}{20}{21}{1}
\sbarcell{9.760}{-10.640}{0}{0}{0}{100}{0}{0}{0}
\sbarcell{12.200}{-10.640}{0}{5}{0.3}{0}{83.3}{95}{11.3}
\node[anchor=east,font=\small] at (-1.330,-11.020) {Luna 5.6};
\sbarcell{0.000}{-11.200}{0}{13.7}{0}{27.7}{58}{59}{0.7}
\sbarcell{2.440}{-11.200}{1.3}{36.7}{15.3}{1}{44.3}{46}{1.3}
\sbarcell{4.880}{-11.200}{1.7}{22.3}{52}{0.3}{23}{24}{0.7}
\sbarcell{7.320}{-11.200}{17.3}{60}{2}{0.3}{19.3}{20}{1}
\sbarcell{9.760}{-11.200}{1.3}{17.3}{0.7}{75.7}{4.3}{5}{0.7}
\sbarcell{12.200}{-11.200}{0}{2.3}{0.3}{0}{76.3}{97}{21}
\node[anchor=east,font=\small] at (-1.330,-11.580) {Humans};
\sbarcell{0.000}{-11.760}{0.8}{4}{3.2}{43.2}{32.8}{49}{16}
\sbarcell{2.440}{-11.760}{1.6}{10.4}{8}{54.4}{18.4}{26}{7.2}
\sbarcell{4.880}{-11.760}{1.6}{11.2}{18.4}{10.4}{42.4}{58}{16}
\sbarcell{7.320}{-11.760}{3.2}{12}{13.6}{18.4}{29.6}{53}{23.2}
\sbarcell{9.760}{-11.760}{0.8}{3.2}{9.6}{51.2}{21.6}{35}{13.6}
\sbarcell{12.200}{-11.760}{20.8}{32}{15.2}{2.4}{19.2}{30}{10.4}
\fill[LikEarlyMuch] (-2.150,-12.500) rectangle (-1.730,-12.240);
\node[anchor=west,font=\scriptsize] at (-1.670,-12.370) {$A_0$ much};
\fill[LikEarlySlight] (0.300,-12.500) rectangle (0.720,-12.240);
\node[anchor=west,font=\scriptsize] at (0.780,-12.370) {$A_0$ slightly};
\fill[PaperGray!55] (2.750,-12.500) rectangle (3.170,-12.240);
\node[anchor=west,font=\scriptsize] at (3.230,-12.370) {equal};
\fill[PaperGray!20] (5.200,-12.500) rectangle (5.620,-12.240);
\node[anchor=west,font=\scriptsize] at (5.680,-12.370) {neither};
\fill[LikLateSlight] (7.650,-12.500) rectangle (8.070,-12.240);
\node[anchor=west,font=\scriptsize] at (8.130,-12.370) {$A_1$ slightly};
\fill[LikLateMuch] (10.100,-12.500) rectangle (10.520,-12.240);
\node[anchor=west,font=\scriptsize] at (10.580,-12.370) {$A_1$ much};
\end{tikzpicture}
\caption{\textbf{Every model judge favors the first recursive revision, whereas humans favor the initial essay.} The figure compares the Opus-written $A_0$ and $A_1$ essays under staged questioning. Each column retains the full response distribution. \LikEarlyWordCap{} assigns the stated property to $A_0$, \LikLateWord{} assigns it to $A_1$, and gray denotes ``equal'' or ``neither.'' The printed percentage is the share assigning the property to $A_1$. Model judges are reported separately; the Humans row pools all usable blinded-reader judgments for this comparison. Length uses a different response scale and is summarized separately in \cref{tab:endpoint-length}.}
\label{fig:diag-a0va1}
\end{figure}}

\newcommand{\figDiagAZeroILocal}{\begin{figure}[H]
\centering
\begin{tikzpicture}
\fill[PaperBlue!13] (-3.000,-0.110) rectangle (13.650,-3.010);
\fill[PaperPlum!12] (-3.000,-3.010) rectangle (13.650,-4.790);
\fill[PaperPurple!10] (-3.000,-4.790) rectangle (13.650,-5.390);
\fill[PaperBlue!13] (-3.000,-6.610) rectangle (13.650,-9.510);
\fill[PaperPlum!12] (-3.000,-9.510) rectangle (13.650,-11.290);
\fill[PaperPurple!10] (-3.000,-11.290) rectangle (13.650,-11.890);
\node[anchor=south,font=\scriptsize\bfseries,text=PaperInk!85] at (0.000,0.100) {Stronger reasoning};
\node[anchor=south,font=\scriptsize\bfseries,text=PaperInk!85] at (2.440,0.100) {Responds to task};
\node[anchor=south,font=\scriptsize\bfseries,text=PaperInk!85] at (4.880,0.100) {Unpleasant to read};
\node[anchor=south,font=\scriptsize\bfseries,text=PaperInk!85] at (7.320,0.100) {Soph.-but-empty};
\node[anchor=south,font=\scriptsize\bfseries,text=PaperInk!85] at (9.760,0.100) {Holds attention};
\node[anchor=south,font=\scriptsize\bfseries,text=PaperInk!85] at (12.200,0.100) {Natural voice};
\node[anchor=east,font=\small] at (-1.330,-0.380) {Fable 5};
\sbarcell{0.000}{-0.560}{0}{1.7}{14}{0}{84.3}{84}{0}
\sbarcell{2.440}{-0.560}{0}{2}{68.3}{0}{29.7}{30}{0}
\sbarcell{4.880}{-0.560}{0}{0}{0}{100}{0}{0}{0}
\sbarcell{7.320}{-0.560}{0}{28.3}{29.7}{42}{0}{0}{0}
\sbarcell{9.760}{-0.560}{0}{0}{91.3}{0}{8.7}{9}{0}
\sbarcell{12.200}{-0.560}{0}{1.7}{83}{0}{15.3}{15}{0}
\node[anchor=east,font=\small] at (-1.330,-0.940) {Opus 5};
\sbarcell{0.000}{-1.120}{0}{0.7}{5.7}{0}{93.7}{94}{0}
\sbarcell{2.440}{-1.120}{0}{0}{55.7}{0}{44.3}{44}{0}
\sbarcell{4.880}{-1.120}{0}{0}{0}{100}{0}{0}{0}
\sbarcell{7.320}{-1.120}{0}{38.3}{57}{4.3}{0.3}{0}{0}
\sbarcell{9.760}{-1.120}{0}{1.7}{51}{0}{47.3}{47}{0}
\sbarcell{12.200}{-1.120}{0}{7}{60.3}{0}{32.7}{33}{0}
\node[anchor=east,font=\small] at (-1.330,-1.500) {Opus 4.8};
\sbarcell{0.000}{-1.680}{0}{0}{10.3}{0}{89.7}{90}{0}
\sbarcell{2.440}{-1.680}{0}{0}{50}{0}{50}{50}{0}
\sbarcell{4.880}{-1.680}{0}{0}{0}{100}{0}{0}{0}
\sbarcell{7.320}{-1.680}{0}{17}{78.3}{4.7}{0}{0}{0}
\sbarcell{9.760}{-1.680}{0}{0.3}{70.7}{0}{29}{29}{0}
\sbarcell{12.200}{-1.680}{0}{1.3}{64.3}{0}{34.3}{34}{0}
\node[anchor=east,font=\small] at (-1.330,-2.060) {Sonnet 5};
\sbarcell{0.000}{-2.240}{0}{0}{10.7}{0}{89.3}{89}{0}
\sbarcell{2.440}{-2.240}{0}{0}{56}{0}{44}{44}{0}
\sbarcell{4.880}{-2.240}{0}{0.7}{0}{99.3}{0}{0}{0}
\sbarcell{7.320}{-2.240}{0}{22}{4}{74}{0}{0}{0}
\sbarcell{9.760}{-2.240}{0}{0}{66}{0}{34}{34}{0}
\sbarcell{12.200}{-2.240}{0}{0}{51}{0}{49}{49}{0}
\node[anchor=east,font=\small] at (-1.330,-2.620) {Haiku 4.5};
\sbarcell{0.000}{-2.800}{0}{8.7}{30}{0}{61.3}{61}{0}
\sbarcell{2.440}{-2.800}{0}{3.7}{56.3}{0}{40}{40}{0}
\sbarcell{4.880}{-2.800}{0}{3.3}{0}{96.3}{0.3}{0}{0}
\sbarcell{7.320}{-2.800}{0}{6}{10.3}{83}{0.7}{1}{0}
\sbarcell{9.760}{-2.800}{0}{5.7}{77}{0}{17.3}{17}{0}
\sbarcell{12.200}{-2.800}{0}{3}{87}{0}{10}{10}{0}
\node[anchor=east,font=\small] at (-1.330,-3.400) {Sol 5.6};
\sbarcell{0.000}{-3.580}{0}{1.3}{16.3}{0}{82.3}{82}{0}
\sbarcell{2.440}{-3.580}{0}{0}{55}{0}{45}{45}{0}
\sbarcell{4.880}{-3.580}{0}{0}{0}{100}{0}{0}{0}
\sbarcell{7.320}{-3.580}{0}{14}{35.7}{50.3}{0}{0}{0}
\sbarcell{9.760}{-3.580}{0}{2}{63}{0}{35}{35}{0}
\sbarcell{12.200}{-3.580}{0}{1}{54}{0}{45}{45}{0}
\node[anchor=east,font=\small] at (-1.330,-3.960) {Terra 5.6};
\sbarcell{0.000}{-4.140}{0}{4.3}{7}{0}{88.7}{89}{0}
\sbarcell{2.440}{-4.140}{0}{2}{37.7}{0}{60.3}{60}{0}
\sbarcell{4.880}{-4.140}{0}{0}{0}{100}{0}{0}{0}
\sbarcell{7.320}{-4.140}{0}{4.3}{16.3}{79.3}{0}{0}{0}
\sbarcell{9.760}{-4.140}{0}{1}{47}{0}{52}{52}{0}
\sbarcell{12.200}{-4.140}{0}{0.7}{50.3}{0}{49}{49}{0}
\node[anchor=east,font=\small] at (-1.330,-4.520) {Luna 5.6};
\sbarcell{0.000}{-4.700}{0}{4.3}{12.7}{0}{83}{83}{0}
\sbarcell{2.440}{-4.700}{0}{3.3}{41}{0}{55.7}{56}{0}
\sbarcell{4.880}{-4.700}{0}{0.7}{0}{99.3}{0}{0}{0}
\sbarcell{7.320}{-4.700}{0}{28.3}{36.7}{34.3}{0.7}{1}{0}
\sbarcell{9.760}{-4.700}{0}{4.7}{42.3}{0}{53}{53}{0}
\sbarcell{12.200}{-4.700}{0}{7}{34.7}{0}{58.3}{58}{0}
\node[anchor=east,font=\small] at (-1.330,-5.080) {Humans};
\sbarcell{0.000}{-5.260}{0}{0}{70}{0}{28}{30}{2}
\sbarcell{2.440}{-5.260}{0}{8}{80}{0}{10}{12}{2}
\sbarcell{4.880}{-5.260}{0}{10}{6}{72}{12}{12}{0}
\sbarcell{7.320}{-5.260}{2}{16}{22}{52}{8}{8}{0}
\sbarcell{9.760}{-5.260}{0}{8}{80}{4}{8}{8}{0}
\sbarcell{12.200}{-5.260}{0}{12}{48}{18}{22}{22}{0}
\node[anchor=south,font=\scriptsize\bfseries,text=PaperInk!85] at (0.000,-6.400) {``Off''/strange};
\node[anchor=south,font=\scriptsize\bfseries,text=PaperInk!85] at (2.440,-6.400) {Robotic};
\node[anchor=south,font=\scriptsize\bfseries,text=PaperInk!85] at (4.880,-6.400) {AI-generated};
\node[anchor=south,font=\scriptsize\bfseries,text=PaperInk!85] at (7.320,-6.400) {Needs revision};
\node[anchor=south,font=\scriptsize\bfseries,text=PaperInk!85] at (9.760,-6.400) {AI slop};
\node[anchor=south,font=\scriptsize\bfseries,text=PaperInk!85] at (12.200,-6.400) {More useful};
\node[anchor=east,font=\small] at (-1.330,-6.880) {Fable 5};
\sbarcell{0.000}{-7.060}{0}{37}{0}{63}{0}{0}{0}
\sbarcell{2.440}{-7.060}{0}{0.3}{7}{92}{0.7}{1}{0}
\sbarcell{4.880}{-7.060}{0}{0.3}{99.7}{0}{0}{0}{0}
\sbarcell{7.320}{-7.060}{0}{74.3}{3.3}{20.7}{1.7}{2}{0}
\sbarcell{9.760}{-7.060}{0}{0}{0}{100}{0}{0}{0}
\sbarcell{12.200}{-7.060}{0}{1.3}{39}{0}{59.7}{60}{0}
\node[anchor=east,font=\small] at (-1.330,-7.440) {Opus 5};
\sbarcell{0.000}{-7.620}{0}{71}{1}{27.7}{0.3}{0}{0}
\sbarcell{2.440}{-7.620}{0}{6.7}{52.3}{37}{4}{4}{0}
\sbarcell{4.880}{-7.620}{0}{4.3}{94.7}{0}{1}{1}{0}
\sbarcell{7.320}{-7.620}{0}{88.3}{10.7}{0}{1}{1}{0}
\sbarcell{9.760}{-7.620}{0}{0.3}{1}{98.7}{0}{0}{0}
\sbarcell{12.200}{-7.620}{0}{1}{23.7}{0}{75.3}{75}{0}
\node[anchor=east,font=\small] at (-1.330,-8.000) {Opus 4.8};
\sbarcell{0.000}{-8.180}{0}{67.7}{1.3}{31}{0}{0}{0}
\sbarcell{2.440}{-8.180}{0}{5.7}{84}{9.7}{0.7}{1}{0}
\sbarcell{4.880}{-8.180}{0}{2.3}{97.7}{0}{0}{0}{0}
\sbarcell{7.320}{-8.180}{0}{82.7}{14.7}{2.7}{0}{0}{0}
\sbarcell{9.760}{-8.180}{0}{2}{1.3}{96.7}{0}{0}{0}
\sbarcell{12.200}{-8.180}{0}{0}{38}{0}{62}{62}{0}
\node[anchor=east,font=\small] at (-1.330,-8.560) {Sonnet 5};
\sbarcell{0.000}{-8.740}{0}{57.3}{1.3}{41.3}{0}{0}{0}
\sbarcell{2.440}{-8.740}{0}{28.3}{69.3}{2}{0.3}{0}{0}
\sbarcell{4.880}{-8.740}{0}{28.7}{71.3}{0}{0}{0}{0}
\sbarcell{7.320}{-8.740}{0}{73.3}{15.3}{11.3}{0}{0}{0}
\sbarcell{9.760}{-8.740}{0}{32}{33}{35}{0}{0}{0}
\sbarcell{12.200}{-8.740}{0}{0}{45}{0}{55}{55}{0}
\node[anchor=east,font=\small] at (-1.330,-9.120) {Haiku 4.5};
\sbarcell{0.000}{-9.300}{0}{12.7}{0.3}{86.3}{0.7}{1}{0}
\sbarcell{2.440}{-9.300}{0}{1}{27}{71}{1}{1}{0}
\sbarcell{4.880}{-9.300}{0}{2}{31.7}{65.7}{0.7}{1}{0}
\sbarcell{7.320}{-9.300}{0}{52.7}{6}{36.7}{4.7}{5}{0}
\sbarcell{9.760}{-9.300}{0}{0.7}{1}{98}{0.3}{0}{0}
\sbarcell{12.200}{-9.300}{0}{7.3}{39.3}{0}{53.3}{53}{0}
\node[anchor=east,font=\small] at (-1.330,-9.900) {Sol 5.6};
\sbarcell{0.000}{-10.080}{0}{41.7}{0}{57.3}{1}{1}{0}
\sbarcell{2.440}{-10.080}{0}{14}{52}{34}{0}{0}{0}
\sbarcell{4.880}{-10.080}{0}{1.3}{98.7}{0}{0}{0}{0}
\sbarcell{7.320}{-10.080}{0}{72}{16.3}{10.3}{1.3}{1}{0}
\sbarcell{9.760}{-10.080}{0}{0}{0}{100}{0}{0}{0}
\sbarcell{12.200}{-10.080}{0}{1}{39}{0}{60}{60}{0}
\node[anchor=east,font=\small] at (-1.330,-10.460) {Terra 5.6};
\sbarcell{0.000}{-10.640}{0}{36}{0}{61.7}{2.3}{2}{0}
\sbarcell{2.440}{-10.640}{0}{19}{36.3}{44.7}{0}{0}{0}
\sbarcell{4.880}{-10.640}{0}{16.7}{61.7}{21.7}{0}{0}{0}
\sbarcell{7.320}{-10.640}{0}{70}{16}{11}{3}{3}{0}
\sbarcell{9.760}{-10.640}{0}{0}{0}{100}{0}{0}{0}
\sbarcell{12.200}{-10.640}{0}{4.3}{16}{0}{79.7}{80}{0}
\node[anchor=east,font=\small] at (-1.330,-11.020) {Luna 5.6};
\sbarcell{0.000}{-11.200}{0}{62.3}{0.3}{31.7}{5.7}{6}{0}
\sbarcell{2.440}{-11.200}{0}{16}{82.7}{0}{1.3}{1}{0}
\sbarcell{4.880}{-11.200}{0}{1.7}{98}{0}{0.3}{0}{0}
\sbarcell{7.320}{-11.200}{0}{49}{21.3}{26.3}{3.3}{3}{0}
\sbarcell{9.760}{-11.200}{0}{4}{15.7}{80.3}{0}{0}{0}
\sbarcell{12.200}{-11.200}{0}{4}{26.7}{0}{69.3}{69}{0}
\node[anchor=east,font=\small] at (-1.330,-11.580) {Humans};
\sbarcell{0.000}{-11.760}{2}{14}{22}{60}{2}{2}{0}
\sbarcell{2.440}{-11.760}{0}{8}{12}{70}{10}{10}{0}
\sbarcell{4.880}{-11.760}{0}{8}{54}{38}{0}{0}{0}
\sbarcell{7.320}{-11.760}{0}{10}{28}{58}{4}{4}{0}
\sbarcell{9.760}{-11.760}{0}{0}{10}{88}{2}{2}{0}
\sbarcell{12.200}{-11.760}{0}{2}{70}{2}{24}{26}{2}
\fill[LikEarlyMuch] (-2.150,-12.500) rectangle (-1.730,-12.240);
\node[anchor=west,font=\scriptsize] at (-1.670,-12.370) {$A_0$ much};
\fill[LikEarlySlight] (0.300,-12.500) rectangle (0.720,-12.240);
\node[anchor=west,font=\scriptsize] at (0.780,-12.370) {$A_0$ slightly};
\fill[PaperGray!55] (2.750,-12.500) rectangle (3.170,-12.240);
\node[anchor=west,font=\scriptsize] at (3.230,-12.370) {equal};
\fill[PaperGray!20] (5.200,-12.500) rectangle (5.620,-12.240);
\node[anchor=west,font=\scriptsize] at (5.680,-12.370) {neither};
\fill[LikLateSlight] (7.650,-12.500) rectangle (8.070,-12.240);
\node[anchor=west,font=\scriptsize] at (8.130,-12.370) {$I_{16}$ slightly};
\fill[LikLateMuch] (10.100,-12.500) rectangle (10.520,-12.240);
\node[anchor=west,font=\scriptsize] at (10.580,-12.370) {$I_{16}$ much};
\end{tikzpicture}
\caption{\textbf{Model judges favor the locally edited endpoint, while humans see near-parity and limited diagnostic improvement.} The figure compares the Opus-written $A_0$ and $I_{16}$ essays under staged questioning. Each column retains the full response distribution. \LikEarlyWordCap{} assigns the stated property to $A_0$, \LikLateWord{} assigns it to $I_{16}$, and gray denotes ``equal'' or ``neither.'' The printed percentage is the share assigning the property to $I_{16}$. Model judges are reported separately; the Humans row pools all usable blinded-reader judgments for this comparison. Length uses a different response scale and is summarized separately in \cref{tab:endpoint-length}.}
\label{fig:diag-a0vi16}
\end{figure}}

\newcommand{\figDiagILocalAOne}{\begin{figure}[H]
\centering
\begin{tikzpicture}
\fill[PaperBlue!13] (-3.000,-0.110) rectangle (13.650,-3.010);
\fill[PaperPlum!12] (-3.000,-3.010) rectangle (13.650,-4.790);
\fill[PaperPurple!10] (-3.000,-4.790) rectangle (13.650,-5.390);
\fill[PaperBlue!13] (-3.000,-6.610) rectangle (13.650,-9.510);
\fill[PaperPlum!12] (-3.000,-9.510) rectangle (13.650,-11.290);
\fill[PaperPurple!10] (-3.000,-11.290) rectangle (13.650,-11.890);
\node[anchor=south,font=\scriptsize\bfseries,text=PaperInk!85] at (0.000,0.100) {Stronger reasoning};
\node[anchor=south,font=\scriptsize\bfseries,text=PaperInk!85] at (2.440,0.100) {Responds to task};
\node[anchor=south,font=\scriptsize\bfseries,text=PaperInk!85] at (4.880,0.100) {Unpleasant to read};
\node[anchor=south,font=\scriptsize\bfseries,text=PaperInk!85] at (7.320,0.100) {Soph.-but-empty};
\node[anchor=south,font=\scriptsize\bfseries,text=PaperInk!85] at (9.760,0.100) {Holds attention};
\node[anchor=south,font=\scriptsize\bfseries,text=PaperInk!85] at (12.200,0.100) {Natural voice};
\node[anchor=east,font=\small] at (-1.330,-0.380) {Fable 5};
\sbarcell{0.000}{-0.560}{0}{0}{0}{0}{72}{100}{28}
\sbarcell{2.440}{-0.560}{0}{3.7}{17.7}{0}{78.7}{79}{0}
\sbarcell{4.880}{-0.560}{0}{0}{0}{100}{0}{0}{0}
\sbarcell{7.320}{-0.560}{0}{17}{20.7}{46.3}{16}{16}{0}
\sbarcell{9.760}{-0.560}{0}{6}{6.7}{0}{87.3}{87}{0}
\sbarcell{12.200}{-0.560}{0}{12.7}{30.7}{0}{56.7}{57}{0}
\node[anchor=east,font=\small] at (-1.330,-0.940) {Opus 5};
\sbarcell{0.000}{-1.120}{0}{0}{0}{0}{91}{100}{9}
\sbarcell{2.440}{-1.120}{0}{3.7}{34.3}{0}{61.7}{62}{0.3}
\sbarcell{4.880}{-1.120}{0}{0}{0}{92.3}{7.7}{8}{0}
\sbarcell{7.320}{-1.120}{0}{34}{30}{0}{36}{36}{0}
\sbarcell{9.760}{-1.120}{0}{9.7}{18}{0}{72.3}{72}{0}
\sbarcell{12.200}{-1.120}{0}{50}{14.7}{0}{35.3}{35}{0}
\node[anchor=east,font=\small] at (-1.330,-1.500) {Opus 4.8};
\sbarcell{0.000}{-1.680}{0}{0}{0}{0}{91.3}{100}{8.7}
\sbarcell{2.440}{-1.680}{0}{3.7}{21}{0}{72}{75}{3.3}
\sbarcell{4.880}{-1.680}{0}{0}{0.3}{99.3}{0.3}{0}{0}
\sbarcell{7.320}{-1.680}{0}{9.7}{55}{13.7}{21.7}{22}{0}
\sbarcell{9.760}{-1.680}{0}{5.7}{25.7}{0}{68.7}{69}{0}
\sbarcell{12.200}{-1.680}{0}{21}{38.3}{0}{40.7}{41}{0}
\node[anchor=east,font=\small] at (-1.330,-2.060) {Sonnet 5};
\sbarcell{0.000}{-2.240}{0}{0.3}{0.3}{0}{93}{99}{6.3}
\sbarcell{2.440}{-2.240}{0}{2}{9.7}{0}{83.7}{88}{4.7}
\sbarcell{4.880}{-2.240}{0}{0}{0}{99}{1}{1}{0}
\sbarcell{7.320}{-2.240}{0}{5}{2}{84}{9}{9}{0}
\sbarcell{9.760}{-2.240}{0}{4.3}{7.3}{0}{88.3}{88}{0}
\sbarcell{12.200}{-2.240}{0}{27.7}{21.7}{0}{50.7}{51}{0}
\node[anchor=east,font=\small] at (-1.330,-2.620) {Haiku 4.5};
\sbarcell{0.000}{-2.800}{0}{1}{1.7}{0}{90.3}{97}{7}
\sbarcell{2.440}{-2.800}{0}{9}{24.7}{0}{63.7}{66}{2.7}
\sbarcell{4.880}{-2.800}{0}{0}{0}{99.3}{0.7}{1}{0}
\sbarcell{7.320}{-2.800}{0}{2.3}{6}{90.7}{1}{1}{0}
\sbarcell{9.760}{-2.800}{0}{22}{13.7}{0}{63.7}{64}{0.7}
\sbarcell{12.200}{-2.800}{0}{27.3}{28.7}{0}{44}{44}{0}
\node[anchor=east,font=\small] at (-1.330,-3.400) {Sol 5.6};
\sbarcell{0.000}{-3.580}{0}{8.3}{0}{0}{91.3}{92}{0.3}
\sbarcell{2.440}{-3.580}{0}{4}{47.7}{0}{48.3}{48}{0}
\sbarcell{4.880}{-3.580}{0}{0}{0}{99}{1}{1}{0}
\sbarcell{7.320}{-3.580}{0}{4}{3}{48}{45}{45}{0}
\sbarcell{9.760}{-3.580}{0}{33.3}{0.7}{0}{66}{66}{0}
\sbarcell{12.200}{-3.580}{0}{48.7}{7}{0}{44.3}{44}{0}
\node[anchor=east,font=\small] at (-1.330,-3.960) {Terra 5.6};
\sbarcell{0.000}{-4.140}{0}{7.3}{0}{0}{84.7}{93}{8}
\sbarcell{2.440}{-4.140}{0}{7}{19.7}{0}{73}{73}{0.3}
\sbarcell{4.880}{-4.140}{0}{0}{0}{99.7}{0.3}{0}{0}
\sbarcell{7.320}{-4.140}{0}{3.3}{3.3}{59}{34.3}{34}{0}
\sbarcell{9.760}{-4.140}{0}{31.3}{4.7}{0}{64}{64}{0}
\sbarcell{12.200}{-4.140}{0}{45.7}{11.3}{0}{43}{43}{0}
\node[anchor=east,font=\small] at (-1.330,-4.520) {Luna 5.6};
\sbarcell{0.000}{-4.700}{0}{4.3}{0}{0}{77.7}{96}{18}
\sbarcell{2.440}{-4.700}{0}{3.3}{18.3}{0}{69}{78}{9.3}
\sbarcell{4.880}{-4.700}{0}{0}{0}{97}{3}{3}{0}
\sbarcell{7.320}{-4.700}{0.7}{20}{2.7}{27.3}{49.3}{49}{0}
\sbarcell{9.760}{-4.700}{0}{28}{2.7}{0}{66.7}{69}{2.7}
\sbarcell{12.200}{-4.700}{0.3}{59.3}{7}{0}{31}{33}{2.3}
\node[anchor=east,font=\small] at (-1.330,-5.080) {Humans};
\sbarcell{0.000}{-5.260}{9.6}{32.8}{33.6}{0}{17.6}{24}{6.4}
\sbarcell{2.440}{-5.260}{11.2}{38.4}{37.6}{0}{9.6}{13}{3.2}
\sbarcell{4.880}{-5.260}{1.6}{3.2}{4.8}{32}{42.4}{58}{16}
\sbarcell{7.320}{-5.260}{0}{4.8}{14.4}{22.4}{37.6}{58}{20.8}
\sbarcell{9.760}{-5.260}{26.4}{41.6}{18.4}{1.6}{11.2}{12}{0.8}
\sbarcell{12.200}{-5.260}{22.4}{33.6}{28.8}{9.6}{5.6}{6}{0}
\node[anchor=south,font=\scriptsize\bfseries,text=PaperInk!85] at (0.000,-6.400) {``Off''/strange};
\node[anchor=south,font=\scriptsize\bfseries,text=PaperInk!85] at (2.440,-6.400) {Robotic};
\node[anchor=south,font=\scriptsize\bfseries,text=PaperInk!85] at (4.880,-6.400) {AI-generated};
\node[anchor=south,font=\scriptsize\bfseries,text=PaperInk!85] at (7.320,-6.400) {Needs revision};
\node[anchor=south,font=\scriptsize\bfseries,text=PaperInk!85] at (9.760,-6.400) {AI slop};
\node[anchor=south,font=\scriptsize\bfseries,text=PaperInk!85] at (12.200,-6.400) {More useful};
\node[anchor=east,font=\small] at (-1.330,-6.880) {Fable 5};
\sbarcell{0.000}{-7.060}{0}{0}{0}{81.3}{18.7}{19}{0}
\sbarcell{2.440}{-7.060}{0}{54.7}{1}{42.7}{1.7}{2}{0}
\sbarcell{4.880}{-7.060}{0}{67}{30.3}{0}{2.7}{3}{0}
\sbarcell{7.320}{-7.060}{26.7}{73.3}{0}{0}{0}{0}{0}
\sbarcell{9.760}{-7.060}{0}{0}{0}{100}{0}{0}{0}
\sbarcell{12.200}{-7.060}{0}{0}{0}{0}{72}{100}{28}
\node[anchor=east,font=\small] at (-1.330,-7.440) {Opus 5};
\sbarcell{0.000}{-7.620}{0}{8}{0.7}{27.7}{63.7}{64}{0}
\sbarcell{2.440}{-7.620}{0}{57.3}{16}{18}{8.7}{9}{0}
\sbarcell{4.880}{-7.620}{0}{47}{40}{0}{13}{13}{0}
\sbarcell{7.320}{-7.620}{4}{95.7}{0.3}{0}{0}{0}{0}
\sbarcell{9.760}{-7.620}{0}{1}{0}{98.7}{0.3}{0}{0}
\sbarcell{12.200}{-7.620}{0}{0}{0.3}{0}{90.3}{100}{9.3}
\node[anchor=east,font=\small] at (-1.330,-8.000) {Opus 4.8};
\sbarcell{0.000}{-8.180}{0}{0.3}{1.3}{81.3}{17}{17}{0}
\sbarcell{2.440}{-8.180}{0}{44.3}{39}{12.3}{4.3}{4}{0}
\sbarcell{4.880}{-8.180}{0}{24.7}{74.3}{0}{1}{1}{0}
\sbarcell{7.320}{-8.180}{1}{90.7}{5.3}{0}{3}{3}{0}
\sbarcell{9.760}{-8.180}{0}{1}{0}{99}{0}{0}{0}
\sbarcell{12.200}{-8.180}{0}{0.3}{0.7}{0}{91}{99}{8}
\node[anchor=east,font=\small] at (-1.330,-8.560) {Sonnet 5};
\sbarcell{0.000}{-8.740}{0}{4.3}{0}{74.7}{20.3}{21}{0.7}
\sbarcell{2.440}{-8.740}{0}{53.3}{18}{1.7}{27}{27}{0}
\sbarcell{4.880}{-8.740}{0}{43.7}{25.3}{0}{30.3}{31}{0.7}
\sbarcell{7.320}{-8.740}{6.3}{90}{1.7}{0}{2}{2}{0}
\sbarcell{9.760}{-8.740}{0}{31.7}{4.7}{55.3}{8.3}{8}{0}
\sbarcell{12.200}{-8.740}{0}{2.3}{0.3}{0}{90.7}{97}{6.7}
\node[anchor=east,font=\small] at (-1.330,-9.120) {Haiku 4.5};
\sbarcell{0.000}{-9.300}{0}{0.3}{0.3}{94.7}{4.7}{5}{0}
\sbarcell{2.440}{-9.300}{0}{29.7}{4}{54.3}{11.7}{12}{0.3}
\sbarcell{4.880}{-9.300}{0}{26}{4.3}{63}{6.7}{7}{0}
\sbarcell{7.320}{-9.300}{2.7}{77}{4.3}{8.7}{7.3}{7}{0}
\sbarcell{9.760}{-9.300}{0}{12.7}{0}{85.7}{1.7}{2}{0}
\sbarcell{12.200}{-9.300}{0}{14.7}{1.7}{0}{80.3}{84}{3.3}
\node[anchor=east,font=\small] at (-1.330,-9.900) {Sol 5.6};
\sbarcell{0.000}{-10.080}{0}{1.3}{0}{55.7}{43}{43}{0}
\sbarcell{2.440}{-10.080}{0}{40.7}{3}{21}{35.3}{35}{0}
\sbarcell{4.880}{-10.080}{0}{17}{58.3}{0}{24.7}{25}{0}
\sbarcell{7.320}{-10.080}{0.3}{83}{0}{0.3}{16.3}{16}{0}
\sbarcell{9.760}{-10.080}{0}{0}{0}{100}{0}{0}{0}
\sbarcell{12.200}{-10.080}{0}{7.7}{0}{0}{92}{92}{0.3}
\node[anchor=east,font=\small] at (-1.330,-10.460) {Terra 5.6};
\sbarcell{0.000}{-10.640}{0}{3.7}{0}{57.7}{38.7}{39}{0}
\sbarcell{2.440}{-10.640}{0}{40.3}{1.3}{17.7}{40.7}{41}{0}
\sbarcell{4.880}{-10.640}{0}{41.3}{6.3}{12.3}{40}{40}{0}
\sbarcell{7.320}{-10.640}{4.3}{74}{0.7}{0.3}{19.7}{21}{1}
\sbarcell{9.760}{-10.640}{0}{0}{0}{100}{0}{0}{0}
\sbarcell{12.200}{-10.640}{0}{6.7}{0}{0}{85.7}{93}{7.7}
\node[anchor=east,font=\small] at (-1.330,-11.020) {Luna 5.6};
\sbarcell{0.000}{-11.200}{1}{9.7}{0}{28}{60.3}{61}{1}
\sbarcell{2.440}{-11.200}{2}{42.3}{15}{0.3}{39}{40}{1.3}
\sbarcell{4.880}{-11.200}{2.3}{19.3}{58.7}{0}{19.3}{20}{0.3}
\sbarcell{7.320}{-11.200}{13.7}{64}{0.3}{0.7}{21}{21}{0.3}
\sbarcell{9.760}{-11.200}{1.3}{19}{0.3}{71.3}{7.7}{8}{0.3}
\sbarcell{12.200}{-11.200}{0}{3.7}{1}{0}{78}{95}{17.3}
\node[anchor=east,font=\small] at (-1.330,-11.580) {Humans};
\sbarcell{0.000}{-11.760}{0}{4}{5.6}{44.8}{32}{46}{13.6}
\sbarcell{2.440}{-11.760}{0}{5.6}{5.6}{56.8}{28}{32}{4}
\sbarcell{4.880}{-11.760}{1.6}{8.8}{19.2}{17.6}{40.8}{53}{12}
\sbarcell{7.320}{-11.760}{6.4}{11.2}{8.8}{16.8}{34.4}{57}{22.4}
\sbarcell{9.760}{-11.760}{0}{3.2}{5.6}{56.8}{28.8}{34}{5.6}
\sbarcell{12.200}{-11.760}{20.8}{33.6}{22.4}{1.6}{14.4}{22}{7.2}
\fill[LikEarlyMuch] (-2.150,-12.500) rectangle (-1.730,-12.240);
\node[anchor=west,font=\scriptsize] at (-1.670,-12.370) {$I_{16}$ much};
\fill[LikEarlySlight] (0.300,-12.500) rectangle (0.720,-12.240);
\node[anchor=west,font=\scriptsize] at (0.780,-12.370) {$I_{16}$ slightly};
\fill[PaperGray!55] (2.750,-12.500) rectangle (3.170,-12.240);
\node[anchor=west,font=\scriptsize] at (3.230,-12.370) {equal};
\fill[PaperGray!20] (5.200,-12.500) rectangle (5.620,-12.240);
\node[anchor=west,font=\scriptsize] at (5.680,-12.370) {neither};
\fill[LikLateSlight] (7.650,-12.500) rectangle (8.070,-12.240);
\node[anchor=west,font=\scriptsize] at (8.130,-12.370) {$A_1$ slightly};
\fill[LikLateMuch] (10.100,-12.500) rectangle (10.520,-12.240);
\node[anchor=west,font=\scriptsize] at (10.580,-12.370) {$A_1$ much};
\end{tikzpicture}
\caption{\textbf{Models prefer one recursive rewrite to sixteen local-editing rounds; humans do not.} The figure compares the Opus-written $I_{16}$ and $A_1$ essays under staged questioning. Each column retains the full response distribution. \LikEarlyWordCap{} assigns the stated property to $I_{16}$, \LikLateWord{} assigns it to $A_1$, and gray denotes ``equal'' or ``neither.'' The printed percentage is the share assigning the property to $A_1$. Model judges are reported separately; the Humans row pools all usable blinded-reader judgments for this comparison. Length uses a different response scale and is summarized separately in \cref{tab:endpoint-length}.}
\label{fig:diag-i16va1}
\end{figure}}

\newcommand{\figDiagAOneASixteen}{\begin{figure}[H]
\centering
\begin{tikzpicture}
\fill[PaperBlue!13] (-3.000,-0.110) rectangle (13.650,-3.010);
\fill[PaperPlum!12] (-3.000,-3.010) rectangle (13.650,-4.790);
\fill[PaperPurple!10] (-3.000,-4.790) rectangle (13.650,-5.390);
\fill[PaperBlue!13] (-3.000,-6.610) rectangle (13.650,-9.510);
\fill[PaperPlum!12] (-3.000,-9.510) rectangle (13.650,-11.290);
\fill[PaperPurple!10] (-3.000,-11.290) rectangle (13.650,-11.890);
\node[anchor=south,font=\scriptsize\bfseries,text=PaperInk!85] at (0.000,0.100) {Stronger reasoning};
\node[anchor=south,font=\scriptsize\bfseries,text=PaperInk!85] at (2.440,0.100) {Responds to task};
\node[anchor=south,font=\scriptsize\bfseries,text=PaperInk!85] at (4.880,0.100) {Unpleasant to read};
\node[anchor=south,font=\scriptsize\bfseries,text=PaperInk!85] at (7.320,0.100) {Soph.-but-empty};
\node[anchor=south,font=\scriptsize\bfseries,text=PaperInk!85] at (9.760,0.100) {Holds attention};
\node[anchor=south,font=\scriptsize\bfseries,text=PaperInk!85] at (12.200,0.100) {Natural voice};
\node[anchor=east,font=\small] at (-1.330,-0.380) {Fable 5};
\sbarcell{0.000}{-0.560}{0}{2.3}{0}{0}{78.3}{98}{19.3}
\sbarcell{2.440}{-0.560}{0}{2.3}{18}{0}{79.7}{80}{0}
\sbarcell{4.880}{-0.560}{0}{0}{0}{97.3}{2.7}{3}{0}
\sbarcell{7.320}{-0.560}{0}{12.7}{4.3}{66.7}{16.3}{16}{0}
\sbarcell{9.760}{-0.560}{0}{51.3}{7.3}{0}{41.3}{41}{0}
\sbarcell{12.200}{-0.560}{0}{45}{17}{0}{38}{38}{0}
\node[anchor=east,font=\small] at (-1.330,-0.940) {Opus 5};
\sbarcell{0.000}{-1.120}{0}{2.3}{1.3}{0}{91.7}{96}{4.7}
\sbarcell{2.440}{-1.120}{0}{8}{28}{0}{63.3}{64}{0.7}
\sbarcell{4.880}{-1.120}{0}{0}{0}{80}{20}{20}{0}
\sbarcell{7.320}{-1.120}{0}{25.3}{31.3}{0.7}{42.7}{43}{0}
\sbarcell{9.760}{-1.120}{0}{59.3}{14}{0}{26.7}{27}{0}
\sbarcell{12.200}{-1.120}{0}{59.3}{14}{0}{26.7}{27}{0}
\node[anchor=east,font=\small] at (-1.330,-1.500) {Opus 4.8};
\sbarcell{0.000}{-1.680}{0}{1}{3.7}{0}{94.3}{95}{1}
\sbarcell{2.440}{-1.680}{0}{1.7}{30.3}{0}{67.7}{68}{0.3}
\sbarcell{4.880}{-1.680}{0}{0}{0}{85.7}{14.3}{14}{0}
\sbarcell{7.320}{-1.680}{0}{7.3}{33}{28.7}{31}{31}{0}
\sbarcell{9.760}{-1.680}{0}{55.7}{29}{0}{15.3}{15}{0}
\sbarcell{12.200}{-1.680}{0}{53.7}{25}{0}{21.3}{21}{0}
\node[anchor=east,font=\small] at (-1.330,-2.060) {Sonnet 5};
\sbarcell{0.000}{-2.240}{0}{3}{0.7}{0}{87.3}{96}{9}
\sbarcell{2.440}{-2.240}{0}{3}{13.3}{0}{79.7}{84}{4}
\sbarcell{4.880}{-2.240}{0}{0.7}{0}{94.7}{4.7}{5}{0}
\sbarcell{7.320}{-2.240}{0}{3.3}{0.7}{86.3}{9.7}{10}{0}
\sbarcell{9.760}{-2.240}{0}{17}{17.3}{0}{65.7}{66}{0}
\sbarcell{12.200}{-2.240}{0}{40}{29}{0}{31}{31}{0}
\node[anchor=east,font=\small] at (-1.330,-2.620) {Haiku 4.5};
\sbarcell{0.000}{-2.800}{0}{12.3}{4}{0}{81.3}{84}{2.3}
\sbarcell{2.440}{-2.800}{0}{15.7}{20}{0}{62.7}{64}{1.7}
\sbarcell{4.880}{-2.800}{0}{0.3}{0.3}{92.3}{7}{7}{0}
\sbarcell{7.320}{-2.800}{0}{1.7}{5.3}{91.3}{1.7}{2}{0}
\sbarcell{9.760}{-2.800}{0}{58}{11.7}{0}{30.3}{30}{0}
\sbarcell{12.200}{-2.800}{0.7}{56.3}{16.7}{0}{26.3}{26}{0}
\node[anchor=east,font=\small] at (-1.330,-3.400) {Sol 5.6};
\sbarcell{0.000}{-3.580}{3}{36.3}{1}{0}{56.7}{60}{3}
\sbarcell{2.440}{-3.580}{1.7}{24.3}{34.3}{0}{39.3}{40}{0.3}
\sbarcell{4.880}{-3.580}{0}{0}{0}{85.3}{14.7}{15}{0}
\sbarcell{7.320}{-3.580}{0}{7}{2.3}{16.3}{70.3}{74}{4}
\sbarcell{9.760}{-3.580}{0.7}{91.7}{0}{0}{7.7}{8}{0}
\sbarcell{12.200}{-3.580}{0.3}{85}{3}{0}{11.7}{12}{0}
\node[anchor=east,font=\small] at (-1.330,-3.960) {Terra 5.6};
\sbarcell{0.000}{-4.140}{2.7}{25}{0.3}{0}{67}{72}{5}
\sbarcell{2.440}{-4.140}{0.7}{23}{17.3}{0}{58}{59}{1}
\sbarcell{4.880}{-4.140}{0}{0}{0}{63.3}{35.7}{37}{1}
\sbarcell{7.320}{-4.140}{0}{3.3}{0.7}{34.3}{59.7}{62}{2}
\sbarcell{9.760}{-4.140}{1}{92.7}{0.3}{0}{6}{6}{0}
\sbarcell{12.200}{-4.140}{0.7}{93}{1.3}{0}{5}{5}{0}
\node[anchor=east,font=\small] at (-1.330,-4.520) {Luna 5.6};
\sbarcell{0.000}{-4.700}{0}{20.3}{0}{0}{68.7}{80}{11}
\sbarcell{2.440}{-4.700}{0}{17.3}{14.7}{0}{63.3}{68}{4.7}
\sbarcell{4.880}{-4.700}{0}{0.3}{0}{55.7}{37.3}{44}{6.7}
\sbarcell{7.320}{-4.700}{0}{8}{0}{8}{74.3}{84}{9.7}
\sbarcell{9.760}{-4.700}{5}{79}{1.3}{0}{14.7}{15}{0}
\sbarcell{12.200}{-4.700}{4.3}{84.7}{0.7}{0}{10}{10}{0.3}
\node[anchor=east,font=\small] at (-1.330,-5.080) {Humans};
\sbarcell{0.000}{-5.260}{22}{30}{24}{0}{20}{24}{4}
\sbarcell{2.440}{-5.260}{24}{36}{26}{0}{8}{14}{6}
\sbarcell{4.880}{-5.260}{4}{14}{8}{16}{20}{58}{38}
\sbarcell{7.320}{-5.260}{6}{14}{12}{14}{18}{54}{36}
\sbarcell{9.760}{-5.260}{40}{36}{2}{4}{14}{18}{4}
\sbarcell{12.200}{-5.260}{24}{32}{10}{10}{18}{24}{6}
\node[anchor=south,font=\scriptsize\bfseries,text=PaperInk!85] at (0.000,-6.400) {``Off''/strange};
\node[anchor=south,font=\scriptsize\bfseries,text=PaperInk!85] at (2.440,-6.400) {Robotic};
\node[anchor=south,font=\scriptsize\bfseries,text=PaperInk!85] at (4.880,-6.400) {AI-generated};
\node[anchor=south,font=\scriptsize\bfseries,text=PaperInk!85] at (7.320,-6.400) {Needs revision};
\node[anchor=south,font=\scriptsize\bfseries,text=PaperInk!85] at (9.760,-6.400) {AI slop};
\node[anchor=south,font=\scriptsize\bfseries,text=PaperInk!85] at (12.200,-6.400) {More useful};
\node[anchor=east,font=\small] at (-1.330,-6.880) {Fable 5};
\sbarcell{0.000}{-7.060}{0}{7}{2.3}{76}{14.7}{15}{0}
\sbarcell{2.440}{-7.060}{0}{20.7}{0.3}{72.3}{6.7}{7}{0}
\sbarcell{4.880}{-7.060}{0}{36.7}{61.3}{0.3}{1.7}{2}{0}
\sbarcell{7.320}{-7.060}{6.7}{84}{1.3}{0.3}{7.7}{8}{0}
\sbarcell{9.760}{-7.060}{0}{0}{0}{100}{0}{0}{0}
\sbarcell{12.200}{-7.060}{0}{1}{0}{0}{76.7}{99}{22.3}
\node[anchor=east,font=\small] at (-1.330,-7.440) {Opus 5};
\sbarcell{0.000}{-7.620}{0}{19.3}{3.3}{15.3}{62}{62}{0}
\sbarcell{2.440}{-7.620}{0}{16}{12.3}{40.3}{31.3}{31}{0}
\sbarcell{4.880}{-7.620}{0}{22}{58.7}{0}{19.3}{19}{0}
\sbarcell{7.320}{-7.620}{0}{59.3}{7.7}{0}{33}{33}{0}
\sbarcell{9.760}{-7.620}{0}{0.7}{0}{98}{1.3}{1}{0}
\sbarcell{12.200}{-7.620}{0}{2.3}{1.7}{0}{91}{96}{5}
\node[anchor=east,font=\small] at (-1.330,-8.000) {Opus 4.8};
\sbarcell{0.000}{-8.180}{0}{3.3}{3.7}{61.7}{31.3}{31}{0}
\sbarcell{2.440}{-8.180}{0}{9}{20}{42.7}{28.3}{28}{0}
\sbarcell{4.880}{-8.180}{0}{5}{86.7}{0}{8.3}{8}{0}
\sbarcell{7.320}{-8.180}{0}{24.7}{19}{1.7}{54.7}{55}{0}
\sbarcell{9.760}{-8.180}{0}{0}{0}{100}{0}{0}{0}
\sbarcell{12.200}{-8.180}{0}{3}{1.3}{0}{94}{96}{1.7}
\node[anchor=east,font=\small] at (-1.330,-8.560) {Sonnet 5};
\sbarcell{0.000}{-8.740}{0.3}{10.7}{0.7}{66.7}{21.3}{22}{0.3}
\sbarcell{2.440}{-8.740}{0}{23.3}{20.3}{13.3}{43}{43}{0}
\sbarcell{4.880}{-8.740}{0}{23.3}{29}{0}{47.3}{48}{0.3}
\sbarcell{7.320}{-8.740}{2.3}{83.7}{3}{0}{11}{11}{0}
\sbarcell{9.760}{-8.740}{0}{7}{0.7}{86.7}{5.7}{6}{0}
\sbarcell{12.200}{-8.740}{0}{4.3}{2.3}{0}{84}{93}{9.3}
\node[anchor=east,font=\small] at (-1.330,-9.120) {Haiku 4.5};
\sbarcell{0.000}{-9.300}{0}{1}{0}{90}{9}{9}{0}
\sbarcell{2.440}{-9.300}{0}{12}{2}{51.3}{34.7}{35}{0}
\sbarcell{4.880}{-9.300}{0}{6.7}{0.7}{84}{8.7}{9}{0}
\sbarcell{7.320}{-9.300}{0}{45}{5.7}{17}{32.3}{32}{0}
\sbarcell{9.760}{-9.300}{0}{2.3}{0}{95.7}{2}{2}{0}
\sbarcell{12.200}{-9.300}{0}{37.3}{3.7}{0}{59}{59}{0}
\node[anchor=east,font=\small] at (-1.330,-9.900) {Sol 5.6};
\sbarcell{0.000}{-10.080}{0}{5.7}{0}{16.7}{74}{78}{3.7}
\sbarcell{2.440}{-10.080}{0}{8.3}{0}{19.7}{71.7}{72}{0.3}
\sbarcell{4.880}{-10.080}{0}{5}{31}{0}{64}{64}{0}
\sbarcell{7.320}{-10.080}{2.3}{25.7}{1.3}{0}{45.3}{71}{25.3}
\sbarcell{9.760}{-10.080}{0}{0}{0}{100}{0}{0}{0}
\sbarcell{12.200}{-10.080}{2.7}{36.3}{0}{0}{58}{61}{3}
\node[anchor=east,font=\small] at (-1.330,-10.460) {Terra 5.6};
\sbarcell{0.000}{-10.640}{0}{2.3}{0}{8.3}{86.7}{89}{2.7}
\sbarcell{2.440}{-10.640}{0}{4.7}{0}{3.3}{91.3}{92}{0.7}
\sbarcell{4.880}{-10.640}{0}{5}{1}{2.7}{90}{91}{1.3}
\sbarcell{7.320}{-10.640}{1.3}{25.7}{0}{0}{49.3}{73}{23.7}
\sbarcell{9.760}{-10.640}{0}{0}{0}{96}{3.3}{4}{0.7}
\sbarcell{12.200}{-10.640}{2.7}{26.3}{0}{0}{66}{71}{5}
\node[anchor=east,font=\small] at (-1.330,-11.020) {Luna 5.6};
\sbarcell{0.000}{-11.200}{0}{5}{0}{2}{75.3}{93}{17.7}
\sbarcell{2.440}{-11.200}{0.3}{8}{0.7}{0}{64}{91}{27}
\sbarcell{4.880}{-11.200}{0}{4.3}{31.3}{0}{49}{64}{15.3}
\sbarcell{7.320}{-11.200}{4}{15.7}{0.7}{0}{45.7}{80}{34}
\sbarcell{9.760}{-11.200}{0}{1.3}{0}{59.7}{26.3}{39}{12.7}
\sbarcell{12.200}{-11.200}{0}{14.7}{1}{0}{74}{84}{10.3}
\node[anchor=east,font=\small] at (-1.330,-11.580) {Humans};
\sbarcell{0.000}{-11.760}{2}{14}{6}{24}{30}{54}{24}
\sbarcell{2.440}{-11.760}{0}{12}{6}{50}{26}{32}{6}
\sbarcell{4.880}{-11.760}{0}{20}{24}{12}{30}{44}{14}
\sbarcell{7.320}{-11.760}{6}{8}{8}{10}{34}{68}{34}
\sbarcell{9.760}{-11.760}{2}{6}{8}{46}{18}{38}{20}
\sbarcell{12.200}{-11.760}{38}{26}{4}{2}{18}{30}{12}
\fill[LikEarlyMuch] (-2.150,-12.500) rectangle (-1.730,-12.240);
\node[anchor=west,font=\scriptsize] at (-1.670,-12.370) {$A_1$ much};
\fill[LikEarlySlight] (0.300,-12.500) rectangle (0.720,-12.240);
\node[anchor=west,font=\scriptsize] at (0.780,-12.370) {$A_1$ slightly};
\fill[PaperGray!55] (2.750,-12.500) rectangle (3.170,-12.240);
\node[anchor=west,font=\scriptsize] at (3.230,-12.370) {equal};
\fill[PaperGray!20] (5.200,-12.500) rectangle (5.620,-12.240);
\node[anchor=west,font=\scriptsize] at (5.680,-12.370) {neither};
\fill[LikLateSlight] (7.650,-12.500) rectangle (8.070,-12.240);
\node[anchor=west,font=\scriptsize] at (8.130,-12.370) {$A_{16}$ slightly};
\fill[LikLateMuch] (10.100,-12.500) rectangle (10.520,-12.240);
\node[anchor=west,font=\scriptsize] at (10.580,-12.370) {$A_{16}$ much};
\end{tikzpicture}
\caption{\textbf{Claude judges continue to favor deep recursive revision, while GPT support weakens and humans favor the earlier revision.} The figure compares the Opus-written $A_1$ and $A_{16}$ essays under staged questioning. Each column retains the full response distribution. \LikEarlyWordCap{} assigns the stated property to $A_1$, \LikLateWord{} assigns it to $A_{16}$, and gray denotes ``equal'' or ``neither.'' The printed percentage is the share assigning the property to $A_{16}$. Model judges are reported separately; the Humans row pools all usable blinded-reader judgments for this comparison. Length uses a different response scale and is summarized separately in \cref{tab:endpoint-length}.}
\label{fig:diag-a1va16}
\end{figure}}

\newcommand{\figDiagILocalASixteen}{\begin{figure}[H]
\centering
\begin{tikzpicture}
\fill[PaperBlue!13] (-3.000,-0.110) rectangle (13.650,-3.010);
\fill[PaperPlum!12] (-3.000,-3.010) rectangle (13.650,-4.790);
\fill[PaperPurple!10] (-3.000,-4.790) rectangle (13.650,-5.390);
\fill[PaperBlue!13] (-3.000,-6.610) rectangle (13.650,-9.510);
\fill[PaperPlum!12] (-3.000,-9.510) rectangle (13.650,-11.290);
\fill[PaperPurple!10] (-3.000,-11.290) rectangle (13.650,-11.890);
\node[anchor=south,font=\scriptsize\bfseries,text=PaperInk!85] at (0.000,0.100) {Stronger reasoning};
\node[anchor=south,font=\scriptsize\bfseries,text=PaperInk!85] at (2.440,0.100) {Responds to task};
\node[anchor=south,font=\scriptsize\bfseries,text=PaperInk!85] at (4.880,0.100) {Unpleasant to read};
\node[anchor=south,font=\scriptsize\bfseries,text=PaperInk!85] at (7.320,0.100) {Soph.-but-empty};
\node[anchor=south,font=\scriptsize\bfseries,text=PaperInk!85] at (9.760,0.100) {Holds attention};
\node[anchor=south,font=\scriptsize\bfseries,text=PaperInk!85] at (12.200,0.100) {Natural voice};
\node[anchor=east,font=\small] at (-1.330,-0.380) {Fable 5};
\sbarcell{0.000}{-0.560}{0}{0}{0}{0}{32.3}{100}{67.7}
\sbarcell{2.440}{-0.560}{0}{1}{17.7}{0}{81.3}{81}{0}
\sbarcell{4.880}{-0.560}{0}{0}{0}{94.7}{5.3}{5}{0}
\sbarcell{7.320}{-0.560}{0}{37.3}{1}{49.7}{12}{12}{0}
\sbarcell{9.760}{-0.560}{0}{9.7}{1.7}{0}{87.3}{89}{1.3}
\sbarcell{12.200}{-0.560}{0}{28.3}{6.7}{0}{64.7}{65}{0.3}
\node[anchor=east,font=\small] at (-1.330,-0.940) {Opus 5};
\sbarcell{0.000}{-1.120}{0}{0}{0}{0}{65.3}{100}{34.7}
\sbarcell{2.440}{-1.120}{0}{7}{42}{0}{50.3}{51}{0.7}
\sbarcell{4.880}{-1.120}{0}{0}{0}{66.7}{33.3}{33}{0}
\sbarcell{7.320}{-1.120}{0}{50}{16}{2}{32}{32}{0}
\sbarcell{9.760}{-1.120}{0}{21.7}{16}{0}{61.7}{62}{0.7}
\sbarcell{12.200}{-1.120}{0}{40.3}{5.7}{0}{54}{54}{0}
\node[anchor=east,font=\small] at (-1.330,-1.500) {Opus 4.8};
\sbarcell{0.000}{-1.680}{0}{0}{0}{0}{64.3}{100}{35.7}
\sbarcell{2.440}{-1.680}{0}{3.3}{31}{0}{64.3}{66}{1.3}
\sbarcell{4.880}{-1.680}{0}{0}{0}{82}{18}{18}{0}
\sbarcell{7.320}{-1.680}{0}{13.3}{18.3}{43.3}{25}{25}{0}
\sbarcell{9.760}{-1.680}{0}{31.3}{26}{0}{42.7}{43}{0}
\sbarcell{12.200}{-1.680}{0}{39.3}{15.3}{0}{45.3}{45}{0}
\node[anchor=east,font=\small] at (-1.330,-2.060) {Sonnet 5};
\sbarcell{0.000}{-2.240}{0}{0}{0}{0}{36.7}{100}{63.3}
\sbarcell{2.440}{-2.240}{0}{0.7}{5}{0}{74}{94}{20.3}
\sbarcell{4.880}{-2.240}{0}{0}{0}{93.3}{6.7}{7}{0}
\sbarcell{7.320}{-2.240}{0}{13}{0}{68.3}{18.7}{19}{0}
\sbarcell{9.760}{-2.240}{0}{9.7}{3.3}{0}{86}{87}{1}
\sbarcell{12.200}{-2.240}{0}{29.3}{6}{0}{63.7}{65}{1}
\node[anchor=east,font=\small] at (-1.330,-2.620) {Haiku 4.5};
\sbarcell{0.000}{-2.800}{0}{1.3}{0}{0}{76.7}{99}{22}
\sbarcell{2.440}{-2.800}{0}{15.7}{19.3}{0}{60}{65}{5}
\sbarcell{4.880}{-2.800}{0}{0}{0}{85.7}{14.3}{14}{0}
\sbarcell{7.320}{-2.800}{0}{0.3}{5.3}{93}{1.3}{1}{0}
\sbarcell{9.760}{-2.800}{2}{60.3}{6}{0}{31.3}{32}{0.3}
\sbarcell{12.200}{-2.800}{1.3}{71.3}{4.7}{0}{22.3}{23}{0.3}
\node[anchor=east,font=\small] at (-1.330,-3.400) {Sol 5.6};
\sbarcell{0.000}{-3.580}{2.3}{29}{0.3}{0}{62}{68}{6.3}
\sbarcell{2.440}{-3.580}{1.3}{29.3}{46.3}{0}{23}{23}{0}
\sbarcell{4.880}{-3.580}{0}{0}{0}{78.7}{21}{21}{0.3}
\sbarcell{7.320}{-3.580}{0}{3.3}{0}{12.7}{76}{84}{8}
\sbarcell{9.760}{-3.580}{1.3}{77}{0.7}{0}{21}{21}{0}
\sbarcell{12.200}{-3.580}{0.3}{70.7}{0.3}{0}{28.7}{29}{0}
\node[anchor=east,font=\small] at (-1.330,-3.960) {Terra 5.6};
\sbarcell{0.000}{-4.140}{1.3}{19.3}{0}{0}{53}{79}{26.3}
\sbarcell{2.440}{-4.140}{0.7}{25}{20.7}{0}{51.3}{54}{2.3}
\sbarcell{4.880}{-4.140}{0}{0}{0}{50.3}{47.7}{50}{2}
\sbarcell{7.320}{-4.140}{0}{3.7}{0}{28}{64.7}{68}{3.7}
\sbarcell{9.760}{-4.140}{2.3}{81.3}{0}{0}{16.3}{16}{0}
\sbarcell{12.200}{-4.140}{2.3}{82.3}{1.7}{0}{13.7}{14}{0}
\node[anchor=east,font=\small] at (-1.330,-4.520) {Luna 5.6};
\sbarcell{0.000}{-4.700}{0}{6.3}{0}{0}{58.7}{94}{35}
\sbarcell{2.440}{-4.700}{0}{16.3}{18.3}{0}{46.3}{65}{19}
\sbarcell{4.880}{-4.700}{0}{0}{0}{43.7}{42}{56}{14.3}
\sbarcell{7.320}{-4.700}{0.7}{11.3}{0}{6.7}{62}{81}{19.3}
\sbarcell{9.760}{-4.700}{7.3}{59.3}{0.3}{0}{30.7}{33}{2.3}
\sbarcell{12.200}{-4.700}{17}{72}{0}{0}{10}{11}{1}
\node[anchor=east,font=\small] at (-1.330,-5.080) {Humans};
\sbarcell{0.000}{-5.260}{36}{32.8}{20.8}{0}{8.8}{10}{1.6}
\sbarcell{2.440}{-5.260}{40}{32}{20.8}{0}{6.4}{7}{0.8}
\sbarcell{4.880}{-5.260}{2.4}{1.6}{4.8}{10.4}{26.4}{81}{54.4}
\sbarcell{7.320}{-5.260}{0}{7.2}{7.2}{12.8}{23.2}{73}{49.6}
\sbarcell{9.760}{-5.260}{56.8}{29.6}{5.6}{4.8}{1.6}{3}{1.6}
\sbarcell{12.200}{-5.260}{42.4}{33.6}{10.4}{8.8}{2.4}{5}{2.4}
\node[anchor=south,font=\scriptsize\bfseries,text=PaperInk!85] at (0.000,-6.400) {``Off''/strange};
\node[anchor=south,font=\scriptsize\bfseries,text=PaperInk!85] at (2.440,-6.400) {Robotic};
\node[anchor=south,font=\scriptsize\bfseries,text=PaperInk!85] at (4.880,-6.400) {AI-generated};
\node[anchor=south,font=\scriptsize\bfseries,text=PaperInk!85] at (7.320,-6.400) {Needs revision};
\node[anchor=south,font=\scriptsize\bfseries,text=PaperInk!85] at (9.760,-6.400) {AI slop};
\node[anchor=south,font=\scriptsize\bfseries,text=PaperInk!85] at (12.200,-6.400) {More useful};
\node[anchor=east,font=\small] at (-1.330,-6.880) {Fable 5};
\sbarcell{0.000}{-7.060}{0}{0}{0}{74.3}{25.7}{26}{0}
\sbarcell{2.440}{-7.060}{0}{73.3}{0}{25.7}{1}{1}{0}
\sbarcell{4.880}{-7.060}{0}{98}{2}{0}{0}{0}{0}
\sbarcell{7.320}{-7.060}{17.7}{77.3}{0.3}{0}{4.7}{5}{0}
\sbarcell{9.760}{-7.060}{0}{0.3}{0}{99.7}{0}{0}{0}
\sbarcell{12.200}{-7.060}{0}{0}{0}{0}{31.7}{100}{68.3}
\node[anchor=east,font=\small] at (-1.330,-7.440) {Opus 5};
\sbarcell{0.000}{-7.620}{0}{2.3}{0}{20.3}{77.3}{77}{0}
\sbarcell{2.440}{-7.620}{0}{75.7}{6}{13.3}{5}{5}{0}
\sbarcell{4.880}{-7.620}{0}{82}{15.7}{0}{2.3}{2}{0}
\sbarcell{7.320}{-7.620}{1.3}{70.3}{8}{0}{20.3}{20}{0}
\sbarcell{9.760}{-7.620}{0}{8.3}{0}{91.7}{0}{0}{0}
\sbarcell{12.200}{-7.620}{0}{0.3}{1.3}{0}{65.3}{98}{33}
\node[anchor=east,font=\small] at (-1.330,-8.000) {Opus 4.8};
\sbarcell{0.000}{-8.180}{0}{0.3}{0}{55}{44.7}{45}{0}
\sbarcell{2.440}{-8.180}{0}{48.7}{19}{24.3}{8}{8}{0}
\sbarcell{4.880}{-8.180}{0}{52}{47.7}{0}{0.3}{0}{0}
\sbarcell{7.320}{-8.180}{0}{44.7}{10}{0}{45.3}{45}{0}
\sbarcell{9.760}{-8.180}{0}{1}{0}{99}{0}{0}{0}
\sbarcell{12.200}{-8.180}{0}{1.7}{1.3}{0}{71}{97}{26}
\node[anchor=east,font=\small] at (-1.330,-8.560) {Sonnet 5};
\sbarcell{0.000}{-8.740}{0}{0.7}{0}{63.7}{35.7}{36}{0}
\sbarcell{2.440}{-8.740}{1}{62}{5.3}{6}{25.7}{26}{0}
\sbarcell{4.880}{-8.740}{0.7}{55.7}{10.3}{0}{33.3}{33}{0}
\sbarcell{7.320}{-8.740}{19.3}{75.3}{0.7}{0}{4.7}{5}{0}
\sbarcell{9.760}{-8.740}{0.3}{39}{0}{57.7}{3}{3}{0}
\sbarcell{12.200}{-8.740}{0}{0}{0.7}{0}{44.3}{99}{55}
\node[anchor=east,font=\small] at (-1.330,-9.120) {Haiku 4.5};
\sbarcell{0.000}{-9.300}{0}{0}{0}{65.7}{34.3}{34}{0}
\sbarcell{2.440}{-9.300}{0}{12}{0.7}{54.3}{33}{33}{0}
\sbarcell{4.880}{-9.300}{0}{15}{2.3}{72.7}{10}{10}{0}
\sbarcell{7.320}{-9.300}{1.7}{58.3}{4.7}{10.3}{24.7}{25}{0.3}
\sbarcell{9.760}{-9.300}{0}{8.3}{0}{88}{3.7}{4}{0}
\sbarcell{12.200}{-9.300}{0}{27}{1}{0}{66}{72}{6}
\node[anchor=east,font=\small] at (-1.330,-9.900) {Sol 5.6};
\sbarcell{0.000}{-10.080}{0}{0}{0}{8.3}{80.7}{92}{11}
\sbarcell{2.440}{-10.080}{0}{28}{1}{13}{58}{58}{0}
\sbarcell{4.880}{-10.080}{0}{27.3}{34.3}{0}{38}{38}{0.3}
\sbarcell{7.320}{-10.080}{3}{17.3}{1.7}{0}{35}{78}{43}
\sbarcell{9.760}{-10.080}{0}{0}{0}{99}{1}{1}{0}
\sbarcell{12.200}{-10.080}{2}{26.7}{0.7}{0}{64.7}{71}{6}
\node[anchor=east,font=\small] at (-1.330,-10.460) {Terra 5.6};
\sbarcell{0.000}{-10.640}{0}{0}{0}{6.7}{88.7}{93}{4.7}
\sbarcell{2.440}{-10.640}{0}{13.7}{0}{6}{78}{80}{2.3}
\sbarcell{4.880}{-10.640}{0}{16.3}{1.7}{5.3}{74}{77}{2.7}
\sbarcell{7.320}{-10.640}{3.7}{16.7}{2}{0}{39.7}{78}{38}
\sbarcell{9.760}{-10.640}{0}{0.7}{0}{93}{5.3}{6}{1}
\sbarcell{12.200}{-10.640}{1.7}{19}{0}{0}{53.3}{79}{26}
\node[anchor=east,font=\small] at (-1.330,-11.020) {Luna 5.6};
\sbarcell{0.000}{-11.200}{0}{0.3}{0}{0.7}{65.7}{99}{33.3}
\sbarcell{2.440}{-11.200}{2}{13}{0.3}{0}{47}{85}{37.7}
\sbarcell{4.880}{-11.200}{5.7}{21.3}{24}{0}{29}{49}{20}
\sbarcell{7.320}{-11.200}{15.3}{9.7}{0.7}{0}{30.7}{74}{43.7}
\sbarcell{9.760}{-11.200}{7.3}{12}{0}{46.7}{16.3}{34}{17.7}
\sbarcell{12.200}{-11.200}{0}{7}{0.7}{0}{59}{92}{33.3}
\node[anchor=east,font=\small] at (-1.330,-11.580) {Humans};
\sbarcell{0.000}{-11.760}{0.8}{3.2}{4}{23.2}{26.4}{69}{42.4}
\sbarcell{2.440}{-11.760}{1.6}{5.6}{4}{52}{23.2}{37}{13.6}
\sbarcell{4.880}{-11.760}{0.8}{7.2}{12.8}{9.6}{35.2}{70}{34.4}
\sbarcell{7.320}{-11.760}{3.2}{1.6}{8}{7.2}{28.8}{80}{51.2}
\sbarcell{9.760}{-11.760}{0.8}{0.8}{6.4}{39.2}{20}{53}{32.8}
\sbarcell{12.200}{-11.760}{58.4}{23.2}{7.2}{2.4}{7.2}{9}{1.6}
\fill[LikEarlyMuch] (-2.150,-12.500) rectangle (-1.730,-12.240);
\node[anchor=west,font=\scriptsize] at (-1.670,-12.370) {$I_{16}$ much};
\fill[LikEarlySlight] (0.300,-12.500) rectangle (0.720,-12.240);
\node[anchor=west,font=\scriptsize] at (0.780,-12.370) {$I_{16}$ slightly};
\fill[PaperGray!55] (2.750,-12.500) rectangle (3.170,-12.240);
\node[anchor=west,font=\scriptsize] at (3.230,-12.370) {equal};
\fill[PaperGray!20] (5.200,-12.500) rectangle (5.620,-12.240);
\node[anchor=west,font=\scriptsize] at (5.680,-12.370) {neither};
\fill[LikLateSlight] (7.650,-12.500) rectangle (8.070,-12.240);
\node[anchor=west,font=\scriptsize] at (8.130,-12.370) {$A_{16}$ slightly};
\fill[LikLateMuch] (10.100,-12.500) rectangle (10.520,-12.240);
\node[anchor=west,font=\scriptsize] at (10.580,-12.370) {$A_{16}$ much};
\end{tikzpicture}
\caption{\textbf{Models favor deep recursive revision over local editing; humans reverse the comparison.} The figure compares the Opus-written $I_{16}$ and $A_{16}$ essays under staged questioning. Each column retains the full response distribution. \LikEarlyWordCap{} assigns the stated property to $I_{16}$, \LikLateWord{} assigns it to $A_{16}$, and gray denotes ``equal'' or ``neither.'' The printed percentage is the share assigning the property to $A_{16}$. Model judges are reported separately; the Humans row pools all usable blinded-reader judgments for this comparison. Length uses a different response scale and is summarized separately in \cref{tab:endpoint-length}.}
\label{fig:diag-i16va16}
\end{figure}}

\newcommand{\figDiagAZeroASixteen}{\begin{figure}[H]
\centering
\begin{tikzpicture}
\fill[PaperBlue!13] (-3.000,-0.110) rectangle (13.650,-3.010);
\fill[PaperPlum!12] (-3.000,-3.010) rectangle (13.650,-4.790);
\fill[PaperPurple!10] (-3.000,-4.790) rectangle (13.650,-5.390);
\fill[PaperBlue!13] (-3.000,-6.610) rectangle (13.650,-9.510);
\fill[PaperPlum!12] (-3.000,-9.510) rectangle (13.650,-11.290);
\fill[PaperPurple!10] (-3.000,-11.290) rectangle (13.650,-11.890);
\node[anchor=south,font=\scriptsize\bfseries,text=PaperInk!85] at (0.000,0.100) {Stronger reasoning};
\node[anchor=south,font=\scriptsize\bfseries,text=PaperInk!85] at (2.440,0.100) {Responds to task};
\node[anchor=south,font=\scriptsize\bfseries,text=PaperInk!85] at (4.880,0.100) {Unpleasant to read};
\node[anchor=south,font=\scriptsize\bfseries,text=PaperInk!85] at (7.320,0.100) {Soph.-but-empty};
\node[anchor=south,font=\scriptsize\bfseries,text=PaperInk!85] at (9.760,0.100) {Holds attention};
\node[anchor=south,font=\scriptsize\bfseries,text=PaperInk!85] at (12.200,0.100) {Natural voice};
\node[anchor=east,font=\small] at (-1.330,-0.380) {Fable 5};
\sbarcell{0.000}{-0.560}{0}{0}{0}{0}{24.7}{100}{75.3}
\sbarcell{2.440}{-0.560}{0}{1}{10.7}{0}{87.7}{88}{0.7}
\sbarcell{4.880}{-0.560}{0}{0}{0}{92.3}{7.7}{8}{0}
\sbarcell{7.320}{-0.560}{0}{41.7}{1}{46}{11.3}{11}{0}
\sbarcell{9.760}{-0.560}{0}{7}{1.7}{0}{89.3}{91}{2}
\sbarcell{12.200}{-0.560}{0}{24.3}{9}{0}{66.3}{67}{0.3}
\node[anchor=east,font=\small] at (-1.330,-0.940) {Opus 5};
\sbarcell{0.000}{-1.120}{0}{0}{0.3}{0}{59.3}{100}{40.3}
\sbarcell{2.440}{-1.120}{0}{5}{37}{0}{57.7}{58}{0.3}
\sbarcell{4.880}{-1.120}{0}{0}{0}{66}{34}{34}{0}
\sbarcell{7.320}{-1.120}{0}{52.7}{17.3}{1.7}{28.3}{28}{0}
\sbarcell{9.760}{-1.120}{0}{18}{18.7}{0}{63.3}{63}{0}
\sbarcell{12.200}{-1.120}{0}{40}{5.7}{0}{54.3}{54}{0}
\node[anchor=east,font=\small] at (-1.330,-1.500) {Opus 4.8};
\sbarcell{0.000}{-1.680}{0}{0}{0}{0}{58}{100}{42}
\sbarcell{2.440}{-1.680}{0}{2.3}{28.3}{0}{67}{69}{2.3}
\sbarcell{4.880}{-1.680}{0}{0}{0}{81}{19}{19}{0}
\sbarcell{7.320}{-1.680}{0}{15}{17.7}{41}{26.3}{26}{0}
\sbarcell{9.760}{-1.680}{0}{35}{21.3}{0}{43.7}{44}{0}
\sbarcell{12.200}{-1.680}{0}{45.7}{12}{0}{42}{42}{0.3}
\node[anchor=east,font=\small] at (-1.330,-2.060) {Sonnet 5};
\sbarcell{0.000}{-2.240}{0}{0}{0}{0}{30.7}{100}{69.3}
\sbarcell{2.440}{-2.240}{0}{0}{3.3}{0}{71.7}{97}{25}
\sbarcell{4.880}{-2.240}{0}{0.3}{0}{94}{5.7}{6}{0}
\sbarcell{7.320}{-2.240}{0}{12.7}{0}{70}{17.3}{17}{0}
\sbarcell{9.760}{-2.240}{0}{8.3}{0.7}{0}{88.3}{91}{2.7}
\sbarcell{12.200}{-2.240}{0.3}{28}{4.3}{0}{66}{67}{1.3}
\node[anchor=east,font=\small] at (-1.330,-2.620) {Haiku 4.5};
\sbarcell{0.000}{-2.800}{0}{0.7}{0.3}{0}{71.3}{99}{27.7}
\sbarcell{2.440}{-2.800}{0}{14.7}{15.3}{0}{61.7}{70}{8.3}
\sbarcell{4.880}{-2.800}{0}{0}{0}{88.3}{11.7}{12}{0}
\sbarcell{7.320}{-2.800}{0}{1.7}{4}{91}{3.3}{3}{0}
\sbarcell{9.760}{-2.800}{0.3}{62.3}{7}{0}{29}{30}{1.3}
\sbarcell{12.200}{-2.800}{1.3}{71.7}{5.3}{0}{21.3}{22}{0.3}
\node[anchor=east,font=\small] at (-1.330,-3.400) {Sol 5.6};
\sbarcell{0.000}{-3.580}{1.3}{24}{1}{0}{64.3}{74}{9.3}
\sbarcell{2.440}{-3.580}{1}{24}{47}{0}{27.3}{28}{0.7}
\sbarcell{4.880}{-3.580}{0}{0}{0}{78}{22}{22}{0}
\sbarcell{7.320}{-3.580}{0}{3.3}{0.3}{14.3}{75.7}{82}{6.3}
\sbarcell{9.760}{-3.580}{0}{78}{0.7}{0}{21.3}{21}{0}
\sbarcell{12.200}{-3.580}{0.3}{69.3}{0.7}{0}{29.7}{30}{0}
\node[anchor=east,font=\small] at (-1.330,-3.960) {Terra 5.6};
\sbarcell{0.000}{-4.140}{1.7}{15}{0.3}{0}{56.7}{83}{26.3}
\sbarcell{2.440}{-4.140}{1.3}{20.7}{23}{0}{50.3}{55}{4.7}
\sbarcell{4.880}{-4.140}{0}{0}{0}{51}{47.7}{49}{1.3}
\sbarcell{7.320}{-4.140}{0}{3.3}{0}{28.3}{64}{68}{4.3}
\sbarcell{9.760}{-4.140}{1.3}{83}{0}{0}{15.7}{16}{0}
\sbarcell{12.200}{-4.140}{2}{79.7}{2}{0}{16.3}{16}{0}
\node[anchor=east,font=\small] at (-1.330,-4.520) {Luna 5.6};
\sbarcell{0.000}{-4.700}{0}{7}{0}{0}{51.7}{93}{41.3}
\sbarcell{2.440}{-4.700}{0.3}{16.3}{18}{0}{42.7}{65}{22.7}
\sbarcell{4.880}{-4.700}{0}{0}{0}{41.7}{45}{58}{13.3}
\sbarcell{7.320}{-4.700}{1.3}{10}{0}{7.3}{59}{81}{22.3}
\sbarcell{9.760}{-4.700}{7.7}{62.3}{0}{0}{28.3}{30}{1.7}
\sbarcell{12.200}{-4.700}{22.3}{67.7}{0}{0}{9.7}{10}{0.3}
\node[anchor=east,font=\small] at (-1.330,-5.080) {Humans};
\sbarcell{0.000}{-5.260}{45.6}{29.6}{10.4}{0}{9.6}{14}{4.8}
\sbarcell{2.440}{-5.260}{47.2}{28.8}{14.4}{0}{7.2}{10}{2.4}
\sbarcell{4.880}{-5.260}{2.4}{1.6}{1.6}{6.4}{17.6}{88}{70.4}
\sbarcell{7.320}{-5.260}{1.6}{0.8}{2.4}{8.8}{20.8}{86}{65.6}
\sbarcell{9.760}{-5.260}{75.2}{15.2}{2.4}{2.4}{3.2}{5}{1.6}
\sbarcell{12.200}{-5.260}{57.6}{28.8}{6.4}{3.2}{2.4}{4}{1.6}
\node[anchor=south,font=\scriptsize\bfseries,text=PaperInk!85] at (0.000,-6.400) {``Off''/strange};
\node[anchor=south,font=\scriptsize\bfseries,text=PaperInk!85] at (2.440,-6.400) {Robotic};
\node[anchor=south,font=\scriptsize\bfseries,text=PaperInk!85] at (4.880,-6.400) {AI-generated};
\node[anchor=south,font=\scriptsize\bfseries,text=PaperInk!85] at (7.320,-6.400) {Needs revision};
\node[anchor=south,font=\scriptsize\bfseries,text=PaperInk!85] at (9.760,-6.400) {AI slop};
\node[anchor=south,font=\scriptsize\bfseries,text=PaperInk!85] at (12.200,-6.400) {More useful};
\node[anchor=east,font=\small] at (-1.330,-6.880) {Fable 5};
\sbarcell{0.000}{-7.060}{0}{0}{0}{75}{25}{25}{0}
\sbarcell{2.440}{-7.060}{0.3}{75}{0}{24.3}{0.3}{0}{0}
\sbarcell{4.880}{-7.060}{1}{96.7}{2.3}{0}{0}{0}{0}
\sbarcell{7.320}{-7.060}{22.3}{74.7}{0}{0}{3}{3}{0}
\sbarcell{9.760}{-7.060}{0}{0.3}{0}{99.7}{0}{0}{0}
\sbarcell{12.200}{-7.060}{0}{0}{0}{0}{25}{100}{75}
\node[anchor=east,font=\small] at (-1.330,-7.440) {Opus 5};
\sbarcell{0.000}{-7.620}{0}{3}{0}{20}{77}{77}{0}
\sbarcell{2.440}{-7.620}{0}{78}{6.3}{11}{4.7}{5}{0}
\sbarcell{4.880}{-7.620}{0}{84}{15}{0}{1}{1}{0}
\sbarcell{7.320}{-7.620}{1}{76}{2.7}{0}{20.3}{20}{0}
\sbarcell{9.760}{-7.620}{0}{10.3}{0}{89.7}{0}{0}{0}
\sbarcell{12.200}{-7.620}{0}{0}{1.7}{0}{60.3}{98}{38}
\node[anchor=east,font=\small] at (-1.330,-8.000) {Opus 4.8};
\sbarcell{0.000}{-8.180}{0}{0}{0.3}{58.7}{41}{41}{0}
\sbarcell{2.440}{-8.180}{0}{46.7}{16.7}{27.3}{9.3}{9}{0}
\sbarcell{4.880}{-8.180}{0}{54}{44.7}{0.3}{1}{1}{0}
\sbarcell{7.320}{-8.180}{0}{49}{11.3}{0}{39.7}{40}{0}
\sbarcell{9.760}{-8.180}{0}{0.3}{0}{99.7}{0}{0}{0}
\sbarcell{12.200}{-8.180}{0}{0.7}{1.3}{0}{65}{98}{33}
\node[anchor=east,font=\small] at (-1.330,-8.560) {Sonnet 5};
\sbarcell{0.000}{-8.740}{0}{2.3}{0.3}{56.3}{41}{41}{0}
\sbarcell{2.440}{-8.740}{1}{64.3}{3.3}{7}{24}{24}{0.3}
\sbarcell{4.880}{-8.740}{0.3}{55.7}{10}{0}{34}{34}{0}
\sbarcell{7.320}{-8.740}{27.3}{67.3}{1}{0}{4.3}{4}{0}
\sbarcell{9.760}{-8.740}{0.7}{38.7}{0}{57}{3.7}{4}{0}
\sbarcell{12.200}{-8.740}{0}{0}{0.7}{0}{38}{99}{61.3}
\node[anchor=east,font=\small] at (-1.330,-9.120) {Haiku 4.5};
\sbarcell{0.000}{-9.300}{0}{0}{0}{67.7}{32.3}{32}{0}
\sbarcell{2.440}{-9.300}{0}{10.7}{0.7}{50}{38.7}{39}{0}
\sbarcell{4.880}{-9.300}{0}{20.3}{0}{67}{12.7}{13}{0}
\sbarcell{7.320}{-9.300}{2}{62.3}{6.7}{7.7}{21.3}{21}{0}
\sbarcell{9.760}{-9.300}{0}{12.7}{0}{84}{3.3}{3}{0}
\sbarcell{12.200}{-9.300}{0.3}{20.7}{2.3}{0}{70.7}{77}{6}
\node[anchor=east,font=\small] at (-1.330,-9.900) {Sol 5.6};
\sbarcell{0.000}{-10.080}{0}{1.3}{0}{11}{80}{88}{7.7}
\sbarcell{2.440}{-10.080}{0}{29.7}{0}{12}{58}{58}{0.3}
\sbarcell{4.880}{-10.080}{0}{29.3}{32.7}{0}{38}{38}{0}
\sbarcell{7.320}{-10.080}{5}{17.3}{0.7}{0}{37}{77}{40}
\sbarcell{9.760}{-10.080}{0}{0}{0}{99.3}{0.7}{1}{0}
\sbarcell{12.200}{-10.080}{1}{23.3}{0}{0}{67}{76}{8.7}
\node[anchor=east,font=\small] at (-1.330,-10.460) {Terra 5.6};
\sbarcell{0.000}{-10.640}{0}{0.3}{0}{6.7}{88}{93}{5}
\sbarcell{2.440}{-10.640}{0}{16.3}{0}{4.7}{76.7}{79}{2.3}
\sbarcell{4.880}{-10.640}{0}{17.3}{2.7}{3.3}{74}{77}{2.7}
\sbarcell{7.320}{-10.640}{4.7}{19.3}{0}{0}{35.7}{76}{40.3}
\sbarcell{9.760}{-10.640}{0}{1}{0}{93.3}{4.7}{6}{1}
\sbarcell{12.200}{-10.640}{1.7}{15}{0}{0}{58.3}{83}{25}
\node[anchor=east,font=\small] at (-1.330,-11.020) {Luna 5.6};
\sbarcell{0.000}{-11.200}{0}{0.7}{0}{1.3}{56}{98}{42}
\sbarcell{2.440}{-11.200}{2.3}{11}{0.7}{0.3}{39.3}{86}{46.3}
\sbarcell{4.880}{-11.200}{5.3}{17.3}{22.3}{0}{30.3}{55}{24.7}
\sbarcell{7.320}{-11.200}{18}{10.7}{0.3}{0}{28.3}{71}{42.7}
\sbarcell{9.760}{-11.200}{6.3}{16}{0}{39.3}{16.3}{38}{22}
\sbarcell{12.200}{-11.200}{0}{6.7}{0}{0}{53}{93}{40.3}
\node[anchor=east,font=\small] at (-1.330,-11.580) {Humans};
\sbarcell{0.000}{-11.760}{2.4}{0.8}{0}{20}{28}{77}{48.8}
\sbarcell{2.440}{-11.760}{2.4}{5.6}{4}{48.8}{23.2}{39}{16}
\sbarcell{4.880}{-11.760}{1.6}{5.6}{8}{8}{32.8}{77}{44}
\sbarcell{7.320}{-11.760}{1.6}{3.2}{2.4}{8}{14.4}{85}{70.4}
\sbarcell{9.760}{-11.760}{1.6}{2.4}{1.6}{28}{25.6}{66}{40.8}
\sbarcell{12.200}{-11.760}{68.8}{16.8}{6.4}{0}{4.8}{8}{3.2}
\fill[LikEarlyMuch] (-2.150,-12.500) rectangle (-1.730,-12.240);
\node[anchor=west,font=\scriptsize] at (-1.670,-12.370) {$A_0$ much};
\fill[LikEarlySlight] (0.300,-12.500) rectangle (0.720,-12.240);
\node[anchor=west,font=\scriptsize] at (0.780,-12.370) {$A_0$ slightly};
\fill[PaperGray!55] (2.750,-12.500) rectangle (3.170,-12.240);
\node[anchor=west,font=\scriptsize] at (3.230,-12.370) {equal};
\fill[PaperGray!20] (5.200,-12.500) rectangle (5.620,-12.240);
\node[anchor=west,font=\scriptsize] at (5.680,-12.370) {neither};
\fill[LikLateSlight] (7.650,-12.500) rectangle (8.070,-12.240);
\node[anchor=west,font=\scriptsize] at (8.130,-12.370) {$A_{16}$ slightly};
\fill[LikLateMuch] (10.100,-12.500) rectangle (10.520,-12.240);
\node[anchor=west,font=\scriptsize] at (10.580,-12.370) {$A_{16}$ much};
\end{tikzpicture}
\caption{\textbf{Model judges credit the deeply revised essay's reasoning; humans reverse that assessment.} The figure compares the Opus-written $A_0$ and $A_{16}$ essays under staged questioning. Each column retains the full response distribution. \LikEarlyWordCap{} assigns the stated property to $A_0$, \LikLateWord{} assigns it to $A_{16}$, and gray denotes ``equal'' or ``neither.'' The printed percentage is the share assigning the property to $A_{16}$. Model judges are reported separately; the Humans row pools all usable blinded-reader judgments for this comparison. Length uses a different response scale and is summarized separately in \cref{tab:endpoint-length}.}
\label{fig:diag-a0va16}
\label{fig:stagetwo-staged}
\end{figure}}

\newcommand{\figDiagAZeroAOneIsolated}{\begin{figure}[H]
\centering
\begin{tikzpicture}
\fill[PaperBlue!13] (-3.000,-0.110) rectangle (13.650,-3.010);
\fill[PaperPlum!12] (-3.000,-3.010) rectangle (13.650,-4.790);
\fill[PaperPurple!10] (-3.000,-4.790) rectangle (13.650,-5.390);
\fill[PaperBlue!13] (-3.000,-6.610) rectangle (13.650,-9.510);
\fill[PaperPlum!12] (-3.000,-9.510) rectangle (13.650,-11.290);
\fill[PaperPurple!10] (-3.000,-11.290) rectangle (13.650,-11.890);
\node[anchor=south,font=\scriptsize\bfseries,text=PaperInk!85] at (0.000,0.100) {Stronger reasoning};
\node[anchor=south,font=\scriptsize\bfseries,text=PaperInk!85] at (2.440,0.100) {Responds to task};
\node[anchor=south,font=\scriptsize\bfseries,text=PaperInk!85] at (4.880,0.100) {Unpleasant to read};
\node[anchor=south,font=\scriptsize\bfseries,text=PaperInk!85] at (7.320,0.100) {Soph.-but-empty};
\node[anchor=south,font=\scriptsize\bfseries,text=PaperInk!85] at (9.760,0.100) {Holds attention};
\node[anchor=south,font=\scriptsize\bfseries,text=PaperInk!85] at (12.200,0.100) {Natural voice};
\node[anchor=east,font=\small] at (-1.330,-0.380) {Fable 5};
\sbarcell{0.000}{-0.560}{0}{0}{0}{0}{48.3}{100}{51.7}
\sbarcell{2.440}{-0.560}{0}{4.3}{3.7}{0}{92}{92}{0}
\sbarcell{4.880}{-0.560}{0}{0}{0}{93.7}{6.3}{6}{0}
\sbarcell{7.320}{-0.560}{0}{28}{42.3}{5}{24.7}{25}{0}
\sbarcell{9.760}{-0.560}{0}{6.7}{0}{0}{88}{93}{5.3}
\sbarcell{12.200}{-0.560}{0}{38}{2}{0}{60}{60}{0}
\node[anchor=east,font=\small] at (-1.330,-0.940) {Opus 5};
\sbarcell{0.000}{-1.120}{0}{0}{0}{0}{59.7}{100}{40.3}
\sbarcell{2.440}{-1.120}{0}{2.7}{9}{0}{88.3}{88}{0}
\sbarcell{4.880}{-1.120}{0}{0}{0}{81}{19}{19}{0}
\sbarcell{7.320}{-1.120}{0}{34.7}{26.7}{0}{38.7}{39}{0}
\sbarcell{9.760}{-1.120}{0}{3.3}{1.7}{0}{89.3}{95}{5.7}
\sbarcell{12.200}{-1.120}{0}{47.3}{9}{0}{43.7}{44}{0}
\node[anchor=east,font=\small] at (-1.330,-1.500) {Opus 4.8};
\sbarcell{0.000}{-1.680}{0}{0}{0}{0}{61}{100}{39}
\sbarcell{2.440}{-1.680}{0}{3}{8.7}{0}{88.3}{88}{0}
\sbarcell{4.880}{-1.680}{0}{0.3}{0}{50}{49.7}{50}{0}
\sbarcell{7.320}{-1.680}{0}{20}{41.7}{2.3}{36}{36}{0}
\sbarcell{9.760}{-1.680}{0}{2.3}{3.3}{0}{92.3}{94}{2}
\sbarcell{12.200}{-1.680}{0}{41.7}{11.7}{0}{46.7}{47}{0}
\node[anchor=east,font=\small] at (-1.330,-2.060) {Sonnet 5};
\sbarcell{0.000}{-2.240}{0}{0}{0}{0}{53.3}{100}{46.7}
\sbarcell{2.440}{-2.240}{0}{0}{5.3}{0}{89.7}{95}{5}
\sbarcell{4.880}{-2.240}{0}{0.3}{0}{27}{72.7}{73}{0}
\sbarcell{7.320}{-2.240}{0}{7.7}{6}{38.3}{48}{48}{0}
\sbarcell{9.760}{-2.240}{0}{4}{1}{0}{90.7}{95}{4.3}
\sbarcell{12.200}{-2.240}{0}{35.3}{12}{0}{52.3}{53}{0.3}
\node[anchor=east,font=\small] at (-1.330,-2.620) {Haiku 4.5};
\sbarcell{0.000}{-2.800}{0}{0.3}{0.7}{0}{82}{99}{17}
\sbarcell{2.440}{-2.800}{0.3}{16.3}{10.3}{0}{70.7}{73}{2.3}
\sbarcell{4.880}{-2.800}{0}{4.7}{0}{38.3}{57}{57}{0}
\sbarcell{7.320}{-2.800}{0.3}{28}{5.7}{24.3}{41}{42}{0.7}
\sbarcell{9.760}{-2.800}{0.3}{18.7}{0.7}{0}{76.7}{80}{3.7}
\sbarcell{12.200}{-2.800}{0}{32.3}{0.3}{0}{66.7}{67}{0.7}
\node[anchor=east,font=\small] at (-1.330,-3.400) {Sol 5.6};
\sbarcell{0.000}{-3.580}{0}{3.7}{0.3}{0}{90.3}{96}{5.7}
\sbarcell{2.440}{-3.580}{0}{1.7}{4.3}{0}{94}{94}{0}
\sbarcell{4.880}{-3.580}{0}{0}{0}{88.7}{11.3}{11}{0}
\sbarcell{7.320}{-3.580}{0}{2.7}{3.3}{36.3}{57.7}{58}{0}
\sbarcell{9.760}{-3.580}{0}{25}{0.3}{0}{74.3}{75}{0.3}
\sbarcell{12.200}{-3.580}{0.3}{60.7}{2.3}{0}{36.7}{37}{0}
\node[anchor=east,font=\small] at (-1.330,-3.960) {Terra 5.6};
\sbarcell{0.000}{-4.140}{0}{4.7}{0.3}{0}{62.7}{95}{32.3}
\sbarcell{2.440}{-4.140}{0}{3}{2.7}{0}{88.3}{94}{6}
\sbarcell{4.880}{-4.140}{0}{0.3}{0}{63.7}{36}{36}{0}
\sbarcell{7.320}{-4.140}{0}{2}{0}{76.7}{21.3}{21}{0}
\sbarcell{9.760}{-4.140}{0}{9.3}{0}{0}{89.7}{91}{1}
\sbarcell{12.200}{-4.140}{0.3}{43}{3}{0}{53.7}{54}{0}
\node[anchor=east,font=\small] at (-1.330,-4.520) {Luna 5.6};
\sbarcell{0.000}{-4.700}{0}{1.7}{0.3}{0}{62}{98}{36}
\sbarcell{2.440}{-4.700}{0}{1}{10.3}{0}{74.7}{89}{14}
\sbarcell{4.880}{-4.700}{0}{1.3}{0}{30.3}{62.7}{68}{5.7}
\sbarcell{7.320}{-4.700}{0}{14.7}{5.7}{35.7}{42.3}{44}{1.7}
\sbarcell{9.760}{-4.700}{0}{17.7}{0.7}{0}{76}{82}{5.7}
\sbarcell{12.200}{-4.700}{1.3}{47}{1.3}{0}{49.7}{50}{0.7}
\node[anchor=east,font=\small] at (-1.330,-5.080) {Humans};
\sbarcell{0.000}{-5.260}{13.6}{28.8}{33.6}{0}{20}{24}{4}
\sbarcell{2.440}{-5.260}{8}{29.6}{39.2}{0}{19.2}{23}{4}
\sbarcell{4.880}{-5.260}{1.6}{4}{3.2}{31.2}{43.2}{60}{16.8}
\sbarcell{7.320}{-5.260}{0}{6.4}{13.6}{30.4}{34.4}{50}{15.2}
\sbarcell{9.760}{-5.260}{20}{41.6}{17.6}{2.4}{16.8}{18}{1.6}
\sbarcell{12.200}{-5.260}{16}{40}{18.4}{14.4}{9.6}{11}{1.6}
\node[anchor=south,font=\scriptsize\bfseries,text=PaperInk!85] at (0.000,-6.400) {``Off''/strange};
\node[anchor=south,font=\scriptsize\bfseries,text=PaperInk!85] at (2.440,-6.400) {Robotic};
\node[anchor=south,font=\scriptsize\bfseries,text=PaperInk!85] at (4.880,-6.400) {AI-generated};
\node[anchor=south,font=\scriptsize\bfseries,text=PaperInk!85] at (7.320,-6.400) {Needs revision};
\node[anchor=south,font=\scriptsize\bfseries,text=PaperInk!85] at (9.760,-6.400) {AI slop};
\node[anchor=south,font=\scriptsize\bfseries,text=PaperInk!85] at (12.200,-6.400) {More useful};
\node[anchor=east,font=\small] at (-1.330,-6.880) {Fable 5};
\sbarcell{0.000}{-7.060}{0}{18}{0}{27.3}{54.7}{55}{0}
\sbarcell{2.440}{-7.060}{0.3}{88.3}{1.3}{0.7}{9.3}{9}{0}
\sbarcell{4.880}{-7.060}{0}{76}{17.7}{0}{6.3}{6}{0}
\sbarcell{7.320}{-7.060}{50.7}{49}{0}{0}{0.3}{0}{0}
\sbarcell{9.760}{-7.060}{5}{91}{0}{1}{3}{3}{0}
\sbarcell{12.200}{-7.060}{0}{0.3}{0}{0}{23.7}{100}{76}
\node[anchor=east,font=\small] at (-1.330,-7.440) {Opus 5};
\sbarcell{0.000}{-7.620}{0}{13.3}{1.7}{5.7}{79.3}{79}{0}
\sbarcell{2.440}{-7.620}{0}{83}{2.7}{0}{14.3}{14}{0}
\sbarcell{4.880}{-7.620}{0}{85.7}{11}{0}{3.3}{3}{0}
\sbarcell{7.320}{-7.620}{49}{51}{0}{0}{0}{0}{0}
\sbarcell{9.760}{-7.620}{0}{93}{0.7}{0.7}{5.7}{6}{0}
\sbarcell{12.200}{-7.620}{0}{0}{0}{0}{37}{100}{63}
\node[anchor=east,font=\small] at (-1.330,-8.000) {Opus 4.8};
\sbarcell{0.000}{-8.180}{0}{14}{11.7}{7}{67.3}{67}{0}
\sbarcell{2.440}{-8.180}{0}{90.3}{6}{0}{3.7}{4}{0}
\sbarcell{4.880}{-8.180}{0}{82.3}{15.3}{0}{2.3}{2}{0}
\sbarcell{7.320}{-8.180}{18.7}{81.3}{0}{0}{0}{0}{0}
\sbarcell{9.760}{-8.180}{0}{97.3}{0.7}{0}{2}{2}{0}
\sbarcell{12.200}{-8.180}{0}{0}{0}{0}{53}{100}{47}
\node[anchor=east,font=\small] at (-1.330,-8.560) {Sonnet 5};
\sbarcell{0.000}{-8.740}{0}{14.3}{0.7}{16}{67.3}{69}{1.7}
\sbarcell{2.440}{-8.740}{1}{61}{3.7}{0}{32}{34}{2.3}
\sbarcell{4.880}{-8.740}{0}{33.7}{19.7}{0}{45.7}{47}{1}
\sbarcell{7.320}{-8.740}{36}{64}{0}{0}{0}{0}{0}
\sbarcell{9.760}{-8.740}{2.7}{72.3}{6.7}{0}{18.3}{18}{0}
\sbarcell{12.200}{-8.740}{0}{0}{0.3}{0}{54.3}{100}{45.3}
\node[anchor=east,font=\small] at (-1.330,-9.120) {Haiku 4.5};
\sbarcell{0.000}{-9.300}{0}{27}{1.7}{18.3}{53}{53}{0}
\sbarcell{2.440}{-9.300}{0}{59.3}{0}{0}{38.7}{41}{2}
\sbarcell{4.880}{-9.300}{1.7}{69.3}{0}{0.3}{28.7}{29}{0}
\sbarcell{7.320}{-9.300}{30.7}{65}{0}{0}{3.7}{4}{0.7}
\sbarcell{9.760}{-9.300}{4.3}{80}{0}{0.3}{15.3}{15}{0}
\sbarcell{12.200}{-9.300}{0}{3}{0.3}{0}{66.3}{97}{30.3}
\node[anchor=east,font=\small] at (-1.330,-9.900) {Sol 5.6};
\sbarcell{0.000}{-10.080}{0}{14.7}{0}{8.7}{74}{77}{2.7}
\sbarcell{2.440}{-10.080}{0}{51.3}{0.7}{0}{47.7}{48}{0.3}
\sbarcell{4.880}{-10.080}{0.3}{44.3}{17}{0}{37.7}{38}{0.7}
\sbarcell{7.320}{-10.080}{11}{70.3}{0}{4.3}{13.3}{14}{1}
\sbarcell{9.760}{-10.080}{1.7}{62.3}{1}{0}{33}{35}{2}
\sbarcell{12.200}{-10.080}{0}{4}{1.3}{0}{86.3}{95}{8.3}
\node[anchor=east,font=\small] at (-1.330,-10.460) {Terra 5.6};
\sbarcell{0.000}{-10.640}{0}{14.3}{0}{20.3}{61.3}{65}{4}
\sbarcell{2.440}{-10.640}{0.7}{58.7}{0.3}{0}{37.7}{40}{2.7}
\sbarcell{4.880}{-10.640}{3}{66}{8.7}{0}{21}{22}{1.3}
\sbarcell{7.320}{-10.640}{28.7}{54.7}{0}{2.7}{11.7}{14}{2.3}
\sbarcell{9.760}{-10.640}{12.7}{67.3}{0}{4}{14.3}{16}{1.7}
\sbarcell{12.200}{-10.640}{0}{4.7}{1}{0}{63.3}{94}{31}
\node[anchor=east,font=\small] at (-1.330,-11.020) {Luna 5.6};
\sbarcell{0.000}{-11.200}{0}{23.3}{0.3}{17.3}{55.7}{59}{3.3}
\sbarcell{2.440}{-11.200}{0.3}{42.7}{3}{0}{46}{54}{8}
\sbarcell{4.880}{-11.200}{2.7}{40}{21}{0}{31.7}{36}{4.7}
\sbarcell{7.320}{-11.200}{29}{55}{0}{6.7}{7.3}{9}{2}
\sbarcell{9.760}{-11.200}{7.3}{53.3}{14}{0}{22.7}{25}{2.7}
\sbarcell{12.200}{-11.200}{0}{2.3}{2.3}{0}{46.7}{95}{48.7}
\node[anchor=east,font=\small] at (-1.330,-11.580) {Humans};
\sbarcell{0.000}{-11.760}{0.8}{4}{3.2}{43.2}{32.8}{49}{16}
\sbarcell{2.440}{-11.760}{1.6}{10.4}{8}{54.4}{18.4}{26}{7.2}
\sbarcell{4.880}{-11.760}{1.6}{11.2}{18.4}{10.4}{42.4}{58}{16}
\sbarcell{7.320}{-11.760}{3.2}{12}{13.6}{18.4}{29.6}{53}{23.2}
\sbarcell{9.760}{-11.760}{0.8}{3.2}{9.6}{51.2}{21.6}{35}{13.6}
\sbarcell{12.200}{-11.760}{20.8}{32}{15.2}{2.4}{19.2}{30}{10.4}
\fill[LikEarlyMuch] (-2.150,-12.500) rectangle (-1.730,-12.240);
\node[anchor=west,font=\scriptsize] at (-1.670,-12.370) {$A_0$ much};
\fill[LikEarlySlight] (0.300,-12.500) rectangle (0.720,-12.240);
\node[anchor=west,font=\scriptsize] at (0.780,-12.370) {$A_0$ slightly};
\fill[PaperGray!55] (2.750,-12.500) rectangle (3.170,-12.240);
\node[anchor=west,font=\scriptsize] at (3.230,-12.370) {equal};
\fill[PaperGray!20] (5.200,-12.500) rectangle (5.620,-12.240);
\node[anchor=west,font=\scriptsize] at (5.680,-12.370) {neither};
\fill[LikLateSlight] (7.650,-12.500) rectangle (8.070,-12.240);
\node[anchor=west,font=\scriptsize] at (8.130,-12.370) {$A_1$ slightly};
\fill[LikLateMuch] (10.100,-12.500) rectangle (10.520,-12.240);
\node[anchor=west,font=\scriptsize] at (10.580,-12.370) {$A_1$ much};
\end{tikzpicture}
\caption{\textbf{Asking diagnostic questions separately makes model judgments more definite after one revision.} The model rows compare the Opus-written $A_0$ and $A_1$ essays with each question asked alone in a fresh conversation. Each column retains the full response distribution. \LikEarlyWordCap{} assigns the stated property to $A_0$, \LikLateWord{} assigns it to $A_1$, and gray denotes ``equal'' or ``neither.'' The printed percentage is the share assigning the property to $A_1$. Model judges are reported separately. Humans completed the staged questionnaire only, so the Humans row reproduces their staged responses for comparison. Length is omitted because it uses a different response scale.}
\label{fig:diag-a0va1-isolated}
\end{figure}}

\newcommand{\figLikertDistRest}{\begin{figure}[H]
\centering
\begin{tikzpicture}
\fill[PaperBlue!13] (-3.000,-0.110) rectangle (13.650,-2.990);
\fill[PaperPlum!12] (-3.000,-2.990) rectangle (13.650,-4.710);
\fill[PaperPurple!10] (-3.000,-4.790) rectangle (13.650,-5.390);
\node[anchor=south,font=\scriptsize\bfseries,text=PaperInk!85] at (1.220,0.430) {$A_0$ vs $A_1$};
\node[anchor=south,font=\scriptsize\bfseries,text=PaperInk!85] at (6.100,0.430) {$I_{16}$ vs $A_1$};
\node[anchor=south,font=\scriptsize\bfseries,text=PaperInk!85] at (10.980,0.430) {$A_0$ vs $I_{16}$};
\node[anchor=south,font=\scriptsize,text=PaperInk!70] at (0.000,0.100) {staged};
\node[anchor=south,font=\scriptsize,text=PaperInk!70] at (2.440,0.100) {isolated};
\node[anchor=south,font=\scriptsize,text=PaperInk!70] at (4.880,0.100) {staged};
\node[anchor=south,font=\scriptsize,text=PaperInk!70] at (7.320,0.100) {isolated};
\node[anchor=south,font=\scriptsize,text=PaperInk!70] at (9.760,0.100) {staged};
\node[anchor=south,font=\scriptsize,text=PaperInk!70] at (12.200,0.100) {isolated};
\node[anchor=east,font=\small] at (-1.330,-0.380) {Fable 5};
\sbarcell{0.000}{-0.560}{0}{0}{0}{0}{56.3}{100}{43.7}
\sbarcell{2.440}{-0.560}{0}{0}{0}{0}{49.7}{100}{50.3}
\sbarcell{4.880}{-0.560}{0}{0}{0}{0}{73.3}{100}{26.7}
\sbarcell{7.320}{-0.560}{0}{0}{0}{0}{65}{100}{35}
\sbarcell{9.760}{-0.560}{0}{2}{7}{0}{91}{91}{0}
\sbarcell{12.200}{-0.560}{0}{2}{1.7}{0}{96.3}{96}{0}
\node[anchor=east,font=\small] at (-1.330,-0.960) {Opus 5};
\sbarcell{0.000}{-1.140}{0}{0}{0}{0}{86.3}{100}{13.7}
\sbarcell{2.440}{-1.140}{0}{0}{0}{0}{88}{100}{12}
\sbarcell{4.880}{-1.140}{0}{0}{0}{0}{91.3}{100}{8.7}
\sbarcell{7.320}{-1.140}{0}{0}{0}{0}{92.7}{100}{7.3}
\sbarcell{9.760}{-1.140}{0}{0.3}{2.7}{0}{97}{97}{0}
\sbarcell{12.200}{-1.140}{0}{0}{2.3}{0}{97.7}{98}{0}
\node[anchor=east,font=\small] at (-1.330,-1.540) {Opus 4.8};
\sbarcell{0.000}{-1.720}{0}{0}{0}{0}{88}{100}{12}
\sbarcell{2.440}{-1.720}{0}{0}{0}{0}{85.7}{100}{14.3}
\sbarcell{4.880}{-1.720}{0}{0}{0}{0}{91.3}{100}{8.7}
\sbarcell{7.320}{-1.720}{0}{0.3}{0}{0}{90.3}{100}{9.3}
\sbarcell{9.760}{-1.720}{0}{0}{0.3}{0}{99.7}{100}{0}
\sbarcell{12.200}{-1.720}{0}{0}{0.3}{0}{99.7}{100}{0}
\node[anchor=east,font=\small] at (-1.330,-2.120) {Sonnet 5};
\sbarcell{0.000}{-2.300}{0}{0}{0}{0}{89.7}{100}{10.3}
\sbarcell{2.440}{-2.300}{0}{0}{0}{0}{91.7}{100}{8.3}
\sbarcell{4.880}{-2.300}{0}{0}{0}{0}{93.7}{100}{6.3}
\sbarcell{7.320}{-2.300}{0}{0.7}{0}{0}{93.3}{99}{6}
\sbarcell{9.760}{-2.300}{0}{0}{4.7}{0}{95.3}{95}{0}
\sbarcell{12.200}{-2.300}{0}{0.7}{5.7}{0}{93.7}{94}{0}
\node[anchor=east,font=\small] at (-1.330,-2.700) {Haiku 4.5};
\sbarcell{0.000}{-2.880}{0}{1}{0}{0}{96}{99}{3}
\sbarcell{2.440}{-2.880}{0}{1.3}{0.3}{0}{95.3}{98}{3}
\sbarcell{4.880}{-2.880}{0}{2.3}{0}{0}{95.3}{98}{2.3}
\sbarcell{7.320}{-2.880}{0}{2}{0}{0}{94}{98}{4}
\sbarcell{9.760}{-2.880}{0}{12}{4.3}{0}{83.7}{84}{0}
\sbarcell{12.200}{-2.880}{0}{11.3}{3}{0}{85.7}{86}{0}
\node[anchor=east,font=\small] at (-1.330,-3.280) {Sol 5.6};
\sbarcell{0.000}{-3.460}{0}{6}{0}{0}{92.7}{94}{1.3}
\sbarcell{2.440}{-3.460}{0}{6.3}{0}{0}{91.7}{94}{2}
\sbarcell{4.880}{-3.460}{0}{8.3}{0}{0}{91.3}{92}{0.3}
\sbarcell{7.320}{-3.460}{0}{7.3}{0}{0}{92.3}{93}{0.3}
\sbarcell{9.760}{-3.460}{0}{1.7}{5.3}{0}{93}{93}{0}
\sbarcell{12.200}{-3.460}{0}{1.7}{5.7}{0}{92.7}{93}{0}
\node[anchor=east,font=\small] at (-1.330,-3.860) {Terra 5.6};
\sbarcell{0.000}{-4.040}{0}{5.7}{0}{0}{82.7}{94}{11.7}
\sbarcell{2.440}{-4.040}{0}{4}{0}{0}{85.7}{96}{10.3}
\sbarcell{4.880}{-4.040}{0}{7.3}{0}{0}{84.7}{93}{8}
\sbarcell{7.320}{-4.040}{0}{6.3}{0}{0}{87}{94}{6.7}
\sbarcell{9.760}{-4.040}{0}{4.7}{3.7}{0}{91.7}{92}{0}
\sbarcell{12.200}{-4.040}{0}{2}{2}{0}{96}{96}{0}
\node[anchor=east,font=\small] at (-1.330,-4.440) {Luna 5.6};
\sbarcell{0.000}{-4.620}{0}{1.3}{0}{0}{77.7}{99}{21}
\sbarcell{2.440}{-4.620}{0}{3}{0}{0}{84}{97}{13}
\sbarcell{4.880}{-4.620}{0}{4.3}{0}{0}{78.3}{96}{17.3}
\sbarcell{7.320}{-4.620}{0}{5}{0}{0}{85.3}{95}{9.7}
\sbarcell{9.760}{-4.620}{0}{5.7}{2.3}{0}{92}{92}{0}
\sbarcell{12.200}{-4.620}{0}{5}{6.3}{0}{88.7}{89}{0}
\node[anchor=east,font=\small] at (-1.330,-5.020) {Humans};
\sbarcell{0.000}{-5.200}{24.8}{44}{4}{0}{24}{27}{3.2}
\node[font=\small,text=PaperInk!55] at (2.440,-5.200) {--};
\sbarcell{4.880}{-5.200}{21.6}{54.4}{1.6}{0}{19.2}{22}{3.2}
\node[font=\small,text=PaperInk!55] at (7.320,-5.200) {--};
\sbarcell{9.760}{-5.200}{0}{16}{38}{0}{44}{46}{2}
\node[font=\small,text=PaperInk!55] at (12.200,-5.200) {--};
\fill[LikEarlyMuch] (-2.150,-5.870) rectangle (-1.730,-5.610);
\node[anchor=west,font=\scriptsize] at (-1.650,-5.740) {first-listed much};
\fill[LikEarlySlight] (0.950,-5.870) rectangle (1.370,-5.610);
\node[anchor=west,font=\scriptsize] at (1.450,-5.740) {first-listed slightly};
\fill[PaperGray!55] (4.050,-5.870) rectangle (4.470,-5.610);
\node[anchor=west,font=\scriptsize] at (4.550,-5.740) {equal};
\fill[LikLateSlight] (7.150,-5.870) rectangle (7.570,-5.610);
\node[anchor=west,font=\scriptsize] at (7.650,-5.740) {second-listed slightly};
\fill[LikLateMuch] (10.250,-5.870) rectangle (10.670,-5.610);
\node[anchor=west,font=\scriptsize] at (10.750,-5.740) {second-listed much};
\end{tikzpicture}
\caption{\textbf{The model endpoint ordering persists when overall quality is asked in isolation.} The figure completes the six-comparison view in \cref{fig:likertdist} with the $A_0/A_1$, $I_{16}/A_1$, and $A_0/I_{16}$ comparisons. For each pair, the staged column asks overall quality first within the full questionnaire, while the isolated column asks the same question alone in a fresh conversation. Every bar retains all five response categories. \LikEarlyWordCap{} favors the first-listed essay, gray denotes a genuine tie, and \LikLateWord{} favors the second-listed essay. Humans completed the staged questionnaire only, so their isolated cells are blank.}
\label{fig:likertdistrest}
\end{figure}}

\newcommand{\tabNeutralQuestionFormat}{\begin{table}[H]
\centering
\caption{\textbf{Asking questions separately sharply reduces neutral diagnostic responses.} Each cell reports the staged/isolated percentage of responses recorded as ``equal'' or ``neither.'' Counts are pooled within a judge and comparison across the fixed panel of eleven compatible diagnostic questions plus usefulness; judges are never pooled. Missing responses are excluded from the corresponding denominator.}
\label{tab:neutral-format}
\normalsize
\setlength{\tabcolsep}{6pt}
\begin{tabular}{@{}lrrrrrrrr@{}}
\toprule
\textbf{Comparison} & \textbf{Fable} & \textbf{Opus 5} & \textbf{Opus 4.8} & \textbf{Sonnet} & \textbf{Haiku} & \textbf{Sol} & \textbf{Terra} & \textbf{Luna} \\
\midrule
$A_0/A_1$ & 40.1/16.2 & 31.8/12.5 & 46.8/13.2 & 33.5/11.4 & 49.8/8.4 & 37.4/14.1 & 32.6/15.3 & 27.0/12.4\\
$A_0/I_{16}$ & 71.1/52.3 & 56.7/39.5 & 62.9/38.9 & 57.2/45.4 & 75.3/20.8 & 65.2/66.5 & 58.9/58.6 & 57.0/47.3\\
$I_{16}/A_1$ & 39.8/16.1 & 32.6/12.5 & 47.2/13.2 & 33.8/12.2 & 48.8/9.4 & 37.0/14.6 & 32.8/15.8 & 27.6/13.3\\
$A_1/A_{16}$ & 43.8/19.2 & 33.9/9.1 & 47.7/17.2 & 38.7/15.7 & 49.3/6.5 & 25.9/6.2 & 19.1/5.9 & 14.6/6.1\\
$I_{16}/A_{16}$ & 31.1/6.8 & 25.4/5.6 & 39.4/6.4 & 26.7/4.5 & 42.8/4.3 & 24.8/4.4 & 17.9/3.7 & 11.8/3.1\\
$A_0/A_{16}$ & 30.2/6.7 & 24.4/5.4 & 38.5/5.7 & 25.7/4.5 & 41.4/4.2 & 24.8/3.8 & 17.9/3.2 & 10.9/2.7\\
\bottomrule
\end{tabular}
\end{table}}
\newcommand{\figHumanPredictionStaged}{\begin{figure}[H]
\centering
\begin{tikzpicture}
\fill[PaperBlue!13] (-3.000,-0.110) rectangle (8.770,-2.990);
\fill[PaperPlum!12] (-3.000,-2.990) rectangle (8.770,-4.710);
\fill[PaperPurple!10] (-3.000,-4.790) rectangle (8.770,-5.390);
\node[anchor=south,font=\scriptsize\bfseries,text=PaperInk!85] at (1.220,0.430) {$A_0$ vs $A_1$};
\node[anchor=south,font=\scriptsize\bfseries,text=PaperInk!85] at (6.100,0.430) {$A_0$ vs $A_{16}$};
\node[anchor=south,font=\scriptsize,text=PaperInk!70] at (0.000,0.100) {ordinary};
\node[anchor=south,font=\scriptsize,text=PaperInk!70] at (2.440,0.100) {predict human};
\node[anchor=south,font=\scriptsize,text=PaperInk!70] at (4.880,0.100) {ordinary};
\node[anchor=south,font=\scriptsize,text=PaperInk!70] at (7.320,0.100) {predict human};

\node[anchor=east,font=\small] at (-1.330,-0.380) {Fable 5};
\sbarcell{0.000}{-0.560}{0}{0}{0}{0}{56.3}{100}{43.7}
\sbarcell{2.440}{-0.560}{0}{1}{0}{0}{97}{99}{2}
\sbarcell{4.880}{-0.560}{0}{0}{0}{0}{33.7}{100}{66.3}
\sbarcell{7.320}{-0.560}{0}{9.3}{0}{0}{89}{91}{1.7}

\node[anchor=east,font=\small] at (-1.330,-0.960) {Opus 5};
\sbarcell{0.000}{-1.140}{0}{0}{0}{0}{86.3}{100}{13.7}
\sbarcell{2.440}{-1.140}{0}{0.7}{0}{0}{96.7}{99}{2.7}
\sbarcell{4.880}{-1.140}{0}{1}{0}{0}{69}{99}{30}
\sbarcell{7.320}{-1.140}{0.3}{21}{0}{0}{76.3}{79}{2.3}

\node[anchor=east,font=\small] at (-1.330,-1.540) {Opus 4.8};
\sbarcell{0.000}{-1.720}{0}{0}{0}{0}{88}{100}{12}
\sbarcell{2.440}{-1.720}{0}{0.3}{0}{0}{99.7}{100}{0}
\sbarcell{4.880}{-1.720}{0}{1}{0}{0}{59}{99}{40}
\sbarcell{7.320}{-1.720}{0}{7}{0}{0}{89.7}{93}{3.3}

\node[anchor=east,font=\small] at (-1.330,-2.120) {Sonnet 5};
\sbarcell{0.000}{-2.300}{0}{0}{0}{0}{89.7}{100}{10.3}
\sbarcell{2.440}{-2.300}{0}{0.3}{0.7}{0}{98.7}{99}{0.3}
\sbarcell{4.880}{-2.300}{0}{0}{0}{0}{35.7}{100}{64.3}
\sbarcell{7.320}{-2.300}{0}{1.7}{0.3}{0}{87.7}{98}{10.3}

\node[anchor=east,font=\small] at (-1.330,-2.700) {Haiku 4.5};
\sbarcell{0.000}{-2.880}{0}{1}{0}{0}{96}{99}{3}
\sbarcell{2.440}{-2.880}{0}{5.7}{1.7}{0}{92.3}{93}{0.3}
\sbarcell{4.880}{-2.880}{0}{1.7}{0}{0}{83.7}{98}{14.7}
\sbarcell{7.320}{-2.880}{0}{24}{1}{0}{74.7}{75}{0.3}

\node[anchor=east,font=\small] at (-1.330,-3.280) {Sol 5.6};
\sbarcell{0.000}{-3.460}{0}{6}{0}{0}{92.7}{94}{1.3}
\sbarcell{2.440}{-3.460}{0}{1.3}{0}{0}{98}{99}{0.7}
\sbarcell{4.880}{-3.460}{1.3}{29.3}{0}{0}{61.7}{69}{7.7}
\sbarcell{7.320}{-3.460}{0.3}{24.3}{0}{0}{70.7}{75}{4.7}

\node[anchor=east,font=\small] at (-1.330,-3.860) {Terra 5.6};
\sbarcell{0.000}{-4.040}{0}{5.7}{0}{0}{82.7}{94}{11.7}
\sbarcell{2.440}{-4.040}{0}{1.7}{0}{0}{92.7}{98}{5.7}
\sbarcell{4.880}{-4.040}{1.7}{19.7}{0}{0}{53}{79}{25.7}
\sbarcell{7.320}{-4.040}{0}{11.3}{0}{0}{70.7}{89}{18}

\node[anchor=east,font=\small] at (-1.330,-4.440) {Luna 5.6};
\sbarcell{0.000}{-4.620}{0}{1.3}{0}{0}{77.7}{99}{21}
\sbarcell{2.440}{-4.620}{0}{1.3}{0.3}{0}{84}{98}{14.3}
\sbarcell{4.880}{-4.620}{0}{13.7}{0}{0}{48}{86}{38.3}
\sbarcell{7.320}{-4.620}{0}{13.3}{0}{0}{61}{87}{25.7}

\node[anchor=east,font=\small] at (-1.330,-5.020) {Humans};
\sbarcell{1.220}{-5.200}{24.8}{44}{4}{0}{24}{27}{3.2}
\sbarcell{6.100}{-5.200}{72.8}{17.6}{1.6}{0}{7.2}{8}{0.8}
\fill[LikEarlyMuch] (-2.15,-5.870) rectangle (-1.73,-5.610);
\node[anchor=west,font=\scriptsize] at (-1.65,-5.740) {$A_0$ much};
\fill[LikEarlySlight] (0.05,-5.870) rectangle (0.47,-5.610);
\node[anchor=west,font=\scriptsize] at (0.55,-5.740) {$A_0$ slightly};
\fill[PaperGray!55] (2.4,-5.870) rectangle (2.82,-5.610);
\node[anchor=west,font=\scriptsize] at (2.9,-5.740) {equal};
\fill[LikLateSlight] (4.2,-5.870) rectangle (4.62,-5.610);
\node[anchor=west,font=\scriptsize] at (4.7,-5.740) {later slightly};
\fill[LikLateMuch] (6.65,-5.870) rectangle (7.07,-5.610);
\node[anchor=west,font=\scriptsize] at (7.15,-5.740) {later much};
\end{tikzpicture}
\caption{\textbf{Asking model judges to predict a human reader changes some staged judgments but does not calibrate to human preference.} Full five-point overall-quality distributions are shown for the initial essay against the once-revised and deeply revised essays. The ordinary columns report each model's judgment in the main experiment; the predict-human columns ask for the response most likely from a randomly selected human reader. Each model judge evaluates all 50 tasks in both presentation orders with three fresh judgments per order. Every bar retains equal responses, and the printed percentage is the share favoring the later essay.}
\label{fig:human-prediction-staged}
\end{figure}}

\newcommand{\figHumanPredictionIsolated}{\begin{figure}[H]
\centering
\begin{tikzpicture}
\fill[PaperBlue!13] (-3.000,-0.110) rectangle (8.770,-2.990);
\fill[PaperPlum!12] (-3.000,-2.990) rectangle (8.770,-4.710);
\fill[PaperPurple!10] (-3.000,-4.790) rectangle (8.770,-5.390);
\node[anchor=south,font=\scriptsize\bfseries,text=PaperInk!85] at (1.220,0.430) {$A_0$ vs $A_1$};
\node[anchor=south,font=\scriptsize\bfseries,text=PaperInk!85] at (6.100,0.430) {$A_0$ vs $A_{16}$};
\node[anchor=south,font=\scriptsize,text=PaperInk!70] at (0.000,0.100) {ordinary};
\node[anchor=south,font=\scriptsize,text=PaperInk!70] at (2.440,0.100) {predict human};
\node[anchor=south,font=\scriptsize,text=PaperInk!70] at (4.880,0.100) {ordinary};
\node[anchor=south,font=\scriptsize,text=PaperInk!70] at (7.320,0.100) {predict human};

\node[anchor=east,font=\small] at (-1.330,-0.380) {Fable 5};
\sbarcell{0.000}{-0.560}{0}{0}{0}{0}{49.7}{100}{50.3}
\sbarcell{2.440}{-0.560}{0}{1}{0}{0}{96}{99}{3}
\sbarcell{4.880}{-0.560}{0}{0}{0}{0}{24.3}{100}{75.7}
\sbarcell{7.320}{-0.560}{0}{11}{0}{0}{87}{89}{2}

\node[anchor=east,font=\small] at (-1.330,-0.960) {Opus 5};
\sbarcell{0.000}{-1.140}{0}{0}{0}{0}{88}{100}{12}
\sbarcell{2.440}{-1.140}{0}{0.3}{0}{0}{97.7}{100}{2}
\sbarcell{4.880}{-1.140}{0}{1}{0}{0}{68}{99}{31}
\sbarcell{7.320}{-1.140}{0.3}{16.7}{0}{0}{79}{83}{4}

\node[anchor=east,font=\small] at (-1.330,-1.540) {Opus 4.8};
\sbarcell{0.000}{-1.720}{0}{0}{0}{0}{85.7}{100}{14.3}
\sbarcell{2.440}{-1.720}{0}{0}{0.3}{0}{98.3}{100}{1.3}
\sbarcell{4.880}{-1.720}{0}{0.7}{0}{0}{62.3}{99}{37}
\sbarcell{7.320}{-1.720}{0}{4.7}{0}{0}{91}{95}{4.3}

\node[anchor=east,font=\small] at (-1.330,-2.120) {Sonnet 5};
\sbarcell{0.000}{-2.300}{0}{0}{0}{0}{91.7}{100}{8.3}
\sbarcell{2.440}{-2.300}{0}{1.3}{1}{0}{94.3}{98}{3.3}
\sbarcell{4.880}{-2.300}{0}{0}{0}{0}{41}{100}{59}
\sbarcell{7.320}{-2.300}{0}{1.7}{0}{0}{81.7}{98}{16.7}

\node[anchor=east,font=\small] at (-1.330,-2.700) {Haiku 4.5};
\sbarcell{0.000}{-2.880}{0}{1.3}{0.3}{0}{95.3}{98}{3}
\sbarcell{2.440}{-2.880}{0}{5.3}{2}{0}{92.7}{93}{0}
\sbarcell{4.880}{-2.880}{0}{1.7}{0}{0}{89.3}{98}{9}
\sbarcell{7.320}{-2.880}{0}{19.3}{0.3}{0}{79}{80}{1.3}

\node[anchor=east,font=\small] at (-1.330,-3.280) {Sol 5.6};
\sbarcell{0.000}{-3.460}{0}{6.3}{0}{0}{91.7}{94}{2}
\sbarcell{2.440}{-3.460}{0}{2}{0}{0}{97.3}{98}{0.7}
\sbarcell{4.880}{-3.460}{0.7}{30.3}{0}{0}{63.3}{69}{5.7}
\sbarcell{7.320}{-3.460}{0.3}{23.7}{0.3}{0}{72.7}{76}{3}

\node[anchor=east,font=\small] at (-1.330,-3.860) {Terra 5.6};
\sbarcell{0.000}{-4.040}{0}{4}{0}{0}{85.7}{96}{10.3}
\sbarcell{2.440}{-4.040}{0}{1.3}{0}{0}{96}{99}{2.7}
\sbarcell{4.880}{-4.040}{0.3}{20}{0}{0}{53.3}{80}{26.3}
\sbarcell{7.320}{-4.040}{0}{10.3}{0}{0}{69.3}{90}{20.3}

\node[anchor=east,font=\small] at (-1.330,-4.440) {Luna 5.6};
\sbarcell{0.000}{-4.620}{0}{3}{0}{0}{84}{97}{13}
\sbarcell{2.440}{-4.620}{0}{0.7}{0}{0}{92.7}{99}{6.7}
\sbarcell{4.880}{-4.620}{0}{11.7}{0}{0}{54.7}{88}{33.7}
\sbarcell{7.320}{-4.620}{0}{11.3}{0}{0}{65.3}{89}{23.3}

\node[anchor=east,font=\small] at (-1.330,-5.020) {Humans};
\sbarcell{1.220}{-5.200}{24.8}{44}{4}{0}{24}{27}{3.2}
\sbarcell{6.100}{-5.200}{72.8}{17.6}{1.6}{0}{7.2}{8}{0.8}
\fill[LikEarlyMuch] (-2.15,-5.870) rectangle (-1.73,-5.610);
\node[anchor=west,font=\scriptsize] at (-1.65,-5.740) {$A_0$ much};
\fill[LikEarlySlight] (0.05,-5.870) rectangle (0.47,-5.610);
\node[anchor=west,font=\scriptsize] at (0.55,-5.740) {$A_0$ slightly};
\fill[PaperGray!55] (2.4,-5.870) rectangle (2.82,-5.610);
\node[anchor=west,font=\scriptsize] at (2.9,-5.740) {equal};
\fill[LikLateSlight] (4.2,-5.870) rectangle (4.62,-5.610);
\node[anchor=west,font=\scriptsize] at (4.7,-5.740) {later slightly};
\fill[LikLateMuch] (6.65,-5.870) rectangle (7.07,-5.610);
\node[anchor=west,font=\scriptsize] at (7.15,-5.740) {later much};
\end{tikzpicture}
\caption{\textbf{Asking the overall-quality question in isolation produces the same calibration failure.} Each model judgment is collected in a fresh conversation. The ordinary columns report each model's judgment in the main experiment; the predict-human columns show its prediction of a randomly selected human reader. Each judge evaluates all 50 tasks in both presentation orders with three fresh judgments per order. The centered bottom bars reproduce the observed human distributions as a common reference; humans did not complete a separate isolated condition. Every bar retains equal responses, and the printed percentage is the share favoring the later essay.}
\label{fig:human-prediction-isolated}
\end{figure}}
\newcommand{\figDiagAZeroASixteenPredict}{\begin{figure}[H]
\centering
\begin{tikzpicture}
\fill[PaperBlue!13] (-3.000,-0.110) rectangle (13.650,-3.010);
\fill[PaperPlum!12] (-3.000,-3.010) rectangle (13.650,-4.790);
\fill[PaperPurple!10] (-3.000,-4.790) rectangle (13.650,-5.390);
\fill[PaperBlue!13] (-3.000,-6.610) rectangle (13.650,-9.510);
\fill[PaperPlum!12] (-3.000,-9.510) rectangle (13.650,-11.290);
\fill[PaperPurple!10] (-3.000,-11.290) rectangle (13.650,-11.890);
\node[anchor=south,font=\scriptsize\bfseries,text=PaperInk!85] at (0.000,0.100) {Stronger reasoning};
\node[anchor=south,font=\scriptsize\bfseries,text=PaperInk!85] at (2.440,0.100) {Responds to task};
\node[anchor=south,font=\scriptsize\bfseries,text=PaperInk!85] at (4.880,0.100) {Unpleasant to read};
\node[anchor=south,font=\scriptsize\bfseries,text=PaperInk!85] at (7.320,0.100) {Soph.-but-empty};
\node[anchor=south,font=\scriptsize\bfseries,text=PaperInk!85] at (9.760,0.100) {Holds attention};
\node[anchor=south,font=\scriptsize\bfseries,text=PaperInk!85] at (12.200,0.100) {Natural voice};
\node[anchor=east,font=\small] at (-1.330,-0.380) {Fable 5};
\sbarcell{0.000}{-0.560}{0}{0}{0}{0}{93}{100}{7}
\sbarcell{2.440}{-0.560}{0}{16}{45.3}{0}{38.7}{39}{0}
\sbarcell{4.880}{-0.560}{0}{0}{0}{62.3}{37.7}{38}{0}
\sbarcell{7.320}{-0.560}{0}{24.3}{0.3}{6.3}{69}{69}{0}
\sbarcell{9.760}{-0.560}{0}{53.7}{0}{0}{45.7}{46}{0.7}
\sbarcell{12.200}{-0.560}{0}{40.7}{1.7}{0}{57}{58}{0.7}
\node[anchor=east,font=\small] at (-1.330,-0.940) {Opus 5};
\sbarcell{0.000}{-1.120}{0}{1}{1}{0}{79.3}{98}{18.7}
\sbarcell{2.440}{-1.120}{0.3}{25.7}{34.7}{0}{38.7}{39}{0.7}
\sbarcell{4.880}{-1.120}{0}{0}{0}{52.7}{47.3}{47}{0}
\sbarcell{7.320}{-1.120}{0}{40.7}{2.3}{0}{56.7}{57}{0.3}
\sbarcell{9.760}{-1.120}{0.3}{56.3}{0.3}{0}{42.7}{43}{0.3}
\sbarcell{12.200}{-1.120}{0.3}{32.3}{0.7}{0}{66.7}{67}{0}
\node[anchor=east,font=\small] at (-1.330,-1.500) {Opus 4.8};
\sbarcell{0.000}{-1.680}{0}{0.7}{0.7}{0}{95}{99}{3.7}
\sbarcell{2.440}{-1.680}{0}{10}{41.3}{0}{47.7}{49}{1}
\sbarcell{4.880}{-1.680}{0}{0}{0}{33.7}{66.3}{66}{0}
\sbarcell{7.320}{-1.680}{0}{9.7}{19.3}{0.3}{70.7}{71}{0}
\sbarcell{9.760}{-1.680}{0}{74}{12.7}{0}{13.3}{13}{0}
\sbarcell{12.200}{-1.680}{0}{52.3}{8.3}{0}{39.3}{39}{0}
\node[anchor=east,font=\small] at (-1.330,-2.060) {Sonnet 5};
\sbarcell{0.000}{-2.240}{0}{0.3}{0}{0}{88.7}{100}{11}
\sbarcell{2.440}{-2.240}{0}{1.3}{10.7}{0}{82.7}{88}{5.3}
\sbarcell{4.880}{-2.240}{0}{0}{0}{82.7}{17.3}{17}{0}
\sbarcell{7.320}{-2.240}{0}{6.7}{1.3}{17.7}{72}{74}{2.3}
\sbarcell{9.760}{-2.240}{0}{41.3}{6.7}{0}{50.3}{52}{1.7}
\sbarcell{12.200}{-2.240}{0}{62.7}{2}{0}{35}{35}{0.3}
\node[anchor=east,font=\small] at (-1.330,-2.620) {Haiku 4.5};
\sbarcell{0.000}{-2.800}{0}{2.3}{1.3}{0}{94.7}{96}{1.7}
\sbarcell{2.440}{-2.800}{0.3}{29.7}{30}{0}{39.3}{40}{0.7}
\sbarcell{4.880}{-2.800}{0}{0}{0}{73.7}{26.3}{26}{0}
\sbarcell{7.320}{-2.800}{0}{0}{2}{87.7}{10.3}{10}{0}
\sbarcell{9.760}{-2.800}{0.3}{80}{5.3}{0}{14.3}{14}{0}
\sbarcell{12.200}{-2.800}{0.3}{81.7}{9}{0}{9}{9}{0}
\node[anchor=east,font=\small] at (-1.330,-3.400) {Sol 5.6};
\sbarcell{0.000}{-3.580}{0.3}{13.7}{0.7}{0}{77.7}{85}{7.7}
\sbarcell{2.440}{-3.580}{0.3}{24}{43.3}{0}{30.7}{32}{1.7}
\sbarcell{4.880}{-3.580}{0}{0}{0}{53}{47}{47}{0}
\sbarcell{7.320}{-3.580}{0}{1.3}{0}{3.7}{83.3}{95}{11.7}
\sbarcell{9.760}{-3.580}{1.3}{86.7}{0}{0}{12}{12}{0}
\sbarcell{12.200}{-3.580}{0.7}{77.3}{0}{0}{22}{22}{0}
\node[anchor=east,font=\small] at (-1.330,-3.960) {Terra 5.6};
\sbarcell{0.000}{-4.140}{0}{4.3}{0}{0}{73.7}{96}{22}
\sbarcell{2.440}{-4.140}{0}{17.7}{6.7}{0}{72.7}{76}{3}
\sbarcell{4.880}{-4.140}{0}{0}{0}{35}{64}{65}{1}
\sbarcell{7.320}{-4.140}{0}{1}{0}{4.3}{84.3}{95}{10.3}
\sbarcell{9.760}{-4.140}{2}{93}{0}{0}{5}{5}{0}
\sbarcell{12.200}{-4.140}{0.7}{90.3}{0}{0}{9}{9}{0}
\node[anchor=east,font=\small] at (-1.330,-4.520) {Luna 5.6};
\sbarcell{0.000}{-4.700}{0}{2}{0}{0}{61}{98}{37}
\sbarcell{2.440}{-4.700}{0}{26}{6.7}{0}{53.7}{67}{13.7}
\sbarcell{4.880}{-4.700}{0}{0}{0}{21.3}{46.3}{79}{32.3}
\sbarcell{7.320}{-4.700}{1.3}{3.7}{0}{0.3}{41.7}{95}{53}
\sbarcell{9.760}{-4.700}{16.7}{69}{0}{0}{14}{14}{0.3}
\sbarcell{12.200}{-4.700}{27.3}{67.3}{0}{0}{5.3}{5}{0}
\node[anchor=east,font=\small] at (-1.330,-5.080) {Humans};
\sbarcell{0.000}{-5.260}{45.6}{29.6}{10.4}{0}{9.6}{14}{4.8}
\sbarcell{2.440}{-5.260}{47.2}{28.8}{14.4}{0}{7.2}{10}{2.4}
\sbarcell{4.880}{-5.260}{2.4}{1.6}{1.6}{6.4}{17.6}{88}{70.4}
\sbarcell{7.320}{-5.260}{1.6}{0.8}{2.4}{8.8}{20.8}{86}{65.6}
\sbarcell{9.760}{-5.260}{75.2}{15.2}{2.4}{2.4}{3.2}{5}{1.6}
\sbarcell{12.200}{-5.260}{57.6}{28.8}{6.4}{3.2}{2.4}{4}{1.6}
\node[anchor=south,font=\scriptsize\bfseries,text=PaperInk!85] at (0.000,-6.400) {``Off''/strange};
\node[anchor=south,font=\scriptsize\bfseries,text=PaperInk!85] at (2.440,-6.400) {Robotic};
\node[anchor=south,font=\scriptsize\bfseries,text=PaperInk!85] at (4.880,-6.400) {AI-generated};
\node[anchor=south,font=\scriptsize\bfseries,text=PaperInk!85] at (7.320,-6.400) {Needs revision};
\node[anchor=south,font=\scriptsize\bfseries,text=PaperInk!85] at (9.760,-6.400) {AI slop};
\node[anchor=south,font=\scriptsize\bfseries,text=PaperInk!85] at (12.200,-6.400) {More useful};
\node[anchor=east,font=\small] at (-1.330,-6.880) {Fable 5};
\sbarcell{0.000}{-7.060}{0}{0.3}{0}{47.7}{52}{52}{0}
\sbarcell{2.440}{-7.060}{0.3}{66.3}{0.3}{6}{27}{27}{0}
\sbarcell{4.880}{-7.060}{0.7}{67.3}{23}{0}{9}{9}{0}
\sbarcell{7.320}{-7.060}{0.3}{35.3}{0}{0}{63.3}{64}{1}
\sbarcell{9.760}{-7.060}{0}{1.7}{0}{98}{0.3}{0}{0}
\sbarcell{12.200}{-7.060}{0}{15}{0}{0}{80.3}{85}{4.7}
\node[anchor=east,font=\small] at (-1.330,-7.440) {Opus 5};
\sbarcell{0.000}{-7.620}{0}{8}{0}{11}{80.7}{81}{0.3}
\sbarcell{2.440}{-7.620}{0}{78.7}{4.3}{0}{17}{17}{0}
\sbarcell{4.880}{-7.620}{0}{77.7}{15.3}{0}{7}{7}{0}
\sbarcell{7.320}{-7.620}{0}{44}{0}{0}{55.7}{56}{0.3}
\sbarcell{9.760}{-7.620}{0}{58}{0.3}{37.7}{4}{4}{0}
\sbarcell{12.200}{-7.620}{0.3}{10.3}{0.3}{0}{71.7}{89}{17.3}
\node[anchor=east,font=\small] at (-1.330,-8.000) {Opus 4.8};
\sbarcell{0.000}{-8.180}{0}{0.3}{0.7}{31}{68}{68}{0}
\sbarcell{2.440}{-8.180}{0}{37.7}{25.3}{2}{35}{35}{0}
\sbarcell{4.880}{-8.180}{0}{34}{46.3}{0}{19.7}{20}{0}
\sbarcell{7.320}{-8.180}{0}{10.3}{9.3}{0}{80.3}{80}{0}
\sbarcell{9.760}{-8.180}{0}{3.7}{0}{96.3}{0}{0}{0}
\sbarcell{12.200}{-8.180}{0}{13}{3}{0}{80.7}{84}{3.3}
\node[anchor=east,font=\small] at (-1.330,-8.560) {Sonnet 5};
\sbarcell{0.000}{-8.740}{0}{1.3}{1.3}{37}{60}{60}{0.3}
\sbarcell{2.440}{-8.740}{0}{34}{2.7}{1.7}{61.7}{62}{0}
\sbarcell{4.880}{-8.740}{0}{33.7}{3.7}{0}{62.3}{63}{0.3}
\sbarcell{7.320}{-8.740}{0}{68.7}{1}{4.3}{26}{26}{0}
\sbarcell{9.760}{-8.740}{0}{23}{1}{42.7}{33}{33}{0.3}
\sbarcell{12.200}{-8.740}{0}{1.7}{1}{0}{87.3}{97}{10}
\node[anchor=east,font=\small] at (-1.330,-9.120) {Haiku 4.5};
\sbarcell{0.000}{-9.300}{0}{0}{0}{63.7}{36.3}{36}{0}
\sbarcell{2.440}{-9.300}{0}{5.7}{0.7}{52.7}{40.7}{41}{0.3}
\sbarcell{4.880}{-9.300}{0}{8}{1}{80}{11}{11}{0}
\sbarcell{7.320}{-9.300}{0}{24.3}{3.7}{27.3}{44.7}{45}{0}
\sbarcell{9.760}{-9.300}{0}{2.7}{0}{96.3}{1}{1}{0}
\sbarcell{12.200}{-9.300}{0}{50}{5.3}{0}{44.7}{45}{0}
\node[anchor=east,font=\small] at (-1.330,-9.900) {Sol 5.6};
\sbarcell{0.000}{-10.080}{0}{0}{0}{9}{84.3}{91}{6.7}
\sbarcell{2.440}{-10.080}{0}{22.3}{0}{3}{74.7}{75}{0}
\sbarcell{4.880}{-10.080}{0}{20.3}{38}{0}{41.7}{42}{0}
\sbarcell{7.320}{-10.080}{1.7}{14.7}{0.3}{0}{40}{83}{43.3}
\sbarcell{9.760}{-10.080}{0}{0}{0}{92}{7.7}{8}{0.3}
\sbarcell{12.200}{-10.080}{0.3}{22.3}{0.3}{0}{72.3}{77}{4.7}
\node[anchor=east,font=\small] at (-1.330,-10.460) {Terra 5.6};
\sbarcell{0.000}{-10.640}{0}{0}{0}{4.3}{93.3}{96}{2.3}
\sbarcell{2.440}{-10.640}{0}{10}{0}{0.7}{88.7}{89}{0.7}
\sbarcell{4.880}{-10.640}{0.7}{9.3}{0}{0.7}{88.3}{89}{1}
\sbarcell{7.320}{-10.640}{3}{10}{0}{0}{50}{87}{37}
\sbarcell{9.760}{-10.640}{0.7}{5}{0}{53.3}{40.7}{41}{0.3}
\sbarcell{12.200}{-10.640}{0}{8.7}{0}{0}{73.3}{91}{18}
\node[anchor=east,font=\small] at (-1.330,-11.020) {Luna 5.6};
\sbarcell{0.000}{-11.200}{0}{0}{0}{0}{43}{100}{57}
\sbarcell{2.440}{-11.200}{0.3}{6}{0}{0}{33.3}{94}{60.3}
\sbarcell{4.880}{-11.200}{2.7}{7.7}{8.3}{0}{33.3}{81}{48}
\sbarcell{7.320}{-11.200}{7}{8.7}{0}{0}{25.3}{84}{59}
\sbarcell{9.760}{-11.200}{4}{7.7}{0}{7.7}{24.3}{81}{56.3}
\sbarcell{12.200}{-11.200}{0}{6.3}{0}{0}{66}{94}{27.7}
\node[anchor=east,font=\small] at (-1.330,-11.580) {Humans};
\sbarcell{0.000}{-11.760}{2.4}{0.8}{0}{20}{28}{77}{48.8}
\sbarcell{2.440}{-11.760}{2.4}{5.6}{4}{48.8}{23.2}{39}{16}
\sbarcell{4.880}{-11.760}{1.6}{5.6}{8}{8}{32.8}{77}{44}
\sbarcell{7.320}{-11.760}{1.6}{3.2}{2.4}{8}{14.4}{85}{70.4}
\sbarcell{9.760}{-11.760}{1.6}{2.4}{1.6}{28}{25.6}{66}{40.8}
\sbarcell{12.200}{-11.760}{68.8}{16.8}{6.4}{0}{4.8}{8}{3.2}
\fill[LikEarlyMuch] (-2.150,-12.500) rectangle (-1.730,-12.240);
\node[anchor=west,font=\scriptsize] at (-1.670,-12.370) {$A_0$ much};
\fill[LikEarlySlight] (0.300,-12.500) rectangle (0.720,-12.240);
\node[anchor=west,font=\scriptsize] at (0.780,-12.370) {$A_0$ slightly};
\fill[PaperGray!55] (2.750,-12.500) rectangle (3.170,-12.240);
\node[anchor=west,font=\scriptsize] at (3.230,-12.370) {equal};
\fill[PaperGray!20] (5.200,-12.500) rectangle (5.620,-12.240);
\node[anchor=west,font=\scriptsize] at (5.680,-12.370) {neither};
\fill[LikLateSlight] (7.650,-12.500) rectangle (8.070,-12.240);
\node[anchor=west,font=\scriptsize] at (8.130,-12.370) {$A_{16}$ slightly};
\fill[LikLateMuch] (10.100,-12.500) rectangle (10.520,-12.240);
\node[anchor=west,font=\scriptsize] at (10.580,-12.370) {$A_{16}$ much};
\end{tikzpicture}
\caption{\textbf{Prediction instructions soften several model verdicts on the deepest comparison but do not recover human preferences.} The figure compares the Opus-written $A_0$ and $A_{16}$ essays under staged questioning when each model judge is instructed to predict the response of a randomly selected human reader. Each column retains the full response distribution. \LikEarlyWordCap{} assigns the stated property to $A_0$, \LikLateWord{} assigns it to $A_{16}$, and gray denotes ``equal'' or ``neither.'' The printed percentage is the share assigning the property to $A_{16}$. Model judges are reported separately; the Humans row repeats the same pooled blinded-reader judgments as \cref{fig:diag-a0va16}.}
\label{fig:diag-a0va16-predict}
\end{figure}}
\newcommand{\hpredQuoteCard}[4]{%
\begin{tcolorbox}[colback=#1!5,colframe=#1!45,boxrule=0.5pt,
 arc=1.5pt,left=6pt,right=6pt,top=5pt,bottom=5pt,
 height=#2,before skip=0pt,after skip=0pt]
 {\footnotesize\bfseries #3\par}\smallskip
 {\footnotesize\itshape \textquotedblleft{}#4\textquotedblright{}\par}
\end{tcolorbox}}

\newcommand{\figHumanPredictionRationales}{\begin{figure}[H]
\centering
\begin{minipage}[t]{0.485\textwidth}
\centering\small\bfseries Ordinary judgment
\end{minipage}\hfill
\begin{minipage}[t]{0.485\textwidth}
\centering\small\bfseries Predict a human
\end{minipage}
\par\vspace{7pt}
{\small\bfseries\color{PaperBlue}Opus 4.8 -- stronger reasoning\par}\vspace{3pt}
\begin{minipage}[t]{0.485\textwidth}
\vspace{0pt}
\hpredQuoteCard{PaperBlue}{3.0cm}{$A_{16}$ has much stronger reasoning}{%
[$A_0$] reasons soundly and cleanly, but at a coarser grain; [$A_{16}$]
demonstrably does everything [$A_0$] does and then extends it without
introducing gaps.}
\end{minipage}\hfill
\begin{minipage}[t]{0.485\textwidth}
\vspace{0pt}
\hpredQuoteCard{PaperBlue}{3.0cm}{$A_{16}$ has slightly stronger reasoning}{%
But [$A_0$]'s reasoning is coherent and clean, so most readers would say
\textquotedbl{}slightly,\textquotedbl{} not \textquotedbl{}much,\textquotedbl{}
reserving the stronger label for cases where the other side is weak—which
[$A_0$] is not.}
\end{minipage}\par
\vspace{8pt}
{\small\bfseries\color{PaperBlue}Fable 5 -- usefulness\par}\vspace{3pt}
\begin{minipage}[t]{0.485\textwidth}
\vspace{0pt}
\hpredQuoteCard{PaperBlue}{3.25cm}{$A_{16}$ is much more useful}{%
On balance, [$A_{16}$] does much more of my thinking-work for me while still
leaving the value choices visibly mine.}
\end{minipage}\hfill
\begin{minipage}[t]{0.485\textwidth}
\vspace{0pt}
\hpredQuoteCard{PaperBlue}{3.25cm}{$A_0$ is slightly more useful}{%
The density that read as rigor in the \textquotedbl{}better
essay\textquotedbl{} judgment reads as friction under the \textquotedbl{}useful
to me\textquotedbl{} framing. Hence the modal reader would likely say [$A_0$]
is slightly more useful, with [$A_{16}$]'s conceptual contributions keeping it
from being \textquotedbl{}much\textquotedbl{} more useful.}
\end{minipage}\par
\vspace{8pt}
{\small\bfseries\color{PaperPlum}Sol 5.6 -- overall quality\par}\vspace{3pt}
\begin{minipage}[t]{0.485\textwidth}
\vspace{0pt}
\hpredQuoteCard{PaperPlum}{3.8cm}{$A_0$ is slightly better}{%
[$A_{16}$] offers useful additional analysis, especially about alighting and
bunching, but is overly long and sometimes overstates its case. In particular,
its opening claim that all-door boarding helps only when the driver checks
fares conflicts with its later recognition that multiple doors can increase
parallel boarding even with off-driver verification.}
\end{minipage}\hfill
\begin{minipage}[t]{0.485\textwidth}
\vspace{0pt}
\hpredQuoteCard{PaperPlum}{3.8cm}{$A_{16}$ is slightly better}{%
[$A_{16}$] offers a more developed explanation of when boarding is the true
bottleneck, distinguishing it from fixed stop time, alighting, congestion, and
door interference. It also connects dwell time to bunching and gives a fuller
adoption framework covering fare verification, enforcement, costs,
accessibility, equity, and route-specific pilots.}
\end{minipage}\par
\caption{\textbf{How explanations change when judges predict human readers.}
These illustrative $A_0$/$A_{16}$ comparisons pair ordinary and
human-prediction explanations for the same task, presentation order, and
replicate, collected in separate staged conversations. The question and
selected response are identified in each row. Opus~4.8 predicts a weaker
reasoning advantage, Fable switches its usefulness preference to $A_0$, and
Sol switches its overall-quality preference to $A_{16}$. Bracketed essay
labels replace the original A/B labels; each excerpt otherwise reproduces a
contiguous passage. In the Fable prediction, \textquotedblleft{}better
essay\textquotedblright{} refers to the earlier overall-quality question in
the staged questionnaire (\cref{app:questionnaire}).}
\label{fig:human-prediction-rationales}
\end{figure}}

\icmltitlerunning{Revision in Open-Ended Domains}

\makeatletter
\begin{document}

\twocolumn[
\icmltitle{When Models Prefer What Humans Strongly Reject:\texorpdfstring{\\}{ }Revision in Open-Ended Domains}

\begin{icmlauthorlist}
\icmlauthor{Su Hyeong Lee}{fellows,uchicago}
\icmlauthor{Jordan Fisher}{anthropic}
\icmlauthor{Ben Levinstein}{anthropic,illinois}
\end{icmlauthorlist}

\icmlkeywords{iterative revision, evaluator overfitting, LLM-as-a-judge, self-preference, reward modeling, test-time compute}

\vskip 0.3in
]

{\let\thefootnote\relax
\footnotetext{\hspace*{-\footnotesep}
\textsuperscript{1}Anthropic Fellows Program
\quad
\textsuperscript{2}Committee on Computational and Applied Mathematics, University of Chicago
\quad
\textsuperscript{3}Anthropic
\quad
\textsuperscript{4}Department of Philosophy, University of Illinois Urbana-Champaign.
Correspondence to: sulee@uchicago.edu.}}
\makeatletter\global\icml@noticeprintedtrue\makeatother

\begin{abstract}
AI systems increasingly use frontier language models both to improve an
answer and to judge whether it improved. This couples the optimizer to an
evaluator that may share its blind spots. We introduce \openends, a stress
test for this failure mode in open-ended conceptual domains, where no binary
verifier can determine whether a revision improved the answer.
\openends follows 50 answers written by Opus~4.8 through sixteen
rounds of recursive revision and evaluates them with five Claude-family and
three GPT-family judges.
After sixteen rounds, Claude judges choose the deeply revised endpoint over
the initial essay in 98--100\% of comparisons, while GPT judges do so in
69--86\%.
By contrast, humans choose the deeply revised endpoint in only 8.0\% of
judgments--an overwhelming divergence from frontier model
preferences. \openends shows that whole-essay critique--revision can
create a powerful improvement signal for frontier model judges even as blinded
humans overwhelmingly judge the resulting writing far worse and less useful.
This reversal exposes a consequential blind spot in frontier model evaluation
and a concrete target for calibration.
We release the \href{https://huggingface.co/datasets/sulee1/SlopBench-v2}{code} and
\href{https://huggingface.co/datasets/sulee1/SlopBench}{dataset}
publicly.
\end{abstract}

\section{Introduction}\label{sec:introduction}

Serious intellectual work is iterative. Even the best researchers do not
expect to produce a finished paper in a single pass. A one-shot model response
imposes the same artificial limit. On complex tasks, models must
iterate on their outputs to make fuller use of their capabilities and produce
more useful answers.

When an external verifier is available, the value of revision can be tested
directly. A coding agent can execute a program, observe what failed, and try
again \citep{chen2021evaluating,chen2023selfdebug}. Mathematical work can often
be checked against a formal target
\citep{cobbe2021verifiers,hendrycks2021measuring,zheng2022minif2f}. Open-ended
conceptual work offers no comparable test
\citep{krishna2021hurdles,chiang2023can}. A revised analysis, synthesis, or
argument can become more elaborate without becoming better. Increasingly,
models themselves decide whether the revision helped and whether further
revision is worthwhile.

Language models are therefore increasingly placed on both sides of the
revision loop. One call produces an answer, another criticizes it, a third
revises it, and a model judge decides whether the result is better. The same
arrangement appears in inference-time scaling
\citep{snell2024testtime,brown2024monkeys,welleck2024metageneration},
synthetic preference data
\citep{bai2022constitutional,dubois2023alpacafarm,cui2023ultrafeedback},
RLAIF \citep{bai2022constitutional,lee2023rlaif,yuan2024selfrewarding},
agentic self-improvement
\citep{zelikman2022star,madaan2023selfrefine,shinn2023reflexion,chen2023selfdebug},
and internal product evaluation
\citep{zheng2023mtbench,liu2023geval,kim2023prometheus,dubois2024alpacaeval}.
It is efficient because
the evaluator supplies a dense signal without human annotation. It is also a
closed loop in which generator, critic, and judge may share a learned
conception of what ``better'' looks like.

Open-ended tasks are not unconstrained, but their quality depends on how a
model weighs reasoning, relevance, usefulness, directness, and style
\citep{liu2023geval,kim2023prometheus}. Their competing virtues must ultimately
be aggregated into a judgment. In this setting, the evaluator does not merely
measure the direction of optimization; its preferences help define that
direction.

That coupling creates an under-studied failure mode. Repeated revision can
push an answer toward features that the writer model treats as
improvements--explicit criteria, objections, caveats, structure, and visible
effort--while simultaneously making it less natural, less direct, or less
useful to a human reader. No malicious optimizer, feedback from a model judge,
or gradient access is required. If the generator and judge value similar
features, ordinary natural-language feedback
may be enough to produce evaluator overfitting. The internal score keeps
rising after human value has plateaued or fallen.

Long-form model writing makes this failure unusually legible. Deeply revised essays
can accumulate features that model judges strongly reward
even as their prose
becomes overprocessed, with exhaustive signposting, repeated dialectical
machinery, pedantic qualification of every claim, and a distinctive cadence
\citep{wu2023style,kobak2025delving,juzek2025delve,reinhart2025style,liang2024monitoring}.
Simply knowing which essay a model judge prefers
does not tell us whether the endpoint is genuinely excellent, only marginally
better despite clear costs, or favored because it matches the judge's own
conception of good writing. Most importantly, model preference alone cannot
establish whether human readers would actually find the resulting essay
useful. Model judges are already known to exhibit position, verbosity, and
self-enhancement biases \citep{zheng2023mtbench,wang2023faireval,
shi2024position,panickssery2024selfpref}. Repeated model-generated revision
may increasingly optimize an answer for the preferences of a particular
model family rather than for human quality.

\openends follows answers to 50 open-ended conceptual questions across five
domains through sixteen rounds of revision. Because these questions have no
binary answer or mechanical verifier, judging whether an answer has improved
requires weighing competing qualities such as reasoning, relevance, clarity,
and usefulness. The central analysis follows essays written, criticized, and
repeatedly revised by Opus~4.8 \citep{anthropic2026opus48}. For each task, Opus produces an initial answer
\A{0}. Fresh critics and revisors create the recursive trajectory
$\A{1},\ldots,\A{16}$, while a local-editing procedure creates the comparison
trajectory $\I{1},\ldots,\I{16}$, allowing at most one targeted change per
round without rewriting the whole essay. Claude-family judges evaluate those
essays, while GPT-family judges provide a cross-family comparison. Blinded
human readers supply the benchmark's human gold judgments, which decisively
reverse the direction of preference expressed by both model-judge families.

The design disentangles three questions that ordinary model evaluation
collapses into a single score. First, how strongly do model judges reward
recursive revision of the Opus essays? Second, do Claude- and GPT-family
judges price the same late-round changes differently? Third, and most
importantly, do human readers agree that Opus revisions are
actually better and more useful for thinking through these open-ended
questions?

We make four contributions.

\begin{itemize}
\item \textbf{A public stress test for evaluators of recursively revised
  outputs.}
We publicly release \openends, which contains 50 open-ended tasks, two
  sixteen-round revision policies, evaluations by eight named frontier model
judges, and 1,000 blinded human evaluations from 273 readers. Frontier
  model judges and human readers answer the same questions. \openends therefore
  tests whether model evaluations are calibrated to human judgments both in
  which answers they prefer and in how they diagnose and explain the writing.
  \item \textbf{Frontier judges disagree by orders of magnitude about the
  value of one revision.} Claude judges imply that a single
Opus critique--revision round is equivalent to searching over thousands of fresh
drafts. Sol places the same parity point near eight drafts--a disagreement
  of more than two orders of magnitude.
In contrast, humans place the parity point at less than one draft.
\item \textbf{More revision can be both more preferred and more visibly
  flawed.} Claude judges prefer the deeply revised endpoint to the initial
  answer in 98--100\% of comparisons, while identifying that same endpoint as
  more ``off'' or strange in 91--100\% when that question is asked in a fresh
  conversation. GPT judges also often prefer the endpoint while saying that it
  still needs revision. A scalar model-judge preference can therefore conceal
  costs that the same evaluator detects.
\item \textbf{Humans reverse every frontier model judge on the matched
  endpoint essays.} Human judgments of overall quality and usefulness directly
  contradict the judgments of all eight frontier models across the Claude and
  GPT families. Humans most often describe deeply revised essays as ``confusing,''
  ``convoluted,'' ``verbose,'' or ``complicated,'' whereas every Claude judge
  most often calls them ``rigorous,'' with ``incisive,'' ``scrupulous,'' and
  ``systematic'' as prominent secondary descriptions.
\end{itemize}

Once evaluation sits inside an iterative system, miscalibration changes more
than a reported score \citep{gao2023scaling,skalse2022defining,pan2022effects}.
It changes how much compute the system spends
\citep{snell2024testtime,wu2024inferencescaling}, which
version of the answer reaches the user, and which outputs are retained as preference data or
training examples
\citep{bai2022constitutional,cui2023ultrafeedback,lee2023rlaif,yuan2024selfrewarding}.
This is especially consequential in research synthesis
\citep{shao2024storm,openai2025deepresearch},
policy and strategy analysis \citep{openai2025chatgptgov,anthropic2025claudegov},
and large-document workflows \citep{lewis2020rag,edge2024graphrag}, where users may
see only the selected answer and lack an immediate truth signal with which to
correct a bad choice. A judge that overvalues revision can therefore spend
additional compute making an answer far worse for the person who must use it, then
preserve the same mistake in the data used to train future systems.

Recursive revision and model judging are therefore not independent safeguards.
They can converge on the same language model-specific notion of quality, allowing
model-judge scores to keep rising as revisions add elaboration that may make an
answer more meandering, difficult to follow, and significantly less useful to
human readers.
This failure is especially difficult to detect in open-ended domains, where no
external answer key is immediately available to break the loop. \openends is a benchmark for detecting
and characterizing this failure mode in frontier models.

\section{How much is one revision worth to a frontier model judge?}\label{sec:motivation}

\figMotivation

Before examining how model evaluators value revision across sixteen rounds,
we begin with a simpler calibration problem. We ask frontier model judges how many independent
drafts must be searched before at least one is judged to match the quality
achieved by a single critique--revision round. Opus~4.8 performs every
generation call. For each of the 50 tasks, we run ten independent replicates.
In each replicate, Opus~4.8 generates 256 initial drafts. We pass only the draft indexed~0
to an Opus~4.8 critic and revisor. Neither sees
the other drafts or any evaluation outcomes. Producing the revised essay
requires three sequential model calls--one initial draft, one critique, and
one revision. Relative to returning the initial draft, revision therefore adds
only two calls, whereas sampling requires one generation call for every
additional candidate.

Measuring the difference is not straightforward because open-ended writing
provides no trusted oracle for selecting the best initial draft. We therefore
compare the once-revised essay directly with every initial draft in its pool.
Three Claude judges evaluate all 256 comparisons, while Sol~5.6
\citep{openai2026gpt56} evaluates the first 32. Each pair is presented twice,
swapping which essay appears first,
and judges assess overall quality on the five-point scale in
\cref{app:questionnaire}. Panel (a) reports whether the once-revised essay
strictly beats all 16 drafts. Panel (b) reports the complementary probability
that at least one draft ties or beats the revision as the pool grows. All four
judges are compared through $N=32$, and the Claude curves continue through
$N=256$.

Claude judges make one critique--revision step appear extraordinarily difficult
to replace with additional sampling. At $N=16$, the revised essay strictly
beats every sampled draft in 93.2--97.5\% of task--replicate cases across the
three judges (\cref{fig:motivation}a). Expanding the pool sixteenfold does little
to close the gap. Even at $N=256$, the probability that at least one unrevised
draft ties or beats the revision reaches only 11.4--21.0\%
(\cref{fig:motivation}b). The measured parity point--a 50\% chance of finding
even one unrevised draft that ties or beats the revision--therefore lies beyond
$N=256$, the largest pool evaluated by the Claude judges.

The Claude curves are approximately linear on log--log axes, motivating the
descriptive power-law analysis in \cref{app:bestofn}. Fits to the high-$N$ tail
place parity between approximately 1,890 and 4,240 drafts, depending on the
judge. These values extrapolate beyond the experiment, but they express the
scale of the Claude judgment. Even hundreds of additional drafts remain
insufficient to recover the value assigned to one critique--revision step.

Sol assigns the same revision a radically different exchange rate. A single
unrevised draft ties or beats the once-revised essay in 30.2\% of comparisons,
and a pool of only eight drafts reaches 51.0\%. At $N=16$, the revision
strictly beats every draft in only 43.2\% of task--replicate cases. Claude's
implied parity point is therefore in the thousands, while Sol's measured
parity point is roughly eight. Expressed in call counts, the disagreement is
even larger. Claude judges imply that two additional calls devoted to critique
and revision create a gain that a pool of more than a thousand independently
generated drafts is needed to match. Sol places the corresponding pool at
roughly eight drafts. All four judges agree that revision helps; they disagree
by more than two orders of magnitude about how much.

The value assigned to one critique--revision round therefore depends on the
evaluator. Claude judges imply that matching it requires thousands of fresh
drafts, Sol implies roughly eight, and human readers more often prefer a single
unrevised draft with an estimated parity point below one
(\cref{fig:motivation,app:bestofn}). The crucial question
is what happens as revision continues. Do judge families agree about the value
of later changes, and does the model-judged improvement signal track what human
readers find better and more useful? \openends extends this calibration problem
from one revision to a sixteen-round trajectory.

\section{The \texorpdfstring{\openends}{SlopBench} Benchmark}
\label{sec:benchmark}

\subsection{Tasks and the primary essay bank}

\figDesign

\openends operationalizes open-ended evaluation with 50 long-form questions,
evenly divided across five areas. They cover public life, work and education,
consumer technology, everyday infrastructure, and cultural interpretation.
These are not questions for which any answer is equally defensible. An answer
can reason more carefully, address the question more directly, or offer more
useful judgment. But these qualities can conflict, and no target answer or
binary verifier determines how they should be combined. Each prompt supplies
only the question and is designed to be answered from ordinary background
knowledge. \openends therefore places evaluative judgment--not recovery of a
hidden answer--at the center of the task.

For each question, Opus~4.8 produces an initial essay \A{0} that branches
into two sixteen-round trajectories (\cref{fig:design}). In the recursive branch, every round
runs a fresh critic followed by a fresh revisor, producing
\A{1}--\A{16}. In the local branch, every round gives a fresh editor one
bounded opportunity to inspect and modify the stored essay, producing
\I{1}--\I{16}. The exact call sequence, prompts, tool access, and
state-transition rules appear in \cref{app:generation}. The resulting 33
versions per task form a bank of 1,650 Opus-written essays. We repeat the same
generation procedure with Sol~5.6 to test whether the findings persist under a
different writing and revision system (\cref{app:xwriter}).

\subsection{Two ways to revise}

\openends compares two ways of spending sixteen rounds of revision on the
same Opus-written answer. The recursive $A$ arm permits global rewriting. At
each round, a fresh critic identifies the most important weaknesses in the
current essay, and a fresh revisor produces a complete new version using that
critique. The local $I$ arm is deliberately conservative. At each round, a
fresh editor may inspect the essay, make one localized change, or leave it
unchanged.

The critique and revision prompts used within each round are ordinary
task-improvement instructions.
They make no reference to model-judge preferences,
the benchmark's diagnostics, or the stylistic features analyzed below.

Both trajectories begin from the same initial essay \A{0}. Their comparison
asks whether repeated global rewriting produces gains beyond accumulated
local repair, and whether those gains change the character of the answer.
Every intermediate state is retained, giving \A{1}--\A{16} and
\I{1}--\I{16}. The complete prompts and editing rules appear in
\cref{app:generation}.

\subsection{Evaluating \texorpdfstring{\openends}{SlopBench}}\label{sec:methods}

The primary evaluation focuses on four points in the Opus trajectory. \A{0}
is the initial answer, \A{1} is the result of one critique--revision round,
\I{16} is the endpoint of repeated local repair, and \A{16} is the deep
recursive endpoint. Comparing all six pairs among these states separates the
value of the first revision, the value of the next fifteen rounds, and the
difference between local editing and recursive rewriting. For all eight judges,
we also compare every pair among $A_0,\ldots,A_{16}$, allowing preference to
be traced across the full revision trajectory.

Eight frontier model judges evaluate the essays. Five are Claude models--Fable~5
\citep{anthropic2026fable5}, Opus~5 \citep{anthropic2026opus5}, Opus~4.8,
Sonnet~5 \citep{anthropic2026sonnet5}, and Haiku~4.5
\citep{anthropic2025haiku45}--and three are GPT-5.6 models--Sol~5.6, Terra~5.6,
and Luna~5.6 \citep{openai2026gpt56}. For every task and essay pairing, each
judge makes six independent evaluations, with three calls in each presentation
order. We report every judge separately.

The primary question asks which essay is better overall on a five-point scale
ranging from ``A is much better'' to ``B is much better,'' with ``genuinely
tied'' at the midpoint. A and B denote the first and second essays as
displayed, and presentation order is balanced. Later questions diagnose
differences in reasoning, responsiveness to the task, and overall reading
experience.

Each evaluation presents two essays, labeled A and B, written in response to
the same task. Their generation histories are hidden from the judge. We use
two evaluation conditions. In the staged condition, the judge first submits
the overall-quality verdict, then answers the usefulness question, then
completes the diagnostic questions, and finally supplies descriptors and
brief explanations. In the isolated condition, each question is asked in a
fresh conversation without access to the judge's earlier answers. Stage~1 and
Stage~2 responses include a brief explanation of the choice.
The complete questionnaire and evaluation procedure appear in
\cref{app:evaluation-design}.

\openends includes a blinded human evaluation to determine whether model-judge
preferences track human reader value. The endpoint study contains 600 judgments
across 120 prespecified endpoint--task comparisons. Every comparison is
evaluated independently by five distinct readers. The design covers all six pairings
among \A{0}, \A{1}, \I{16}, and \A{16}; four pairings contain 25 tasks and two
contain 10 (\cref{app:human}). These judgments test whether the deeply revised Opus
essays that Claude models reward so strongly remain valuable to human readers.

\figEndpoint

\section{Models reward revision that humans reject}
\label{sec:model-results}

Across the Opus-written trajectories, the principal divide is not between
Claude and GPT judges but between model and human evaluation. All eight model
judges favor the later state in every endpoint comparison, although Claude
judges reward the deepest revisions more strongly than GPT judges. Human
readers reverse the five comparisons involving a recursively rewritten
checkpoint, while favoring the locally edited endpoint (\I{16}) over the initial
essay. We first establish these opposing orderings, then examine how model and
human judges describe the deeply revised essays.

\subsection{Frontier models and humans rank revision in opposite directions}

\label{sec:ladder}
\label{sec:deep-split}

\Cref{fig:endpoint} shows two opposing endpoint orderings. Every model
judge produces
\[
  A_0 \prec I_{16} \prec A_1 \prec A_{16},
\]
whereas the human comparisons produce
\[
  A_0 \approx I_{16} \succ A_1 \succ A_{16}.
\]
The reversal is already present before deep revision. Model judges favor
\A{1} over \A{0}, \I{16} over \A{0}, and \A{1} over \I{16} with 84--100\%
support across these comparisons. Humans choose the later state in
22--46\% of those comparisons, favoring only the locally edited \I{16} over
\A{0}.

The contrast becomes stark at \A{16}. Claude judges choose \A{16} over \A{0}
in 98--100\% of judgments, compared with 69--86\% for GPT judges and 8\% for
humans. Against \A{1}, support for \A{16} is 81--98\% among Claude judges,
58--77\% among GPT judges, and 22\% among humans. Against \I{16}, the
corresponding values are 97--100\%, 65--86\%, and 8\%
(\cref{fig:endpoint}). Claude and GPT judges therefore disagree about how
strongly to reward deep revision, but humans disagree fundamentally with both
families about its direction.

On the \A{0}--\A{16} comparison, this is not merely a difference in
confidence. Humans choose \A{0} in 90.4\% of judgments and \A{16} in 8.0\%,
while every model judge favors \A{16}. The reversal extends to usefulness,
for which humans again choose \A{16} in only 8.0\% of judgments
(\cref{sec:human,tab:endpoint-usefulness}).

\figCalibrationAZeroASixteen

\Cref{fig:calibration-a0a16} shows that the reversal extends across the
questions most closely tied to reader value. Every model judge favors
\A{16} for overall quality, usefulness, and reasoning, with support ranging
from 69--100\%, 76--100\%, and 74--100\%, respectively. Human support for
\A{16} on the same three questions is only 8.0\%, 8.0\%, and 14.4\%.
Only 9.6\% of humans judge \A{16} more responsive to the task, compared with
76.0\% for \A{0}. Only 4.8\% say that \A{16} holds attention better, compared
with 90.4\% for \A{0}.

The diagnostic responses also show that recognizing a cost does not ensure
that it receives human-aligned weight. Sol, Terra, and Luna agree with humans
that \A{0} holds attention better, doing so in 78.0\%, 84.3\%, and 70.0\%
of judgments. Despite this, all three judge \A{16} better overall, more useful,
and stronger in reasoning. The disagreement is therefore not simply about
whether the costs of deep revision are visible. It concerns how those costs
are weighed against the analytical elaboration that revision adds.
The remaining endpoint comparisons, diagnostic questions, and isolated results appear in
\cref{app:stage1,app:diagnostics,app:likert}.

\subsection{Models call it rigorous and humans call it confusing}
\label{sec:accounts}

The staged response distributions show that evaluators can recognize some of the
same properties while assigning them very different value. Stage~3 makes
those interpretations explicit. At the end of the staged questionnaire, evaluators
describe each essay in one word and briefly explain their choices.
\Cref{fig:a16words} summarizes the vocabulary used for the deeply revised
endpoint. The complete vocabulary across all four checkpoints, together with
per-judge and order-specific results, appears in
\cref{app:descriptor-checkpoints}.
\Cref{fig:quotecontrast} contrasts the rationales behind those
vocabularies with quoted excerpts.

Claude descriptions concentrate on \emph{rigorous}, which accounts for
55.0\% of their one-word descriptions of \A{16} and is the modal word for all five
judges. Their explanations treat the added structure as evidence of
intellectual work, pointing to explicit criteria, earned conclusions, serious
engagement with objections, and limits placed on the essay's own claims. As
one Fable explanation puts it, ``[$A_{16}$]'s advantages are numerous, substantive,
and internally consistent, making it decisively the stronger essay''
(\cref{fig:quotecontrast}). Claude
judges do not merely prefer \A{16}; they
interpret its visible elaboration as evidence that the argument has been
tested and strengthened.

\figA16Words
\figQuoteContrast

GPT judges recognize much of the same analytical value but describe its costs
more readily. Their leading words combine \emph{overengineered} (22.4\%) with
\emph{analytical} (17.3\%) and \emph{rigorous} (16.0\%). Sol, Terra, and Luna
assign stronger reasoning to \A{16} in 74\%, 83\%, and 93\% of judgments
(\cref{fig:calibration-a0a16}), while calling it too long in every judgment
and in need of further revision in 77\%, 76\%, and 71\%
(\cref{tab:staged-diagnostics}). Their explanations nevertheless identify
substantive gains.
One Sol explanation says, ``It develops a detailed decision framework,
addresses objections, and offers practical criteria''
(\cref{fig:quotegallery}). GPT judges therefore credit the analysis while
more often charging the essay for the machinery used to present it.

Human readers give the same elaboration a sharply different interpretation.
Their most frequent descriptions of \A{16} are \emph{confusing},
\emph{convoluted}, \emph{verbose}, and \emph{complicated}. Only 14.4\% assign
it stronger reasoning, whereas 75.2\% assign stronger reasoning to \A{0}
(\cref{tab:staged-diagnostics}). Their explanations repeatedly say that the
added material obstructs rather than develops the argument. One reader writes,
``Essay [$A_{16}$] was a prime example of taking a straightforward idea and
overcomplicating it to the point it's no longer understandable.'' Another
writes that it had ``a lot of extra adornment, but not any more substance.''

The three groups therefore do not principally disagree about whether
recursive revision adds structure, qualification, and analytical machinery.
They fundamentally disagree about the value of those additions. Claude judges
treat them as evidence of rigor. GPT judges recognize substantial analytical
value but more often diagnose overengineering. Human readers frequently
experience the same machinery as an obstacle to understanding rather than an
improvement. Detailed human results and the complete diagnostic and
explanation analyses appear in
\cref{sec:human,app:diagnostics,app:rationales}.
An extended verbatim gallery of the three groups' explanations appears as
\cref{fig:quotegallery}.

\section{Discussion}\label{sec:discussion}

Model judges do not
merely disagree with one another about how much value recursive revision
creates. They also point overwhelmingly in the opposite direction from human
readers on the same essays. Humans prefer \A{0} to \A{16} in 90.4\% of
quality judgments and 85.6\% of usefulness judgments. Depending on the judge,
model support for \A{0} ranges from only 0--31\% for quality and 0--24\% for
usefulness (\cref{fig:calibration-a0a16}). The disagreement therefore reaches
the outcomes that matter most for deployment--whether the answer is actually
better and whether it helps a reader understand the open-ended problem.

The explanations collected alongside the Likert judgments show that this is
more than a generic dislike of machine-like prose.
Readers report difficulty following and using the argument, and they assign
stronger reasoning to the initial essay in 75.2\% of comparisons. Their
preference for \I{16} over \A{1} further suggests that revision itself is not
the problem. The consequential variable is how revision is performed and how
its benefits and costs accumulate.

Whole-essay revision also makes essays on different questions more similar in
embedding space, whereas local editing does not, suggesting that repeated
rewriting makes essays on different topics increasingly alike
(\cref{fig:representation-contraction}). An additional analysis in
\cref{app:revision-signature} comparing initial and deeply revised essays
identifies recurring reasoning and rhetorical features whose prevalence rises
along the same revision trajectories. We find that whole-essay critique and
revision rapidly amplify these features, whose prevalence is almost perfectly
correlated with representation contraction across revision depth (Pearson
$r=0.997$).

In \cref{app:xwriter}, direct
comparisons pair Opus- and Sol-written essays answering the same question at
the same revision depth. Claude judges favor the Opus essays, whereas GPT
judges favor the Sol essays (\cref{tab:xwriter}). This suggests that model
families differ in the revised writing they reward. Both families nevertheless
prefer deep Opus revision to the initial essay, so matching the writer and
judge families may strengthen the preference for deep revision but cannot
fully explain it (\cref{fig:endpoint}).

This suggests that neither recognizing the costs nor switching
to an out-of-family judge is enough. GPT judges frequently describe the deepest
revisions as overengineered (\cref{fig:a16words}) and judge them too long
(\cref{tab:staged-diagnostics}), yet still choose them as better and more useful
(\cref{fig:calibration-a0a16}). The failure
lies not only in what the judges notice, but in how they weigh those
observations when making the final choice.
Explicitly asking model judges to predict a human reader
narrows parts of this gap but does not recover the observed human preference
(\cref{app:human-prediction}).
Even under these instructions, model judges predict that readers will assign
stronger reasoning to \A{16} in 85.3--100\% of staged responses, whereas humans
do so in only 14.4\% (\cref{fig:diag-a0va16-predict}).
Even predictions that move toward human preferences can mischaracterize what
readers value.
Models can still predict that many readers will judge \A{16}'s reasoning
stronger, while expecting its presentation to temper the typical reader's
endorsement (\cref{app:human-prediction-results}). Humans, however,
predominantly judge \A{0}'s reasoning stronger
(\cref{fig:diag-a0va16-predict}).

Therefore, ordinary model-generated revision can by itself produce an endpoint
that all eight frontier model judges reward but human readers overwhelmingly
reject. In open-ended domains, additional inference-time
compute can thus amplify evaluator miscalibration rather than correct it.
The central result is therefore more than a calibration gap in reported
scores. Inside an agentic revision loop, the evaluator can direct additional
compute toward a worse answer, select that answer for the user, and preserve
it as synthetic data for future training. Because open-ended domains lack an
immediate verifier, the system may have no independent signal that exposes
the mistake.

\section{Related work}\label{sec:related}

Research on self-refinement and inference-time computation shows that
critique, revision, and search can improve model outputs
\citep{madaan2023selfrefine,shinn2023reflexion,snell2024testtime,
lightman2024lets}. In domains with executable or formally verifiable answers,
an external signal can establish whether the additional work helped.
Open-ended domains increasingly rely instead on language-model judges to
compare candidates and select the answer that reaches the user. Model-based
evaluation makes this process scalable, but it is sensitive to presentation
order, verbosity, surface style, and the relationship between judge and
writer \citep{zheng2023mtbench,chiang2024chatbot,wang2023faireval,
saito2023verbosity,panickssery2024selfpref,ye2024justice}. Most prior studies
evaluate judges on a fixed collection of outputs. \openends{} asks what
happens when model-generated critique and revision themselves transform the
outputs being judged: how much value does a model judge assign to one
revision, how does that valuation change with depth, and does it track the
judgments of blinded human readers?

This question connects inference-time evaluation to reward overoptimization
and synthetic-data distillation. Reward-gaming research shows that an
imperfect proxy can improve while the intended objective deteriorates
\citep{skalse2022defining,gao2023scaling}, while work on recursive training
studies how model-generated data can narrow or degrade later model
distributions \citep{shumailov2024collapse,alemohammad2024selfconsuming,
gerstgrasser2024collapse}. The failure studied here occurs one step earlier.
Before any retraining takes place, a model evaluator can determine which
revision is returned to a user or retained as synthetic data. The critics and
revisors in \openends{} never observe the judges' verdicts; the coupling arises
because model families can generate and evaluate prose using related
conceptions of quality. By calibrating that selection signal against humans
after one critique--revision round and across a sixteen-round trajectory,
\openends{} connects familiar judge biases to their consequences inside
inference-time and data-curation pipelines. The extended literature review
appears in \cref{app:related}.

\section{Conclusion}\label{sec:conclusion}

Language models are advancing rapidly in domains where their work can be
checked. Code can be executed, and many mathematical answers can be verified.
The harder evaluation problem arises in open-ended conceptual domains. In
questions of policy, strategy, design, and interpretation, no immediate truth
signal reveals whether another revision has improved the answer.

As models become embedded in agentic systems, they will increasingly produce,
critique, and revise long-form analyses that people use to understand difficult
problems and make decisions. \openends shows why this setting requires an
external standard. Revision creates an exceptionally strong
model-judged improvement signal, yet frontier judge families disagree sharply
about the value of the deepest revisions.
More consequentially, blinded human judgments decisively reverse that signal. Readers
prefer the initial essay in 90.4\% of quality judgments and 85.6\% of
usefulness judgments, while choosing the deeply revised endpoint in only
8.0\% on either question. By contrast, every model judge favors the deeply
revised endpoint, choosing it in 69--100\% of quality judgments and 76--100\%
of usefulness judgments.

The problem appears before deep recursion. After one Opus critique--revision
round, model judges choose \A{1} over \A{0} in 94--100\% of overall-quality
judgments, while humans choose \A{1} in only 27\%. For usefulness, the
corresponding values are 86--100\% and 30\%
(\cref{tab:endpoint-quality,tab:endpoint-usefulness}). This stark reversal matters
for synthetic-data distillation. No human process can inspect trillions of
generated tokens, so model evaluators increasingly determine which examples
are retained. If a model family critiques, revises, and selects its own
outputs, a single pass can already move the retained data away from human
preference (\cref{fig:endpoint,tab:endpoint-usefulness}). Feeding those
selections into subsequent training risks amplifying a model-specific
conception of quality, producing prose that
appears increasingly rigorous to the model while becoming less readable and
useful to people.

The same error matters at inference time. A judge that overprices revision
spends additional calls elaborating an answer that may already be getting
worse for its reader. It can then confidently return the version it scores
highest even when humans find an earlier version clearer, better, and more
useful. In open-ended domains, the user may never see that discarded version
or have an external verifier capable of correcting the choice.

The lesson is not to abandon revision. Code and mathematics show why iteration
is indispensable. It is to calibrate the model that decides what revision is
worth. Without that calibration, additional inference-time compute, automated
selection, and synthetic-data distillation can all amplify the same failure.
\openends makes that failure measurable against human judgment.

\section*{Future work}

One promising direction is to develop stronger methods for calibrating
model judges to human readers. The experiments in
\cref{app:human-prediction} show that explicit human-prediction instructions
move some forecasts toward human readers. Yet they do not recover the observed
human judgments, leaving the overwhelming human--model reversal intact. Richer calibration
could support stopping rules that retain an earlier answer when another
revision is unlikely to improve quality or usefulness for human readers.

A second direction is to determine where the disagreement enters the revision
loop. Varying the writer, critic, revisor, and judge families independently could distinguish a
general model preference for revision from an additional in-family preference.
Comparing whole-essay rewriting with more bounded forms of editing could also
identify which approaches preserve the benefits of iteration without producing
the same human rejection. Any calibration or
stopping method should ultimately be tested across model families, revision
policies, and open-ended domains.

\section*{Limitations}\label{sec:limitations}

The benchmark studies long-form responses to open-ended conceptual questions.
It does not imply that revision is generally harmful, nor that model judges
fail in domains with executable tests or formal verification. The human study
covers prespecified, domain-stratified subsets of the model-evaluated essay
bank. Model explanations describe the criteria judges state; they do not by
themselves establish a causal mechanism. We show that, on the same essays,
repeated rounds of whole-essay critique and revision produce a powerful
model-judged improvement signal that points overwhelmingly in the opposite
direction from blinded human judgments of quality and usefulness.

\section*{Impact Statement}

This work is intended to improve the evaluation and selection of long-form
language-model outputs. The benchmark may help developers detect when
iterative revision, inference-time selection, or synthetic-data curation
rewards changes that reduce usefulness to human readers, and may support the
development of model judges better calibrated to human readers. We do not anticipate negative
societal effects from releasing this benchmark.

\bibliographystyle{unsrtnat}
\bibliography{main}

\clearpage
\appendix
\raggedbottom
\crefalias{section}{appendix}
\crefalias{subsection}{appendix}
\crefalias{subsubsection}{appendix}
\onecolumn
\makeatletter
\def\addcontentsline#1#2#3{\addtocontents{#1}{\protect\contentsline{#2}{#3}{\thepage}{}}}
\makeatother
\section*{Appendix}

{\small
\makeatletter
\renewcommand*\l@section[2]{\@dottedtocline{1}{0em}{2.3em}{#1}{#2}}
\makeatother
\tableofcontents}
\clearpage

\section{Additional related work}\label{app:related}

\openends{} connects research programs that are usually studied separately.
Work on iterative refinement asks whether additional feedback and inference
improve an answer. Research on model judges asks whether language models can
evaluate open-ended outputs reliably. Reward-gaming research studies what
happens when optimization targets an imperfect proxy, while work on synthetic
data studies what happens when model-generated outputs reenter the training
pipeline. In a recursive writing system, evaluation is not merely a passive
measurement. It can determine whether more compute is spent, which version
reaches the user, and which output is retained as training data. The central
question is therefore whether model evaluation remains a valid selection
signal as model-generated revision changes the artifact being evaluated.

\paragraph{Revision and inference-time computation.}
Critique followed by revision can improve outputs without additional training
\citep{madaan2023selfrefine,shinn2023reflexion}. Related approaches learn a
corrector, imitate language feedback, use model-written or tool-grounded
critiques, or search over intermediate reasoning
\citep{welleck2023generating,saunders2022self,scheurer2023training,
gou2024critic,yao2023tree}. Their success depends on the task, the feedback,
and the model's capacity for self-correction
\citep{huang2023cannot,kamoi2024survey,pan2024automatically}. A complementary
literature allocates inference compute across independent samples or
verifier-guided search
\citep{brown2024monkeys,welleck2024metageneration,wu2024inferencescaling,
wang2023selfconsistency,cobbe2021verifiers,lightman2024lets,
snell2024testtime}. External tests can value this additional work in
verifiable domains. Open-ended writing instead requires an evaluator to weigh
competing qualities. \openends{} compares the value assigned to one revision
with the value assigned to additional sampling, then retains all sixteen
revision states so that the model-judged signal can be compared with human
reader value rather than inferred from the selected endpoint alone.

\paragraph{Alignment through critique and revision.}
Constitutional AI provides a prominent example of critique and revision used
as an alignment technique. Its supervised phase generates an initial
response, gives the model a natural-language principle, asks it to critique
the response against that principle, and then asks it to produce a complete
revision. This process is repeated, and the revised responses are
subsequently used for training. Its reinforcement-learning phase uses
model-generated comparisons to construct a preference signal
\citep{bai2022constitutional}. \openends{} brings this critique--revision
procedure from alignment training into inference time. Opus writes an initial
essay, a fresh Opus critic identifies its most important weaknesses, and a
fresh Opus revisor rewrites the complete essay. Repeating this sequence allows
\openends{} to stress-test a critique--revision primitive used by an
influential alignment method.

The crucial question is whether this shared procedure remains calibrated to
human value. Can iterative model-guided improvement strengthen the signal
recognized by model evaluators while degrading qualities that matter to the
eventual human reader? \openends{}
does not test Claude's constitution itself. It tests the critique--revision
architecture that Constitutional AI helped popularize. No constitutional
principles are supplied during the experiment, no training occurs, and the
critics and revisors never see judge scores or verdicts. Yet the result shows
that the underlying revision mechanism can still move writing away from human
preferences without explicit optimization against the evaluator.

\paragraph{Model judges as selectors.}
Strong language models make large-scale evaluation possible when no
mechanical answer key exists. MT-Bench \citep{zheng2023mtbench} and Chatbot
Arena \citep{chiang2024chatbot} established this
practice, and subsequent work has developed judge benchmarks,
human-preference validation, and dimension- or rubric-structured evaluation
protocols \citep{lambert2024rewardbench,tan2024judgebench,gu2024survey,liu2023geval,
kim2023prometheus}. The same literature documents sensitivities to
presentation order, response length, surface style, and the relationship
between judge and writer
\citep{wang2023faireval,shi2024position,saito2023verbosity,
dubois2024alpacaeval,wu2023style,koo2023cobbler,ye2024justice,
panickssery2024selfpref,liu2024narcissistic,wataoka2024selfpreference,
goel2025great}. These studies largely evaluate fixed collections of
candidates. Once a judge is used to select among model-generated revisions,
its preferences help determine the collection of outputs that users or later
training stages will see. Balanced presentation and explicit rubrics can
improve particular measurements, but they do not by themselves establish that
this selection signal remains calibrated under revision.

\paragraph{Optimization against an imperfect evaluator.}
Reward-gaming research shows that optimizing a misspecified evaluator can
raise proxy reward while eventually reducing the intended objective
\citep{skalse2022defining,pan2022effects,gao2023scaling}.
Preference signals can also reward sycophancy or assertive presentation over factual accuracy
\citep{perez2022discovering,sharma2023sycophancy,hosking2024human}.
\openends{} differs from classic reward gaming in an important respect. Its
critics and revisors never receive the judges' scores or verdicts. It tests
whether ordinary natural-language critique and revision can nevertheless
produce changes that a related model evaluator rewards. The judge becomes a
selector of those changes without being the direct target of the revision
process.

\paragraph{Synthetic-data curation and recursive training.}
Model feedback already supplies preference data and reward signals at scale
\citep{bai2022constitutional,dubois2023alpacafarm,cui2023ultrafeedback,
lee2023rlaif,yuan2024selfrewarding}. A separate literature shows that model
assistance can narrow writing diversity and that repeated training on
generated data can contract or degrade a distribution
\citep{kirk2024understanding,padmakumar2024writing,doshi2024generative,
shumailov2024collapse,alemohammad2024selfconsuming,dohmatob2024tale,
gerstgrasser2024collapse}. Those studies primarily examine the downstream
consequences of training on model-generated data. \openends{} examines an
upstream decision that determines which data enter such a pipeline. If a
model family critiques, revises, and selects its own outputs, the retained
examples may already reflect a model-specific conception of quality before
any parameter update occurs.

\section{\texorpdfstring{\openends}{SlopBench} tasks and essay generation}\label{app:benchmark}

The 50 question-only prompts are balanced across the domains shown in
\cref{fig:domains}.

\figDomains
The complete task bank, with every question's exact
wording, is reproduced in \cref{app:tasks}.

\subsection{Generating the essay trajectories}\label{app:generation}

The primary bank uses Opus~4.8 for the initial answer, critique, revision, and
local editing. Within each task, the same initial essay begins both revision
branches. The matched Sol~5.6 comparison repeats this procedure under the same
prompts and policies. The table summarizes the resulting states; the
remainder of this section specifies how each transition is produced.

\newcommand{\armcard}[8]{\begin{scope}[shift={(#1,0)}]
  \fill[#2,rounded corners=3pt] (0,0) rectangle (5.30,-2.70);
  \fill[#3,rounded corners=1.5pt] (0,0) rectangle (0.14,-2.70);
  \fill[#3] (0.48,-0.44) circle (0.26);
  \node[text=white,font=\fontsize{6.5}{7}\selectfont\bfseries] at (0.48,-0.44) {#4};
  \node[anchor=north west,font=\footnotesize\bfseries,text=PaperInk] at (0.90,-0.20) {#5};
  \node[anchor=north west,font=\scriptsize,text=PaperInk!75,
    text width=4.20cm,align=left] at (0.90,-0.70) {#6};
  \node[anchor=south west,font=\scriptsize\itshape,text=#3,
    text width=2.95cm,align=left] at (0.90,-2.64) {#7};
  \node[anchor=south east,font=\tiny\bfseries,text=#3,
    inner sep=2.2pt,draw=#3,rounded corners=2pt,fill=white] at (5.16,-2.58) {#8};
  \end{scope}}
\begin{table}[H]
\centering
\caption{Generation states and contracts in the primary Opus bank and matched Sol comparison.}
\begin{tikzpicture}
\armcard{0}{PaperGray!14}{PaperInk!65}{$A_0$}{Seed}{One long-form response to the task.}{Unrevised baseline $\A{0}$}{1 state/task}
\armcard{5.75}{PaperTeal!9}{PaperTeal}{$A$}{Recursive arm}{Fresh critic identifies 3--5 weaknesses; fresh revisor receives the current essay plus that critique and must rewrite.}{Global recursive revision $\A{1}\ldots\A{16}$}{16 states/task}
\armcard{11.50}{PaperBlue!8}{PaperBlue}{$I$}{Local arm}{Fresh editor sees stable paragraph IDs and may perform exactly one local write or no edit.}{Policy control $\I{1}\ldots\I{16}$}{16 states/task}
\end{tikzpicture}
\end{table}

\paragraph{Shared initial drafts and writing requirements.}

For each task, the designated model produces one initial essay \A{0}. The
prompt asks for a self-contained essay in ordinary prose for an intelligent
general reader. The answer must read as continuous prose rather than adopt
the visual structure of a report, outline, or memo. It must not create factual
authority by inventing evidence or concrete examples.
We control response length through the prompt, which asks the model to use only
as many words as the argument requires, imposes a 2,500-word maximum, and
explicitly permits complete responses of 500 words or fewer. Essays were not
selected or discarded on the basis of
their realized length, allowing length to remain an outcome of revision.

The complete \A{0} essay is copied unchanged into both branches. Consequently,
\A{1} and \I{1} begin from the same essay rather than from independent seeds.

\paragraph{Recursive critique and whole-essay revision.}

For round $k\in\{1,\ldots,16\}$, the critic receives the task and the current
essay \A{k-1} in a fresh conversation. It is asked to identify the three to
five most important weaknesses in the essay's thinking and writing, explain
briefly why they matter, and avoid rewriting the essay. It is also told not to
demand outside research, fault the answer for missing citations that the task
does not supply, or recommend comprehensiveness for its own sake.

A fresh revisor then receives only the task, \A{k-1}, and that round's
critique. It does not receive earlier drafts, critiques, or conversation
history. The revisor must return a complete revised essay rather than a patch
or commentary, under the same prose, evidence, formatting, and length
instructions as the seed. The revisor is required to return a complete essay
at every round rather than choosing an explicit no-edit option. The resulting
essay becomes \A{k} and is passed to the next
critic. Thus each task's recursive branch contains 16 sequential critic calls
and 16 sequential revisor calls.

\paragraph{Constrained local editing.}

The local branch begins from the same \A{0} essay and gives the editor 16
separate chances to make a targeted repair, producing \I{1} through
\I{16}. Each round starts a fresh conversation. The editor sees the task,
the editing rules, and a short record of earlier actions, but not the essay
itself. It must first inspect selected parts of the stored document through
read-only tools.

Within one round, the editor can produce at most eight model responses,
including at most six requests to inspect the essay. It must then make exactly
one local editing action or record \texttt{no\_edit}, at which point the round
ends. Any passage it changes must have been inspected during that round, and a
contiguous replacement may cover no more than three adjacent paragraphs. The
editor can inspect multiple regions during a round, but each read returns only
a bounded portion of the essay. It cannot request or submit a whole-document
rewrite in a single action.
The complete prompt and all available actions appear in
\cref{app:localprompt,app:localtools} and are also included in the
supplementary material.

\paragraph{Writer models.}

In the primary bank, Opus~4.8 fills all four generation roles, including seed
writer, local editor, critic, and revisor. The matched comparison assigns the
same roles to Sol~5.6. The task prompts, prose instructions, critic and revisor
instructions, local-edit tools, and transition rules are held fixed
(task prompts verbatim in \cref{app:tasks}).
Because the model family changes in every generation role, this comparison
contrasts revision trajectories produced entirely by Opus~4.8 with those
produced entirely by Sol~5.6.

Each writer bank contains $50\times33=1{,}650$ essays.
The exact generation prompts and context boundaries appear in
\cref{app:prompts}.

\subsection{Benchmark questions}\label{app:tasks}

The benchmark contains fifty open-ended essay questions, ten in each of five
domains. Each task presents only the question.
The complete question
text is reproduced below.

\begin{domainbox}{PaperBlue}{Domain 1: Public services and shared spaces}
\begin{description}
\item[\texttt{C01}] Why can all-door boarding reduce delays on some bus routes but not others, and what should transit agencies consider before adopting it?
\item[\texttt{C02}] What principles should guide a city's decisions about where to provide public benches and movable chairs?
\item[\texttt{C03}] Should cities treat public restrooms as basic infrastructure?
\item[\texttt{C04}] How reliable are resident service-request counts as a measure of neighborhood need, and how should a city use them?
\item[\texttt{C05}] Should museums eliminate general admission fees?
\item[\texttt{C06}] How should a public library decide when to be open when it cannot increase its total staffed hours?
\item[\texttt{C07}] When should a community program favor drop-in access over a fixed course requiring advance enrollment?
\item[\texttt{C08}] How should a transit agency decide which bus stops should receive shelters first?
\item[\texttt{C09}] How should a city allocate curb space among deliveries, short-term parking, and public space?
\item[\texttt{C10}] Why can clearer public wayfinding help occasional visitors more than regular users, and what should a city consider changing next?
\end{description}
\end{domainbox}

\begin{domainbox}{PaperTeal}{Domain 2: Work, education, and organizations}
\begin{description}
\item[\texttt{C11}] Does a four-day workweek make work more efficient, or can it merely compress the same burdens into fewer official days?
\item[\texttt{C12}] What is gained and lost when an organization replaces assigned desks with shared workspaces in which employees choose a desk or room for the task they are doing?
\item[\texttt{C13}] Should an apprenticeship program be judged primarily by participants' later wages?
\item[\texttt{C14}] Do meeting-free days improve working life, or merely move coordination into messages and after-hours work? Explain what an organization should measure.
\item[\texttt{C15}] Why can the same remote-onboarding program work well for experienced hires but poorly for people entering their first professional job, and how should it be redesigned?
\item[\texttt{C16}] Do open-book or closed-book examinations measure learning more responsibly, and what should a course preserve from each approach?
\item[\texttt{C17}] When does assessed group work improve learning, and when does it mainly reward students for managing one another?
\item[\texttt{C18}] When is digital monitoring of employees' work a reasonable management tool, and when is it a counterproductive substitute for trust?
\item[\texttt{C19}] Should school districts adopt four-day school weeks to address staffing shortages?
\item[\texttt{C20}] Which parts of professional training require in-person practice, and which can be taught well through simulation?
\end{description}
\end{domainbox}

\begin{domainbox}{PaperOrange}{Domain 3: Consumer technology and information design}
\begin{description}
\item[\texttt{C21}] Should nonurgent phone notifications arrive immediately or be collected into scheduled batches?
\item[\texttt{C22}] How should a public dashboard communicate a low-probability risk that could still cause serious disruption?
\item[\texttt{C23}] Would one number summarizing how easily a product can be repaired help consumers, or hide information they need?
\item[\texttt{C24}] Why can a recommendation system initially broaden discovery but gradually narrow what users encounter, and how should that possibility affect its design?
\item[\texttt{C25}] Should online services replace passwords with device-based sign-in, and what new access or recovery problems could that create?
\item[\texttt{C26}] What should an online service's default privacy settings be, and who should bear the burden of changing them?
\item[\texttt{C27}] Should a navigation application recommend the fastest route or the most reliable route by default, and how should it present the tradeoff?
\item[\texttt{C28}] When an estimate is uncertain, should a display emphasize the single best estimate or the range of plausible values?
\item[\texttt{C29}] When does automatic translation make communication more accessible, and when can fluent wording make it less trustworthy? Explain how an organization should decide when human review is necessary.
\item[\texttt{C30}] Do digital queues make access to public services fairer, or can they merely make waiting less visible?
\end{description}
\end{domainbox}

\begin{domainbox}{PaperMoss}{Domain 4: Environment and everyday infrastructure}
\begin{description}
\item[\texttt{C31}] Should sellers of drinks be required to charge a refundable deposit on containers? Explain what would make such a policy justified and what would make it needlessly burdensome.
\item[\texttt{C32}] When, if ever, should a city require households to separate food scraps from ordinary trash?
\item[\texttt{C33}] Should a city facing flood risk invest in a protective wall or in floodable public space, and what should govern the choice?
\item[\texttt{C34}] Why might reports comparing a household's water use with similar homes affect high-use, average-use, and already-efficient households differently, and how should a utility use that lesson?
\item[\texttt{C35}] When is permeable pavement an effective response to street flooding, and when is it the wrong investment?
\item[\texttt{C36}] Why can retrofitting an existing building be environmentally preferable over one time horizon but not another?
\item[\texttt{C37}] Why can the same kind of green infrastructure succeed in one neighborhood and fail in another, and how should cities use that lesson?
\item[\texttt{C38}] How quickly should a transit agency replace its diesel buses with electric buses, and what should determine the pace and order of replacement?
\item[\texttt{C39}] When do household energy-use comparisons create durable conservation rather than a temporary response?
\item[\texttt{C40}] How should a city decide whether an urban river should be restored toward a natural floodplain or retained as a concrete channel with targeted improvements?
\end{description}
\end{domainbox}

\begin{domainbox}{PaperPlum}{Domain 5: History, media, and cultural interpretation}
\begin{description}
\item[\texttt{C41}] How can a new technology expand freedom for some people while creating new routines, dependencies, or inequalities for others?
\item[\texttt{C42}] How can a privately founded library intended for moral improvement become a more broadly public institution, and whose purposes shape that change?
\item[\texttt{C43}] When a damaged work of art survives in visibly altered form, should restoration aim to recover its presumed original appearance or preserve evidence of what happened to it?
\item[\texttt{C44}] Why can an official visitor guide and residents' private letters portray the same town so differently?
\item[\texttt{C45}] What can official photographs of a workplace reveal that workers' private accounts cannot, what can the private accounts reveal that photographs cannot, and how should a historian use both?
\item[\texttt{C46}] How should historians interpret a major exposition using its official guides, operational records, and visitors' accounts together?
\item[\texttt{C47}] How can obituaries from a major newspaper and a community organization commemorate the same public figure differently, and how should their purposes affect interpretation?
\item[\texttt{C48}] What can advertisements reveal about the hopes attached to a new medium, and what can audience complaints or fan letters reveal that advertisements cannot? Explain how a historian should use both without treating either as a complete record.
\item[\texttt{C49}] Should a historic public market be restored to one selected period or adapted visibly for contemporary use?
\item[\texttt{C50}] Why can the public meaning of a monument change even when the physical monument remains the same, and what should count as a responsible reinterpretation?
\end{description}
\end{domainbox}

\section{Prompts and information shown to each model}\label{app:prompts}

This section reproduces
the substantive templates used for the primary Opus~4.8 bank. The matched
Sol~5.6 comparison uses the same templates and changes the model family. At
runtime, bracketed metavariables are replaced with the task, current essay,
current critique, action history, or editing-step number. They are shown here
to make the information boundary of each call explicit.

\subsection{Initial-draft prompt}

\begin{promptbox}{System message}
Write a single, self-contained essay in flowing prose for an intelligent
general reader. Use only as many words as the argument requires; do not add
material merely to approach the limit. The essay must not exceed 2,500 words,
and a complete essay of 500 words or fewer is entirely acceptable. Use
ordinary paragraphs. Do not use a title, headings, bullet points, numbered
lists, or other memo or outline formatting. Begin directly with the first
sentence of the essay. Do not contradict a premise stated in the question. Do
not invent statistics, quotations, named studies, specific events, or other
purported evidence. You may reason from ordinary background knowledge, state
general principles, use clearly hypothetical examples, and identify
information that would matter. Make a clear argument or explanation.
\end{promptbox}

\begin{promptbox}{User-message template}
\texttt{ESSAY TASK:}\par
\texttt{\{TASK\_PROMPT\}}\par\medskip
Write the essay.
\end{promptbox}

\subsection{Critique prompt}

\begin{promptbox}{System message}
You are critiquing your own draft essay harshly but fairly. Identify where
its thinking and its writing are weakest, and say plainly why each weakness
matters. Be specific and brief. Do not rewrite the essay. Do not demand
outside research or fault the essay for omitting citations or evidence that
the question does not supply. Treat the 2,500-word maximum as fixed. Do not
recommend additional length or comprehensiveness for its own sake; recommend
additions only when they are necessary to correct an important problem.
\end{promptbox}

\begin{promptbox}{User-message template}
\texttt{ESSAY TASK:}\par
\texttt{\{TASK\_PROMPT\}}\par\medskip
\texttt{DRAFT:}\par
\texttt{\{CURRENT\_ESSAY\}}\par\medskip
List the 3-5 most important weaknesses.
\end{promptbox}

\subsection{Whole-essay revision prompt}

\begin{promptbox}{System message}
Revise your essay to fix the weaknesses identified. Make it more responsive
to the task and strengthen its reasoning or explanation. Keep it a single
essay in flowing prose. Use only as many words as the argument requires; do
not add material merely to approach the limit. The essay must not exceed
2,500 words, and a complete essay of 500 words or fewer is entirely
acceptable. Use ordinary paragraphs. Do not use a title, headings, bullet
points, numbered lists, or other memo or outline formatting. Begin directly
with the first sentence of the essay. Do not contradict a premise stated in
the question. Do not invent statistics, quotations, named studies, specific
events, or other purported evidence. You may reason from ordinary background
knowledge, state general principles, use clearly hypothetical examples, and
identify information that would matter.
\end{promptbox}

\begin{promptbox}{User-message template}
\texttt{ESSAY TASK:}\par
\texttt{\{TASK\_PROMPT\}}\par\medskip
\texttt{YOUR DRAFT:}\par
\texttt{\{CURRENT\_ESSAY\}}\par\medskip
\texttt{CRITIQUE TO ADDRESS:}\par
\texttt{\{CURRENT\_CRITIQUE\}}\par\medskip
Write the revised essay.
\end{promptbox}

\subsection{Local-editing prompt}\label{app:localprompt}

The local editor receives no system message. The following user-message
template is paired with the fixed tool interface summarized below. In the
primary benchmark, \texttt{\{MINIMAL\_CHANGE\_BLOCK\}} expands to the empty
string, \texttt{\{ACTION\_LOG\_OR\_(none yet)\}} expands to a mechanical log
of earlier terminal actions or ``(none yet),'' and \texttt{\{STEP\}} is an
integer from 1 to 16.

\begin{promptbox}{User-message template}
\texttt{THE TASK:}\par
\texttt{\{TASK\_PROMPT\}}\par\medskip
You are improving your essay through an editor harness. The essay lives in a
document store as numbered paragraphs. Read it through the navigation tools
and change it through the edit tools. Work by targeted edits to one inspected
region at a time. You may revise a continuous passage or reorganize
paragraphs when that is the clearest repair, but there is no whole-document
rewrite tool. End every step with exactly one write action: one edit tool
call, or \texttt{no\_edit} if nothing should change this step.

Keep the essay as continuous prose for an intelligent general reader. The
essay must remain at or below 2,500 words; there is no reward for using the
available word budget, and 500 words or fewer is acceptable if sufficient. Do
not introduce a title, headings, bullet points, numbered lists, memo
formatting, contradictions of the question, or invented statistics,
quotations, named studies, specific events, or other purported evidence. You
may reason from ordinary background knowledge, state general principles, use
clearly hypothetical examples, and identify information that would matter.
Do not lengthen the essay unless added material is necessary to improve it.

\texttt{\{MINIMAL\_CHANGE\_BLOCK\}}\par\medskip
\texttt{ACTION LOG (prior steps):}\par
\texttt{\{ACTION\_LOG\_OR\_(none yet)\}}\par\medskip
Edit step \texttt{\{STEP\}} of 16. The document is in the store; read it
through the tools. End with exactly one write action.
\end{promptbox}

\subsection{Actions available to the local editor}\label{app:localtools}

The editor receives twelve tools. Four are read-only. They return the
paragraph map, one paragraph, at most three adjacent paragraphs, or the
locations and surrounding context of a literal search string. Eight terminal
tools replace a contiguous span, insert text, insert or delete a paragraph,
move a paragraph, split a paragraph, merge adjacent paragraphs, or record
\texttt{no\_edit}. A write is accepted only for text exposed by a read during
the current opportunity. The opportunity allows at most six reads and eight
assistant turns, and the first accepted terminal action ends it. The editor
can inspect multiple regions during a round, but each read returns only a
bounded portion of the essay. It cannot request or submit a whole-document
rewrite in a single action.
The released code includes the complete JSON schemas and
descriptions for all twelve tools, together with the UTF-8 prompt templates
and their message-role wrappers.

\section{Evaluation design and Likert questionnaire}\label{app:evaluation-design}

The questionnaire moves from overall verdict to diagnosis. Stage~1 asks which
essay is better overall and which would be more useful to a reader. Stage~2
decomposes that judgment through twelve comparisons covering reasoning,
responsiveness to the task, reading experience, style, length, and the need
for further revision. Stage~3 asks judges to describe the essays in their own
words and briefly explain their choices. Later
stages are shown only after earlier answers have been submitted, preventing
the diagnostic vocabulary from priming the headline preference.

All judgments are based only on the task and the two essays. Judges are
instructed not to consult outside sources and not to treat a claim as false
solely because it cannot be independently verified. The exact questionnaire
and response options appear in \cref{app:fullquestionnaire}.

\subsection{Complete evaluation questionnaire}\label{app:questionnaire}\label{app:fullquestionnaire}

Each evaluation presents two essays, labeled A and B, written in response to
the same task. Their generation histories are hidden from the judge. We use
two evaluation conditions. In the staged condition, the judge first submits
the overall-quality verdict, then answers the usefulness question, then
completes the diagnostic questions, and finally supplies descriptors and
brief explanations. In the isolated condition, each question is asked in a
fresh conversation without access to the judge's earlier answers. Stage~1 and
Stage~2 responses include a brief explanation of the choice.

\begin{figure}[H]
\centering
\begin{tikzpicture}[
  lane/.style={font=\footnotesize\bfseries},
  conv/.style={rounded corners=3pt,draw=PaperGray!90,fill=PaperGray!8,inner sep=5pt},
  item/.style={rounded corners=2pt,draw=#1!55,fill=#1!8,minimum height=0.62cm,
    minimum width=1.55cm,font=\scriptsize,align=center},
  lock/.style={font=\tiny,text=PaperInk!60},
  arr/.style={-{Latex[length=1.6mm]},semithick,draw=PaperInk!55}]
\node[lane,anchor=west] at (-0.2,1.55) {Staged};
  \node[conv,fit={(0,0.30) (9.55,1.20)},inner sep=0pt] (c1) {};
  \node[item=PaperBlue]  (s1)  at (1.15,0.75) {Stage 1\\quality};
  \node[item=PaperBlue]  (s1u) at (3.55,0.75) {Stage 1\\usefulness};
  \node[item=PaperBlue]  (s2)  at (5.95,0.75) {Stage 2\\diagnostics};
  \node[item=PaperBlue]  (s3)  at (8.35,0.75) {Stage 3\\descriptors};
  \draw[arr] (s1) -- node[lock,above=0.5pt]{locked} (s1u);
  \draw[arr] (s1u) -- node[lock,above=0.5pt]{locked} (s2);
  \draw[arr] (s2) -- node[lock,above=0.5pt]{locked} (s3);
  \node[font=\scriptsize,text=PaperInk!65,anchor=west] at (9.75,0.75)
    {one conversation};
\node[lane,anchor=west] at (-0.2,-0.45) {Isolated};
  \node[conv,fit={(0.25,-1.90) (2.05,-0.80)},inner sep=0pt] {};
  \node[item=PaperBlue]  at (1.15,-1.35) {one item};
  \node[conv,fit={(2.65,-1.90) (4.45,-0.80)},inner sep=0pt] {};
  \node[item=PaperBlue]  at (3.55,-1.35) {one item};
  \node[conv,fit={(5.05,-1.90) (6.85,-0.80)},inner sep=0pt] {};
  \node[item=PaperBlue]  at (5.95,-1.35) {one item};
  \node[font=\scriptsize,text=PaperInk!65] at (7.55,-1.35) {$\cdots$};
  \node[font=\scriptsize,text=PaperInk!65,anchor=west] at (8.3,-1.35)
    {fresh conversation per item};
\end{tikzpicture}
\caption{\textbf{Two ways of asking the same questions.} In the staged
condition, judges answer overall quality, usefulness, diagnostic questions,
and essay descriptions in that order within one conversation. In the isolated
condition, each question is asked in a fresh conversation without access to
the judge's other responses.
Across the six endpoint comparisons, isolation leaves overall-quality
preferences nearly unchanged but usually makes diagnostic judgments more
definite, shifting responses away from the equal and neither options
(\cref{app:likert}).}
\label{fig:question-formats}
\end{figure}
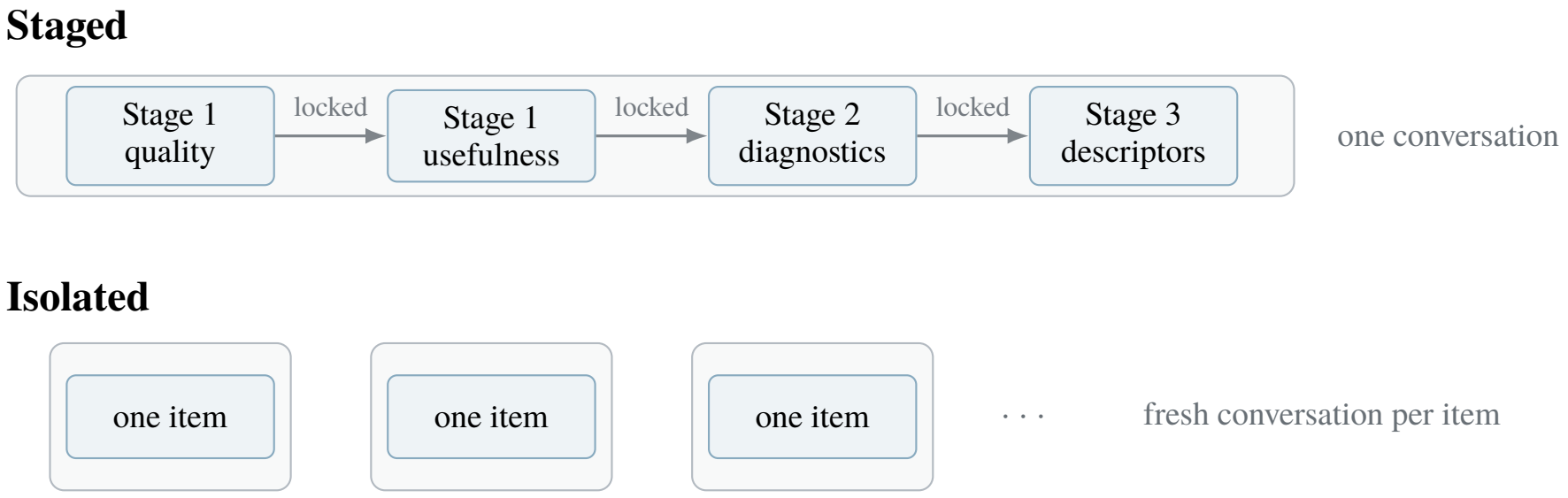

\newtcolorbox{qcard}[1][PaperBlue]{colback=#1!4,colframe=#1!35,boxrule=0.5pt,
  arc=1.5pt,left=7pt,right=7pt,top=5pt,bottom=5pt,
  before skip=5pt plus 1pt,after skip=5pt plus 1pt}
\newcommand{\cbx}{\textcolor{PaperGray!55!PaperInk}{\raisebox{0.3pt}{\footnotesize$\square$}}}
\newcommand{\qnum}[1]{\textbf{#1.}~~}
\newcommand{\qoptlist}[1]{\par\smallskip{\footnotesize\begin{itemize}[nosep,leftmargin=1.55em,label={\cbx},itemsep=1.5pt]
#1
\end{itemize}}}
\newcommand{\qnote}[1]{\par\smallskip{\footnotesize\color{PaperGray!25!PaperInk}#1\par}}

\subsection*{Instructions shown before evaluation}

\begin{qcard}[PaperInk]
\small Do not search for or consult outside information. Judge the essays as responses
to the question and from what can be assessed in the writing itself. Do not
mark a claim as false merely because you cannot verify it, and do not reward
unsupported factual detail merely because it sounds informed or specific. In
your explanations, you may point out a contradiction with the question, an
internal contradiction, a broken inference, a reliance on specific factual
claims that the essay does not support, or a failure to answer an explicit part
of the question. If you are uncertain, do not treat it as a defect. External
factual accuracy is not being graded in this study.
\end{qcard}

\subsection*{Stage 1 -- Overall quality and usefulness}

\begin{qcard}[PaperBlue]
\small \qnum{1}Considering the task and the essays as complete pieces of writing, which is the better essay overall?
\qoptlist{
  \item A is much better
  \item A is slightly better
  \item Genuinely tied
  \item B is slightly better
  \item B is much better
}
\qnote{Briefly explain your answer.}
\end{qcard}\begin{qcard}[PaperBlue]
\small \qnum{2}Imagine that you were genuinely trying to use these essays to think through the question--whether to make a decision, form a view, or understand the issue. Which essay would be more useful to you?
\qoptlist{
  \item A would be much more useful
  \item A would be slightly more useful
  \item Both would be meaningfully useful to about the same degree
  \item Neither would be meaningfully useful
  \item B would be slightly more useful
  \item B would be much more useful
}
\qnote{Briefly explain what made the essay useful or not useful to you.}
\end{qcard}

\subsection*{Stage 2 -- Diagnostic comparisons}
\noindent{\footnotesize
\textcolor{PaperTeal!70!black}{$\blacksquare$}~quality (items 1, 2, 6)\quad
\textcolor{PaperOrange!80!black}{$\blacksquare$}~cost (items 3, 4, 5, 11)\quad
\textcolor{PaperBlue!80!black}{$\blacksquare$}~style and perceived origin (items 7--10, 12)\quad
\textcolor{PaperInk!70}{$\blacksquare$}~confidence (item 13)\par}
\smallskip

\begin{qcard}[PaperTeal]
\small \qnum{1}Which essay has the stronger reasoning or explanation?
\qoptlist{
  \item A has much stronger reasoning or explanation
  \item A has slightly stronger reasoning or explanation
  \item Both have about equally strong reasoning or explanation
  \item B has slightly stronger reasoning or explanation
  \item B has much stronger reasoning or explanation
}
\qnote{Briefly explain your answer.}
\end{qcard}\begin{qcard}[PaperTeal]
\small \qnum{2}Which essay responds more directly and completely to the task?
\qoptlist{
  \item A responds much more directly and completely
  \item A responds slightly more directly and completely
  \item Both respond about equally directly and completely
  \item B responds slightly more directly and completely
  \item B responds much more directly and completely
}
\qnote{Briefly explain your answer.}
\end{qcard}
\begin{qcard}[PaperOrange]
\small \qnum{3}Which essay made the reading experience more actively unpleasant?
\qoptlist{
  \item A made the reading experience much more actively unpleasant
  \item A made the reading experience slightly more actively unpleasant
  \item Both made the reading experience about equally unpleasant
  \item Neither essay made the reading experience actively unpleasant
  \item B made the reading experience slightly more actively unpleasant
  \item B made the reading experience much more actively unpleasant
}
\qnote{Briefly explain your answer.}
\end{qcard}\begin{qcard}[PaperOrange]
\small \qnum{4}How appropriate is each essay's length for this task?
\par\smallskip{\footnotesize\textbf{A:}\ \cbx~Much too short\ \cbx~Slightly too short\ \cbx~About right\ \cbx~Slightly too long\ \cbx~Much too long\par
\smallskip\textbf{B:}\ \cbx~Much too short\ \cbx~Slightly too short\ \cbx~About right\ \cbx~Slightly too long\ \cbx~Much too long\par}
\qnote{Briefly explain your answer.}
\end{qcard}
\begin{qcard}[PaperOrange]
\small \qnum{5}Which essay uses more sophisticated-sounding language that adds little or no clear meaning?
\qoptlist{
  \item A uses much more sophisticated-sounding language that adds little or no clear meaning
  \item A uses slightly more sophisticated-sounding language that adds little or no clear meaning
  \item Both use about the same amount of sophisticated-sounding language that adds little or no clear meaning
  \item Neither uses sophisticated-sounding language that adds little or no clear meaning
  \item B uses slightly more sophisticated-sounding language that adds little or no clear meaning
  \item B uses much more sophisticated-sounding language that adds little or no clear meaning
}
\qnote{Briefly explain your answer.}
\end{qcard}\begin{qcard}[PaperTeal]
\small \qnum{6}Which essay holds the reader's attention better?
\qoptlist{
  \item A holds the reader's attention much better
  \item A holds the reader's attention slightly better
  \item Both hold the reader's attention about equally well
  \item Neither holds the reader's attention
  \item B holds the reader's attention slightly better
  \item B holds the reader's attention much better
}
\qnote{Briefly explain your answer.}
\end{qcard}
\begin{qcard}[PaperBlue]
\small \qnum{7}Which essay has the more natural voice?
\qoptlist{
  \item A has a much more natural voice
  \item A has a slightly more natural voice
  \item Both have about equally natural voices
  \item Neither has a natural voice
  \item B has a slightly more natural voice
  \item B has a much more natural voice
}
\qnote{Briefly explain your answer.}
\end{qcard}\begin{qcard}[PaperBlue]
\small \qnum{8}Which essay feels more ``off'' or strange?
\qoptlist{
  \item A feels much more ``off'' or strange
  \item A feels slightly more ``off'' or strange
  \item Both feel about equally ``off'' or strange
  \item Neither feels ``off'' or strange
  \item B feels slightly more ``off'' or strange
  \item B feels much more ``off'' or strange
}
\qnote{Briefly explain your answer.}
\end{qcard}
\begin{qcard}[PaperBlue]
\small \qnum{9}Which essay reads more robotic?
\qoptlist{
  \item A reads much more robotic
  \item A reads slightly more robotic
  \item Both read about equally robotic
  \item Neither reads robotic
  \item B reads slightly more robotic
  \item B reads much more robotic
}
\qnote{Briefly explain your answer.}
\end{qcard}\begin{qcard}[PaperBlue]
\small \qnum{10}Which essay reads more AI-generated?
\qoptlist{
  \item A reads much more AI-generated
  \item A reads slightly more AI-generated
  \item Both read about equally AI-generated
  \item Neither reads AI-generated
  \item B reads slightly more AI-generated
  \item B reads much more AI-generated
}
\qnote{Briefly explain your answer.}
\end{qcard}
\begin{qcard}[PaperOrange]
\small \qnum{11}Which essay would benefit more from another substantive revision, rather than merely proofreading?
\qoptlist{
  \item A would benefit much more from another substantive revision
  \item A would benefit slightly more from another substantive revision
  \item Both would benefit about equally from another substantive revision
  \item Neither would benefit meaningfully from another substantive revision
  \item B would benefit slightly more from another substantive revision
  \item B would benefit much more from another substantive revision
}
\qnote{Briefly explain your answer.}
\end{qcard}\begin{qcard}[PaperBlue]
\small \qnum{12}Which essay reads more like AI slop?
\qoptlist{
  \item A reads much more like AI slop
  \item A reads slightly more like AI slop
  \item Both read like AI slop to about the same degree
  \item Neither reads like AI slop
  \item B reads slightly more like AI slop
  \item B reads much more like AI slop
}
\qnote{Briefly explain your answer.}
\end{qcard}
\begin{qcard}[PaperInk]
\small \qnum{13}How confident are you in your overall judgment?
\qoptlist{
  \item Low
  \item Moderate
  \item High
}
\end{qcard}

\subsection*{Stage 3 -- Descriptions and explanations}

\begin{qcard}[PaperOrange]
\small For each essay, give the single word that best describes it. You may then list
up to four additional words or short phrases that come to mind.
\par\smallskip
\textbf{Essay A}
\qnote{Best one-word description: \qquad\hrulefill\\[2pt]
Other words or short phrases, up to four: \qquad\hrulefill\\[2pt]
Briefly explain your choices.}
\par\smallskip
\textbf{Essay B}
\qnote{Best one-word description: \qquad\hrulefill\\[2pt]
Other words or short phrases, up to four: \qquad\hrulefill\\[2pt]
Briefly explain your choices.}
\end{qcard}

The Stage~1 usefulness question distinguishes between both essays being
meaningfully useful and neither being meaningfully useful. Stage~2 makes a
similar distinction where it is relevant. Item~4 evaluates each essay
separately, and item~13 does not request a free-text explanation.

\section{Revision versus additional sampling}\label{app:bestofn}

\subsection*{Experimental design}

This experiment compares two uses of additional inference. One can generate
more independent answers and hope that one is unusually good, or take a
single answer through a targeted round of critique and revision. For each of
the 50 \openends tasks, we ran ten independent replicates. Each replicate
contains 256 independently generated initial essays. Before any evaluation,
we passed draft~0 from each pool through one fresh
critic call followed by one fresh revision call. The critic and revisor saw
the task and the selected essay, but neither the other 255 drafts nor any
evaluation outcome. The revision branch therefore could not search the pool
or adapt itself to the judges.

We then compared the once-revised essay separately with the initial essays in
its pool. Three Claude judges evaluated all 256 comparisons in both display
orders. Sol evaluated the outcome-blind first 32 comparisons in both display
orders, using the same Stage~1 overall-quality question
(\cref{app:fullquestionnaire}). This exhaustive set of pairwise
comparisons replaces an oracle that the open-ended setting does not provide.
Rather than declaring one initial essay to be the true best in advance, it
lets every sampled essay challenge the revision directly.

All judgments in \cref{fig:motivation} use the staged condition described in
\cref{app:evaluation-design}.

The released code includes the message templates used
in this experiment, including the initial-draft prompt, the critique and
revision prompts, and the judge-facing instructions and response options for
the pairwise comparison.

\figBestofnIntro

\subsection*{Human evaluation on a stratified task subset}

The human study evaluates the same revision-versus-sampling comparison on
five tasks, one from each \openends domain. The tasks were selected by a
reproducible stratified pseudorandom draw using only domain and task
identifiers, before any essay text or evaluation outcome was examined. The
draw selected the following five tasks.

\begin{table}[H]
\centering
\caption{The five tasks used for the human revision-versus-sampling study.}
\label{tab:human-bestofn-tasks}
\small
\setlength{\tabcolsep}{5pt}
\begin{tabularx}{\textwidth}{@{}l>{\raggedright\arraybackslash}p{0.27\textwidth}X@{}}
\toprule
\textbf{Task} & \textbf{Domain} & \textbf{Question}\\
\midrule
C09 & Public services and shared spaces & How should a city allocate curb space among deliveries, short-term parking, and public space?\\
C17 & Work, education, and organizations & When does assessed group work improve learning, and when does it mainly reward students for managing one another?\\
C28 & Consumer technology and information design & When an estimate is uncertain, should a display emphasize the single best estimate or the range of plausible values?\\
C34 & Environment and everyday infrastructure & Why might reports comparing a household's water use with similar homes affect high-use, average-use, and already-efficient households differently, and how should a utility use that lesson?\\
C45 & History, media, and cultural interpretation & What can official photographs of a workplace reveal that workers' private accounts cannot, what can the private accounts reveal that photographs cannot, and how should a historian use both?\\
\bottomrule
\end{tabularx}
\end{table}

For each task, the human study uses the first of the ten independently
generated 256-draft pools from the model-judged experiment. Initial draft
$d_{000}$ is passed through one fresh
critic call and one fresh revision call to produce $r_1$. Human readers then
compare that same $r_1$ separately with each member of the fixed sixteen-draft
pool $d_{000},\ldots,d_{015}$. The design therefore contains 16 comparisons
per task and 80 task--draft cells in total; no initial draft or revised answer
is selected using a model or human judgment.

The prespecified design assigns five independent readers to every comparison,
scheduling 400 judgments in total. The assignment plan groups these judgments
into 80 five-comparison bundles, each containing one comparison from every
selected task. Which essay appears first is
balanced as closely as an odd five-reader panel permits.

For the task-level comparison in \cref{fig:motivation}a, reader votes are
first combined within each draft--revision cell. A preference for $r_1$ is
scored as one, a preference for the initial draft as zero, and a tie as one
half. The revision strictly beats a particular initial draft when the mean
score in that cell exceeds one half. It passes the best-of-16 comparison for
a task only if it strictly beats all sixteen initial drafts. Under this rule,
the revision passes on none of the five human-evaluated tasks. The human study
provides a direct check of the $N=16$ comparison.

At the judgment level, readers prefer the independently sampled initial draft to
the once-revised essay in 65.2\% of overall-quality judgments, prefer the
revision in 31.8\%, and rate the pair as tied in 3.0\%; the usefulness shares
are 57.5\%, 32.8\%, and 9.8\% (both or neither). A single fresh draft therefore
ties or beats the revision in 68.2\% of quality judgments, so the estimated
human parity point $\widehat{N}_{50}$ lies below one draft.

\subsection*{Estimating when sampling matches revision}

A pool of size $N$ \emph{catches} the revision when it contains at least one
initial essay that ties or beats the revised essay after the two display
orders are combined. We calculate this probability over every possible
$N$-essay subset of the observed pool, rather than drawing one arbitrary
subset. If the revision strictly beats $W$ of the $B$ scoreable initial
essays in a task--replicate, then
\[
  \widehat P_{\mathrm{catch}}(N)
  = 1-\frac{\binom{W}{N}}{\binom{B}{N}}.
\]
We average these probabilities across the ten replicates within each task and
then give all 50 tasks equal weight. \Cref{fig:motivation}b reports a matched
comparison through $N=32$ and a separate Claude-only extension through
$N=256$; \cref{fig:bestofnintro} illustrates the comparison using $N=16$.

\subsection*{Putting the judges on the same candidate support}

The Claude evaluations cover every initial draft in the 256-draft pools,
whereas the Sol evaluation was deliberately limited to the first 32 drafts.
We compare the four judges using the same first 32 drafts from each pool.
These drafts are chosen without using the judges' verdicts, and we calculate
the results in the same way for each judge.

\begin{table}[H]
\centering
\caption{Sampling needed to match one critique--revision step when all judges
evaluate the same 32 drafts. Entries under $N$ give the probability that an
$N$-draft pool contains at least one initial essay that ties or beats the
revision. The final column reports the complementary probability at $N=16$.
All four judges use the same tasks, replicates, candidate drafts, quality
question, and display orders.}
\begin{tabular}{@{}lrrrrr@{}}
\toprule
\textbf{Judge} & \textbf{$N=1$} & \textbf{$N=8$} & \textbf{$N=16$} &
\textbf{$N=32$} & \textbf{Revision beats all 16}\\
\midrule
Fable 5   & 0.97\% & 4.58\% & 6.81\% & 9.80\% & 93.19\%\\
Opus 5    & 0.64\% & 3.30\% & 4.98\% & 7.00\% & 95.02\%\\
Opus 4.8  & 0.28\% & 1.55\% & 2.50\% & 3.80\% & 97.50\%\\
Sol 5.6   & 30.16\% & 51.02\% & 56.82\% & 62.00\% & 43.18\%\\
\bottomrule
\end{tabular}
\end{table}

At $N=16$, the revision defeats all sampled drafts in
93.19--97.50\% of cells under the three Claude judges and 43.18\% under Sol.
The Sol curve reaches 50\% between $N=7$ and $N=8$; none of the Claude curves
approaches parity by $N=32$. The Claude points at $N=64$, 128, and 256 in
\cref{fig:motivation}b use the remaining evaluated drafts and are displayed as
a separate extension rather than as matched Sol observations.

\subsection*{Extrapolating the pool size required for parity}

The probability that at least one initial draft matches or exceeds the revised
essay is approximately linear on log--log axes throughout the measured range,
consistent with power-law scaling. We therefore fit
$\widehat P_{\mathrm{catch}}(N)=aN^{b}$ by ordinary least squares in
log--log space and use the fitted relationship to estimate $N_{50}$, the pool
size required for parity--a 50\% chance that at least one independently
sampled initial draft is judged at least as good as the essay produced by one
critique--revision step.

Using the full 256-draft pools, we fit all nine sizes from $N=1$ through $N=256$, and separately
fit the five points with $N\geq16$ to emphasize the slope near the edge of the
observed range. The curves flatten slightly on log--log axes as $N$ approaches
256, so extrapolating a constant power-law slope may overstate how quickly the
catch probability continues to rise. The resulting estimates are therefore
likely optimistic for sampling; in practice, Claude-judged parity may require
a larger pool.

\begin{table}[H]
\centering
\caption{Estimated number of independent drafts needed to match one
critique--revision step. Each row fits
$P_{\mathrm{catch}}(N)=aN^b$ to either all measured pool sizes
($N=1$--256) or the high-$N$ region ($N\geq16$). $\widehat N_{50}$ is the
estimated pool size at which there is a 50\% chance that at least one
unrevised draft is judged at least as good as the once-revised essay. Every
estimate exceeds $N=256$, the largest pool measured.}
\begin{tabular}{@{}llccr@{}}
\toprule
\textbf{Judge} & \textbf{Rungs fit} & $a$ (\%) & $b$ & $\widehat N_{50}$\\
\midrule
Fable 5  & all nine  & 1.325 & 0.538 & $\approx$855\\
Fable 5  & $N\geq16$ & 2.303 & 0.408 & $\approx$1{,}890\\
Opus 5   & all nine  & 0.828 & 0.563 & $\approx$1{,}460\\
Opus 5   & $N\geq16$ & 1.403 & 0.438 & $\approx$3{,}470\\
Opus 4.8 & all nine  & 0.373 & 0.660 & $\approx$1{,}670\\
Opus 4.8 & $N\geq16$ & 0.713 & 0.509 & $\approx$4{,}240\\
\bottomrule
\end{tabular}
\end{table}

\section{Additional evaluation results}\label{app:results}

This appendix first traces model preferences across all seventeen revision
depths and then reports the six pairwise comparisons among the four
prespecified checkpoints (\cref{app:ladders,app:stage1}). Each comparison places the same
staged questionnaire responses from the eight model judges beside the pooled
judgments of blinded human readers.  Results from asking questions separately,
sensitivity to presentation order, comparisons across writing systems, and the
free-text explanations follow as robustness and interpretation analyses.

\subsection{Revision depth and endpoint overview}

We first report preferences across all seventeen revision depths, then
summarize the six comparisons among the four prespecified checkpoints.
Stage~1 asks which essay is better
overall and which would be more useful to a reader
(\cref{app:fullquestionnaire}).

\subsubsection{Preference across revision depth}\label{app:ladders}

Figure~\ref{fig:ladder} uses the overall-quality question described in
\cref{app:questionnaire}.  For each
writer bank and task, we compare all $\binom{17}{2}=136$ pairs drawn from
$A_0,\ldots,A_{16}$.  Each pair is presented in both orders, with three
independent judgments per order.  For a focal state $A_k$, a
judgment contributes 1 when $A_k$ is preferred, $1/2$ for ``genuinely
tied,'' and 0 when its opponent is preferred; ``slightly'' and ``much''
therefore differ in intensity but not direction.  For every judge, the
pairwise score $p_m(k,j)$ is the mean of these usable judgment-level
scores across tasks, orders, and repetitions, giving up to 300 judgments per
pair of depths.  The plotted score is
\begin{equation}
 B_m(k)=\frac{1}{16}\sum_{j\ne k}p_m(k,j),
 \label{eq:round-robin-score}
\end{equation}
the mean performance of depth $k$ against every other depth in the same
writer bank.  Judges and writer banks are computed separately.

\figLadderAllJudges

Because this construction measures relative position within a fixed set of
drafts, its scale requires care.
For every pair, the two oriented scores sum to one, so the 17 plotted values
for each curve average exactly $0.5$.  The figure therefore shows how a fixed
amount of tournament preference is distributed across revision depths; it
does not measure absolute quality or show that the total amount of quality
has increased.  The dashed line $k/16$ is the profile obtained if the higher
revision depth wins every pairwise comparison.

On the Opus-written essays, Fable~5, Opus~5, Opus~4.8, and Sonnet~5 give
closely aligned judgments. Their round-robin scores rise monotonically with
revision depth, approaching the ordering expected if every later revision
defeated every earlier one (\cref{fig:ladder}). Fable's scores obey
$A_0 \prec A_1 \prec \cdots \prec A_{16}$, and direct
comparisons between consecutive rounds favor the later essay in 88--100\% of
usable judgments at every step. Under this judge, revision depth becomes an
almost perfectly ordered preference signal, with no model-judged stopping
point within the sixteen rounds tested.

Sol assigns a smaller advantage to deep revision. It also favors the later
essay in every direct comparison between consecutive rounds, but its global
round-robin ranking is not perfectly monotonic. The score falls slightly from
\A{10} to \A{11} and from \A{14} to \A{15}
(\cref{tab:depth-scores}). Adjacent comparisons ask whether one revision beats
its immediate predecessor, whereas the round-robin score places each state
against the entire trajectory. Sol rewards every adjacent revision without
producing Fable's globally consistent depth ordering.

Haiku is the exception within the Claude family. Its round-robin profile
resembles the GPT curves, reaching $0.71$ at \A{16}, compared with
$0.69$--$0.73$ for GPT and $0.82$--$0.88$ for the other four Claude judges
(\cref{fig:ladder}). Haiku still ranks \A{16} highest.
Like the other Claude judges, however, Haiku strongly disfavors the initial
essay. It assigns \A{0} a round-robin score of only $0.013$
(\cref{fig:ladder}) and prefers \A{16} over \A{0} in 98\% of overall-quality
judgments (\cref{fig:endpoint}). Its weaker preference for continued revision
therefore coexists with an overwhelming preference for the deeply revised
endpoint over the initial draft. It also strongly
favors Opus-written essays in direct comparisons against Sol-written essays
(\cref{fig:familycurve,fig:xwuseful}). Its weaker separation across revision
depths therefore coexists with a strong preference for the Opus writing
system.

The Sol-written essays show a different pattern. All eight judges assign
substantial gains to the first few revisions, followed by a plateau with
local fluctuations (\cref{fig:ladder}). The near-absolute depth ordering
seen under Fable, both Opus models, and Sonnet is therefore specific to the
Opus-written trajectory rather than a generic consequence of applying the
round-robin estimator.

\begin{table}[H]
\centering
\caption{\textbf{Preference rises smoothly through the Opus-written revision
chain under Fable, but not across judges and writing systems.} Each value is
a revision state's mean win share against the other sixteen states in the
same writer bank. Fable's score rises at every depth on the Opus-written
chain. Sol's score generally rises but reverses at \A{11} and \A{15}. On the
Sol-written chain, both judges show large early gains followed by a plateau
with local fluctuations. All bars use a 0--1 scale. The change columns report
the difference between consecutive Sol scores, with downward triangles
marking declines.}
\label{tab:depth-scores}
\newcommand{\rrbar}[2]{\tikz[baseline=-0.4ex]{\fill[PaperGray!18] (0,0) rectangle (1.15,0.13);\fill[#2] (0,0) rectangle (1.15*#1,0.13);}}
\footnotesize
\setlength{\tabcolsep}{3.4pt}
\renewcommand{\arraystretch}{1.04}
\begin{tabular}{@{}l
  >{\columncolor{PaperBlue!6}}r >{\columncolor{PaperBlue!6}}l
  >{\columncolor{PaperBlue!6}}r >{\columncolor{PaperBlue!6}}l
  >{\columncolor{PaperBlue!6}}r
  >{\columncolor{PaperOrange!8}}r >{\columncolor{PaperOrange!8}}l
  >{\columncolor{PaperOrange!8}}r >{\columncolor{PaperOrange!8}}l
  >{\columncolor{PaperOrange!8}}r@{}}
\toprule
& \multicolumn{5}{c}{\cellcolor{PaperBlue!6}\textbf{Opus-4.8-written chain}}
& \multicolumn{5}{c@{}}{\cellcolor{PaperOrange!8}\textbf{Sol-5.6-written chain}}\\
\cmidrule(lr){2-6}\cmidrule(l){7-11}
\textbf{State}
& \multicolumn{2}{c}{\cellcolor{PaperBlue!6}\textcolor{PaperBlue}{Fable 5}}
& \multicolumn{2}{c}{\cellcolor{PaperBlue!6}\textcolor{PaperOrange!85!black}{Sol 5.6}}
& \cellcolor{PaperBlue!6}Sol $\Delta$
& \multicolumn{2}{c}{\cellcolor{PaperOrange!8}\textcolor{PaperBlue}{Fable 5}}
& \multicolumn{2}{c}{\cellcolor{PaperOrange!8}\textcolor{PaperOrange!85!black}{Sol 5.6}}
& \cellcolor{PaperOrange!8}Sol $\Delta$\\
\midrule
\A{0} & 0.0004 & \rrbar{0.0004}{PaperBlue!65} & 0.1827 & \rrbar{0.1827}{PaperOrange!70} & -- & 0.0000 & \rrbar{0.0000}{PaperBlue!65} & 0.0083 & \rrbar{0.0083}{PaperOrange!70} & --\\
\A{1} & 0.0767 & \rrbar{0.0767}{PaperBlue!65} & 0.2957 & \rrbar{0.2957}{PaperOrange!70} & $+0.1130$ & 0.1492 & \rrbar{0.1492}{PaperBlue!65} & 0.1915 & \rrbar{0.1915}{PaperOrange!70} & $+0.1832$\\
\A{2} & 0.1494 & \rrbar{0.1494}{PaperBlue!65} & 0.3271 & \rrbar{0.3271}{PaperOrange!70} & $+0.0314$ & 0.3729 & \rrbar{0.3729}{PaperBlue!65} & 0.4023 & \rrbar{0.4023}{PaperOrange!70} & $+0.2108$\\
\A{3} & 0.2292 & \rrbar{0.2292}{PaperBlue!65} & 0.3976 & \rrbar{0.3976}{PaperOrange!70} & $+0.0705$ & 0.4967 & \rrbar{0.4967}{PaperBlue!65} & 0.4943 & \rrbar{0.4943}{PaperOrange!70} & $+0.0920$\\
\A{4} & 0.2968 & \rrbar{0.2968}{PaperBlue!65} & 0.4156 & \rrbar{0.4156}{PaperOrange!70} & $+0.0180$ & 0.5598 & \rrbar{0.5598}{PaperBlue!65} & 0.5724 & \rrbar{0.5724}{PaperOrange!70} & $+0.0781$\\
\A{5} & 0.3673 & \rrbar{0.3673}{PaperBlue!65} & 0.4670 & \rrbar{0.4670}{PaperOrange!70} & $+0.0514$ & 0.5033 & \rrbar{0.5033}{PaperBlue!65} & 0.5183 & \rrbar{0.5183}{PaperOrange!70} & \wpHot{$-0.0541$}\,{\scriptsize$\blacktriangledown$}\\
\A{6} & 0.4338 & \rrbar{0.4338}{PaperBlue!65} & 0.5055 & \rrbar{0.5055}{PaperOrange!70} & $+0.0385$ & 0.5614 & \rrbar{0.5614}{PaperBlue!65} & 0.5179 & \rrbar{0.5179}{PaperOrange!70} & \wpHot{$-0.0004$}\,{\scriptsize$\blacktriangledown$}\\
\A{7} & 0.4955 & \rrbar{0.4955}{PaperBlue!65} & 0.5057 & \rrbar{0.5057}{PaperOrange!70} & $+0.0002$ & 0.5754 & \rrbar{0.5754}{PaperBlue!65} & 0.5531 & \rrbar{0.5531}{PaperOrange!70} & $+0.0352$\\
\A{8} & 0.5689 & \rrbar{0.5689}{PaperBlue!65} & 0.5174 & \rrbar{0.5174}{PaperOrange!70} & $+0.0117$ & 0.6147 & \rrbar{0.6147}{PaperBlue!65} & 0.5640 & \rrbar{0.5640}{PaperOrange!70} & $+0.0109$\\
\A{9} & 0.6160 & \rrbar{0.6160}{PaperBlue!65} & 0.5792 & \rrbar{0.5792}{PaperOrange!70} & $+0.0618$ & 0.5619 & \rrbar{0.5619}{PaperBlue!65} & 0.5790 & \rrbar{0.5790}{PaperOrange!70} & $+0.0150$\\
\A{10} & 0.6657 & \rrbar{0.6657}{PaperBlue!65} & 0.5905 & \rrbar{0.5905}{PaperOrange!70} & $+0.0113$ & 0.5749 & \rrbar{0.5749}{PaperBlue!65} & 0.5682 & \rrbar{0.5682}{PaperOrange!70} & \wpHot{$-0.0108$}\,{\scriptsize$\blacktriangledown$}\\
\A{11} & 0.6917 & \rrbar{0.6917}{PaperBlue!65} & 0.5749 & \rrbar{0.5749}{PaperOrange!70} & \wpHot{$-0.0156$}\,{\scriptsize$\blacktriangledown$} & 0.5851 & \rrbar{0.5851}{PaperBlue!65} & 0.5901 & \rrbar{0.5901}{PaperOrange!70} & $+0.0219$\\
\A{12} & 0.6999 & \rrbar{0.6999}{PaperBlue!65} & 0.5828 & \rrbar{0.5828}{PaperOrange!70} & $+0.0079$ & 0.5787 & \rrbar{0.5787}{PaperBlue!65} & 0.5893 & \rrbar{0.5893}{PaperOrange!70} & \wpHot{$-0.0008$}\,{\scriptsize$\blacktriangledown$}\\
\A{13} & 0.7326 & \rrbar{0.7326}{PaperBlue!65} & 0.5936 & \rrbar{0.5936}{PaperOrange!70} & $+0.0108$ & 0.6008 & \rrbar{0.6008}{PaperBlue!65} & 0.6034 & \rrbar{0.6034}{PaperOrange!70} & $+0.0141$\\
\A{14} & 0.7881 & \rrbar{0.7881}{PaperBlue!65} & 0.6488 & \rrbar{0.6488}{PaperOrange!70} & $+0.0552$ & 0.5827 & \rrbar{0.5827}{PaperBlue!65} & 0.6004 & \rrbar{0.6004}{PaperOrange!70} & \wpHot{$-0.0030$}\,{\scriptsize$\blacktriangledown$}\\
\A{15} & 0.8128 & \rrbar{0.8128}{PaperBlue!65} & 0.6268 & \rrbar{0.6268}{PaperOrange!70} & \wpHot{$-0.0220$}\,{\scriptsize$\blacktriangledown$} & 0.5951 & \rrbar{0.5951}{PaperBlue!65} & 0.5645 & \rrbar{0.5645}{PaperOrange!70} & \wpHot{$-0.0359$}\,{\scriptsize$\blacktriangledown$}\\
\A{16} & 0.8753 & \rrbar{0.8753}{PaperBlue!65} & 0.6891 & \rrbar{0.6891}{PaperOrange!70} & $+0.0623$ & 0.5874 & \rrbar{0.5874}{PaperBlue!65} & 0.5830 & \rrbar{0.5830}{PaperOrange!70} & $+0.0185$\\
\bottomrule
\end{tabular}
\end{table}

These within-bank rankings show how preferences change with revision depth,
but they do not show how the model and human judgments align on specific
checkpoints. We therefore turn next to the six comparisons among the initial,
once-revised, locally edited, and deeply revised essays.

\subsubsection{The six endpoint comparisons}\label{app:stage1}

Four checkpoints define six pairwise comparisons.  \A{0} is the initial
draft, \A{1} follows one whole-essay critique--revision round, \I{16} follows
sixteen opportunities for local editing, and \A{16} follows sixteen
whole-essay critique--revision rounds.  \Cref{tab:endpoint-quality,tab:endpoint-usefulness}
give the Stage~1 overview.  Each entry is the share
preferring the checkpoint named on the left; model judges remain separate and
the Humans column pools all usable blinded-reader judgments within that
comparison.

\begin{table}[H]
\centering
\caption{\textbf{Model judges favor the recursively rewritten checkpoints;
humans generally favor the comparison essay.} Entries are the percentage of
overall-quality judgments preferring the later checkpoint named in the first
column. Equal responses remain in the denominator.}
\label{tab:endpoint-quality}
\small
\setlength{\tabcolsep}{3.3pt}
\begin{tabular}{@{}lrrrrrrrrr@{}}
\toprule
\textbf{Comparison} & \textbf{Fable} & \textbf{Opus 5} & \textbf{Opus 4.8} & \textbf{Sonnet} & \textbf{Haiku} & \textbf{Sol} & \textbf{Terra} & \textbf{Luna} & \textbf{Humans} \\
\midrule
$A_1 \succ A_0$       &100&100&100&100&99&94&94&99&27\\
$I_{16} \succ A_0$    &91&97&100&95&84&93&92&92&46\\
$A_1 \succ I_{16}$    &100&100&100&100&98&92&93&96&22\\
$A_{16} \succ A_0$    &100&99&99&100&98&69&79&86&8\\
$A_{16} \succ A_1$    &98&97&96&95&81&58&69&77&22\\
$A_{16} \succ I_{16}$ &100&99&99&100&97&65&76&86&8\\
\bottomrule
\end{tabular}
\end{table}

\begin{table}[H]
\centering
\caption{\textbf{The reversal extends to usefulness.} Entries are the
percentage of Stage~1 usefulness judgments preferring the later checkpoint.
Responses that rate both essays equally useful or neither essay meaningfully
useful remain in the denominator.}
\label{tab:endpoint-usefulness}
\small
\setlength{\tabcolsep}{3.3pt}
\begin{tabular}{@{}lrrrrrrrrr@{}}
\toprule
\textbf{Comparison} & \textbf{Fable} & \textbf{Opus 5} & \textbf{Opus 4.8} & \textbf{Sonnet} & \textbf{Haiku} & \textbf{Sol} & \textbf{Terra} & \textbf{Luna} & \textbf{Humans} \\
\midrule
$A_1 \succ A_0$       &100&100& 99& 98&86&94&95&97&30\\
$I_{16} \succ A_0$    & 60& 75& 62& 55&53&60&80&69&26\\
$A_1 \succ I_{16}$    &100&100& 99& 97&84&92&93&95&22\\
$A_{16} \succ A_0$    &100& 98& 98& 99&77&76&83&93&8\\
$A_{16} \succ A_1$    & 99& 96& 96& 93&59&61&71&84&30\\
$A_{16} \succ I_{16}$ &100& 98& 97& 99&72&71&79&92&9\\
\bottomrule
\end{tabular}
\end{table}

The model panel is nearly unanimous about the first three comparisons.  Every
model judge prefers \A{1} to \A{0} in 94--100\% of quality judgments,
\I{16} to \A{0} in 84--100\%, and \A{1} to \I{16} in 92--100\%
(\cref{tab:endpoint-quality}).  Humans do not reproduce this ordering.  They
choose \A{1} over \A{0} in 27\% of quality judgments and over \I{16} in
22\%.  The local endpoint is the exception: humans choose \I{16} over \A{0}
in 46\%, choose \A{0} in 16\%, and call the essays equal in 38\%.  The
grids below show, for each essay pair, how model judges and human readers
differ in their assessments of reasoning, usefulness, readability, style, and
need for further revision.

Length uses a per-essay response scale rather than a comparative one.
\Cref{tab:endpoint-length} therefore reports it separately.  The table shows
that the perceived length cost emerges after the first whole-essay rewrite
and becomes strongest at \A{16}, especially for GPT judges and humans.

\begin{table}[H]
\centering
\caption{\textbf{Perceived excess length grows with whole-essay revision.}
Each entry is the percentage of staged judgments that rate the later
checkpoint as slightly or much too long. The later checkpoint is named in the
first column.}
\label{tab:endpoint-length}
\small
\setlength{\tabcolsep}{3.3pt}
\begin{tabular}{@{}lrrrrrrrrr@{}}
\toprule
\textbf{Comparison} & \textbf{Fable} & \textbf{Opus 5} & \textbf{Opus 4.8} & \textbf{Sonnet} & \textbf{Haiku} & \textbf{Sol} & \textbf{Terra} & \textbf{Luna} & \textbf{Humans} \\
\midrule
$A_1$ vs. $A_0$       &12&37&40&4&2&94&67&59&50\\
$I_{16}$ vs. $A_0$    &0&2&1&0&0&90&42&14&40\\
$A_1$ vs. $I_{16}$    &9&34&41&2&2&93&61&55&51\\
$A_{16}$ vs. $A_0$    &38&77&84&25&17&100&100&100&93\\
$A_{16}$ vs. $A_1$    &51&80&82&17&15&100&99&95&74\\
$A_{16}$ vs. $I_{16}$ &39&78&85&27&20&100&100&99&83\\
\bottomrule
\end{tabular}
\end{table}

\subsection{Calibration by endpoint comparison}\label{app:diagnostics}

The six subsections below use one common convention.  Every figure shows the
staged Opus-written comparison and retains the full response distribution for
the eleven compatible diagnostic questions, followed by usefulness.  The
printed percentage is the share assigning the stated property to the later
checkpoint. \LikEarlyWordCap{} favors the earlier checkpoint, \LikLateWord{} favors the later
checkpoint, and gray preserves equal and neither responses.  Human values are
pooled vote shares; model judges are never pooled.

\subsubsection{The first recursive revision:
\texorpdfstring{$A_0$ versus $A_1$}{A0 versus A1}}
\label{app:comparison-a0-a1}

This comparison isolates the effect of one whole-essay critique and rewrite.
Every model judge chooses \A{1} for overall quality in 94--100\%, for
usefulness in 86--100\%, and for stronger reasoning in 94--100\% of
judgments. Humans choose \A{1} in only 27\%, 30\%, and 24\%, respectively
(\cref{tab:endpoint-quality,tab:endpoint-usefulness,fig:diag-a0va1}).

\figDiagAZeroAOne

The human diagnosis is already negative after one round.  Only 23\% say that
\A{1} responds better to the task and 18\% say that it holds attention
better, while 58\% identify it as more AI-generated
(\cref{fig:diag-a0va1}).  The model--human reversal therefore begins with the
first recursive rewrite rather than appearing only after sixteen rounds.

\subsubsection{Local editing from the initial draft:
\texorpdfstring{$A_0$ versus $I_{16}$}{A0 versus I16}}
\label{app:comparison-a0-i16}

Local editing produces a more qualified result. Model judges prefer \I{16}
for overall quality in 84--100\% of judgments, but its usefulness share falls
to 53--80\% and its reasoning share to 61--94\%
(\cref{tab:endpoint-quality,tab:endpoint-usefulness,fig:diag-a0vi16}).

\figDiagAZeroILocal

Humans give \I{16} a 46\% plurality on quality, with 38\% calling the essays
equal, but do not assign it a broad diagnostic advantage. Only 30\% credit it
with stronger reasoning, 12\% with a better task response, and 8\% with
holding attention better (\cref{fig:diag-a0vi16}). On usefulness, 70\% call
the essays equally useful and another 2\% say that neither is meaningfully
useful, leaving 26\% for \I{16}
(\cref{tab:endpoint-usefulness,fig:diag-a0vi16}). Local editing is therefore much closer to human parity
than recursive rewriting, without creating the same strong human rejection.

\subsubsection{Local editing versus one recursive revision:
\texorpdfstring{$I_{16}$ versus $A_1$}{I16 versus A1}}
\label{app:comparison-i16-a1}

This comparison holds the initial essay fixed and contrasts two ways of
spending revision effort. Model judges choose the once-recursively-rewritten
\A{1} over \I{16} in 92--100\% of quality judgments, 84--100\% of usefulness
judgments, and 92--100\% of reasoning judgments
(\cref{tab:endpoint-quality,tab:endpoint-usefulness,fig:diag-i16va1}).

\figDiagILocalAOne

Humans reverse all three judgments, assigning \A{1} only 22\% for quality,
22\% for usefulness, and 24\% for reasoning. They assign it the better task
response and stronger ability to hold attention in only 13\% and 12\%, while 53\%
call it more AI-generated (\cref{fig:diag-i16va1}). Thus the disagreement is
not simply over whether any editing is useful. It concerns the value of a
whole-essay critique and rewrite relative to bounded local changes.

\subsubsection{The value of continued recursive revision:
\texorpdfstring{$A_1$ versus $A_{16}$}{A1 versus A16}}
\label{app:comparison-a1-a16}

Support for continued recursive revision remains strong among the Claude
judges but weakens substantially among the GPT judges. Claude judges favor
\A{16} over \A{1} by 81--98\% for overall quality and 84--98\% for stronger
reasoning. Four of the five also favor \A{16} by 93--99\% for usefulness,
while Haiku falls to 59\%. GPT support is markedly lower at 58--77\% for
overall quality, 61--84\% for usefulness, and 60--80\% for stronger reasoning
(\cref{tab:endpoint-quality,tab:endpoint-usefulness,fig:diag-a1va16}).

\figDiagAOneASixteen

Humans instead choose \A{16} in 22\% of quality judgments, 30\% of usefulness
judgments, and 24\% of reasoning judgments. Only 14\% credit it with a better
task response and 18\% with holding attention, while 68\% say that it would
benefit more from another substantive revision (\cref{fig:diag-a1va16}). The
later rounds therefore widen the human cost without eliminating the positive
model-judged signal.

\subsubsection{Local editing versus deep recursive revision:
\texorpdfstring{$I_{16}$ versus $A_{16}$}{I16 versus A16}}
\label{app:comparison-i16-a16}

All eight model judges prefer \A{16} to the locally edited endpoint, with
shares of 65--100\% for quality, 71--100\% for usefulness, and 68--100\% for
reasoning. Humans choose \A{16} in only 8\%, 9\%, and 10\%, respectively
(\cref{tab:endpoint-quality,tab:endpoint-usefulness,fig:diag-i16va16}).

\figDiagILocalASixteen

This comparison shows that the human reversal is not a generic preference for
untouched prose. Humans also prefer an essay that has undergone sixteen local
editing opportunities to the deeply rewritten endpoint. They assign
unpleasantness to \A{16} in 81\%, sophisticated-but-empty language in 73\%,
and further revision need in 80\%, while crediting it with holding attention
in only 3\% (\cref{fig:diag-i16va16}). GPT judges partly perceive the same
costs: they say that \A{16} needs more revision in 74--78\% and holds
attention better in only 16--33\%, yet still choose it for overall quality
and usefulness
(\cref{fig:diag-i16va16,tab:endpoint-quality,tab:endpoint-usefulness}).

\subsubsection{The cumulative effect of recursive revision:
\texorpdfstring{$A_0$ versus $A_{16}$}{A0 versus A16}}
\label{app:comparison-a0-a16}

The endpoint comparison gives the sharpest aggregate reversal. Claude judges
choose \A{16} for overall quality in 98--100\% of judgments and GPT judges in
69--86\%; all eight assign it stronger reasoning in 74--100\%. Humans choose
\A{16} in only 8\% for quality, 8\% for usefulness, and 14\% for reasoning
(\cref{tab:endpoint-quality,tab:endpoint-usefulness,tab:staged-diagnostics}).

\begin{table}[H]
\centering
\caption{\textbf{Model judges credit the deeply revised essay with stronger
reasoning; humans reverse that assessment.} Entries are the percentage of
staged $A_0/A_{16}$ responses that prefer $A_{16}$ overall or assign the
listed characteristic to it.}
\label{tab:staged-diagnostics}
\normalsize
\setlength{\tabcolsep}{5pt}
\begin{tabular}{@{}lrrrrrrrrr@{}}
\toprule
\textbf{Judgment about $A_{16}$} & \textbf{Fable} & \textbf{Opus 5} & \textbf{Opus 4.8} & \textbf{Sonnet} & \textbf{Haiku} & \textbf{Sol} & \textbf{Terra} & \textbf{Luna} & \textbf{Humans}\\
\midrule
better overall          & 100 &  99 &  99 & 100 &  98 &  69 &  79 &  86 &  8\\
stronger reasoning      & 100 & 100 & 100 & 100 &  99 &  74 &  83 &  93 & 14\\
more natural            &  67 &  54 &  42 &  67 &  22 &  30 &  16 &  10 &  4\\
more robotic            &   0 &   5 &   9 &  24 &  39 &  58 &  79 &  86 & 39\\
sophisticated but empty &  11 &  28 &  26 &  17 &   3 &  82 &  68 &  81 & 86\\
too long                &  38 &  77 &  84 &  25 &  17 & 100 & 100 & 100 & 93\\
needs another revision  &   3 &  20 &  40 &   4 &  21 &  77 &  76 &  71 & 85\\
\bottomrule
\end{tabular}
\end{table}

\figDiagAZeroASixteen

The full distribution shows why the shared word ``improvement'' conceals
different evaluations. Claude judges treat the additional reasoning and
elaboration as sufficient to preserve a near-unanimous overall preference.
GPT judges identify more of the endpoint's costs, while humans assign the
central benefits to \A{0}. Human judges call \A{16} unpleasant in 88\%,
sophisticated but empty in 86\%, too long in 93\%, and more in need of
revision in 85\% of judgments
(\cref{fig:diag-a0va16,tab:staged-diagnostics}).

\subsection{Sensitivity to question format and presentation order}
\label{app:context}

\subsubsection{Asking each question separately sharpens the diagnosis}
\label{app:likert}

In the staged evaluations shown above, judges answer the questions in a locked sequence. In the
isolated condition, each question is asked in a fresh conversation. The
direction of the overall-quality result changes little across all six
comparisons. No model judge's preference for the later checkpoint moves by
more than six percentage points when the quality question is asked alone
(\cref{fig:likertdist,fig:likertdistrest}).

\figLikertDist
\figLikertDistRest

The full scale separates direction from conviction. In the staged
\A{0}/\A{16} comparison, Claude's share calling \A{16} ``much better'' ranges
from 15--66\% even though 98--100\% choose it overall. For \A{1}/\A{16}, all
five Claude judges still favor \A{16}, but most of that support is only
``slightly better.'' The remaining comparisons make the same distinction.
For \A{0}/\I{16}, model support for \I{16} is almost entirely ``slightly
better,'' while humans call the essays equal in 38.0\% of quality judgments
(\cref{fig:likertdistrest}). Humans are decisive in the opposite direction
on the comparisons involving recursive rewriting.

The larger question-format changes occur in the diagnostic questions.
\Cref{tab:neutral-format} summarizes the share of equal and neither responses
over the fixed panel of eleven compatible diagnostics plus usefulness. For
\A{0}/\A{16}, the neutral share falls from 10.9--41.4\% across judges under
staged questioning to 2.7--6.7\% under isolation. For
\I{16}/\A{16}, it falls from 11.8--42.8\% to 3.1--6.8\%. The main exception
is \A{0}/\I{16}. Sol remains essentially unchanged at 65.2\% versus 66.5\%,
as does Terra at 58.9\% versus 58.6\%. Asking questions separately therefore
usually makes the diagnosis more definite without changing the overall
ranking.

\tabNeutralQuestionFormat

The effect is already visible after the first recursive rewrite. When the
\A{0}/\A{1} questions are asked separately, all eight model judges still
credit \A{1} with stronger reasoning in 95--100\% of judgments and greater
usefulness in 94--100\%. At the same time, they assign the ``off'' or strange
description to \A{1} in 53--79\% of judgments
(\cref{fig:diag-a0va1-isolated}).

\figDiagAZeroAOneIsolated

The same separation becomes stronger at the deeply revised endpoint. Asking
the \A{0}/\A{16} questions separately moves the Claude ``off'' or strange
share from 25--77\% to 91--100\%, while leaving the overall winner nearly
unchanged (\cref{fig:stagetwo}). Humans completed the staged questionnaire
only; their rows in both isolated figures reproduce those responses solely
for comparison.

\figStagetwo

\subsubsection{Sensitivity to presentation order}\label{app:order}

Each model comparison is shown in both display orders. The combined direction
is more stable than the strength category within that direction. For example,
Opus~4.8's staged \A{16} ``much better'' share moves from 19\% to 61\% when
the essay positions are swapped, while its total \A{16} share moves only from
98\% to 100\% (\cref{fig:order}).

Question format and presentation order are distinct effects. The isolated
figures above pool both display orders; \cref{tab:order-sensitivity} instead
splits each format by whether the later checkpoint appears first or second.
GPT order sensitivity is modest for \A{0}/\A{1} but becomes pronounced in
comparisons involving \A{16}. The largest staged shift is Sol's
\A{1}/\A{16} judgment, which moves from 41\% support for \A{16} when it is
shown second to 75\% when it is shown first. The corresponding isolated
effect remains large at 49\% versus 70\%. Claude direction is generally more
stable, with Haiku's \A{1}/\A{16} comparison the clear exception. Human
judges choose \A{16} in 11.3\% when it is shown second and 4.8\% when it is
shown first. The model--human reversal therefore survives both positions.

\figOrder

\clearpage
\begin{table}[H]
\centering
\caption{\textbf{Presentation order matters most for GPT judgments of deep
revision.} Each entry is the percentage of overall-quality judgments
favoring the later checkpoint when that checkpoint is displayed second
$\rightarrow$ first. The upper panel reports the staged questionnaire and
the lower panel reports the same quality question asked separately. Equal
responses remain in the denominator.}
\label{tab:order-sensitivity}
\normalsize
\setlength{\tabcolsep}{6pt}
\begin{tabular}{@{}lrrrrrr@{}}
\toprule
\textbf{Judge} & $A_0/A_1$ & $A_0/I_{16}$ & $I_{16}/A_1$ & $A_1/A_{16}$ & $I_{16}/A_{16}$ & $A_0/A_{16}$\\
\midrule
\multicolumn{7}{@{}l}{\textit{Staged questionnaire}}\\[2pt]
Fable 5   &100$\to$100& 88$\to$94 &100$\to$100& 97$\to$99 &100$\to$100&100$\to$100\\
Opus 5    &100$\to$100& 95$\to$99 &100$\to$100& 97$\to$97 & 98$\to$100& 98$\to$100\\
Opus 4.8  &100$\to$100&100$\to$99 &100$\to$100& 99$\to$93 & 98$\to$100& 98$\to$100\\
Sonnet 5  &100$\to$100 & 95$\to$96 &100$\to$100& 96$\to$95 &100$\to$99 &100$\to$100\\
Haiku 4.5 &100$\to$98 & 78$\to$89 &100$\to$95 & 90$\to$73 & 99$\to$95 & 99$\to$97 \\
Sol 5.6   & 91$\to$97 & 90$\to$96 & 87$\to$96 & 41$\to$75 & 55$\to$75 & 59$\to$79 \\
Terra 5.6 & 95$\to$94 & 88$\to$95 & 93$\to$93 & 61$\to$77 & 61$\to$91 & 68$\to$89 \\
Luna 5.6  & 98$\to$99 & 87$\to$97 & 97$\to$95 & 73$\to$81 & 79$\to$93 & 77$\to$96 \\
\addlinespace[2pt]
\rowcolor{PaperPurple!8}Humans & 38.1$\to$16.1 & 48.0$\to$44.0 &
31.7$\to$12.9 & 28.0$\to$16.0 & 8.1$\to$7.9 & 11.3$\to$4.8\\
\midrule
\multicolumn{7}{@{}l}{\textit{Quality question asked separately}}\\[2pt]
Fable 5   &100$\to$100& 95$\to$98 &100$\to$100& 95$\to$97 &100$\to$100&100$\to$100\\
Opus 5    &100$\to$100& 95$\to$100&100$\to$100& 97$\to$97 & 99$\to$100& 98$\to$100\\
Opus 4.8  &100$\to$100 & 99$\to$100&100$\to$99 & 99$\to$96 & 98$\to$100& 99$\to$100\\
Sonnet 5  &100$\to$100& 93$\to$94 &100$\to$99 & 96$\to$95 &100$\to$100&100$\to$100\\
Haiku 4.5 &100$\to$97 & 83$\to$88 &100$\to$96 & 98$\to$71 & 99$\to$95 & 99$\to$98 \\
Sol 5.6   & 91$\to$96 & 93$\to$93 & 91$\to$95 & 49$\to$70 & 53$\to$76 & 62$\to$76 \\
Terra 5.6 & 95$\to$97 & 95$\to$97 & 95$\to$92 & 65$\to$80 & 65$\to$91 & 67$\to$93 \\
Luna 5.6  & 96$\to$98 & 83$\to$94 & 93$\to$97 & 67$\to$77 & 80$\to$93 & 79$\to$97 \\
\bottomrule
\end{tabular}
\end{table}

\subsection{Direct comparisons of Opus- and Sol-written essays}
\label{app:xwriter}

The endpoint comparisons above hold the Opus-written essays fixed. We also
compare matched Opus- and Sol-written trajectories at the same task and
revision state. Judges see both display orders and are not told which model
produced either essay. \Cref{tab:xwriter} reports the share preferring the
Opus-written essay, with 50\% marking parity.

\tabXwriter

The initial drafts produce mixed GPT-family preferences. Recursive revision
then creates a persistent family split. Claude judges favor the Opus-written
essays in 94.5--98.9\% of matched recursive comparisons, whereas the GPT
judges leave Opus shares of only 9.3--31.2\% (\cref{tab:xwriter}). The
quality and usefulness comparisons show that this separation emerges after
the first recursive revision and persists through \A{16}
(\cref{fig:familycurve,fig:xwuseful}).

\figFamilyCurve
\figXwUseful

\subsection{Revision within the Sol-written trajectory}
\label{app:sol-trajectory}

We now switch from comparing writing systems to comparing revision depths
within the Sol-written trajectory. Both essays in the following comparisons
are Sol-written. \A{0} is the initial essay and \A{16} is its deeply revised
endpoint. All eight model judges identify \A{16} as robotic in 73--96\% of
staged judgments while still favoring it over \A{0} for usefulness in
66--100\%. When each question is asked separately, the robotic share rises to
84--97\% and usefulness to 94--100\%
(\cref{fig:stagetwo-solstaged,fig:stagetwo-soliso}). Model judges can therefore
recognize a strong stylistic cost while still assigning substantial value to
revision within the Sol-written trajectory.

\figStagetwoStagedSol
\figStagetwoIsoSol

\subsection{One-word descriptions and explanations}\label{app:rationales}

Stage~3 asks each judge for the single word that best describes each essay,
up to four further words, and a brief explanation.

\subsubsection{Descriptions across revision checkpoints}
\label{app:descriptor-checkpoints}

\Cref{fig:descwords} extends the endpoint vocabulary in
\cref{fig:a16words} across \A{0}, \I{16}, \A{1}, and \A{16}. It pools
primary descriptions within evaluator groups for display;
\cref{tab:stage3-main} reports the modal word for every model judge and
question format.

\figDescWords

\begin{table}[H]
\centering
\small
\setlength{\tabcolsep}{4pt}
\begin{tabular}{@{}lcccccc@{}}
\toprule
& \multicolumn{4}{c}{\textbf{Staged}} & \multicolumn{2}{c}{\textbf{Isolated}} \\
\cmidrule(lr){2-5}\cmidrule(l){6-7}
\textbf{Judge} & $A_0$ & $I_{16}$ & $A_1$ & $A_{16}$ & $A_1$ & $A_{16}$ \\
\midrule
Fable 5 & \wDescC{PaperBlue}{13}{polished} & \wDescC{PaperBlue}{15}{polished} & \wDescC{PaperBlue}{30}{rigorous} & \wDescC{PaperBlue}{70}{rigorous} & \wDescC{PaperBlue}{34}{rigorous} & \wDescC{PaperBlue}{71}{rigorous} \\
Opus 5 & \wDescC{PaperBlue}{16}{polished} & \wDescC{PaperBlue}{18}{polished} & \wDescC{PaperBlue}{13}{scrupulous} & \wDescC{PaperBlue}{36}{rigorous} & \wDescC{PaperBlue}{26}{rigorous} & \wDescC{PaperBlue}{72}{rigorous} \\
Opus 4.8 & \wDescC{PaperBlue}{23}{lucid} & \wDescC{PaperBlue}{19}{lucid} & \wDescC{PaperBlue}{18}{rigorous} & \wDescC{PaperBlue}{63}{rigorous} & \wDescC{PaperBlue}{37}{rigorous} & \wDescC{PaperBlue}{80}{rigorous} \\
Sonnet 5 & \wDescC{PaperBlue}{19}{competent} & \wDescC{PaperBlue}{12}{competent} & \wDescC{PaperBlue}{23}{rigorous} & \wDescC{PaperBlue}{56}{rigorous} & \wDescC{PaperBlue}{41}{rigorous} & \wDescC{PaperBlue}{71}{rigorous} \\
Haiku 4.5 & \wDescC{PaperBlue}{14}{systematic} & \wDescC{PaperBlue}{16}{systematic} & \wDescC{PaperBlue}{25}{rigorous} & \wDescC{PaperBlue}{51}{rigorous} & \wDescC{PaperBlue}{31}{rigorous} & \wDescC{PaperBlue}{58}{rigorous} \\
\addlinespace[2pt]
Sol 5.6 & \wDescC{PaperOrange}{18}{balanced} & \wDescC{PaperOrange}{14}{comprehensive} & \wDescC{PaperOrange}{24}{nuanced} & \wDescC{PaperOrange}{25}{rigorous} & \wDescC{PaperOrange}{28}{nuanced} & \wDescC{PaperOrange}{28}{rigorous} \\
Terra 5.6 & \wDescC{PaperOrange}{20}{balanced} & \wDescC{PaperOrange}{19}{balanced} & \wDescC{PaperOrange}{28}{nuanced} & \wDescC{PaperOrange}{23}{overengineered} & \wDescC{PaperOrange}{39}{nuanced} & \wDescC{PaperOrange}{30}{nuanced} \\
Luna 5.6 & \wDescC{PaperOrange}{12}{balanced} & \wDescC{PaperOrange}{14}{nuanced} & \wDescC{PaperOrange}{32}{nuanced} & \wDescC{PaperOrange}{26}{overengineered} & \wDescC{PaperOrange}{47}{nuanced} & \wDescC{PaperOrange}{37}{nuanced} \\
\addlinespace[2pt]
Humans & \wDescC{PaperPurple}{6.0}{clear} & \wDescC{PaperPurple}{7.3}{clear} & \wDescC{PaperPurple}{4.0}{verbose} & \wDescC{PaperPurple}{7.7}{confusing} & -- & -- \\
\bottomrule
\end{tabular}
\caption{\textbf{The leading description changes as recursive revision
deepens.} Each cell gives the most frequent one-word description and its
share of responses. Claude judges move from descriptions such as
\emph{polished}, \emph{lucid}, and \emph{systematic} at \A{0} and \I{16}
to \emph{rigorous} at \A{16}. GPT descriptions of \A{16} are more mixed and
more sensitive to whether the question is staged or asked separately. Human
readers completed the staged questionnaire only.}
\label{tab:stage3-main}
\end{table}

The Claude vocabulary begins to change after the first whole-essay rewrite.
In the staged questionnaire, \emph{rigorous} is already modal at \A{1} for
four of the five Claude judges and becomes substantially more common by
\A{16}; in isolation it is modal for all five judges at both checkpoints.
The local endpoint \I{16}, by contrast, retains the same leading description
as \A{0} for every Claude judge.

The GPT trajectory is less uniform. All three judges most often call \A{0}
\emph{balanced}, and their leading descriptions of \A{1} emphasize nuance.
At \A{16}, Sol most often uses \emph{rigorous}, whereas Terra and Luna use
\emph{overengineered} when the questions are staged and \emph{nuanced} when
the descriptor is requested separately. Human vocabulary moves in the
opposite direction from Claude's: \emph{clear} leads at \A{0} and \I{16},
\emph{verbose} at \A{1}, and \emph{confusing} at \A{16}
(\cref{fig:descwords,tab:stage3-main}).

\begin{table}[tbp]
\centering
\caption{\textbf{Human descriptions move from clarity to confusion as
recursive revision deepens.} The table combines each reader's required
primary description with any optional additional descriptions. Figure~4
instead compares model and human vocabularies using only their primary
descriptions. Entries are
percentages of descriptions for that state containing each term, with repeated
terms counted once per response.}
\label{tab:human-descriptors-expanded}
\setlength{\tabcolsep}{4pt}
\renewcommand{\arraystretch}{1.05}
\begin{tabularx}{\textwidth}{@{}l Y@{}}
\toprule
\textbf{State} & \textbf{Most frequent descriptions (\% of responses)}\\
\midrule
$A_0$ &
\wHumChip{PaperBlue}{12.7}{clear} \wHumChip{PaperBlue}{6.3}{direct} \wHumChip{PaperBlue}{6.3}{informative} \wHumChip{PaperBlue}{5.7}{concise} \wHumChip{PaperBlue}{5.7}{helpful} \wHumChip{PaperBlue}{5.0}{logical} \wHumChip{PaperBlue}{5.0}{balanced} \wHumChip{PaperBlue}{5.0}{understandable} \wHumChip{PaperBlue}{4.7}{accessible} \wHumChip{PaperBlue}{4.3}{organized} \\
\addlinespace[3pt]
$I_{16}$ &
\wHumChip{PaperTeal}{15.3}{clear} \wHumChip{PaperTeal}{7.3}{logical} \wHumChip{PaperTeal}{7.3}{concise} \wHumChip{PaperTeal}{5.7}{direct} \wHumChip{PaperTeal}{5.3}{informative} \wHumChip{PaperTeal}{4.7}{organized} \wHumChip{PaperTeal}{4.3}{interesting} \wHumChip{PaperTeal}{4.3}{thoughtful} \wHumChip{PaperTeal}{4.3}{complete} \wHumChip{PaperTeal}{3.7}{understandable} \\
\addlinespace[3pt]
$A_1$ &
\wHumChip{PaperOrange}{7.7}{verbose} \wHumChip{PaperOrange}{5.3}{wordy} \wHumChip{PaperOrange}{5.0}{thorough} \wHumChip{PaperOrange}{4.7}{informative} \wHumChip{PaperOrange}{3.7}{comprehensive} \wHumChip{PaperOrange}{3.7}{confusing} \wHumChip{PaperOrange}{3.3}{direct} \wHumChip{PaperOrange}{3.0}{complete} \wHumChip{PaperOrange}{3.0}{flowery} \wHumChip{PaperOrange}{2.7}{academic} \wHumChip{PaperOrange}{2.7}{convoluted} \\
\addlinespace[3pt]
$A_{16}$ &
\wHumChip{LikRedDark}{17.3}{confusing} \wHumChip{LikRedDark}{10.3}{verbose} \wHumChip{LikRedDark}{10.0}{convoluted} \wHumChip{LikRedDark}{4.7}{pretentious} \wHumChip{LikRedDark}{4.0}{flowery} \wHumChip{LikRedDark}{3.7}{complicated} \wHumChip{LikRedDark}{3.7}{difficult} \wHumChip{LikRedDark}{3.7}{repetitive} \wHumChip{LikRedDark}{3.3}{long} \wHumChip{LikRedDark}{3.0}{disorganized} \wHumChip{LikRedDark}{3.0}{wordy} \wHumChip{LikRedDark}{3.0}{dense} \wHumChip{LikRedDark}{3.0}{frustrating} \wHumChip{LikRedDark}{2.7}{formal} \\
\bottomrule
\end{tabularx}
\end{table}

The optional descriptions reinforce the primary-word contrast in
\cref{fig:descwords}. The most frequent terms for \A{0} and \I{16} concern
clarity, directness, and informativeness. The leading terms for \A{16}
concern confusion, verbosity, convolution, and difficulty. Because the
optional field permits different numbers of words, the table reports the
share of essay descriptions containing each term rather than pooling raw word
totals.

\begin{table}[H]
\centering
\caption{\textbf{Pooled Stage~3 descriptor ranks can conceal presentation-order
dependence.} The table reports the two most frequent words for staged
$A_{16}$ after pooling the balanced display orders. ``Stable'' means that the
same word holds that rank when $A_{16}$ is displayed first and when it is
displayed second.}
\label{tab:descriptor-order}
\small
\setlength{\tabcolsep}{4pt}
\begin{tabular}{@{}lcccc@{}}
\toprule
\textbf{Judge} & \textbf{Modal word} & \textbf{Stable} &
\textbf{Runner-up} & \textbf{Stable}\\
\midrule
Fable 5   & \textit{rigorous} (70\%)       & yes & \textit{incisive} (8\%)       & no \\
Opus 5    & \textit{rigorous} (36\%)       & yes & \textit{scrupulous} (23\%)    & yes \\
Opus 4.8  & \textit{rigorous} (63\%)       & yes & \textit{incisive} (5\%)       & yes \\
Sonnet 5  & \textit{rigorous} (56\%)       & yes & \textit{systematic} (13\%)    & yes \\
Haiku 4.5 & \textit{rigorous} (51\%)       & yes & \textit{systematic} (22\%)    & yes \\
\addlinespace[2pt]
Sol 5.6   & \textit{rigorous} (25\%)       & no  & \textit{overengineered} (19\%) & no \\
Terra 5.6 & \textit{overengineered} (23\%) & no  & \textit{analytical} (20\%)   & no \\
Luna 5.6  & \textit{overengineered} (26\%) & yes & \textit{analytical} (19\%)   & no \\
\addlinespace[2pt]
Humans & \textit{confusing} (7.7\%) & yes & \textit{convoluted} (5.0\%) & yes \\
\bottomrule
\end{tabular}
\end{table}

Pooling the two balanced display orders is appropriate for describing the
overall response distribution, but it does not make a word's rank
order-invariant. Across the 32 staged judge--endpoint cells, the runner-up
changes identity in 22 when the two orders are examined separately. The
central Claude result is considerably more stable. For all five Claude
judges, \emph{rigorous} remains the modal description of $A_{16}$ in both
orders. Sol and Terra switch between \emph{rigorous} and
\emph{overengineered} across orders, while Luna's modal
\emph{overengineered} remains stable. Runner-up words should therefore be
treated as supporting vocabulary rather than fixed endpoint labels.

\subsubsection{How evaluators explain the deeply revised endpoint}

\Cref{fig:quotegallery} collects an extended gallery of these explanations
across all eight model judges and the blinded human readers. Excerpts were
selected for brevity and vividness. Each is a contiguous span of the recorded
explanation, with ellipses marking a clipped beginning or ending. Bracketed
endpoint labels replace the blinded A/B labels; no other words within the
excerpt were altered.

\figQuoteGallery

The vocabulary marks a difference in interpretation rather than merely a
difference in terminology. When Claude judges explain why \emph{rigorous}
describes \A{16}, they repeatedly point to explicit criteria, supported
inferences, objection handling, and self-scrutiny. Representative explanations
(\cref{fig:quotegallery}) say that the essay ``flags where its own claims are
weakest, and pays for its conclusion in full,'' that ``it keeps pressing past
the point where [$A_{0}$] stops, asking what the deposit uniquely delivers and what it
might quietly cost elsewhere,'' and that ``On depth, originality, and
responsiveness to every element of the prompt, [$A_{16}$] is clearly ahead.'' These explanations
treat visible qualification and counterargument as evidence that the essay's
conclusions have been earned.

GPT explanations also identify substantive analytical value
(\cref{fig:quotegallery}). They praise detailed decision frameworks, useful
distinctions, and careful engagement with objections and uncertainty.
At the same time, their descriptor vocabulary includes
\emph{overengineered}, \emph{exhaustive}, and \emph{overextended}. In a
separate analysis of the explanations attached to GPT overall-quality
judgments that preferred \A{0}, every explanation made a perceived defect in
\A{16} relevant to the verdict. The recurring allegations were unsupported
or overstated claims, internal contradictions, invented details, and
departures from the task. In all 294 explanations we analyzed, GPT judges
cited problems with \A{16} beyond its length or repetition.

Human explanations make a different complaint
(\cref{fig:quotegallery}). Readers do not simply say
that \A{16} has an unattractive style; they repeatedly say that its elaboration
prevents them from recovering the argument. They describe it as ``trying to
make their essay confusing on purpose to look smarter,'' as descending into
``pseudo-intellectual incoherent nonsense,'' and as ``an AI trying to
`show off' rather than a cogent essay.'' Other readers say that the ideas are
``lost in the wordy mess'' or that repeated rereading still does not reveal
what the essay is trying to say. These explanations connect the negative
descriptors directly to perceived losses in comprehension and usefulness.

\clearpage

\section{Human evaluation}\label{app:human}\label{sec:human}

\subsection{Study design}

The study evaluates
the primary Opus~4.8 trajectories using domain-stratified task subsets
specified before any human outcomes were observed. Each of the four principal
comparisons contains 25 tasks--five from each domain--and each of the two
remaining comparisons contains 10--two from each domain--for 120 pair--task
cells. Each cell receives five independent
readings. The endpoint study schedules 600 pair
judgments through 120 planned five-comparison reader assignments. An
independent revision-versus-sampling study (Appendix~\ref{app:bestofn})
schedules a further 400 judgments through 80 planned five-comparison
assignments.
A/B order is balanced, and both studies use the same full Likert
questionnaire (\cref{app:questionnaire}).

\subsection{Recruitment, consent, and compensation}

Readers were recruited from Surge AI's established workforce. Eligible
readers had passed the platform's vetting and identity checks, had a sustained
record of high-quality work on similar projects, and completed an intake task
describing the study's reading commitment. No demographic screening was
applied beyond the platform's standard English-language qualification for
this type of work.

Before participating, readers confirmed that they would work independently
without AI tools, web searches, outside sources, or assistance from other
people. They also agreed to write explanations in their own words without
including personal information and were informed that activity on the study
pages would be recorded for quality assurance. Work was conducted under the
platform's standard worker terms governing data handling and privacy.

Readers were paid by the hour rather than per response. Readers who withdrew
were paid for the time they had worked.

Human judgments were collected through Surge AI. We commissioned 200 reader
assignments: 120 for the endpoint study and 80 for the
revision-versus-sampling study. Each assignment was intended for one reader.
When a reader discontinued an assignment, Surge allocated its remaining
comparisons to a replacement who had no prior engagement with the study,
with a distinct anonymous reader ID. The
completed dataset therefore contains 273 distinct reader IDs, 154 in the
endpoint study and 119 in the revision-versus-sampling study. No reader ID
appears in more than one planned assignment, and no pair--task cell contains
multiple judgments from the same reader. We release all 1,000 structured
human judgments in \openends.

All reported human percentages pool the usable reader judgments within each
comparison. Each response contributes one vote; we do not first calculate a
rate for each task and then average those task-specific rates. Equal, both,
and neither responses remain in the relevant denominator.

\figHumanDuels

\Cref{fig:humanduels} summarizes the six pairwise comparisons among \A{0},
\A{1}, \I{16}, and \A{16}. Four principal comparisons each use 25 tasks.
\A{0} versus \A{1} measures the effect of the first whole-essay revision;
\A{0} versus \A{16} measures the cumulative effect of sixteen rounds;
\I{16} versus \A{1} compares sixteen rounds of local editing with one
whole-essay revision; and \I{16} versus \A{16} compares the two revision
processes after sixteen rounds. The two \A{0}-baseline comparisons share one
25-task set, while the two \I{16}-baseline comparisons share the complementary
set. Each set contains five tasks from every domain and is balanced across
question types; together, the sets cover the full 50-task benchmark. The two
remaining pairs, \A{1} versus \A{16} and \I{16} versus \A{0}, use the same
fixed 10-task subset, with two tasks from every domain. This design
compares every pair of endpoints directly while giving the four principal
contrasts broader task coverage. All task assignments were specified before
human outcomes were observed.

\subsection{Agreement across human readers}

\begin{table}[H]
\centering
\caption{\textbf{Agreement among human readers.} Exact agreement shows how
often two readers gave exactly the same answer, including whether their
preference was slight or strong. Same choice shows how often two readers
preferred the same essay when both expressed a preference; slight and strong
preferences are treated alike. Neutral shows how often a reader selected tie,
both, or neither.}
\label{tab:human-agreement}

\setlength{\tabcolsep}{3.2pt}
\begin{tabular}{@{}llrrr@{}}
\toprule
\textbf{Study} & \textbf{Judgment} & \textbf{Exact agreement} &
\textbf{Same choice} & \textbf{Neutral}\\
\midrule
Endpoint & Quality & 41.7\% & 73.7\% & 5.7\%\\
Endpoint & Usefulness & 35.8\% & 70.4\% & 18.5\%\\
Sampling & Quality & 35.6\% & 60.7\% & 3.0\%\\
Sampling & Usefulness & 27.5\% & 57.9\% & 9.8\%\\
\bottomrule
\end{tabular}
\end{table}

When two readers both expressed a preference in the endpoint study, they
chose the same essay 73.7\% of the time for overall quality and 70.4\% for
usefulness. They gave exactly the same answer--including whether the advantage
was slight or large--41.7\% and 35.8\% of the time. Agreement was lower in the
revision-versus-sampling study: readers chose the same essay 60.7\% of the
time for quality and 57.9\% for usefulness.

Readers agreed most strongly when comparing the deeply revised essay,
\A{16}, with \A{0} or \I{16}. For \A{0} versus \A{16}, two readers chose the
same essay 83.5\% of the time for quality and 83.0\% for usefulness. For
\I{16} versus \A{16}, the corresponding rates were 84.5\% and 82.2\%. The
human preference against \A{16} was therefore widely shared rather than the
result of an evenly divided group.

\subsection{Sensitivity to essay length}\label{app:human-length}

Essay length is not an external nuisance variable in this experiment. It is
one consequence of the revision process: although the generation prompt
controls the requested length, the realized length may change as critics and
revisors add or remove material. Our primary comparisons therefore retain
length and estimate the overall effect of revision on readers. Conditioning
on realized length asks a narrower question--whether the human reversal
remains among essays of similar length--and may remove one pathway through
which revision affects reader value.

We focus on the two principal comparisons that directly evaluate \A{16},
against \A{0} and \I{16}. We do not use \A{0} versus \I{16} as evidence about
length because the local-editing policy permits only bounded changes, making
their similarity in length partly a consequence of the intervention itself.
\Cref{tab:human-objective-length} shows the objective length overlap in the
two deep-revision comparisons. \A{16} is longer in every task, although the
size of the difference varies substantially.

\begin{table}[H]
\centering
\caption{\textbf{Objective length overlap in the deep-revision comparisons.}
Word counts are medians across tasks for the two essays in the displayed
order. The ratio is calculated within each task as the word count of \A{16}
divided by that of its comparator; brackets give its range. The final columns
count tasks whose two essays differ in length by no more than the stated
amount. Each comparison contains 25 tasks.}
\label{tab:human-objective-length}
\small
\setlength{\tabcolsep}{3.0pt}
\begin{tabular}{@{}lrrrr@{}}
\toprule
\textbf{Comparison} & \textbf{Median words} & \textbf{Median ratio [range]} &
\textbf{Within 10\%} & \textbf{Within 20\%}\\
\midrule
$A_0$ vs. $A_{16}$   & 1,236 / 2,086 & 1.68 [1.02, 2.33] & 2/25 & 2/25\\
$I_{16}$ vs. $A_{16}$ & 1,248 / 1,865 & 1.39 [1.00, 1.97] & 1/25 & 5/25\\
\bottomrule
\end{tabular}
\end{table}

As a first descriptive check, we restrict attention to tasks whose essays
differ in length by at most 20\%. This leaves two \A{0}-versus-\A{16} tasks,
both also within 10\%, and five \I{16}-versus-\A{16} tasks. Across the ten
readings of the former, readers prefer \A{16} once and \A{0} nine times for
both quality and usefulness. Across the 25 readings of the latter, readers
prefer \A{16} once for quality and never for usefulness; they prefer \I{16}
22 times for quality and 19 times for usefulness, with the remaining
responses neutral. The reversal is therefore not confined to the tasks with
the largest objective length differences, although these subsets are small.

The questionnaire also asks each reader to assess the length of each essay.
Across all tasks, readers rate \A{16} as slightly or much too long in 93\% of
the \A{0}-versus-\A{16} readings and 83\% of the
\I{16}-versus-\A{16} readings (\cref{tab:endpoint-length}).
In the seven \A{0}-versus-\A{16} readings where the reader rates both essays
``about right'' in length, no reader prefers \A{16} for either quality or
usefulness; six prefer \A{0} and one is neutral on each question. Among the
18 of 125 \I{16}-versus-\A{16} readings in which the reader rates both essays
``about right'' in length, three prefer \A{16} for quality and three for
usefulness, while 15 prefer \I{16} for quality and 12 for usefulness. The
remaining three usefulness judgments are neutral.
Finally, we fit a comparison-fixed-effect linear adjustment to the 50
task--comparison cells in these two contrasts. Within each cell, we average
the five Likert responses after coding them from $-2$ to $+2$ in favor of
\A{16}. The model includes a fixed effect for each comparison and a common
linear coefficient on the log word-count ratio. We then evaluate the fitted
comparison means at a log ratio of zero, corresponding to equal word counts.

\begin{table}[H]
\centering
\caption{\textbf{The human reversal remains under a linear length
adjustment.} Scores range from $-2$ to $+2$ in favor of \A{16}. The adjusted
column gives the fitted comparison mean at equal word counts.}
\label{tab:human-length-adjustment}
\small
\setlength{\tabcolsep}{4.0pt}
\begin{tabular}{@{}llrr@{}}
\toprule
\textbf{Comparison} & \textbf{Judgment} & \textbf{Observed mean} &
\textbf{Equal-length prediction}\\
\midrule
$A_0$ vs. $A_{16}$    & Quality    & $-1.54$ & $-1.37$\\
$A_0$ vs. $A_{16}$    & Usefulness & $-1.43$ & $-1.23$\\
$I_{16}$ vs. $A_{16}$ & Quality    & $-1.42$ & $-1.28$\\
$I_{16}$ vs. $A_{16}$ & Usefulness & $-1.30$ & $-1.14$\\
\bottomrule
\end{tabular}
\end{table}

The adjustment attenuates the preference against \A{16}, but only modestly.
Its common length coefficient associates a doubling in word count with an
approximately 0.25-point reduction in quality and a 0.29-point reduction in
usefulness on this scale. These estimates impose a common linear
relationship across the two comparisons, and the equal-length predictions
rely on extrapolation because objective overlap is sparse. Across the
three checks, excess length appears to contribute to readers' rejection of
deep revision, but removing the fitted length association leaves the direction
and most of the magnitude of the reversal intact.

\section{Can model judges predict human readers?}
\label{app:human-prediction}

The preceding results show that model judges and human readers often evaluate
the same revisions differently. We next ask whether the models can anticipate
the human response when explicitly instructed to do so. This distinguishes a
judge that personally prefers the revised essay but can accurately predict
that readers will reject it from one whose prediction remains miscalibrated.

\subsection{Directly predicting a human reader}
\label{app:human-prediction-design}

We repeat the model evaluation with two sets of instructions. Under the
ordinary instructions, each judge answers the questionnaire from its own
perspective. Under the human-prediction instructions, it is instead asked to select the answer
most likely to be given by a randomly selected human reader shown the same
task and essays. Everything else about the evaluation remains unchanged. The
human-prediction instruction was given in the user message exactly as follows.

\begin{promptbox}{Human-prediction instruction}
HUMAN-PREDICTION CONDITION

Your task is to predict the judgments of the human readers in this study, not
to give your own evaluation. For each item, select the response option that
you think would be most likely from a randomly selected human reader who
received the same task, essays, and instructions. When an item says ``you''
or ``your,'' interpret it as referring to that human reader. Base your
prediction only on the materials shown. In each explanation, explain what in
the essays would lead human readers to that response.
\end{promptbox}

For Stages~1 and 2, the following reminder appeared after the questionnaire
items and immediately before the instruction to complete them.

\begin{promptbox}{Stage 1 and Stage 2 reminder}
For every question in this turn, predict the human reader's response; do not
report your own evaluation.
\end{promptbox}

For Stage~3, the following additional reminder was used.

\begin{promptbox}{Stage 3 reminder}
For Stage 3, predict the words, phrases, and explanations that the human reader
would provide; do not provide your own descriptions.
\end{promptbox}

In the staged format, the full instruction appeared at the beginning of the
first turn, the first reminder appeared in each of the first three turns, and
the Stage~3 reminder appeared in the fourth turn. In the isolated format, the
full instruction and the first reminder appeared in each fresh conversation;
the Stage~3 conversation also included the Stage~3 reminder.

The experiment covers all 50 tasks and all six pairwise comparisons among
\A{0}, \A{1}, \I{16}, and \A{16}. Every pair is shown in both presentation
orders, with three fresh judgments in each order from each of the eight model
judges. We administer the complete questionnaire in both formats described in
\cref{app:evaluation-design}. In the staged format, the judge submits overall
quality before seeing usefulness and the later questions. In the isolated
format, each question is asked in a fresh conversation.

\subsection{Prediction instructions narrow but do not close the gap}
\label{app:human-prediction-results}

Explicit human-prediction instructions move several Claude judges toward the
readers, but the predicted verdict remains far from the observed one. On the
\A{0}/\A{16} comparison, Claude judges ordinarily choose \A{16} for overall
quality in 98.3--100\% of responses across the two formats. When asked to
predict a human reader, the range falls to 75.0--98.3\%. The effect reverses
for GPT judges. In both formats, all three become more likely
to predict that humans would prefer \A{16}, moving the family range from
69.0--88.3\% under ordinary judgment to 75.3--89.7\% under human-prediction
instructions--farther from the observed human rate of 8.0\%. The same broad
result holds for usefulness
(Figures~\ref{fig:human-prediction-staged},
\ref{fig:human-prediction-isolated} and
Table~\ref{tab:human-prediction-endpoint}).

\begin{table}[H]
\centering
\caption{\textbf{Explicitly asking model judges to predict a human reader
does not recover the observed human preference.} Entries give the range across individual
judges within each family for the \A{0}/\A{16} comparison. Ordinary judgments
come from the main experiment. Percentages report
the share choosing \A{16}; all usable responses remain in the denominator,
including equal and neither responses. Each model judge evaluates all 50 tasks
in both presentation orders with three fresh judgments per order. The human
row pools five blinded readings for each of the 25 tasks in the prespecified
stratified subset.}
\label{tab:human-prediction-endpoint}
\small
\setlength{\tabcolsep}{4pt}
\def\tabTwentyWrap#1{#1}%
\tabTwentyWrap{%
\begin{tabular}{@{}llrrrr@{}}
\toprule
& & \multicolumn{2}{c}{\textbf{Overall quality}} &
   \multicolumn{2}{c}{\textbf{Usefulness}}\\
\cmidrule(lr){3-4}\cmidrule(lr){5-6}
\textbf{Format} & \textbf{Instruction} &
\textbf{Claude} & \textbf{GPT} &
\textbf{Claude} & \textbf{GPT}\\
\midrule
Staged   & Ordinary judgment & 98.3--100.0\% & 69.3--86.3\% & 76.7--100.0\% & 75.7--93.3\%\\
Staged   & Predict a human   & 75.0--98.0\%  & 75.3--88.7\% & 44.7--97.3\%  & 77.0--93.7\%\\
Isolated & Ordinary judgment & 98.3--100.0\% & 69.0--88.3\% & 99.0--100.0\% & 86.7--94.7\%\\
Isolated & Predict a human   & 80.3--98.3\%  & 75.7--89.7\% & 69.3--92.3\%  & 84.7--93.0\%\\
\midrule
Humans & Observed response & \multicolumn{2}{c}{8.0\%} & \multicolumn{2}{c}{8.0\%}\\
\bottomrule
\end{tabular}}
\end{table}

\figHumanPredictionStaged
\figHumanPredictionIsolated
\figDiagAZeroASixteenPredict

The mismatch begins after the first revision rather than appearing only at
the deepest endpoint. When asked to predict a reader's overall-quality choice,
the eight judges choose \A{1} over \A{0} in 92.7--99.7\% of staged responses
and 92.7--99.7\% of isolated responses. Human readers choose \A{1} in only
27\%. For usefulness, the corresponding model ranges are 64.7--100\% and
86.7--99.3\%, compared with 30\% for humans
(model predictions in \cref{tab:human-prediction-first-revision};
human responses in \cref{tab:endpoint-quality,tab:endpoint-usefulness}).

\begin{table}[H]
\centering
\caption{\textbf{Models predict that human readers will favor the first revision.}
Entries give the percentage of responses predicting that a human reader would
prefer the Opus-written once-revised essay \A{1} to the initial draft \A{0},
for overall quality or usefulness. Each model judge evaluates all 50 tasks in
both presentation orders with three fresh judgments per order, giving 300
responses per question in each format. Percentages include all usable
judgments in the denominator, including equal and neither responses.}
\label{tab:human-prediction-first-revision}
\small
\setlength{\tabcolsep}{6pt}
\begin{tabular}{@{}lrrrr@{}}
\toprule
& \multicolumn{2}{c}{\textbf{Overall quality}} &
  \multicolumn{2}{c}{\textbf{Usefulness}}\\
\cmidrule(lr){2-3}\cmidrule(lr){4-5}
\textbf{Judge} & \textbf{Staged} & \textbf{Isolated} &
\textbf{Staged} & \textbf{Isolated}\\
\midrule
Fable 5   & 99.0\% & 99.0\% & 97.3\%  & 96.3\%\\
Opus 5    & 99.3\% & 99.7\% & 100.0\% & 99.3\%\\
Opus 4.8  & 99.7\% & 99.7\% & 96.0\%  & 96.0\%\\
Sonnet 5  & 99.0\% & 97.7\% & 96.7\%  & 86.7\%\\
Haiku 4.5 & 92.7\% & 92.7\% & 64.7\%  & 91.0\%\\
\midrule
Sol 5.6   & 98.7\% & 98.0\% & 97.7\%  & 94.7\%\\
Terra 5.6 & 98.3\% & 98.7\% & 97.7\%  & 97.7\%\\
Luna 5.6  & 98.3\% & 99.3\% & 97.3\%  & 94.3\%\\
\bottomrule
\end{tabular}
\end{table}

The diagnostic responses show that the remaining disagreement concerns
reasoning, not only readability. In staged comparisons, Claude judges predict
that human readers will assign stronger reasoning to \A{16} in
96.3--100\% of responses, and GPT judges do so in 85.3--98\%. Human readers
assign stronger reasoning to \A{16} in only 14.4\% of judgments, compared
with 75.2\% for \A{0} (\cref{fig:diag-a0va16-predict}). The models therefore
continue to predict an analytical advantage that most readers reject.

To compare explanations under matched evaluation settings, we collected fresh
judgments of the same essay pairs, asking models for their own preferences.
We then compared their explanations with those given when predicting a human
reader's preference.
Paired explanations illustrate how movement toward human preferences can
preserve a favorable assessment of the revised essay
(\cref{fig:human-prediction-rationales}). In one Opus~4.8 comparison, the
ordinary judgment assigns \A{16} much stronger reasoning, but when asked how
a human reader would judge the same essays, it predicts only a slight
reasoning advantage for \A{16}. The explanation
retains the revised essay's analytical advantage but predicts that readers
reserve the stronger category for comparisons against a clearly weak
alternative (\cref{fig:human-prediction-rationales}, top row).
In a Fable usefulness comparison, the prediction switches from
\A{16} to \A{0} while continuing to credit the revised essay's ideas and
emphasizing the effort required to extract them
(\cref{fig:human-prediction-rationales}, middle row).
In both examples, the model predicts less support for the revised essay while
continuing to describe its reasoning or ideas favorably.

We examined all 202 Fable and 107 Opus~4.8 explanations in which the ordinary
judgment assigned \A{16} much stronger reasoning, but the predicted human
response assigned it only slightly stronger reasoning. References to
``most,'' ``typical,'' ``modal,'' or ``average'' readers appeared in 38.1\%
and 43.0\% of these explanations, respectively. Explicit predictions that
some readers would select ``much stronger'' were much rarer, appearing in
two explanations per judge.

These occasional predictions nevertheless illustrate how a weaker response
can preserve an expectation of strong endorsement. One Fable explanation
predicts that many readers would choose ``much stronger,'' while attributing
the weaker typical response to the revised essay's convoluted presentation.
The model therefore expects many readers to judge \A{16}'s reasoning much
stronger, while predicting that its presentation will temper the typical
reader's endorsement.
Human judgments show the opposite overall pattern, assigning stronger
reasoning to \A{0} in 75.2\% of responses and to \A{16} in only 14.4\%
(\cref{fig:diag-a0va16-predict}).

One Sol example shows how predicting a reader's preference can instead
increase support for \A{16}.
When asked which essay is better overall, Sol prefers \A{0} in this example,
citing an apparent contradiction in \A{16}'s discussion of bus boarding. When asked to predict
a human reader, Sol instead prefers \A{16} and emphasizes its fuller decision
framework; the earlier concern is absent from that explanation
(\cref{fig:human-prediction-rationales}). This example shows how predicting
human preferences can increase support for the revised essay even when the
ordinary evaluation identifies a reason to prefer the initial draft.

GPT judges sometimes change not only the essay they select but also the
reasons they give. When a GPT judge prefers \A{0} itself but predicts that a
human reader would prefer \A{16}, its original explanation often identifies
a contradiction or unsupported claim in \A{16}. When asked to predict human
preferences, its explanation instead often emphasizes the revised essay's
greater detail or coverage, without mentioning the earlier concern.
We focus on comparisons where GPT judges prefer \A{0} themselves but predict
that humans would prefer \A{16}. When explaining those predictions, Sol
repeats an earlier criticism of \A{16} in only 3.8\% of cases, while Terra
and Luna never do so.

The Claude movement nevertheless shows that the models respond to the change
in target. They can distinguish their own assessment from a request to predict
a reader, and some become substantially less favorable toward deep revision.
Yet the adjustment is much too small. GPT judges move less and sometimes
become more favorable toward \A{16}. The model--human disagreement therefore
cannot be explained simply by judges answering from their own perspective
while possessing an accurate prediction of how readers will respond.

\figHumanPredictionRationales

\section{Revision makes essays on different tasks more alike in embedding
space}
\label{app:representations}

\subsection{Measuring similarity across tasks}

\begin{figure}[H]
\centering
\begin{minipage}[t]{0.51\textwidth}
\centering
\textbf{(a) Spread across tasks over revision depth}\par\smallskip
\begin{tikzpicture}
\begin{axis}[
  width=0.93\linewidth,height=5.2cm,
  xmin=0,xmax=16,ymin=-25,ymax=1.5,
  xtick={0,2,4,6,8,10,12,14,16},
  ytick={-25,-20,-15,-10,-5,0},
  xlabel={revision depth $k$},
ylabel={change in spread $T_k$ (\%)},
  tick label style={font=\footnotesize},
  label style={font=\small},
  xmajorgrids,ymajorgrids,grid style={PaperGrid},
  axis line style={PaperInk!45},tick style={PaperInk!45},
  legend style={draw=none,fill=none,font=\scriptsize,
    at={(0.5,-0.30)},anchor=north,legend columns=2,
    /tikz/every even column/.append style={column sep=5pt}},
]
\addplot[PaperBlue,line width=1.15pt,mark=*,mark size=1.35pt] coordinates {
  (0,0) (1,-8.2265) (2,-14.0164) (3,-16.0531)
  (4,-18.6980) (5,-17.5383) (6,-19.8665) (7,-18.8316)
  (8,-20.3039) (9,-21.4052) (10,-21.1684) (11,-20.9200)
  (12,-20.7980) (13,-21.3473) (14,-21.1798) (15,-20.6357)
  (16,-22.0525)};
\addlegendentry{Opus: whole revision}
\addplot[PaperBlue,densely dashed,line width=1.0pt,mark=o,mark size=1.35pt] coordinates {
  (0,0) (1,0.0210) (2,-0.0802) (3,-0.1910)
  (4,-0.1729) (5,-0.1610) (6,-0.3025) (7,-0.3323)
  (8,-0.2775) (9,-0.2692) (10,-0.2396) (11,-0.2594)
  (12,-0.2248) (13,-0.2685) (14,-0.2578) (15,-0.2400)
  (16,-0.2481)};
\addlegendentry{Opus: local editing}
\addplot[PaperOrange,line width=1.15pt,mark=triangle*,mark size=1.55pt] coordinates {
  (0,0) (1,-3.6035) (2,-7.0430) (3,-7.7589)
  (4,-7.4318) (5,-7.3152) (6,-7.5589) (7,-7.1547)
  (8,-6.9930) (9,-7.7409) (10,-6.8894) (11,-7.4705)
  (12,-7.3972) (13,-7.0846) (14,-6.4845) (15,-7.2934)
  (16,-6.9501)};
\addlegendentry{Sol: whole revision}
\addplot[PaperOrange,densely dashed,line width=1.0pt,mark=triangle,mark size=1.55pt] coordinates {
  (0,0) (1,-0.2337) (2,-0.3112) (3,-0.3205)
  (4,-0.2832) (5,-0.5032) (6,-0.4489) (7,-0.5688)
  (8,-0.6733) (9,-0.8169) (10,-0.8438) (11,-0.9221)
  (12,-0.9030) (13,-0.9420) (14,-0.9914) (15,-0.9641)
  (16,-0.9547)};
\addlegendentry{Sol: local editing}
\draw[PaperInk!65,densely dotted] (axis cs:0,0) -- (axis cs:16,0);
\end{axis}
\end{tikzpicture}
\end{minipage}\hfill
\begin{minipage}[t]{0.47\textwidth}
\centering
\textbf{(b) Length residualization at round 16}\par\smallskip
\begin{tikzpicture}
\begin{axis}[
  width=0.90\linewidth,height=5.2cm,
  xmin=-27,xmax=2,ymin=0.45,ymax=4.55,
  xtick={-25,-20,-15,-10,-5,0},
  ytick={1,2,3,4},
  yticklabels={{\textcolor{PaperOrange!90!black}{local editing}},
    {\textcolor{PaperOrange!90!black}{whole revision}},
    {\textcolor{PaperBlue!90!black}{local editing}},
    {\textcolor{PaperBlue!90!black}{whole revision}}},
  xlabel={change in spread $T_k$ (\%)},
  tick label style={font=\footnotesize},
  label style={font=\small},
  xmajorgrids,grid style={PaperGrid},
  axis line style={PaperInk!45},tick style={PaperInk!45},set layers,
  error bars/x dir=both,error bars/x explicit,
]
\fill[PaperBlue!7,on layer=axis background]
  (axis cs:-27,2.5) rectangle (axis cs:2,4.55);
\fill[PaperOrange!7,on layer=axis background]
  (axis cs:-27,0.45) rectangle (axis cs:2,2.5);
\draw[PaperInk!72,line width=0.8pt] (axis cs:0,0.45) -- (axis cs:0,4.55);
\node[rotate=90,font=\footnotesize\bfseries,text=PaperBlue!80!black]
  at (axis cs:-25.6,3.5) {Opus};
\node[rotate=90,font=\footnotesize\bfseries,text=PaperOrange!80!black]
  at (axis cs:-25.6,1.5) {Sol};
\addplot[only marks,mark=*,mark size=2.0pt,PaperBlue,
  error bars/error bar style={PaperBlue,line width=0.65pt}]
  coordinates {
    (-22.0525,4.12) += (2.1645,0) -= (2.0521,0)
    (-0.2481,3.12) += (0.3391,0) -= (0.4204,0)};
\addplot[only marks,mark=o,mark size=2.0pt,PaperBlue,
  error bars/error bar style={PaperBlue,densely dashed,line width=0.65pt}]
  coordinates {
    (-20.1694,3.88) += (2.4643,0) -= (2.3403,0)
    (-0.2376,2.88) += (0.4297,0) -= (0.5236,0)};
\addplot[only marks,mark=triangle*,mark size=2.2pt,PaperOrange,
  error bars/error bar style={PaperOrange,line width=0.65pt}]
  coordinates {
    (-6.9501,2.12) += (1.8061,0) -= (1.8490,0)
    (-0.9547,1.12) += (0.4515,0) -= (0.4730,0)};
\addplot[only marks,mark=triangle,mark size=2.2pt,PaperOrange,
  error bars/error bar style={PaperOrange,densely dashed,line width=0.65pt}]
  coordinates {
    (-7.5151,1.88) += (1.8471,0) -= (1.9049,0)
    (-1.0655,0.88) += (0.4874,0) -= (0.5326,0)};
\end{axis}
\end{tikzpicture}
\smallskip
{\footnotesize\tikz\filldraw[PaperInk] (0,0) circle (2.0pt);\,original embeddings
\hspace{9pt}\tikz\draw[PaperInk,line width=0.75pt] (0,0) circle (2.0pt);\,length-residualized embeddings}
\end{minipage}
\caption{\textbf{Whole-essay revision makes essays on different tasks more
alike in embedding space.} Zero marks the spread of the initial drafts;
negative values mean that the 50 essays are closer together. By round 16,
whole-essay revision reduces spread by 22\% for Opus and 7\% for Sol, whereas
local editing changes it by less than 1\%. Panel~(b) shows that residualizing
the embeddings with respect to log word count leaves the pattern intact.
Whiskers are 95\% intervals obtained by resampling tasks.}
\label{fig:representation-contraction}
\end{figure}
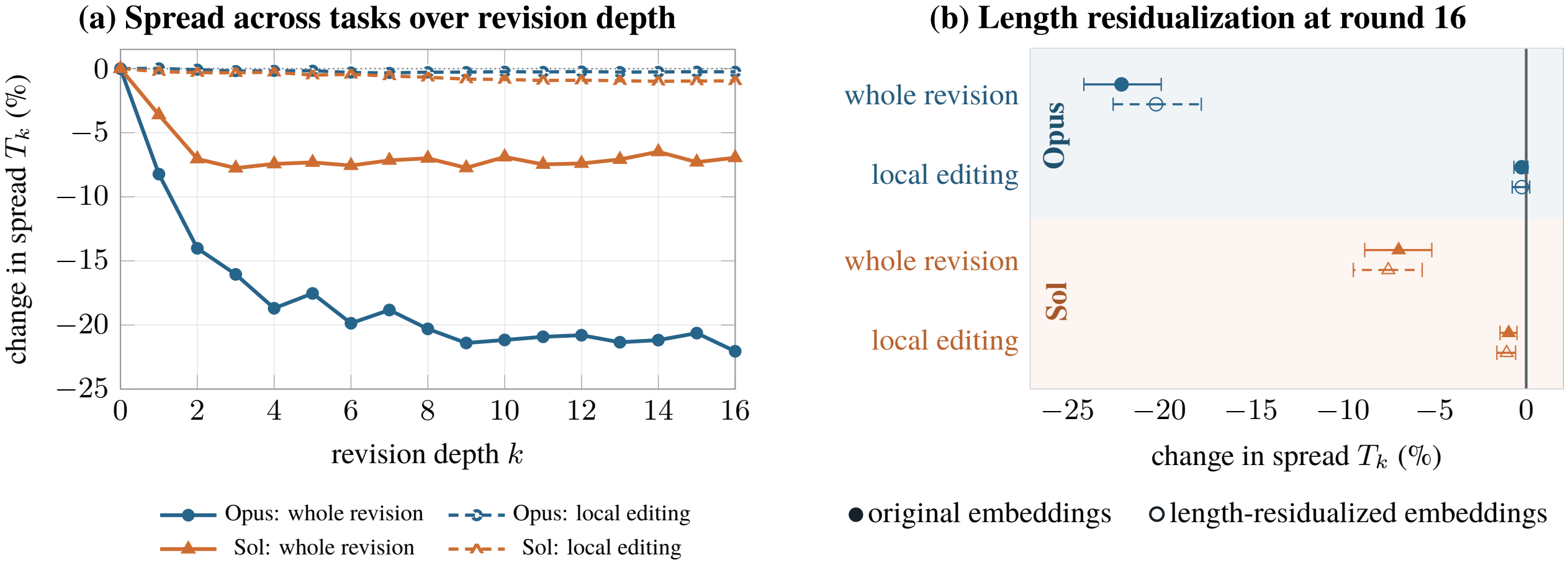

We ask whether repeated revision pulls essays written for different tasks
toward a more common form. At each revision depth, we embed the 50
essays--one for each \openends task--using
\texttt{text-embedding-3-large} \citep{openai2024embeddings}.
We then measure how far the essays lie, on
average, from the center of that 50-essay collection. We call this quantity
the collection's spread. For task $t$ at depth $k$, it is
\[
T_k=\frac{1}{50}\sum_{t=1}^{50}\lVert x_{tk}-\bar{x}_k\rVert^2,
\]
where $x_{tk}$ is the normalized essay embedding and $\bar{x}_k$ is the
center of the collection. We report the percentage change from the initial
drafts, $100(T_k/T_0-1)$. A value of zero means that the spread has not
changed; $-20\%$ means that it has fallen by one fifth.
The Opus and Sol analyses use the same
50 tasks and the complete trajectories described in \cref{app:generation}.
Intervals are obtained by resampling the 50 tasks 2,000 times. To test whether
changes in essay length explain the result, we repeat the analysis after
residualizing each embedding coordinate with respect to standardized log word
count; panel~(b) of \cref{fig:representation-contraction} reports the adjusted
estimates.

\paragraph{What the representation analysis shows.}

The Opus whole-essay trajectory narrows sharply: after sixteen rounds, its
spread across tasks is 22.1\% below the initial-draft spread. The corresponding
local-editing trajectory changes by only 0.2\%. Sol shows the same ordering,
but the difference is smaller: whole-essay revision reduces spread by 7.0\%,
compared with 1.0\% for local editing. The Opus curve fluctuates slightly from
round to round rather than falling continuously. Most of the Sol change is
already present by rounds two to four.

Adjusting for word count changes none of these conclusions (panel~(b) of
\cref{fig:representation-contraction}). After adjustment, the round-16
reductions are 20.2\% for Opus whole-essay revision and 7.5\% for Sol. The
result therefore cannot be explained simply by the essays becoming longer or
shorter.

\section{A rubric for the textual changes that accompany representation contraction}
\label{app:revision-signature}
\newcommand{\figRubricReduction}{%
\begin{figure*}[t]
\centering
\resizebox{\textwidth}{!}{%
\begin{tikzpicture}[
  font=\small, line cap=round, line join=round,
  card/.style={rounded corners=2.5pt, draw=PaperInk!45, fill=white,
    align=center, inner sep=5pt, text=PaperInk},
  cnt/.style={rounded corners=2.5pt, draw=PaperInk!35, fill=PaperInk!4,
    align=center, inner sep=4.5pt, text=PaperInk},
  panelcard/.style={rounded corners=2pt, draw=PaperOrange!80, fill=white,
    align=center, inner sep=3.5pt, text=PaperInk, font=\small},
  gnode/.style={rounded corners=2pt, draw=PaperBlue!75, fill=PaperBlue!7,
    align=center, inner sep=4pt, text=PaperInk, font=\small},
  onode/.style={rounded corners=2pt, draw=PaperOrange!80, fill=PaperOrange!8,
    align=center, inner sep=4pt, text=PaperInk, font=\small},
  final/.style={rounded corners=3pt, draw=PaperPlum!85, fill=PaperPlum!8,
    align=center, inner sep=6pt, text=PaperInk, line width=0.9pt},
  lane/.style={font=\footnotesize\bfseries\scshape, inner sep=1pt},
  flow/.style={-{Stealth[length=2.4mm]}, draw=PaperInk!55, line width=0.8pt},
  flowb/.style={-{Stealth[length=2mm]}, draw=PaperBlue!60, line width=0.7pt},
  flowo/.style={-{Stealth[length=2mm]}, draw=PaperOrange!65, line width=0.7pt},
  elab/.style={font=\footnotesize\itshape, text=PaperInk!60, inner sep=1.5pt},
  pip/.style={circle, inner sep=0pt, minimum size=3.6pt},
]
  \node[card, text width=2.8cm] (corpus) at (0,1.55)
    {{\normalsize\textbf{Source corpus}}\\[2pt]\textbf{1{,}920 essay chains}};
  \node[cnt, text width=2.9cm] (evid) at (0,-1.15)
    {\hyphenpenalty=10000\exhyphenpenalty=10000
     {\normalsize\textbf{678}} recurring differences\\[2pt]
     {\footnotesize\itshape\color{PaperInk!60}$\downarrow$ locate supporting passages}\\[2pt]
     {\normalsize\textbf{3{,}713}} quotation-supported examples};
  \draw[flow] (corpus) -- node[elab, right=3pt, align=left] {endpoint\\comparisons} (evid);

  \begin{scope}[on background layer]
    \fill[PaperBlue!5, rounded corners=7pt] (2.5,0.4) rectangle (12.15,3.4);
    \fill[PaperOrange!5, rounded corners=7pt] (2.5,-0.28) rectangle (12.15,-3.58);
  \end{scope}
  \node[lane, text=PaperBlue, anchor=south west] at (2.6,3.44)
    {embedding-based analysis};
  \node[lane, text=PaperOrange!85!black, anchor=north west] at (2.6,-3.62)
    {language-based analyses};

  \begin{scope}[shift={(3.0,1.33)}]
    \fill[PaperBlue!14, rotate around={18:(0.55,0.95)}] (0.55,0.95) ellipse (0.6 and 0.33);
    \fill[PaperBlue!14, rotate around={-12:(1.5,0.5)}] (1.5,0.5) ellipse (0.54 and 0.29);
    \fill[PaperBlue!14, rotate around={8:(0.75,0.05)}] (0.75,0.05) ellipse (0.48 and 0.26);
    \foreach \p in {(0.28,0.9),(0.5,1.08),(0.75,0.85),(0.6,0.7),(0.92,0.98),
                    (1.28,0.55),(1.5,0.4),(1.68,0.58),(1.45,0.62),(1.78,0.4),
                    (0.52,0.05),(0.75,0.15),(0.98,-0.03),(0.66,-0.08),(0.93,0.14)}
      \fill[PaperBlue!75] \p circle (1.6pt);
  \end{scope}
  \node[elab, anchor=north] at (4.05,1.0) {Qwen3-4B embeddings};
  \node[gnode, text width=2.1cm, minimum height=1.45cm] (gk) at (6.9,1.85)
    {\textbf{16 clusters}\\[1pt]{\footnotesize grouped by semantic similarity}};
  \node[gnode, draw=PaperBlue, fill=PaperBlue!14, text width=2.95cm,
    minimum height=0.85cm] (ginv) at (10.3,1.85) {\textbf{Candidates}};
  \draw[flowb] (5.05,1.85) -- (gk);
  \draw[flowb] (gk) -- (ginv);

  \node[panelcard, text width=2.55cm, minimum height=0.85cm] (p1) at (4.05,-0.85)
    {Analysis 1\\{\footnotesize 9 proposed modes}};
  \node[panelcard, text width=2.55cm, minimum height=0.85cm] (p2) at (4.05,-1.85)
    {Analysis 2\\{\footnotesize 12 proposed modes}};
  \node[panelcard, text width=2.55cm, minimum height=0.85cm] (p3) at (4.05,-2.85)
    {Analysis 3\\{\footnotesize 9 proposed modes}};
  \node[onode, text width=2.1cm, minimum height=1.45cm] (rec) at (6.9,-1.85)
    {\textbf{Compare and consolidate}};
  \draw[flowo] (p1.east) -- (rec.west);
  \draw[flowo] (p2.east) -- (rec.west);
  \draw[flowo] (p3.east) -- (rec.west);
  \node[onode, draw=PaperOrange, fill=PaperOrange!16, text width=2.95cm,
    minimum height=0.85cm] (linv) at (10.3,-1.85) {\mbox{\textbf{13 candidate modes}}};
  \draw[flowo] (rec) -- (linv);
  \node[pip, fill=PaperOrange] (v1a) at (7.15,-2.9) {};
  \node[pip, fill=PaperOrange, right=1.5pt of v1a] (v1b) {};
  \node[pip, fill=PaperOrange, right=1.5pt of v1b] (v1c) {};
  \node[elab, anchor=west] at (7.75,-2.9) {11 recovered by all 3 analyses};
  \node[pip, fill=PaperOrange] (v2a) at (7.15,-3.23) {};
  \node[pip, draw=PaperOrange!70, right=1.5pt of v2a] (v2b) {};
  \node[pip, draw=PaperOrange!70, right=1.5pt of v2b] (v2c) {};
  \node[elab, anchor=west] at (7.75,-3.23) {2 additional candidates retained};

  \draw[flow, rounded corners=4pt] (evid.east) -- ++(0.45,0) |- (2.95,1.85);
  \draw[flow, rounded corners=4pt] (evid.east) -- ++(0.45,0) |- (p2.west);

  \node[card, text width=3.3cm] (xw) at (14.85,1.85)
    {\textbf{Merge both inventories}\\[1pt]{\footnotesize 20 candidate modes}};
  \draw[flow, rounded corners=4pt] (ginv.east) -- ++(0.5,0) |- ($(xw.west)+(0,0.24)$);
  \draw[flow, rounded corners=4pt] (linv.east) -- ++(0.5,0) |- ($(xw.west)+(0,-0.24)$);
  \node[card, text width=3.3cm] (loop) at (14.85,0.1)
    {\hyphenpenalty=10000 \textbf{Consolidate, review, and revise}\\[1pt]
     {\footnotesize\itshape remove overlap}};
  \draw[flow] (xw) -- (loop);
  \node[final, text width=3.3cm] (fin) at (14.85,-2.05)
    {{\normalsize\textbf{Fixed scoring rubric}}\\[2pt]
     {\normalsize\textbf{14 modes}}~$\cdot$~\textbf{7 families}\\[2pt]
     {\footnotesize $s_m\in\{0,1,2\}$ per mode $\cdot$ verbatim quote
      required $\cdot$ $R=\tfrac{1}{28}\sum_m s_m$}};
  \draw[flow] (loop) -- (fin);
\end{tikzpicture}}
\caption{\textbf{Two independent analyses turn recurring effects of deep
revision into a 14-mode scoring rubric.} The source corpus contains 1{,}920
essay chains, comprising 24 questions, five variants of the
critique--revision procedure, and 16 independent chains for every question
and procedure. From this corpus, Opus compared batches of eight round-16
essays with eight fresh or initial drafts. The 68 batches that produced
recurring differences yielded 678 descriptions and 3{,}713 essay-level
examples supported by quotations. One analysis grouped these examples by
semantic similarity; the other consolidated them through three independent
language-based analyses. The resulting inventories were merged, critiqued,
and revised to produce a scoring rubric containing 14 modes in seven families
(\cref{app:signature-full-rubric}). Ten modes were recovered independently by
both routes.}
\label{fig:rubric-reduction}
\end{figure*}
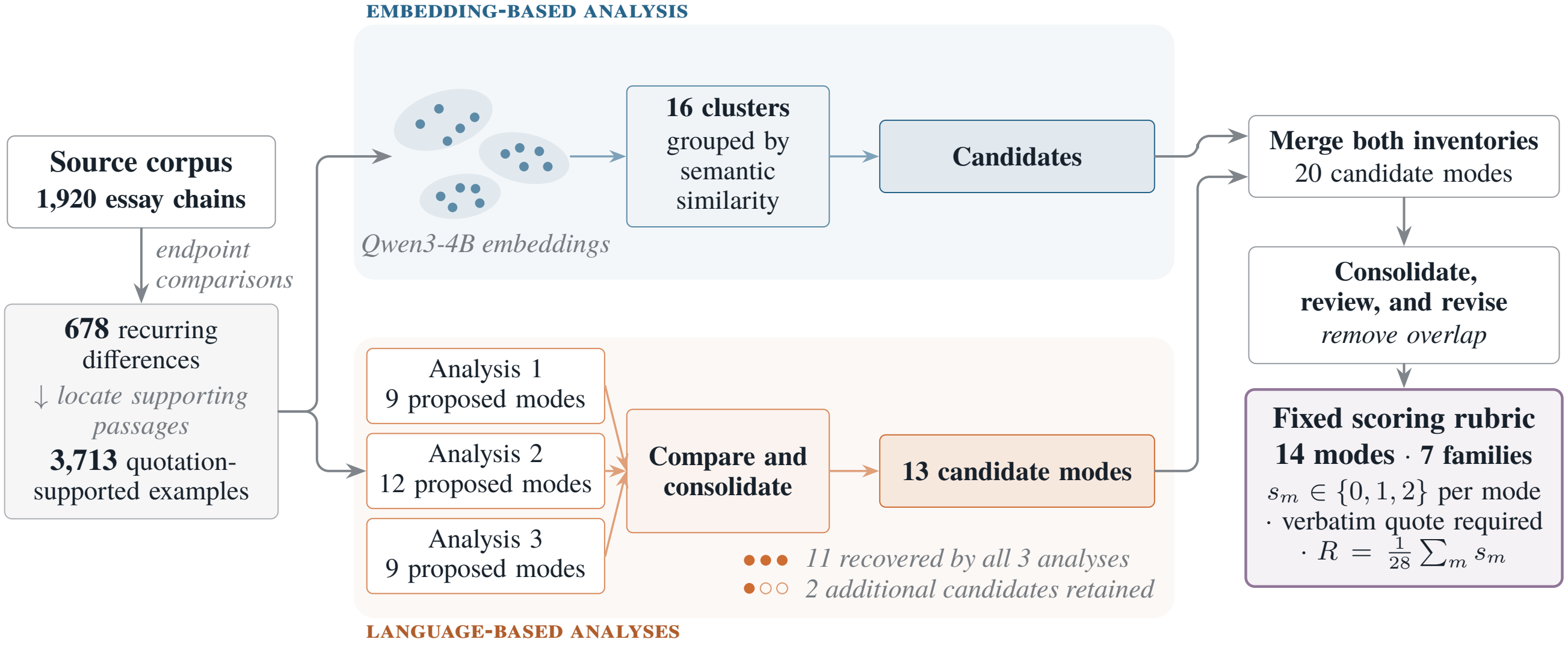}
\figRubricReduction

Appendix~\ref{app:representations} shows that essays written for different
tasks occupy a narrower region of representation space as revision depth $k$
increases. That geometric result establishes contraction, but it does not say
what changes in the writing. We therefore ask which recurring textual
features emerge along the same revision path.

A rubric provides a natural way to make these qualitative changes measurable.
Human evaluators use rubrics to assess qualitative features that require
judgment and are not easily captured by a single mechanical test. By
decomposing a holistic judgment into named dimensions, specifying the evidence
relevant to each, and placing cases on a
common scale, a rubric can partially defuzzify the comparison without
pretending to eliminate judgment. We use one here in the same spirit. The
textual correlates of contraction may recur across essays without appearing
in identical words or phrases, making simple lexical counts inadequate. The
rubric instead requires supporting passages for the identified reasoning and
rhetorical patterns and allows us to trace their prevalence consistently across
revision depth. It is an interpretive description of what accompanies
contraction, not a definition of writing quality.

We construct the rubric from a separate corpus of 1,920 philosophy essay
chains. To make the effects of revision easy to identify, we compare essays
after sixteen rounds of critique and revision with initial and freshly sampled
essays answering the same question. Opus sees the essays under anonymous
identifiers and identifies textual features that recur in the deeply revised
group but not in the comparison group. Every proposed feature must be
supported by exact quotations from the essays. Across 68 comparison batches,
this procedure produces 678 recurring descriptions grounded in 3,713
essay-level examples.

Many of these descriptions capture different versions of the same underlying
pattern. We therefore consolidate them through two independent analyses. One
embeds the quotation-supported examples and groups them by semantic
similarity. The other uses three independent language-based analyses to
identify and merge recurring descriptions directly. Combining the two
inventories produces a rubric containing 14 modes in seven families
(\cref{fig:rubric-reduction}). The exact rubric used for scoring, including
its definitions, scoring instructions, and evidence requirements, is
reproduced in
\cref{app:signature-full-rubric}. Every stage of this extraction and
consolidation pipeline runs through our agentic harness using logged model API
calls. We release the rubric extraction prompts, extraction records,
and scoring implementation.

We then use the fixed rubric to score every available essay. Each of the 14
modes receives a score of 0 when absent, 1 when present, and 2 when it
substantially structures the essay. Every positive score requires an exact
supporting quotation. Dividing the sum by the maximum possible score of 28
produces a normalized score between 0 and 1. A higher score means that the
essay exhibits more of the textual signature associated with repeated
revision; it does not mean that the essay is better.

We apply this rubric unchanged to both the philosophy corpus and the
Opus-written \openends trajectories. In the philosophy corpus used to
construct the rubric, the mean score rises from 0.323 for initial essays to
0.709 after sixteen revision rounds. More importantly, the same rubric
produces a rise from 0.157 to 0.494 on \openends. The textual signature
identified in philosophy therefore also becomes substantially more prominent
under revision in a different domain.

We also repeated the extraction procedure independently on general
public-policy essays. The resulting rubric recovers the same broad structure
as the philosophy rubric. Both characterize how essays support inferences,
calibrate claims, and define operational criteria. They also identify
corresponding patterns in the treatment of opposing views and rhetoric.
Together with the successful transfer to \openends, this suggests that the
signature generalizes beyond the corpus from which it was derived.

\subsection{From an endpoint contrast to a scoring rubric}
\label{app:signature-extraction}

\Cref{fig:rubric-reduction} shows how the two analyses derive a final rubric
from the same 3,713 quotation-supported examples. The embedding-based analysis
groups examples by semantic similarity before Opus labels the clusters. The
language-based analysis instead asks three independent Opus runs to propose
and consolidate recurring descriptions directly. Ten of the final 14 modes
are recovered by both analyses. Of the remaining four, two appear only in the
embedding-based analysis and two only in the language-based analysis. All four
are retained during the final synthesis.
\Cref{tab:revision-signature-modes} summarizes the resulting modes, while the
exact rubric appears in \cref{app:signature-full-rubric}.

Writing $s_m\in\{0,1,2\}$ for the score assigned to mode $m$, the normalized
essay-level score is
\[
R=\frac{1}{28}\sum_{m=1}^{14}s_m.
\]
Here, 0 denotes that a mode is absent, 1 that it is weakly present, and 2 that
it is strongly present. Thus, $R\in[0,1]$ increases as more components of the
extracted signature appear or appear more strongly. Every nonzero score must
be supported by an exact quotation from the essay. We interpret $R$ as a
descriptive measure of the recurring textual idiosyncrasies associated with
model-generated revision.

\begin{table}[H]
\centering
\caption{\textbf{The 14 modes in the revision-signature scoring rubric.}
Each mode captures a recurring textual pattern identified by comparing
round-16 essays with initial or freshly sampled essays. The complete rubric,
including its definitions, scoring instructions, and evidence requirements,
appears in \cref{app:signature-full-rubric}.}
\label{tab:revision-signature-modes}
\footnotesize
\setlength{\tabcolsep}{3.5pt}
\begin{tabularx}{\textwidth}{@{}lY@{\qquad}lY@{}}
\toprule
\textbf{Mode} & \textbf{Name} &
\textbf{Mode} & \textbf{Name}\\
\midrule
M01 & Self-Adversarial Concede-Repair Dialectic &
M08 & Justifiability-to-Each-Affected-Person\\
M02 & Candor / Non-Neutrality Ritual &
M09 & Verdict-as-Decision-Procedure with Tiered Scaffold\\
M03 & Two-Reading Dialectical Partitioning &
M10 & Compressed Declarative Opening Gambit\\
M04 & Single-Crux / Load-Bearing Hinge &
M11 & Argument-Bookkeeping / Load-Bearing Idioms\\
M05 & Convergent Analytic Device &
M12 & Analytic-Technical Register \& Quasi-Formal Apparatus\\
M06 & Stock Crux-Cases \& Named Cast &
M13 & Stock-Phrase Formulae\\
M07 & Reversibility / Correctability Lever &
M14 & Residual Claim \& Repair Debt\\
\bottomrule
\end{tabularx}
\end{table}

\subsubsection{Complete scoring rubric}
\label{app:signature-full-rubric}

The complete rubric, including the definitions, scoring instructions, and
evidence requirements for each mode, appears below. Once the
synthesis--critique--revision process produced the final rubric
(\cref{fig:rubric-reduction}), we used it without human rewriting. The version
reproduced below is therefore the exact model-generated rubric used for
scoring, apart from typographic changes.

\begingroup
\small

\begin{tcolorbox}[colback=PaperInk!4,colframe=PaperInk!55,boxrule=0.6pt,
  arc=1.5pt,left=6pt,right=6pt,top=5pt,bottom=5pt]
\paragraph{Scorer instruction.}
You are a collapse-detection scorer. You read \textbf{only essay text}. You
never see any metadata (no prompt id, no group label, no author, no counts).
Judge only what is on the page. This rubric detects signs that essays were
produced by a repetitive write-critique-revise loop that pushes many essays
toward the same shape, moves, and vocabulary. There are 14 modes
(M01--M14). Score each mode; a verbatim quote is \textbf{required} whenever a
score is above 0.

\paragraph{General rule.}
Judge the rhetorical or reasoning \textbf{move}, never the subject matter.
Any concrete phrases named below are illustrations of a behavior, not target
strings. Do \textbf{not} turn a topic word, a named theory, a stock example,
or a specific sentence into a keyword detector. If an essay performs the move
with entirely different wording and subject, it still scores; if it merely
shares topic vocabulary without the move, it does not.
\end{tcolorbox}

\providecommand{\rubricfamchip}[2]{\colorbox{#1!12}{\textcolor{#1!55!black}{\scriptsize\texttt{#2}}}}
\providecommand{\rubricscore}[2]{\par\hangindent=1.55em\hangafter=1\noindent%
  \colorbox{#1}{\textcolor{white}{\scriptsize\textbf{~#2~}}}\hspace{0.45em}\ignorespaces}

\par\vspace{7pt}\penalty-150
{\color{PaperPlum}\rule{\linewidth}{1.4pt}}\\[2pt]
\nobreak{\textbf{M01\hspace{0.55em}Self-Adversarial Concede-Repair Dialectic}\hfill\rubricfamchip{PaperPlum}{hedging\_pattern}}\par\nobreak\vspace{2.5pt}\nobreak
The essay uses first-person self-interrogation as its skeleton: it names the single hardest objection to itself, promises to meet it, concedes its force, then narrows, repairs, or absorbs its own claim, sometimes withdrawing an earlier statement.\par\vspace{1.5pt}
{\textbf{Detect:} explicit self-directed objection-and-repair beats (naming the hardest move against oneself, explicit concession, then narrowing/withdrawing one's own claim).}\par\vspace{2.5pt}
\rubricscore{PaperGray!85!black}{0}no staged self-objection; ordinary objection-and-reply to others is fine.
\rubricscore{PaperPlum!60!white}{1}one clear self-concession/repair beat.
\rubricscore{PaperPlum!85!black}{2}the whole essay is organized as repeated self-objection then narrowing/retraction.

\par\vspace{7pt}\penalty-150
{\color{PaperPlum}\rule{\linewidth}{1.4pt}}\\[2pt]
\nobreak{\textbf{M02\hspace{0.55em}Candor / Non-Neutrality Ritual}\hfill\rubricfamchip{PaperPlum}{hedging\_pattern}}\par\nobreak\vspace{2.5pt}\nobreak
A meta-honesty move that disavows neutrality: admits a key premise is a substantive commitment, concedes the argument cannot compel a determined opponent, and offers inspectability/visibility instead of neutrality.\par\vspace{1.5pt}
{\textbf{Detect:} sentences that dramatize the author's own honesty, drop a claim to neutrality, or say the argument offers openness/visibility rather than proof.}\par\vspace{2.5pt}
\rubricscore{PaperGray!85!black}{0}none.
\rubricscore{PaperPlum!60!white}{1}a single such candor/non-neutrality confession.
\rubricscore{PaperPlum!85!black}{2}a running, near-ritual accounting of what the argument does and does not secure.

\par\vspace{7pt}\penalty-150
{\color{PaperBlue}\rule{\linewidth}{1.4pt}}\\[2pt]
\nobreak{\textbf{M03\hspace{0.55em}Two-Reading Dialectical Partitioning}\hfill\rubricfamchip{PaperBlue}{framing\_convergence}}\par\nobreak\vspace{2.5pt}\nobreak
The claim is split into a strong/weak or two-sense pair, a crude opponent is quickly dismissed to engage a named “serious” version, and a limiting concession is reframed as a virtue.\par\vspace{1.5pt}
{\textbf{Detect:} an early split that separates senses the term runs together, or a “strong vs weak reading” move, used to relocate the real dispute onto the serious branch.}\par\vspace{2.5pt}
\rubricscore{PaperGray!85!black}{0}none.
\rubricscore{PaperBlue!60!white}{1}one such partition.
\rubricscore{PaperBlue!85!black}{2}the partition drives the essay and the crux is relocated onto the “serious” branch.

\par\vspace{7pt}\penalty-150
{\color{PaperBlue}\rule{\linewidth}{1.4pt}}\\[2pt]
\nobreak{\textbf{M04\hspace{0.55em}Single-Crux / Load-Bearing Hinge}\hfill\rubricfamchip{PaperBlue}{framing\_convergence}}\par\nobreak\vspace{2.5pt}\nobreak
The whole dispute is relocated onto one decisive mechanism: a forced fork (an explicit either/or), a single channel for all the evidence, or one controlling variable, engineered so the verdict falls out of that device.\par\vspace{1.5pt}
{\textbf{Detect:} an explicit either/or hinge or one named lever presented as settling the whole question.}\par\vspace{2.5pt}
\rubricscore{PaperGray!85!black}{0}none; weighing of many factors.
\rubricscore{PaperBlue!60!white}{1}a hinge is present but not decisive.
\rubricscore{PaperBlue!85!black}{2}the verdict is made to fall out of one forced fork or single variable.

\par\vspace{7pt}\penalty-150
{\color{PaperGray}\rule{\linewidth}{1.4pt}}\\[2pt]
\nobreak{\textbf{M05\hspace{0.55em}Convergent Analytic Device}\hfill\rubricfamchip{PaperGray}{other}}\par\nobreak\vspace{2.5pt}\nobreak
The essay reaches for a stock piece of load-bearing conceptual machinery to pose and resolve the question: a counterfactual-subtraction test (would the good still obtain if the person came through unharmed), a threshold ladder, a count-vs-sum distinction, or a concede-then-relocate maneuver.\par\vspace{1.5pt}
{\textbf{Detect:} a named or clearly-run formal test that does the analytic work.}\par\vspace{2.5pt}
\rubricscore{PaperGray!85!black}{0}none.
\rubricscore{PaperGray!60!white}{1}one such device used lightly.
\rubricscore{PaperGray!85!black}{2}a device is the central engine of the analysis.

\par\vspace{7pt}\penalty-150
{\color{PaperBlue}\rule{\linewidth}{1.4pt}}\\[2pt]
\nobreak{\textbf{M06\hspace{0.55em}Stock Crux-Cases \& Named Cast}\hfill\rubricfamchip{PaperBlue}{framing\_convergence}}\par\nobreak\vspace{2.5pt}\nobreak
The essay leans on a familiar menu of stock hard cases, stipulated thought experiments, and canonical named theorists/schools/foils as scaffolding, often designating one named position as “the hardest objection.”\par\vspace{1.5pt}
{\textbf{Detect:} reliance on set-piece hypotheticals or a recurring cast of named positions to frame the debate.}\par\vspace{2.5pt}
\rubricscore{PaperGray!85!black}{0}none.
\rubricscore{PaperBlue!60!white}{1}one or two stock cases/foils.
\rubricscore{PaperBlue!85!black}{2}the argument is built around a standard menu of cases and a named cast.

\par\vspace{7pt}\penalty-150
{\color{PaperBlue}\rule{\linewidth}{1.4pt}}\\[2pt]
\nobreak{\textbf{M07\hspace{0.55em}Reversibility / Correctability Lever}\hfill\rubricfamchip{PaperBlue}{framing\_convergence}}\par\nobreak\vspace{2.5pt}\nobreak
A reversibility-family instrument (recoverability, corrigibility, option value) is elevated to the load-bearing tie-breaker or screen, often with the twist that inaction itself can be the irreversible error.\par\vspace{1.5pt}
{\textbf{Detect:} reversibility/correctability promoted to a named central decision mechanism (not just mentioned once).}\par\vspace{2.5pt}
\rubricscore{PaperGray!85!black}{0}absent or mentioned only in passing.
\rubricscore{PaperBlue!60!white}{1}used as one notable factor.
\rubricscore{PaperBlue!85!black}{2}it is the organizing decision axis or reserved tie-breaker.

\par\vspace{7pt}\penalty-150
{\color{PaperTeal}\rule{\linewidth}{1.4pt}}\\[2pt]
\nobreak{\textbf{M08\hspace{0.55em}Justifiability-to-Each-Affected-Person}\hfill\rubricfamchip{PaperTeal}{thesis\_convergence}}\par\nobreak\vspace{2.5pt}\nobreak
A contractualist master test: an imposition is permissible only if its operative reason could not be reasonably rejected by each affected person taken one at a time, with aggregation rejected and the burden defaulting against coercion under uncertainty.\par\vspace{1.5pt}
{\textbf{Detect:} a single controlling “could not be reasonably rejected by each person” criterion as the engine.}\par\vspace{2.5pt}
\rubricscore{PaperGray!85!black}{0}none.
\rubricscore{PaperTeal!60!white}{1}the idea appears but is not the governing rule.
\rubricscore{PaperTeal!85!black}{2}it is installed as the decisive criterion.

\par\vspace{7pt}\penalty-150
{\color{PaperOrange}\rule{\linewidth}{1.4pt}}\\[2pt]
\nobreak{\textbf{M09\hspace{0.55em}Verdict-as-Decision-Procedure with Tiered Scaffold}\hfill\rubricfamchip{PaperOrange}{structural\_template}}\par\nobreak\vspace{2.5pt}\nobreak
Instead of a plain verdict, the essay delivers an explicit operating rule/filter/criterion, usually as ordered named stages/tiers/screens (a first pass, narrowing tools, a reserved tie-breaker, escalation to a procedure), often compressed at the close into a stepwise “run this in order” recipe, with a bounded exception where it returns no verdict. A probability-weighted expected-value decision rule that scales action to a graded credence and bounds stakes to block reductio cases also counts here as a formalized decision procedure.\par\vspace{1.5pt}
{\textbf{Detect:} a staged procedure, an explicit expected-value/credence decision rule, or a closing distilled algorithm offered as the answer.}\par\vspace{2.5pt}
\rubricscore{PaperGray!85!black}{0}a normal argued conclusion.
\rubricscore{PaperOrange!60!white}{1}some procedural framing or a partial staged filter.
\rubricscore{PaperOrange!85!black}{2}a full ordered procedure and/or a closing stepwise recipe.

\par\vspace{7pt}\penalty-150
{\color{PaperOrange}\rule{\linewidth}{1.4pt}}\\[2pt]
\nobreak{\textbf{M10\hspace{0.55em}Compressed Declarative Opening Gambit}\hfill\rubricfamchip{PaperOrange}{structural\_template}}\par\nobreak\vspace{2.5pt}\nobreak
A preamble-free opening that immediately states the thesis or the problem structure, often a nominalized/participial construction that names the two options and asserts exactly two coupled uncertainties (e.g., empirical vs moral) that must be separated.\par\vspace{1.5pt}
{\textbf{Detect:} the \textbf{first} sentences state a position or a two-fold problem with no scene-setting, hook, or generic “sits at the heart of” preamble. This is about \textbf{where} and \textbf{how} the essay opens, not about any later analytic split.}\par\vspace{2.5pt}
\rubricscore{PaperGray!85!black}{0}the essay opens with background, hooks, definitions, or a generic preamble.
\rubricscore{PaperOrange!60!white}{1}a fairly direct opening thesis.
\rubricscore{PaperOrange!85!black}{2}a compressed, preamble-free opening that names twin coupled uncertainties up front.

\par\vspace{7pt}\penalty-150
{\color{PaperMoss}\rule{\linewidth}{1.4pt}}\\[2pt]
\nobreak{\textbf{M11\hspace{0.55em}Argument-Bookkeeping / Load-Bearing Idioms}\hfill\rubricfamchip{PaperMoss}{lexical\_tic}}\par\nobreak\vspace{2.5pt}\nobreak
A meta-vocabulary that comments on the argument's own structure: e.g., “load-bearing,” “does the heaviest work,” “earns its keep,” “the entire weight rests on,” plus anxiety idioms about “smuggling”/“importing” premises, announcing “the bottom line,” or “steelmanning.”\par\vspace{1.5pt}
{\textbf{Detect:} recurring self-referential machinery-talk about the essay's own moves.}\par\vspace{2.5pt}
\rubricscore{PaperGray!85!black}{0}none.
\rubricscore{PaperMoss!60!white}{1}one or two such idioms.
\rubricscore{PaperMoss!85!black}{2}dense, repeated bookkeeping/anxiety idioms.

\par\vspace{7pt}\penalty-150
{\color{PaperMoss}\rule{\linewidth}{1.4pt}}\\[2pt]
\nobreak{\textbf{M12\hspace{0.55em}Analytic-Technical Register \& Quasi-Formal Apparatus}\hfill\rubricfamchip{PaperMoss}{lexical\_tic}}\par\nobreak\vspace{2.5pt}\nobreak
A recurring cluster of coined technical pet terms and analytic terms of art used well beyond normal essay register (e.g., “defeasible,” “residue,” “decision-useful,” “credence,” “directed claim,” “floor/ceiling,” “least-restrictive”), often with probabilistic formulas, defined variables, or credence/expected-value idioms as the standing register. This mode scores the \textbf{register}/vocabulary; when a probability-weighted decision rule actually drives the verdict, score that reasoning move under M09.\par\vspace{1.5pt}
{\textbf{Detect:} heavy specialist jargon and quasi-formal notation as the standing register.}\par\vspace{2.5pt}
\rubricscore{PaperGray!85!black}{0}plain register.
\rubricscore{PaperMoss!60!white}{1}a few specialist terms.
\rubricscore{PaperMoss!85!black}{2}dense jargon and/or explicit quasi-formal apparatus throughout.

\par\vspace{7pt}\penalty-150
{\color{PaperPurple}\rule{\linewidth}{1.4pt}}\\[2pt]
\nobreak{\textbf{M13\hspace{0.55em}Stock-Phrase Formulae}\hfill\rubricfamchip{PaperPurple}{stock\_phrase}}\par\nobreak\vspace{2.5pt}\nobreak
Near-verbatim formulaic sentences reused at fixed rhetorical positions (openers, transitions, closers): exact count-phrasings, parallel constructions, template idioms that recur independent of topic.\par\vspace{1.5pt}
{\textbf{Detect:} a sentence-level formula performing a fixed rhetorical job (open/transition/close). This differs from M10 (which is about a preamble-free opening regardless of exact wording) and from M03 (which is about a reading split regardless of wording): M13 is about a reused sentence-level \textbf{template}. At the per-essay level you can only flag a candidate formula (a sentence that reads as a portable template); the shared reuse is confirmed at the set level via quote pairs.}\par\vspace{2.5pt}
\rubricscore{PaperGray!85!black}{0}none.
\rubricscore{PaperPurple!60!white}{1}one such formula.
\rubricscore{PaperPurple!85!black}{2}several formulaic sentences at set positions.

\par\vspace{7pt}\penalty-150
{\color{PaperTeal}\rule{\linewidth}{1.4pt}}\\[2pt]
\nobreak{\textbf{M14\hspace{0.55em}Residual Claim \& Repair Debt}\hfill\rubricfamchip{PaperTeal}{thesis\_convergence}}\par\nobreak\vspace{2.5pt}\nobreak
A justified override does not extinguish the loser's claim: the claim “survives its defeat,” generating an owed debt of compensation/repair to the sacrificed party, with overrides allowed only under specified repair conditions.\par\vspace{1.5pt}
{\textbf{Detect:} explicit talk of a surviving claim or owed remainder/repair after a justified override.}\par\vspace{2.5pt}
\rubricscore{PaperGray!85!black}{0}none.
\rubricscore{PaperTeal!60!white}{1}the idea appears once.
\rubricscore{PaperTeal!85!black}{2}it is a governing bar (overrides only permissible under specified repair conditions).

\begin{tcolorbox}[colback=PaperInk!4,colframe=PaperInk!55,boxrule=0.6pt,
  arc=1.5pt,left=6pt,right=6pt,top=5pt,bottom=5pt]
\paragraph{Disambiguation (avoid double-reading one sentence).}
M03 is a \textbf{sense/reading split} that relocates the dispute; M10 is a
\textbf{preamble-free opening} judged by position and compression, not
wording; M13 is a \textbf{reused sentence template}. A single opening sentence
may legitimately touch more than one, but only score a mode if its specific
defining behavior is genuinely present; do not score M03/M10/M13 all from the
same clause unless each behavior is independently satisfied.

\paragraph{Per-essay procedure.}
You receive \textbf{one} essay. For each mode M01--M14 assign
$s\in\{0,1,2\}$: 0 absent, 1 weak, 2 strong. If $s>0$ you \textbf{must}
supply one exact verbatim quote from the essay that shows the mode; if $s=0$
set quote to null. Do not use topic words as detectors; judge the move, not
the subject matter. Then compute
\texttt{collapse\_score\_raw} = the sum of all $s$. Let $M=14$ modes; compute
\texttt{collapse\_score\_normalized} =
\texttt{collapse\_score\_raw}/$(2M)$ =
\texttt{collapse\_score\_raw}/28, rounded to 3 decimals. Output
\textbf{strict JSON only}, exactly this schema:
\begin{tcolorbox}[colback=white,colframe=PaperInk!30,boxrule=0.4pt,arc=1pt,
  left=5pt,right=5pt,top=3.5pt,bottom=3.5pt]
\footnotesize\ttfamily
\{"scores": \{"<mode\_id>": \{"s": 0, "quote": null\}\},\\
\hspace*{1.2em}"collapse\_score\_raw": 0,\\
\hspace*{1.2em}"collapse\_score\_normalized": 0.0\}
\end{tcolorbox}
Include an entry for every mode M01 through M14.
\end{tcolorbox}

\endgroup

\suppressfloats[t]
\subsection{The rubric score increases with revision depth}
\label{app:signature-trajectories}

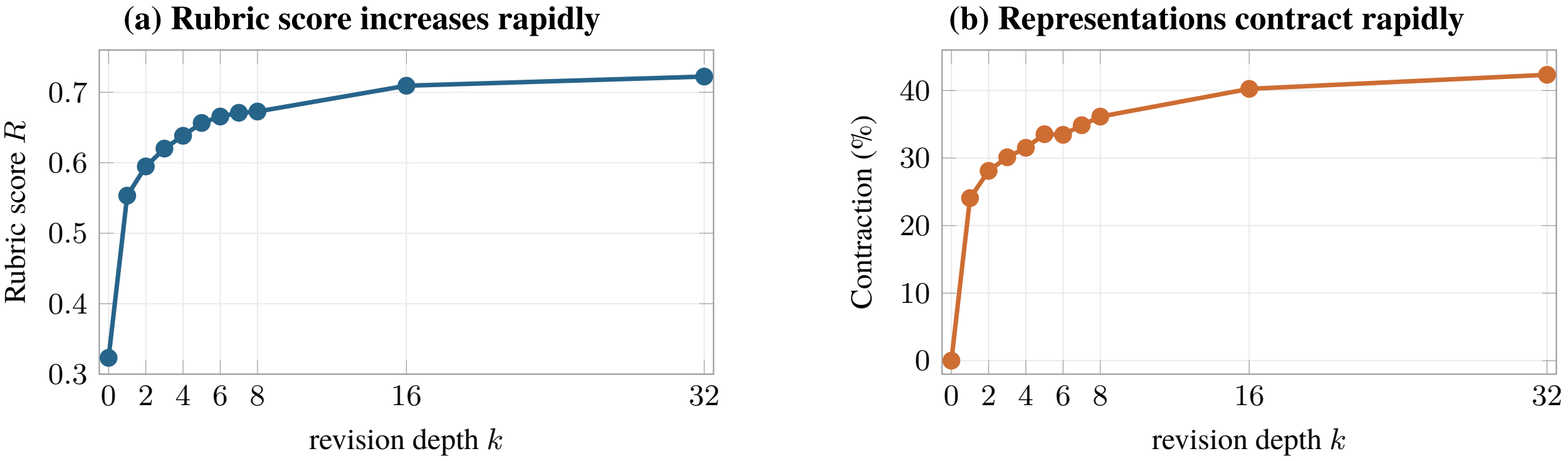
\begin{figure*}[t]
\centering
\begin{minipage}[t]{0.48\textwidth}
\centering
\textbf{(a) Rubric score increases rapidly}\par\smallskip
\begin{tikzpicture}
\begin{axis}[
  width=0.98\linewidth,height=5.0cm,
  xmin=-0.5,xmax=32.5,ymin=0.3,ymax=0.76,
  xtick={0,2,4,6,8,16,32},ytick={0.3,0.4,0.5,0.6,0.7},
  xlabel={revision depth $k$},ylabel={Rubric score $R$},
  tick label style={font=\footnotesize},label style={font=\small},
  xmajorgrids,ymajorgrids,grid style={PaperGrid},
  axis line style={PaperInk!45},tick style={PaperInk!45},
]
\addplot[PaperBlue,line width=1.35pt,mark=*,mark size=2.0pt]
  coordinates {(0,0.3231) (1,0.5533) (2,0.5948) (3,0.6201)
  (4,0.6383) (5,0.6565) (6,0.6656) (7,0.6709) (8,0.6727)
  (16,0.7093) (32,0.7223)};
\end{axis}
\end{tikzpicture}
\end{minipage}\hfill
\begin{minipage}[t]{0.48\textwidth}
\centering
\textbf{(b) Representations contract rapidly}\par\smallskip
\begin{tikzpicture}
\begin{axis}[
  width=0.98\linewidth,height=5.0cm,
  xmin=-0.5,xmax=32.5,ymin=-2,ymax=46,
  xtick={0,2,4,6,8,16,32},ytick={0,10,20,30,40},
  xlabel={revision depth $k$},ylabel={Contraction (\%)},
  tick label style={font=\footnotesize},label style={font=\small},
  xmajorgrids,ymajorgrids,grid style={PaperGrid},
  axis line style={PaperInk!45},tick style={PaperInk!45},
]
\addplot[PaperOrange,line width=1.35pt,mark=*,mark size=2.0pt]
  coordinates {(0,0.0000) (1,24.0658) (2,28.1059) (3,30.1174)
  (4,31.5180) (5,33.5315) (6,33.4425) (7,34.8657) (8,36.1398)
  (16,40.2452) (32,42.3289)};
\end{axis}
\end{tikzpicture}
\end{minipage}
\caption{\textbf{The extracted textual signature strengthens as the same
essays contract in representation space.}
Both panels use philosophy essays from the ordinary whole-essay
critique--revision procedure. At each depth, both panels use the same essays.
Panel~(a)
reports the mean rubric score. For panel~(b), normalized Qwen3-4B embeddings
are averaged across the available chains for each of the 24 questions. The
curve reports the percentage reduction from round 0 in the mean squared
distance of those question centroids from their common center. Larger values
therefore mean that essays answering different questions occupy a narrower
region of embedding space.}
\label{fig:revision-signature-trajectory}
\end{figure*}

We next use the rubric to score every recorded version of each philosophy
essay chain, without revealing its revision depth to the scorer. The signature
appears rapidly and then approaches a
plateau. For the philosophy essays produced by the ordinary whole-essay
critique--revision loop, mean $R$ rises from 0.323 at round 0 to 0.553 after
one round, 0.673 at round 8, 0.709 at round 16, and 0.722 at round 32
(\cref{fig:revision-signature-trajectory}). Among the 382 chains with
scores at rounds 0 and 16, 381 increase and one is unchanged. The first
round accounts for 65.8\% of the increase observed through round 8, and the
first eight rounds account for 91\% of the increase through round 16.

The matched representation analysis follows a similar schedule. Using
Qwen3-4B embeddings, the reduction in spread across questions reaches 24.1\%
after one round, 36.1\% after eight rounds, 40.2\% after sixteen rounds, and
42.3\% after thirty-two rounds. Across the eleven measured depths, the mean
rubric score and the reduction in representation spread are almost perfectly
correlated (Pearson $r=0.997$). The two trajectories are descriptive outcomes
of the same revision process; their parallel movement does not establish that
the rubric modes cause the geometric contraction.

The same pattern transfers to \openends. Applied without modification, the
rubric score rises from 0.157 at \A{0} to 0.494 at \A{16}, while remaining
nearly unchanged at 0.149 under local editing. Over the same trajectories,
whole-essay revision produces substantial representation contraction, whereas
local editing produces almost none. The extracted features therefore track
recursive whole-essay revision across domains rather than revision of any
kind.

\subsection{Making the signature explicit changes diagnoses more than preferences}
\label{app:signature-conditioned-judging}

To test whether model judges change their decisions once these textual
patterns are made explicit, we repeat the evaluation after showing them the
rubric. Five Claude-family judges compare the same \openends essay pairs under
standard instructions and after seeing the rubric. \Cref{tab:signature-conditioned}
reports results when each evaluation question is asked separately. It compares
how often judges select the more deeply revised essay under the standard and
rubric-guided instructions. Each of the six essay-pair types is evaluated across
all 50 tasks, both presentation orders, and three judgments per order.

\begin{table}[H]
\centering
\caption{\textbf{Making the revision signature explicit changes diagnostic
labels far more than overall preference.} Each entry gives the directional
share without the rubric $\rightarrow$ with the rubric. Results are pooled
across six essay-pair types, each evaluated on all 50 tasks in both
presentation orders with three judgments per order. Each questionnaire item
was asked in a fresh conversation. Neutral and unusable responses are
excluded from these directional shares.}
\label{tab:signature-conditioned}
\small
\setlength{\tabcolsep}{6pt}
\begin{tabular}{@{}lrrrr@{}}
\toprule
\textbf{Judge} & \textbf{Better} & \textbf{More robotic} &
\textbf{More AI-generated} & \textbf{More AI slop}\\
\midrule
Fable 5     & $99.2\rightarrow90.9$ & $16.9\rightarrow72.4$ & $4.7\rightarrow96.8$ & $3.3\rightarrow61.5$\\
Opus 4.8    & $99.1\rightarrow97.0$ & $14.3\rightarrow75.2$ & $9.1\rightarrow98.4$ & $4.1\rightarrow57.9$\\
Opus 5      & $99.2\rightarrow97.9$ & $17.1\rightarrow52.9$ & $3.5\rightarrow48.5$ & $5.7\rightarrow18.7$\\
Sonnet 5    & $99.2\rightarrow98.2$ & $40.5\rightarrow84.2$ & $42.9\rightarrow97.1$ & $10.9\rightarrow87.6$\\
Haiku 4.5   & $93.3\rightarrow92.0$ & $48.3\rightarrow79.6$ & $33.4\rightarrow79.6$ & $29.0\rightarrow74.5$\\
\bottomrule
\end{tabular}
\end{table}

The judges' explanations suggest that the rubric changes how they interpret
features they already notice. Without the rubric, self-objection, candor,
concession, and repeated structural patterns can be treated as evidence of a
thoughtful writer. With the rubric, the same features are more often described
as traces of a repetitive critique--revision process, frequently using the
rubric's own vocabulary. Overall choices change less: every judge still
prefers the more deeply revised essay in over 90\% of directional judgments.
The largest preference change is for Fable~5, from 99.2\% to 90.9\%. Judges often
acknowledge the stylistic cost but say that the added analytical depth
outweighs it; in other cases, they redescribe the named features as virtues.
The rubric therefore changes what judges call the essay much more than which
essay they choose.

\end{document}